**Russian Academy of Sciences**
**Institute of Control Sciences**

**Dmitry A. Novikov**

# LEARNING CURVES:

## Mathematics, Psychology, Cybernetics, Machine Learning

The monograph is devoted to mathematical models of iterative learning – the repeated performance, by a learning system (natural or artificial), of the same actions under constant external conditions and an unchanging goal. It systematizes more than thirty models of learning curves proposed over the past century in psychology, cybernetics, control theory, and machine learning.

The core of the book is a general mathematical model of activity and experience formation, within which these approaches turn out to be special cases of a single construction: the shape of the learning curve is determined by the probability distribution of the states of the uncertainty factor, by the probabilities of mastering and forgetting, and by the structure of interaction among the components of activity. Exponential, logistic, and power-law curves are obtained as special cases of this model; problems of optimal learning and models of fatigue, rest, and self-reflection are presented. A separate chapter addresses learning curves in machine learning: the three distinct meanings of this notion, scaling laws, nonmonotonic curves, and the problem of choosing the training distribution. The book concludes with a computational experiment that measures the distinguishability of the mechanisms generating learning curves and quantitatively separates the contributions of the environment and the learner to the shape of the curve.

The book is intended for researchers, university teachers, doctoral candidates, and students specializing in mathematical psychology, cybernetics, and machine learning.

# CONTENTS

# PREFACE

How many times must an action be repeated before one learns to perform it? The question sounds mundane, which makes it all the more galling that no precise answer exists to this day. There is, however, something almost as valuable: we know rather well *how* the error shrinks from one attempt to the next. Plot the attempt number along the horizontal axis and the error along the vertical, and you obtain a *learning curve*: at first it drops steeply, then ever more gently, until it almost settles onto a horizontal line. The surprising thing is that the very same curve has been discovered again and again – in the psychology laboratory, at an aircraft factory, in automata theory, and in the data center where a large language model is being trained. Each time it was given a new name and greeted with fresh astonishment.

**Scene one. Berlin, 1885.** Hermann Ebbinghaus memorizes nonsense syllables – by himself, on himself, for years, with an accountant's precision. He set out to determine how quickly what has been learned is forgotten, and obtained the first quantitative memory curve in the history of psychology. Psychology ceased to be a purely descriptive science: the process of forgetting now had a graph.

**Scene two. Indiana, 1899.** William Bryan and Noble Harter spend months measuring how telegraph operators send and receive Morse code. Speed climbs, then runs into a wall – the famous “plateau” – and a few weeks later climbs again. The explanation proved profound: on the plateau the learner is restructuring the skill, moving from letters to words and from words to phrases. For the first time, the learning curve spoke about the inner workings of the one who learns.

**Scene three. An aircraft factory, 1936.** The engineer Theodore Wright notices that every time the cumulative number of aircraft produced doubles, the labor required to assemble one aircraft falls by the same percentage. Out of this observation grew an entire industry – experience curves in cost planning and strategic management. The psychological curve turned out to be an economic law. Note that Wright's curve describes a factory rather than a person. It is the collective that learns, and the experience it accumulates lives in the organization longer than any individual worker.

**Scene four. Cybernetics, 1950s–1960s.** Robert Bush and Frederick Mosteller describe a rat in a maze by a difference equation for the probability of a correct response. Mikhail Lvovich Tsetlin sets finite automata loose in a random environment and watches them “grow smarter.” W. Ross Ashby builds the homeostat. Machines had begun to learn – and their curves proved indistinguishable from those of the rat and the telegraph operator. This could no longer be attributed to physiology.

**Scene five. The present day.** The training of artificial neural networks (ANNs) is described by scaling laws: the error decreases as a power law in the volume of data, the number of parameters, and the compute budget, with exponents that remain stable across five or six orders of magnitude of resources. Engineers planning the training of the next model are using Wright's curve – only instead of aircraft they have tokens.

The question is what a rat, a telegraph operator, an aircraft factory, and a transformer have in common[1]. The answer “they all learn” explains nothing: they learn in different ways and on utterly different material. Over a hundred years, several dozen mathematical models have accumulated, and almost every one explains its own fragment by its own means. One model derives the curve from the kinetics of a chemical reaction, another from the limited capacity of a communication channel, a third from the law of radioactive decay, a fourth from game theory, a fifth simply postulates an exponential and moves on. Each is convincing on its own; together they amount to a collection with no theory behind it. Edwin Guthrie had reason to write, as far back as 1935, that no general learning curve exists.

This book is an attempt to show that he was wrong – though for a good reason: in Guthrie's day the right language did not exist. That language has appeared only recently, and its central notion is experience (the totality of practically assimilated knowledge, skills, abilities, and habits – individual experience). In pedagogy this category was emphasized by A.M. Novikov (in his book “Foundations of Pedagogy,” 2010). The general probabilistic model of experience formation described in Chapter 8 was proposed by M.V. Belov (and published in our joint monograph “Models of Technologies,” 2019), and many of the results of Chapters 7–11 were obtained jointly.

Imagine a learner (a person, a collective, an automaton, an ANN) who, time after time, encounters situations drawn from some set. Experience is the set of situations for which the learner already knows what to do. The learning level is the probability that the next situation to arise is among those already mastered. Nothing more needs to be postulated: the learning curve is derived from these definitions, and its shape is wholly determined by how frequently different situations occur and how reliably they are mastered and forgotten.

[1] *In the mid-1990s, this question was put to the author of this book (then a young doctoral candidate) by his father, A.M. Novikov, whose habilitation thesis in the 1980s had been devoted to the formation of labor skills. The attempt at an answer was the work "Regularities of Iterative Learning." That attempt was not very successful, since no general model could be found at the time; over the following quarter of a century, however, it worked out, and the results are summarized in this book.*

If all situations are equally likely, one obtains the classical *exponential*, which was derived independently in a dozen twentieth-century models. If the occurrence of situations follows a *power law* – a few typical cases and a long tail of rare ones – the curve becomes a power law, corresponding to “complex” activity: assembly, repair, debugging, language acquisition, the training of a neural network. If the intensity of mastering itself depends on the level attained, logistic curves appear. If one averages the exponential curves of many learners whose rates differ, a power-law curve emerges once again – and the famous “*law of practice*” turns out to be an artifact of averaging. Forgetting, fatigue, rest, experience sharing in a collective, and skill hierarchies are added to this construction as separate, substantively transparent mechanisms, without building new models from scratch.

The same apparatus, unexpectedly, also describes processes that have no direct relation to learning: the testing of complex systems and the verification of their characteristics, software testing, the adoption of new technologies in production. There, too, everything reduces to experience – to the share of possible situations that have already been encountered and dealt with.

This work does not declare the earlier models wrong: each is correct in its own domain, and the aim is to give them their place. Hull's exponential, Thurstone's hyperbola, Bush and Mosteller's logistic curve, Newell and Rosenbloom's power “law of practice,” and the modern *scaling laws* of machine learning are different cross-sections of one construction (rather than competing hypotheses about the nature of learning), corresponding to different assumptions about the environment and the learner. This is why they could not refute one another in a hundred years of dispute.

The shape of the learning curve turns out to be a characteristic chiefly of the environment, and only secondarily of the learner – more precisely, of the occurrence distribution of the situations the learner encounters (the conditions under which this conclusion applies are stated in Chapter 18). The exponential corresponds to a homogeneous environment; the power-law curve, to an environment whose distribution has a “heavy tail” of rare situations – that is, to the complex character of the activity being mastered.

This thesis is nontrivial and, more importantly, polemical with respect to prevailing practice. A century of the psychology of learning has been spent trying to “extract” the learner's inner workings from the shape of the learning curve – from the strengthening of S–R bonds to chunking. The claim that the shape of the curve primarily reflects the statistics of the task rather than the architecture of the solver is empirically testable and, if true, devalues a large part of those attempts. The same idea has been voiced in the machine learning literature in recent years (see Chapter 17); in fact, it is far from new – in “The Sciences of the Artificial,” in the middle of the twentieth century, H. Simon wrote: “The apparent complexity of its behavior over time is largely a reflection of the complexity of the environment in which it finds itself.”

This thesis also has a practical side, for the sake of which the whole enterprise was undertaken. If the shape of the learning curve is determined by how the environment is arranged, and the learning environment is designed by someone – a teacher, a process engineer, the developer of a training set – then the learning curve can also be “assigned,” that is, controlled. Here, too, the answers run counter to expectation. The distribution of practice sessions over time, over which so many lances have been broken, has no effect at all on the final result in the basic model: only the total number of attempts matters. The composition of the training material, by contrast, matters decisively – and when the number of presentations is limited, rare situations should be neglected entirely rather than allotted “at least a few” examples, as is customary. A training sample tailored to the frequencies of real work is good only for short training; for long training it should, on the contrary, be flattened.

This story also has a sobering moral, and it is worth giving warning of it at once. One and the same observed curve is generated by several fundamentally different mechanisms. On seeing a power-law curve, one cannot conclude that the learner is built one way rather than another: the same graph is produced by a spread of individual rates, by a heavy tail of rare situations, and by a power-law spectrum of the task. The beast cannot be reconstructed unambiguously from its tracks. This is not a defect of the theory but an honest result of it, and it should be taken seriously – especially by those who try to judge the workings of intelligence, natural or artificial, from a learning curve.

Still, the situation is not hopeless, and here our generation has an advantage over Ebbinghaus and Guthrie. For a hundred years, learning theory dealt with systems whose inner workings were unknown and inaccessible: one cannot look inside a rat or a telegraph operator; one can only form hypotheses – and we have just seen that the curve cannot test them. A trainable artificial neural network is the first learning system in history whose construction is fully known and whose training conditions can be set arbitrarily: the experiment can be repeated any number of times, one can assign any occurrence distribution of situations, and forgetting can be switched on and off. What for a century remained a matter of plausible reasoning becomes, for the first time, a matter of controlled experiment. To my mind, this is the most interesting thing that has happened to learning curves in a hundred years, and so the seventeenth and eighteenth chapters, which conclude this book, essentially open the next one.

**How the book is organized.** The first two chapters introduce the language and classify the models. Chapters 3–6 are a journey through the century: descriptive models, analogies with physical and cybernetic systems, information-theoretic models, models of collective behavior; they are worth reading if only to appreciate the ingenuity of our predecessors. Chapters 7–9 set out the general model of activity and experience; this is the mathematical core of the book. Chapters 10–12 show how learning curves in models of technologies, generalized curves and – separately and in detail – power-law curves, together with their experimental confirmations, are obtained from it. Chapters 13–14 pass from description to control: how to teach optimally and what can be guaranteed at all. Chapters 15–16 are devoted to fatigue, rest, and self-reflection; Chapter 17, to machine learning; Chapter 18, to the computational verification of the foregoing: it measures whether the mechanisms generating learning curves can be distinguished from realistic accuracy data, separates the contributions of the environment and the learner to the shape of the curve, and checks the analytical results on a learning system of known construction. At the end come a consolidated system of notation, the list of references, and the subject index.

There is no need to read the book straight through. For a practitioner interested in organizing instruction, the first, twelfth, and fifteenth chapters suffice. A mathematician should start with the seventh. Someone coming from machine learning would do better to open Chapter 17 and move backward from there: recognizing old acquaintances in new notation is an instructive experience in itself. The formal arguments are arranged so that they can be skipped without losing the thread: the conclusions of each chapter are collected separately. Chapter 18 is addressed to those interested in experimental data processing and model verification: it can be read immediately after Chapters 12 and 15.

The book ends with a test. Over a hundred years, a multitude of explanations have accumulated here, each consistent with the observations; the question that was almost never asked is whether the hypotheses can be distinguished from one another at all on the data available to an experimenter. Chapter 18 poses this question directly and answers it by computation. The answer is sobering: a substantial part of the century-long dispute was conducted in a region where the hypotheses cannot, in principle, be distinguished on the existing empirical evidence.

The book is addressed to researchers and university teachers, doctoral candidates and students – psychologists, educators, specialists in control theory and operations research, production economists, and developers of machine learning systems. But I hope that even a reader far removed from formulas will find a story here: how scattered observations of rats, telegraph operators, aircraft, and neural networks come together into a single picture.

I am grateful to my colleagues at the V.A. Trapeznikov Institute of Control Sciences of the Russian Academy of Sciences for many years of discussion of these topics, and to the readers of my book “Regularities of Iterative Learning,” published more than a quarter of a century ago, whose questions and comments strongly influenced the content of the present monograph[2].

*D.A. Novikov*
*Moscow*, 2026

[2] *The author used large language models: 1) for formatting and typesetting the book's text, 2) as a demanding reviewer, and 3) for the computations of Chapter 18.*

# INTRODUCTION

Iterative learning – learning under strictly repetitive conditions – is one of the simplest kinds of learning and occurs in a wide class of phenomena: the formation of all sorts of skills, the assimilation of information by humans, animal learning (the development of conditioned reflexes), and the training of technical and cybernetic systems. Various aspects of iterative learning are studied in pedagogy, in human and animal psychology and physiology, in control theory, and in other sciences.

The present work is devoted to describing mathematical models of iterative learning and pursues the following aims:

– first, to give a reasonably complete, though of course not exhaustive, analytical survey of the models of iterative learning that exist today, proposed by different authors in different years (more than thirty such models are considered below), including those proposed by the author of this work;

– second, on the basis of an analysis of the models described, to attempt to identify and explain the most important general regularities and mechanisms of iterative learning, and to assess the capabilities of mathematical modeling as a method for studying iterative learning.

Since the book is devoted to describing and studying mathematical models of iterative learning, we must first of all define what is meant by a “model” and by “iterative learning.”

The term “*model*” we shall use in its broadest sense, as “an analogue of a certain fragment of natural or social reality, … a stand-in for the original in cognition and practice”; a mathematical (abstract) model is “an interpretation of a system of logico-mathematical propositions” (Philosophical Encyclopedic Dictionary. – Moscow: Sovetskaya Entsiklopediya, 1983, p. 382).

*Learning* in the general case is “the process and result of acquiring individual experience” (Concise Psychological Dictionary. – Moscow: IPL, 1985, p. 201).

We shall consider in detail only one kind of learning, namely *iterative learning* (from the Latin iterativus – repeated) – the repeated performance, by a learning system (living or non-living – technical or cybernetic), of actions, trials, attempts, and so on, aimed at a fixed goal under constant external conditions. Iterative learning (IL) underlies the formation of skills in humans and of conditioned reflexes in animals, as well as the training of many technical (physically embodied) and cybernetic (abstract-logical) systems, and is a subject of study in educational and engineering psychology, psychophysiology, pedagogy, control theory, and so on – and, in recent years, in machine learning. IL is among the comparatively simple kinds of learning, and its study broadens our understanding of the mechanisms of learning in general.

The constancy of external conditions makes it possible to describe IL quantitatively in the form of graphs – *learning curves* (LCs), which plot a criterion of the learning level, or the error, against time or against the number of repetitions (iterations).

Abundant experimental evidence indicates that the most important general regularity of iterative learning in living systems (humans, groups of people, animals) and non-living systems (pattern recognition systems, probabilistic automata with variable structure, ANNs, etc.) is the decelerating-asymptotic character of learning curves: they are monotone, the rate of change of the learning-level criterion decreases with time, and the curve itself tends asymptotically to some limit.

We shall be interested mainly in the following questions: what accounts for the regularity – common to iteratively learning systems of the most varied nature – that consists in the decelerating-asymptotic character of LCs? In what cases, and why, do LCs turn out to belong to one class or another (exponential, power-law, logistic LCs)?

There are various approaches to answering these questions: the study of experimental data (phenomenological description); the analysis of the psychophysiological or technical characteristics of the learning systems, their structure, and the principles of interaction of their constituent elements; the construction and study of mathematical, simulation, and other models of IL; and so on. We shall attempt to examine the general regularities of IL by studying its models.

Thus, the object of study in the present work is iterative learning, and the subject of study is its quantitative regularities common to systems of living and non-living nature, the main research method being mathematical modeling. The aim of the work is to provide a theoretical justification and explanation of the general regularities of IL; accordingly, its tasks are to analyze known – and to construct a number of new – general (and derived particular) mathematical models of iterative learning; to establish the adequacy of the models to real systems; and to examine the possibility of explaining known, and predicting new, properties of iteratively learning systems and of the IL process by means of modeling.

Two methods of model construction are distinguished in general, and both can accordingly be used to construct models of iterative learning: the direct method and the inverse method.

With the *direct method*, one makes certain assumptions about the functions, composition, and structure of the learning system and about the mechanisms of interaction of its constituent elements. Then, on the basis of the assumptions introduced and the regularities “built into” the model, the behavior of the model is studied and its correspondence to the behavior of the modeled system is analyzed. The explanatory and predictive power of the model is determined by the generality of the hypotheses used in constructing it. Clearly, even if the model and the modeled system behave identically, the laws of interaction of their elements – and indeed their structures – may have nothing in common. Nevertheless, if the hypothesis that the model is “built” the same way as the learning system is borne out, then the analysis of the model makes it possible to transfer a number of results, and recommendations for organizing its more expedient operation, to the modeled system itself. For example, recommendations on how to raise the effectiveness of learning within a given model can sometimes be used to choose the optimal organization of a real instructional process (reducing the time spent on training, cutting costs, increasing the productivity of the learning system's actions, etc.).

Note that the possibility of such transfer is not limited to recommendations of a qualitative character. If the shape of the learning curve is determined first and foremost by the occurrence distribution of the situations the learning system encounters (this thesis is substantiated in Chapters 8, 9, and 12), and the conditions under which training is conducted are shaped by a designer, then that distribution itself becomes a control variable, and the learning curve becomes an object of control rather than of description alone. The corresponding problem is posed and solved in Chapter 17: for a given occurrence distribution of situations in the operating (*deployment*) mode and a limited number of training presentations, the optimal *training distribution* is written out explicitly (Proposition 39), and its properties prove counterintuitive (Proposition 40): when the number of presentations is small, training should be concentrated on frequent situations more strongly than the deployment mode would suggest, and rare situations should be neglected entirely rather than allotted a small share of examples; as the number of presentations grows, the optimal training distribution tends to the uniform one regardless of the deployment distribution.

The second, *inverse method* of model construction consists in searching for the initial assumptions and premises that lead to the required properties of the model [3, 5]. For example, if the trajectory of some system and its structure are known, then, following the inverse method, one can sometimes find the class of laws of interaction of the system's elements with one another and with the environment that produce the observed behavior. The “internal workings” of the model may then differ greatly from the “workings” of the modeled system. For example, if different assumptions about the laws of interaction lead to one and the same result, then, lacking additional information, one cannot say unambiguously which of the equivalent models corresponds to the real system.

The most striking example of such ambiguity is provided by Chapter 17: three different mechanisms – a spread of individual learning rates, a power-law spectrum of the task being solved, and a heavy tail of the occurrence distribution of situations – generate power-law learning curves that are indistinguishable in shape. Consequently, attempts to judge the construction of a learning system from its observed learning curve – attempts that make up a substantial part of the century-long history of the question – are unsound without information external to the curve itself. A quantitative measure of this ambiguity – at what volume and accuracy of data the mechanism can nevertheless be recovered – is obtained by computational experiment in Section 18.2.

The division into direct and inverse methods of model construction is rather conventional: most of the IL models known today use both approaches to one degree or another. The process of constructing a model (mathematical, simulation-based, etc.) is, as a rule, iterative. First the researcher makes assumptions about the structure of the model and the laws of interaction of its elements, consistent with the available information about the modeled system (the direct method). Then the behavior of the model is compared with the behavior of the original, and on the basis of this comparison the accepted hypotheses and assumptions are revised and the premises are “minimized” (the inverse method), after which the behavior of the model is studied again, and so on. Roughly speaking, successful application of the direct method yields sufficient conditions (of one degree of generality or another) for adequacy, whereas the aim of the inverse method is to find necessary conditions for adequacy. It must therefore be acknowledged that the inverse method is the more constructive one, since a model built with its help supports better-grounded conclusions about the internal workings, mechanisms, and processes of the real modeled systems. At the same time, it is clear that the researcher then faces far greater difficulties.

It follows from the above that many direct models of one and the same real system or process can be built. It is very rare, however, to create a model adequate to the original not only in behavior but also in structure, mechanisms of operation, and so on. Those rare cases in which the structure and properties of a model can be derived and identified unambiguously (of necessity) from information about the modeled system should be regarded as fortunate exceptions to the general rule. In modeling most complex systems (especially biological and socio-economic ones), including in modeling iterative learning, one should speak of a harmonious combination of the direct and inverse methods.

Let us quote one existing opinion on the possibility of creating a general model of iterative learning (E. Guthrie): “For many years investigators have been inspired by the hope of discovering the curve of learning. There is general agreement that the curve changes more rapidly after the start of practice; as practice continues this rate gradually diminishes until the physiological limit set by the learner's nature is reached… There is, of course, no ideal standard curve of learning or curve of forgetting. Everything depends on previous practice of the component actions and on the skills already formed… In other words, no general learning curve exists.” [120, p. 179].

The opinion of E. Guthrie quoted above is, perhaps, too pessimistic. Everything depends on what one means by the “generality” of a model. If “general” means a universal model that explains and generalizes all known models and is a priori capable of explaining all possible, as-yet-unknown effects observed in iterative learning, and is adequate at any level of detail for an arbitrary system, then the possibility of creating such a model does indeed seem problematic today.

An indirect argument against this pessimistic view is provided by the following circumstance, examined in Chapter 17. Both lines of explanation of power-law learning curves established in Chapter 12 – the averaging of exponential curves over a spread of individual rates, and a power-law occurrence distribution of situations – were independently reproduced in the theory of training artificial neural networks: on incomparable material, by different means, and at an interval of almost half a century; moreover, not only the qualitative conclusions coincided but also the formulas relating the exponents. The coincidence of results obtained independently and in such different subject areas should be regarded as evidence that general quantitative regularities of iterative learning do exist and admit a unified description.

A large number of studies are known at present that explain, under various assumptions and premises, the regularities of IL for specific systems. In our view, however, most of the existing models lack sufficient generality. It therefore makes sense to speak of creating a maximally general model of IL (or a suite of such models) using minimal assumptions about the structure of the learning system, the properties of its constituent elements, and the character of their interaction – and of identifying those common assumptions, hypotheses, and so on that are used in the known models and must be used in any mathematical model of IL.

The living systems of interest to us are large and complex, both in the number of their constituent elements and in the diversity of the links among them [36, 145, 330, 331]. In technical systems and in models of living systems the researcher can artificially limit complexity, making the system amenable to analysis. For instance, at present only the properties of individual elements of these living systems – neurons, synergies, and the like – can be described approximately; their characteristics can be measured, and the links among them described, with one degree of detail or another. Sadly, however, no sufficiently complete answer has yet been obtained to the question of how the brain functions and how the properties of individual neurons give rise to the properties of their groups, of individual subsystems, and of the brain as a whole that we observe.

The limitations of current scientific knowledge in understanding the mechanisms of functioning of biological and social systems make the task of modeling iterative learning even harder: if we have no clear idea of the properties of the real system, it is unclear what adequacy of model and system at the level of “internal workings” should mean. This is probably why most IL models are phenomenological in character, describing the aggregated dynamics of the outcome characteristics of learning without “looking inside” the modeled system.

A source of such external information has appeared only recently. Machine learning systems have a known construction; in them the researcher can arbitrarily vary the structure of the environment, the size of the training sample, and the forgetting mechanism – that is, they admit a fully controlled experiment, impossible with humans and animals. The above limitation of the inverse method thereby ceases to be fundamental: assumptions about the internal workings of the learning system, which in psychology are forced to remain hypotheses, can here be tested directly. The formulations of the corresponding problems and the first results are collected in Chapter 17, and the author considers this direction quite promising. The results of the corresponding computational experiments, including a direct “check” of a number of propositions on an artificial neural network, are given in Chapter 18.

Let us try to state, in general terms, what kind of conclusion we would like to obtain in this work. One can hardly hope that for iteratively learning systems a universal law on the level of the fundamental laws of nature will (ever) be obtained, or that a corresponding general formal result will be proved, since this would require introducing a system of axioms – postulates whose self-evidence may prove (and in the existing models does prove) far from indisputable. Consequently, it is desirable to formulate and substantiate a regularity that would, first, explain the experimentally observed behavior of iteratively learning systems and, second, possess the greatest possible generality (i.e., be applicable to the widest possible class of learning systems and require minimal assumptions and premises).

Note that most of the known and used principles and laws of the functioning of biosystems have the character of regularities or hypotheses. To illustrate this claim, and without pretending to completeness, let us briefly list some well-known principles of the functioning of biological systems.

1. **The principle of least action**. When some change occurs in nature, the quantity of action required for that change is the least possible [15, 332].

2. **The law of stable disequilibrium** (E.S. Bauer). All living systems, and only living systems, are never in equilibrium and, at the expense of free energy, perform constant work against the equilibrium required by the laws of physics and chemistry under the corresponding external conditions [15].

3. **The principle of the simplest construction** (N. Rashevsky). The particular structure or construction of a living system that we actually find in nature is the simplest of the possible structures or constructions capable of performing the given function or set of functions [15].

4. **The feedback principle** [330 and others] (see also the principle of the functional system of P.K. Anokhin [14]). It is appropriate to mention here the principle of anticipatory reflection of reality: a complex adaptive system reacts not to an external influence as a whole but to “the first link of a repeatedly recurring successive series of external influences.” A necessary condition for such anticipatory reflection is the successiveness and repeatability of external phenomena (in the case of iterative learning – the constancy of the external conditions and of the goals of learning) [12, 14, 189].

5. **The principle of least interaction** (I.M. Gelfand, M.L. Tsetlin). Nerve centers strive to reach a situation in which the afferentation (from the Latin afferentis – bringing in; that is, the information and control flows and signals transmitted in the central nervous system) is minimal. In other words, a system operates expediently in some external environment if it strives to minimize its interaction with the environment [106, 300]. In modern approaches, free energy is proposed as such a criterion [103, 231].

6. **The principle of probabilistic functioning of the brain** (A.B. Kogan). No individual neuron has an autonomous function – that is, none is a priori responsible for solving a specific task; tasks are distributed in a fairly random manner [15] (see also [92]).

7. **The principle of hierarchical organization**, in particular of information processing by the brain (N.M. Amosov, N.A. Bernstein, G. Walter,

W.R. Ashby). Attaining the overall goal is equivalent to attaining a set of subgoals [88, 151, 189]. “… in every complex system one can distinguish controlling and working levels” [8, p. 81].

8. **The adequacy principle** (W.R. Ashby, Yu.G. Antomonov, and others). The complexity of the controlling system (the dynamics of its changes) must be adequate to the complexity (the rate of change) of the controlled processes [16]. In other words, the “capacity” of the regulator sets an absolute limit on control, however great the capabilities of the controlled system [23]. For modern interpretations of the adequacy principle, see [208, 295].

9. **The principle of probabilistic forecasting** in the construction of actions (N.A. Bernstein). The world is reflected in the form of two models: a model of the needed future (probabilistic forecasting based on previously accumulated experience) and a model of the accomplished (which unambiguously reflects observed reality) [51, 52, 189]. The following definition of learning fits this approach well: “The learning of a system consists in improving, in accordance with its past successes and failures (experience), its internal model of the external world” [281, p. 228].

10. **The principle of selecting the necessary degrees of freedom** (N.A. Bernstein). At the start of training, more degrees of freedom of the learning system are engaged than is necessary to attain the goals of training [13, 50, 204, 308]. In the course of training the number of “participating” variables decreases – inessential variables are “switched off” (cf. the phenomena of generalization and concentration of nervous processes – I.P. Pavlov, A.A. Ukhtomsky, P.V. Simonov, and others) [50–52, 204, 23].

11. **The principle of the necessary destruction of determinism** (Yu.G. Antomonov and others). To attain a qualitatively new state and raise the level of organization of a system, it is necessary to destroy (restructure) the existing deterministic structure of links among the system's elements formed by prior experience [16].

12. **The requisite variety principle** (W.R. Ashby). This principle is quite close in meaning to the adequacy principle: to solve the task before it, a system must possess the corresponding variety (of states, functions, capabilities, etc.); that is, the system must be adequate to the task in the sense of variety (complexity) [23].

13. **The principle of natural selection** (S.M. Dancoff). In systems that have become efficient as a result of natural selection, the variety of mechanisms and the capacity of the information transmission channels will not significantly exceed the minimum required [19, 307, 24, p. 202].

14. **The principle of deterministic representation** (J. Kozielecki and others). In modeling individual decision making, it is assumed that the individual's representations of reality contain no random variables or uncertain factors (the consequences of decisions depend on strictly defined rules) [151].

15. **The principle of complementarity (incompatibility)** (N. Bohr, L.A. Zadeh). High precision in describing a system is incompatible with its great complexity. This principle is sometimes understood more simply: to a first approximation, the real complexity of a system and the attainable precision of its description are inversely proportional.

16. **The monotonicity principle** (“do not lose what has been achieved,” W.R. Ashby). In processes of learning, self-organization, adaptation, and the like, the system on average does not move away from the positive result already attained (the equilibrium position, the goal of learning, etc.) [23, 24, 324].

At first glance, the principles of biosystem functioning listed above can be roughly divided by approach into natural-science approaches (e.g., Nos. 1, 2, 5, 8, 15), empirical approaches (e.g., Nos. 4, 6, 10, 11, 14, 16), and intuitive approaches (e.g., Nos. 3, 7, 9, 12, 13). The physical approaches (“laws”) reflect the general regularities, constraints, and capabilities of biosystems imposed by the laws of nature. The empirical principles are, as a rule, formulated on the basis of analyzing experimental data, the results of trials and observations, and are more local in character than the natural-science ones. Finally, the intuitive laws and principles (which, in principle, should not contradict the natural-science ones and should be consistent with the empirical ones) are the least formal and universal, resting on intuitive notions and common sense.

In fact, closer examination shows that all the “natural-science” principles listed above are really empirical and/or intuitive. For example, the principle of least action, seemingly a classical physical law, is formulated for mechanical systems (it has analogues in optics and other branches of physics). Its unadapted use in the study of biological systems is, generally speaking, not entirely correct or well founded. That is, the claim that biosystems satisfy the principle of least action is merely a hypothesis introduced by researchers and not, as of today, supported by rigorous justification.

Thus, the known principles (and laws) of biosystem functioning fit one of the following formulations. A regularity: “if a system has a certain (definite) internal construction, then it behaves in a corresponding (definite) way”; or a hypothesis: “if a system behaves in a certain (definite) way, then it most likely has a corresponding (definite) internal construction.” The qualifier “most likely” is essential: statements of the first type establish sufficient conditions for the observed behavior to occur (see the description of the direct and inverse methods above) and can be partially or fully confirmed experimentally; statements of the second type have the character of hypotheses – “necessary” conditions (in most cases conjectural and unproven, serving an explanatory function) imposed on the structure and properties of the system on the basis of its observed behavior.

Hence, on the basis of an analysis of the models studied in this work, it is desirable to formulate a regularity of the form “if the learning system has the following properties … and operates under the following conditions …, then its learning curves will be exponential (power-law, logistic, …),” and – as the actual explanation of the regularities of IL – a hypothesis of the form “if the learning curves of some iteratively learning system are exponential (power-law, logistic, …), then the system most likely has the following properties … and operates under the following conditions ….”

So we see that the principles of biosystem functioning listed above are either empirical or intuitive. Accordingly, two lines of research into iterative learning, and two ways of formulating and explaining its mechanisms, can be distinguished. The first is the analysis of experimental data. A survey of the experimental literature on IL (there are thousands of such works) lies beyond the scope of the present study, though it is safe to say that in most cases the experimental dependences are approximated by decelerating-asymptotic curves [204, 241, 283, and others]. The second approach – the construction and analysis of models – is considered below. The analysis of known models, together with the synthesis and study of new mathematical models of IL, will, as the subsequent exposition shows, make it possible to generalize approaches to modeling iterative learning and to explain certain regularities not only of IL but also of processes of control, self-organization, and adaptation for a very broad class of complex systems.

**The logic of the exposition.** This book is built as a movement from multiplicity to unity and then back – from unity to its special cases. First (Chapters 1 and 2) the language of the quantitative description of iterative learning and a classification of its models are introduced. Then (Chapters 3–6) an analytical survey is given of the models proposed over the more than century-long history of research in psychology, physiology, pedagogy, cybernetics, and control theory. Each of these models explains the decelerating-asymptotic character of learning curves, but does so “in its own language” – through the kinetics of chemical reactions, the limited capacity of a commu-nication channel, the law of radioactive decay, the collective behavior of automata, and so on. The mutual incommensurability of these explanations is the problem this book was written to solve.

The answer is given in Chapters 7–9, which set out the general mathematical model of activity and experience formation [40, 43, 44]. In it, the learning level is defined as the probability that the realized value of the uncertainty factor has already been encountered by the learner, successfully mastered, and not forgotten. Under this definition the learning curve is derived, and its shape is fully determined by the probability distribution of the states of the uncertainty factor, the probabilities of mastering and forgetting, and the structure of interaction among the components of activity. The models of Chapters 3–6 turn out to be special cases of this construction – the correspondence between them and the models of Chapters 9–14 is tabulated in the Conclusion.

The subsequent chapters progressively concretize the general model. Chapter 10 carries it over to models of the development and adoption of technologies of complex activity; Chapter 11 systematizes exponential, logistic, and generalized learning curves; Chapter 12 separately investigates power-law curves, their nature and origins, accompanying the theoretical results with the processing of experimental data. Chapters 13 and 14 make the transition from descriptive models to normative ones: the first poses and solves the problem of optimal iterative learning, the second presents bounds on learning curves. Finally, Chapters 15–17 extend the basic model to the effects of fatigue and rest, to processes of self-reflection, and to learning curves in machine learning. The final chapter closes the exposition back onto its beginning: it shows that the learning curves of modern trainable systems are described by the apparatus constructed here with virtually no modification, while continuing the movement “from unity to special cases” within the book itself. Thus the problem of choosing the training distribution (Propositions 39 and 40) contains the earlier Propositions 13 and 16 on the uniform partition of the set of values of the uncertainty factor as a limiting case corresponding to an unlimited training budget. The exposition concludes with Chapter 18, which contains a computational experiment: it measures the distinguishability of the mechanisms generating learning curves, assesses the contributions of the environment and the learner to the shape of the curve, and checks the previously obtained analytical results on an artificial learning system of known construction.

**Conventions of the exposition.** The system of notation is uniform throughout the book and is given separately at the end of the monograph. Propositions, figures, and tables are numbered continuously throughout the text; formulas are numbered continuously within each chapter, the formula number including the chapter number. The description of each model in Chapters 3–6 follows a single scheme (description – hypothesis – formal derivations – conclusion – analysis), explained in detail in Chapter 2; the end of a model description or example is marked by a special symbol. The exposition is arranged so that the formal derivations can be skipped without losing the substantive thread: the main results of each chapter are collected in its brief conclusions. The results of the computational experiment of Chapter 18 are numbered separately and called observations, since they are obtained numerically within the examined region of parameter values rather than derived formally from particular assumptions.

**On the order of reading.** The reader interested in the applied aspects of organizing instruction is addressed primarily by Chapters 1, 12, and 15. The reader interested in the mathematical core of the theory should start with Chapter 7. The reader coming from machine learning is best advised to open Chapter 17 and move from it to Chapters 12 and 8. The reader interested in the normative (control) consequences of the mathematical theory of learning is addressed, in addition to Chapters 13 and 14, by Section 17.9. The historical survey is contained in Chapters 3–6 and can be read independently of the rest of the text. The reader interested mainly in experimental data processing and model verification is addressed by Chapter 18, which can be read immediately after Chapters 12 and 15.

**The principle of iterative learning.** Concluding the introduction and looking ahead, let us formulate – by analogy with the general principles of biosystem functioning given above – the essence of this book in the form of a general principle of iterative learning. As promised above, it consists of two parts: a regularity (“construction and conditions → behavior”) and its dual hypothesis (“behavior → most likely, construction and conditions”).

*The principle of iterative learning* (*the principle of the unity of experience*). Regularity: if a learning system – living, technical, or cybernetic – repeatedly performs actions to attain a fixed goal under constant external conditions, where the outcome of each attempt is determined by whether the realized value of the uncertainty factor (the conditions of activity) has already been encountered, successfully mastered, and not forgotten, and the system's characteristics are stationary (the probabilities of mastering and forgetting do not depend on time, and forgetting is negligibly small) – or the system consists of a large number of elements with stationary distributions of independent learning rates – then the learning curve of this system is decelerating-asymptotic, and its specific shape is determined first and foremost by the probability distribution of the states of the uncertainty factor: a homogeneous environment yields an exponential curve; an environment with a “heavy tail” of rare states – as does averaging over a spread of individual rates – yields a power-law curve; dependence of the mastering intensity on the level attained yields a logistic curve.

<u>Hypothesis</u>: if an observed learning curve is decelerating-asymptotic, then most likely the learning took place under a constant goal and constant external conditions, and the internal characteristics of the system (or their averages over a large number of elements) were stationary; the shape of the curve then reflects above all the statistics of the environment rather than the construction of the learning system, and the specific learning mechanism cannot be recovered from the shape of the curve alone without information external to the curve itself.

Let us comment on the principle just formulated.

First, on its status. Principles 1–16 above are, as was shown, either empirical or intuitive. The principle of iterative learning is constructed differently: its direct part, within the *general model of activity and experience formation* (see [40, 43] and Chapters 7 and 8), has the status of a provable statement – the learning curve in this model is derived, and each of the listed shapes is obtained as a rigorous consequence of explicitly stated assumptions (Chapters 9–12, in particular Propositions 18 and 19). Only the converse part retains hypothetical status, and only to the extent that this is unavoidable: a spread of individual learning rates, the spectral structure of the task, and the frequency structure of the environment generate curves indistinguishable in shape (Chapters 12 and 17); the boundary beyond which the mechanism can nevertheless be recovered from data is established in Section 18.2.

Second, on the primacy of the environment. The central content of the principle is the transfer of “responsibility” for the shape of the learning curve from the learner to the environment; a quantitative measure of this transfer is obtained by variance decomposition in Section 18.3. The principle is thereby an application to learning of H. Simon's thesis that the apparent complexity of a system's behavior largely reflects the complexity of the environment in which it operates (see the Preface).

Third, on the relation to Principles 1–16. The principle of iterative learning localizes them: the monotonicity principle corresponds to the negligibility of forgetting; the adequacy and requisite variety principles, to the correspondence between the carrier of experience and the set of values of the uncertainty factor; the principle of the necessary destruction of determinism manifests itself in the nonmonotone dynamics of the entropy of mastered states (Section 10.4); the analogue of the principles of least action and least interaction in normative settings is the independence of the learning outcome from the distribution of training intensity over time (Proposition 23). Stationarity and averaging over a large number of elements, which underlie the principle, are the two assumptions on which, as will be shown, all known models of iterative learning ultimately rest [214, 218].

Fourth, on the normative consequence. Since the distribution of the states of the uncertainty factor in training is shaped by its organizer – a teacher, a process engineer, the compiler of a training sample – it follows from the principle that the learning curve is also an object of control: the optimal training distribution is written out explicitly; with a small budget of presentations it concentrates on frequent situations, excluding rare ones entirely, and as the budget grows it tends to the uniform distribution (Propositions 39 and 40).

Finally, fifth, on the limits of applicability. The principle also delineates its own boundary: qualitatively new effects – nonmonotonicity of learning curves, plateaus, a drop in level after a break, catastrophic forgetting – arise exactly where its conditions are violated: under nonzero forgetting, fatigue, or nonstationarity of the environment and the goal (Chapters 15–17, Proposition 38). A deviation of an observed curve from the decelerating-asymptotic shape should therefore be read as a diagnostic sign that one of its conditions has been violated, rather than as a refutation of the principle.

# CHAPTER 1. LEARNING CURVES: QUANTITATIVE DESCRIPTION AND QUALITATIVE ANALYSIS

This chapter introduces the language in which the entire subsequent exposition is conducted. Before a regularity can be explained, it must be correctly described and measured, so the logic of the chapter is as follows: first we establish under what conditions learning outcomes at different moments of time are *comparable* at all; then a measurable characteristic is introduced – the learning-level criterion; then its universal form (the mismatch); and finally, analytical approximations of the observed dependences.

The structure of the chapter follows this logic. Two aspects of learning – outcome and process – are discussed, and it is explained why the outcome characteristics are the subject of further consideration. Four groups of learning-level criteria are listed – temporal, speed, accuracy, and informational – and it is shown that they all reduce to the mismatch. The *exponential learning curve*, defined up to a linear transformation, is introduced, along with the *learning rate* as an invariant of the corresponding equivalence class. The chapter concludes with a survey of alternative approximations – from *H. Ebbinghaus's forgetting curve* and the equations of L. Thurstone and H. Gulliksen to *logistic curves* and curves with an intermediate *plateau* – and with an analysis of which observed features pertain to the learning mechanism and which are generated by the choice of measurement scale or by averaging over learners.

In studying any system – including a biological one – in conducting a physical experiment, in investigating a black box, and so on, causal and quantitative relations between input and output variables can be established only if the change in the output signal (the response, the system's reaction, the answering action, etc.) is caused by a change in one of the input signals. If two or more input variables change simultaneously, then in general it is impossible to isolate the influence each input has had on the observed change in the output variable.

Two aspects of learning are distinguished. The first aspect is the *outcome* aspect: in learning, the system must attain the required result – a quality of performance with acceptable expenditures of time, energy, and so on. The second aspect is the *process* aspect: the adaptation, the adjustment of the learning system to a certain kind of action in the course of practice, and so on. Accordingly, one distinguishes the outcome characteristics of iterative learning and the characteristics of adaptation [204]. The present work deals with the outcome characteristics of learning (the characteristics of adaptation often exhibit quite different dynamics).

In the case of iterative learning, one may assume that its outcome characteristics are influenced by two input variables: information about the value of the output variable, and the parameters of the surrounding environment – the external conditions. If at some step both input variables changed, the learning outcomes at that step and at the previous one would simply be incomparable: one could not say why the output variable took the value it did – because the learning system behaved accordingly, or because the conditions of its operation changed. The constancy of external conditions is therefore an essential characteristic of IL. For the comparability of learning outcomes at different moments of time (for a quantitative description to be usable), the constancy of the goal of learning is also important, even under constant external conditions.

The learning-level criterion is usually taken as the main outcome characteristic of IL. In the training of real systems, the following characteristics can serve as the learning-level criterion [202]:

– temporal (the time to perform an action or operation, the reaction time, the time spent correcting an error, etc.);

– speed (labor productivity, the speed of reaction, of movement, etc. – quantities inverse to time);

– accuracy (the magnitude of the error in physical units (millimeters, angles, etc.), the number of errors, the probability of an error, the probability of an accurate reaction or action, etc.);

– informational (the volume of material memorized or of information processed, the span of perception, etc.).

Since what follows deals mainly with models of iterative learning proper, for generality of exposition we shall call the outcome characteristic of interest the *mismatch*. Indeed, in all the cases listed above we have either an error (mismatch) function or a characteristic of the system's “trainedness” that can be reduced to some error function. For example, the time to perform an action can be interpreted as a mismatch if the latter is understood as the difference between the current value of the action time and the minimum possible one.

As noted above, iterative learning is typically characterized by decelerating-asymptotic learning curves approximated by exponentials. In general form, an *exponential curve* is described by the dependence

(1.1) $x(t) = x^{\infty} + (x^0 - x^{\infty}) \, e^{-\gamma t}, \; t > 0,$

or by the sequence

$$x_n = x^{\infty} + (x^0 - x^{\infty}) \, e^{-\gamma n}, \; n = 0, 1, 2, .. , m,$$

where $t$ is the learning time, $n$ is the number of iterations (trials, attempts) since the start of learning (learning is assumed to begin at time zero), $x(t)$ $(x_n)$ is the value of the mismatch at time $t$ (at the $n$-th iteration), $x^0$ is the initial value of the mismatch (corresponding to the start of learning), $x^\infty$ is the “final” value of the mismatch (the quantity to which the LC tends asymptotically; in biological systems it is usually regarded as the physiological limit of learning), and $\gamma$ is a nonnegative constant that determines the rate of change of the LC and is called the learning rate ($\gamma$ has the dimension of inverse time or inverse number of iterations). Sketches of the curves (1.1) are shown in Figures 1 and 2.

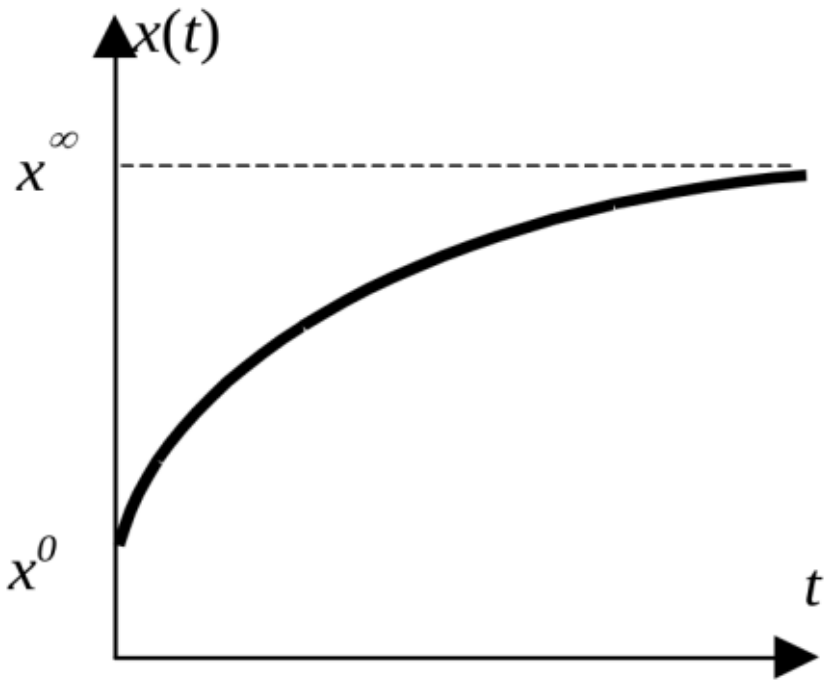

*Fig. 1. An increasing LC* ($x^\infty > x^0$)

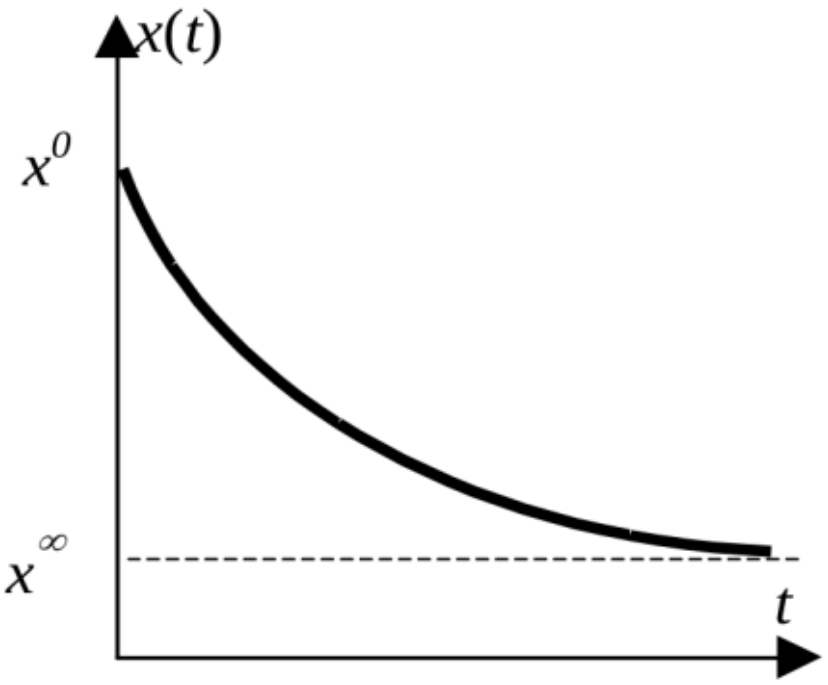

*Fig. 2. A decreasing LC* ($x^\infty < x^0$)

A meta-analysis of initial and asymptotic values for learning various kinds of activity can be found in [171].

Depending on the relation between the initial and final values of the mismatch, expression (1.1) describes both increasing and decreasing LCs: for $x^\infty > x^0$ the curve is increasing, and for $x^0 > x^\infty$ it is decreasing. The quantitative characteristics of learning ($x^0$, $x^\infty$, $\gamma$) depend on many factors: the complexity and properties of the learning system, the external environment, the training methodology used, and so on. We shall be interested mainly in the qualitative shape of the LC, so in most cases we shall use, for simplicity, the following more particular dependences:

(1.2) $x(t) = e^{-\gamma t}$

(1.3) $x(t) = 1 - e^{-\gamma t}$.

If we are speaking of the magnitude of the error, then according to (1.2) the error decreases monotonically. If $x$ is interpreted, say, as the “learning level,” then according to (1.3) it increases monotonically. Obviously, (1.2) and (1.3) can be obtained from the general dependence (1.1) by a linear transformation:

$$x_{(1.2)} = \frac{x_{(1.1)} - x^{\infty}}{x^0 - x^{\infty}}, \; x_{(1.3)} = \frac{x^0 - x_{(1.1)}}{x^0 - x^{\infty}}.$$

Therefore, when speaking of a learning curve we shall mean the family of curves equivalent up to a linear transformation. The characteristic of the family – the quantity common to all LCs in the equivalence class under consideration – is then the learning rate. Sketches of the dependences (1.2) and (1.3) are shown in Figure 3.

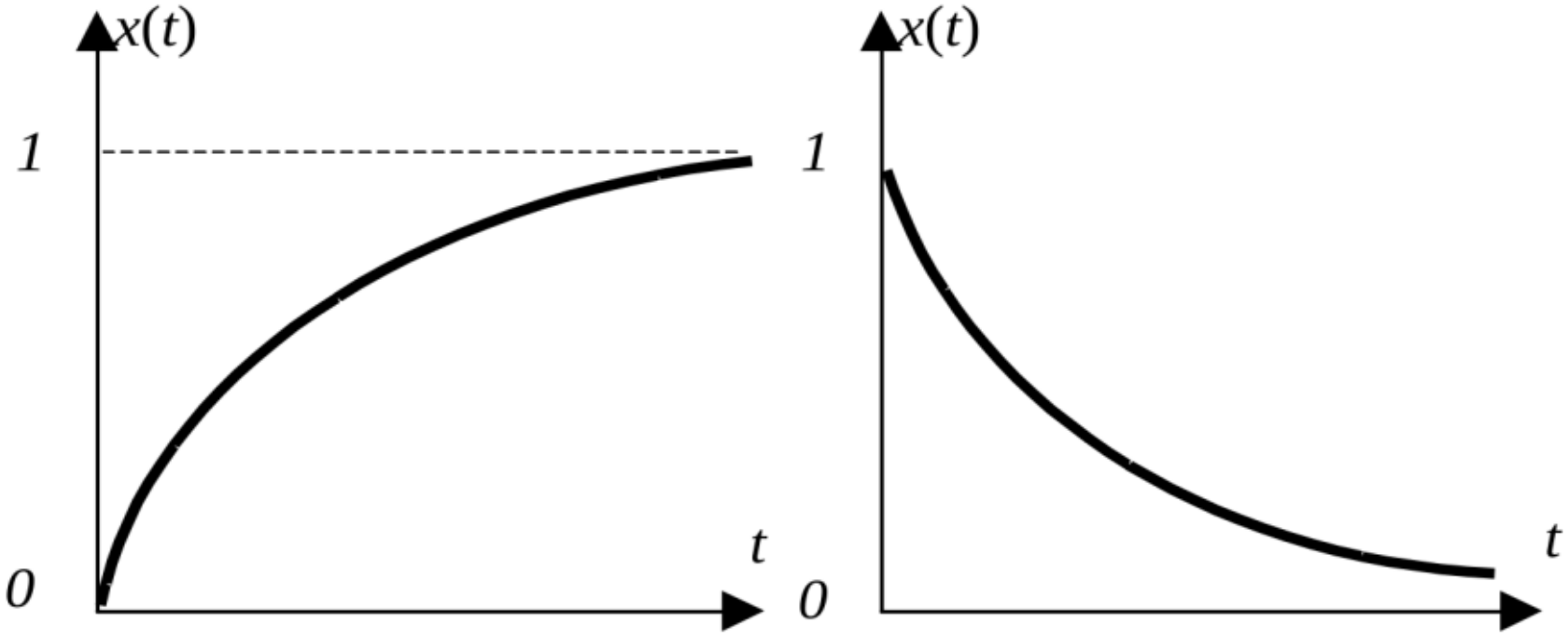

*Fig. 3. Normalized iterative learning curves*

It should be noted that a considerable number of different approaches to approximating learning curves are known today, and exponential LCs of the form (1.1), though the most common, are not the only ones. Without claiming completeness, let us list some well-known dependences.

The idea of using inductive reasoning in pedagogy and psychology was first advanced in 1860 by G. Fechner, who proposed collecting a sufficiently large body of experimental data and approximating it by the best-fitting analytical function. Ever since, both psychology and pedagogy have in most cases followed this path in the quantitative description of phenomena and processes [133, 202, 222, 333].

The approximation of “forgetting curves” proposed by H. Ebbinghaus (1885 – apparently the first quantitative descriptions of IL) was based on a *power-type function* differing rather strongly from (1.1) [283]. The explanation of this difference is simple enough: humans have “short-term” and “long-term” memory, characterized by different times of memorization and storage of information [25].

Using the assumption of an analogy between the learning process and a monomolecular chemical reaction (see Model 5.2 below) leads to an exponential dependence: $x(t) = \alpha + \beta \, e^{-\gamma t}$, where $\alpha$, $\beta$ are constants. By analogy with a monomolecular autocatalytic reaction, or using analogies with the chemical law of mass action [96]: $x(t) = \alpha \, e^{\gamma t} / (\beta + e^{\gamma t})$.

L. Thurstone, generalizing the experimental material of K. Lashley (rats learning to find their way through a maze), proposed approximating the accumulated error (i.e., the total error from time zero or the first iteration) by the following formula (a *hyperbolic LC*):

(1.4) $x(n) = \alpha \, n / (b + n)$,

where $n$ is the number of practice trials and $\alpha$, $\beta$ are positive constants [293].

The empirical LC equation for accumulated errors proposed by H. Gulliksen in [119] passes, in the limit (for a sufficiently small learning rate and reinforcement strength), into (1.1); that is, the LC is approximated by an exponential.

The averaged LC obtained by R. Atkinson and colleagues [26 and others] in accordance with stimulus sampling theory is close to a power-type function.

It should be noted that many works have pointed out the need to study learning curves averaged over subjects (a group of them) or over time, since individual LCs typically show considerable scatter (“… smooth LCs are the result of an averaging process …” [96, p. 392]) [120, 138]. “Averaging” effects are considered below in Chapter 12.

In [253], a formula of the form (1.4) was proposed to describe the quantitative interrelation of the factors of reinforcement, non-reinforcement, and the conditioned response in experiments on the formation of conditioned reflexes (for the dependence of the degree of formation of the conditioned reflex on the number of reinforcements of the conditioned stimulus).

To approximate experimental learning curves, various researchers have used exponential functions, hyperbolas, parabolas, and others [241, 338]. LCs with increasing, decreasing, and constant increments have been distinguished [283]. Postponing the discussion of this diversity of approaches, we note that when comparing different descriptions of IL one must first of all pay attention to whether the learning is in fact iterative, which indicators are analyzed as characteristics of learning effectiveness, and on what scale those indicators are measured.

Besides exponential curves, LCs of other types occur, including logistic LCs.

*Logistic* learning *curves* are approximated by the dependence

(1.5) $x(t) = x^0 \, x^\infty / (x^0 + (x^\infty - x^0) \, e^{-\gamma t})$,

and, depending on the relation between the initial and final values of the mismatch, they can be either increasing or decreasing [282]. A sketch of the normalized increasing logistic curve is shown in Figure 4.

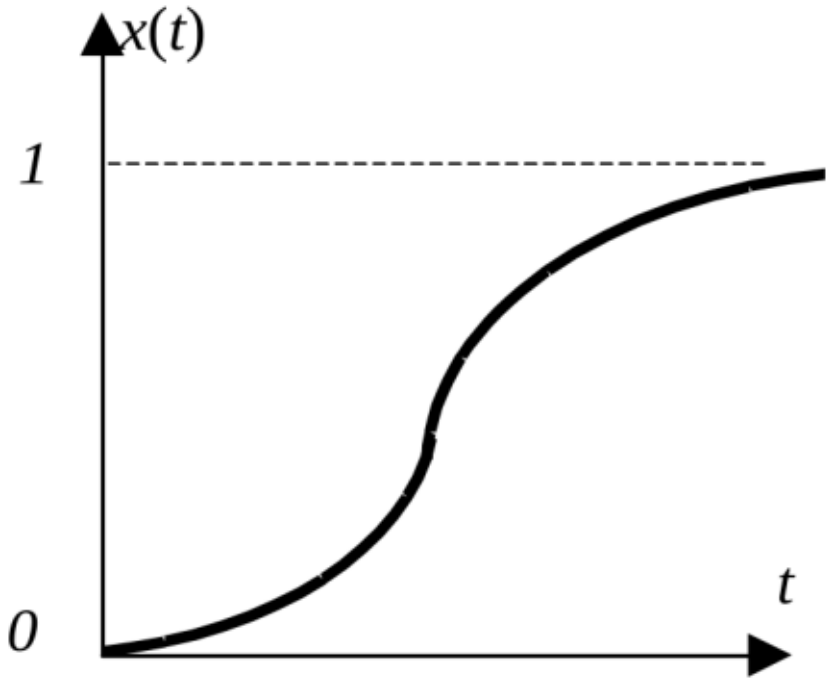

*Fig. 4. A logistic LC*

In comparatively complex kinds of learning, the LC may have a plateau, whose presence is explained by the learning system's hidden search for new ways to improve how the actions are performed – preparation for a transition to a qualitatively new way of mastering the activity, to a new strategy [63, 120, 318]. Figure 5 shows a rather common type of LC with an intermediate plateau: two successive exponentials correspond to the working-out of two different strategies of action.

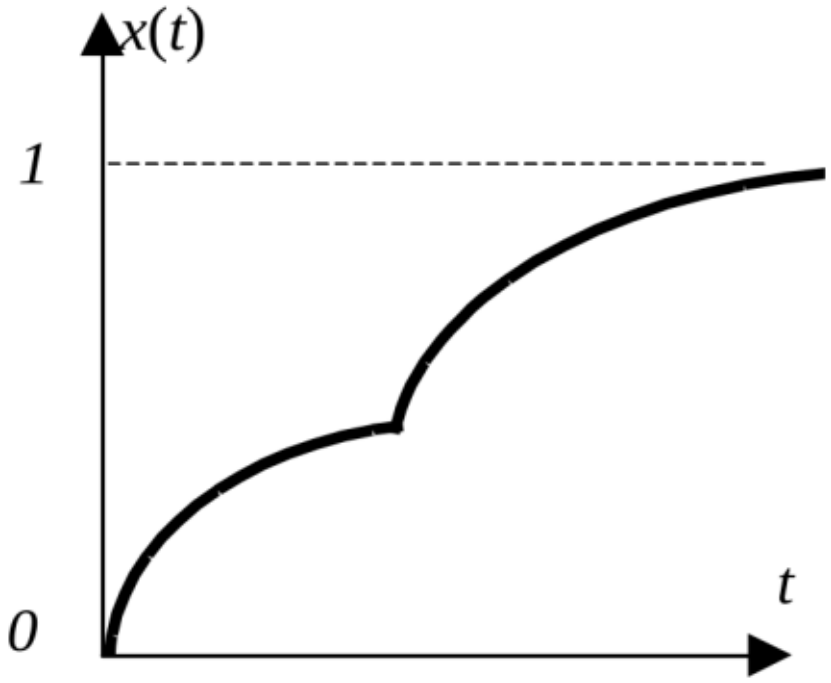

*Fig. 5. An LC with an intermediate plateau*

Several initial trials may be spent searching for the most expedient tactics of behavior, which produces an initial plateau on the logistic curve [204]. In complex learning processes, according to [67], three stages can be distinguished. In the first, “significant” stimuli are selected from a large number of stimuli; this stage can be regarded as the formation of the initial field of events. In the second, correct behavior conditioned by the selected system of events is developed (iterative learning proper is this second stage). The third stage corresponds to a relatively stationary level of trainedness.

Moreover, a plateau can arise as an artifact of averaging different LCs over skills/learners [142].

Finally, logistic curves can also occur when dichotomous scales are used (an arbitrary critical error level is set; if during the performance of an action the error is below the critical value, the action is deemed performed correctly), or when quantities inverse to time, to the accuracy of the action, or to the volume of information processed are chosen as the learning-level criterion – that is, under a divisor transformation (reaction speed, labor productivity, etc., as quantities inverse to time, and so on). In that case their appearance is somewhat unnatural and can be eliminated by choosing an appropriate scale and units of measurement. It can be shown that by taking the inverse of an exponential curve, or by discretizing the scale, one can obtain a logistic LC [202, 234].

Learning curves corresponding to non-outcome characteristics of learning (including iterative learning) – that is, characteristics of adaptation – may be combinations of exponential and logistic LCs, step-shaped, or of any other form, including nonmonotone. Such LCs, which characterize the internal structure of actions – for example, in the formation of various skills in humans and animals – can be observed in complex kinds of learning: in a successive deep restructuring of the skill, in the staged working-out of individual components of actions, and so on [204]. In what follows we shall consider learning curves corresponding only to the outcome characteristics of iterative learning.

The regularity of iterative learning (as the simplest kind of learning in general), which consists in the decelerating-asymptotic shape of the learning curves corresponding to the outcome characteristics of IL, testifies to the existence of common learning mechanisms in objects of living nature – humans, groups of people, animals – and in their artificial analogues – technical and cybernetic systems. Without presenting detailed experimental data – they are contained in the literature cited – we shall attempt below, by analyzing mathematical models of IL, to find out what underlies these common regularities.

**Brief conclusions.** A quantitative description of iterative learning is possible insofar as three things remain unchanged: the learning system, the goal of learning, and the external conditions. Violation of any of these conditions makes the values of the learning-level criterion obtained at different moments of time incomparable, and the learning curve itself meaningless.

This requirement is methodological rather than technical, and it delineates the domain of applicability of all the models considered below.

All four groups of learning-level criteria – temporal, speed, accuracy, and informational – reduce to a single characteristic, the mismatch, and the exponential learning curve itself is defined up to a linear transformation. The invariant of the corresponding equivalence class is the learning rate, and what it depends on is the central question of all the subsequent chapters.

The decelerating-asymptotic character of learning curves is an empirical fact common to systems of living and non-living nature; its most widespread, though not the only, approximation is the exponential. At the same time, some of the observed deviations from it – the logistic shape, initial and intermediate plateaus – are generated by the choice of scale (in particular, a dichotomous or divisor scale) or by the averaging of heterogeneous individual curves, and have nothing to do with the learning mechanism. Separating genuine regularities from such artifacts, and explaining decelerating asymptoticity itself, are the tasks of the exposition that follows.

# CHAPTER 2. A CLASSIFICATION OF MODELS OF ITERATIVE LEARNING

This chapter is auxiliary in character: it proposes a classification of models of iterative learning and fixes uniform conventions for their description, without which it would be impossible to compare models built in the languages of different sciences.

The logic of the chapter is determined by the following observation: the overwhelming majority of models of iterative learning are built by analogy with phenomena and processes occurring in various systems of living or non-living nature. It is therefore natural to base the classification on the type of process with which the analogy is drawn; the resulting system of classifications sets the route of Chapters 3–6. Next, a uniform structure for presenting the models is introduced – description, hypothesis, formal derivations, conclusion, and analysis – which makes it possible to compare, in a uniform way, the constructions of different authors and different decades; the simplifications allowed for the sake of such unification are stipulated.

Figure 6 presents the proposed system of classifications of models of iterative learning.

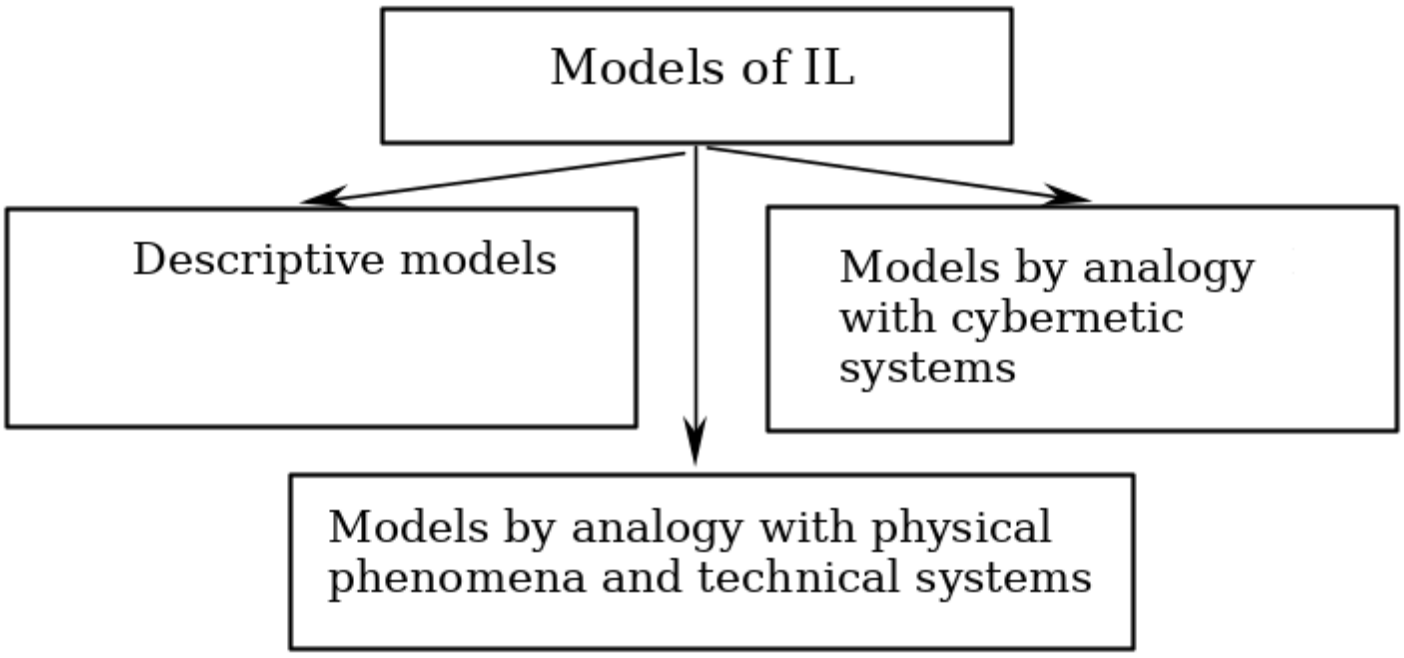

*Fig. 6. A classification of IL models*

In descriptive models (axiomatic and intuitive), certain assumptions about the relations among the system's variables and parameters are introduced (postulated); these assumptions, and the model of the learning system, are as a rule quite abstract and do not appeal to real analogues (in intuitive models they rest on intuition and common sense). This class of models is considered in Chapter 3 of this work.

Chapter 4 is devoted to describing IL models that use analogies with physical phenomena and with the operating principles of technical systems. Their subclass – information-theoretic models – is set apart in view of its specificity and diversity (Chapter 5).

The models using analogies with cybernetic systems (Chapter 4) and the models of collective behavior (Chapter 6) are interesting in that they are artificial, rather abstract models, and the systems by analogy with which they are built are often themselves models of certain real systems (models that are analogies of models).

Since the analogies used are quite diverse, we shall try to keep the exposition at the most general level, specifying the meanings of particular terms only when necessary to prevent ambiguity. Let us give the general structure of the description of a mathematical model of iterative learning.

Suppose the learning system (hereinafter simply the “system”) consists of $n$ elements ($n > 1$), in general interacting, each described by a scalar time-dependent parameter $x_i(t)$, which we shall conventionally call the mismatch of the $i$-th element. The mismatch of the system $x(t)$ depends in some way on the mismatches of its constituent elements:

$$x(t) = F(x_1(t), x_2(t), ..., x_n(t)).$$

Such a description is common to most models, which differ in their assumptions about the interaction of the elements (the function $F(\cdot)$).

The entire exposition of the models below follows this **scheme** (some stages may be omitted, may differ in the substantive interpretation of the terms “system,” “element,” “parameter,” “mismatch,” etc., or may be merged with others):

- description of the model (D) – the language of description, the subject area, the factors and variables;
- hypothesis (H) – assumptions about the relations among variables, the mechanisms of interaction, etc.;
- formal (logical, algebraic, etc.) derivations (F);
- conclusion (C) (the conclusion from the analysis of most of the models below is “the mismatch is described by a dependence of the following form …,” and this dependence is, as a rule, exponential);
- analysis of the model (A) – a discussion of the hypothesis and assumptions and of how well founded they are, an examination of the factors affecting the learning rate, and so on.

The *learning rate* depends, in general, on all the parameters of the model: the number of elements, the links, and the laws of their interaction. Knowing the form of this dependence appears quite important, since studying the parameters that determine the learning rate is essential for finding ways to raise the effectiveness of learning – first and foremost, the learning rate itself. Indeed, knowing how the learning rate depends on the model's parameters, one can propose measures that change these parameters accordingly and hence produce the required change (most often an increase) in the learning rate.

The description of models not due to the author of this work is accompanied by references to the corresponding sources (see the References). In such models the exposition, except for stage A – the analysis – follows the original works of the models' authors.

It must be admitted that, for the sake of uniformity and simplicity of exposition, the author has allowed himself a number of “liberties” that may provoke justified objections from a mathematically minded reader. For example, difference and differential equations are sometimes identified, and claims are made about the “correspondence” of their solutions. In the latter case, in discrete-time models we shall understand by an exponential “curve” a sequence of values of the learning-level criterion whose elements form a geometric progression.

The end of the description of each model or example below is marked by the symbol “•”.

**Brief conclusions.** The proposed classification divides models of iterative learning into descriptive models (axiomatic and intuitive), models by analogy with physical phenomena, information-theoretic models, models by analogy with cybernetic systems, and models of collective behavior. The classification is not exhaustive and does not claim uniqueness; its purpose is practical – it sets the order of exposition of Chapters 3–6 and makes visible which assumptions about the nature of the learning system stand behind each class of models.

The uniform description scheme (description – hypothesis – formal derivations – conclusion – analysis) and the unified system of notation make it possible to compare models originally formulated in the languages of chemical kinetics, information theory, automata theory, and game theory. The price of such comparability is certain “liberties” of exposition – in particular, the identification of difference and differential equations; where this matters, the corresponding reservations are stated explicitly.

Finally, we have fixed the question to which the analysis (stage A) of each subsequent model reduces: on what parameters of the learning system and the external environment does the learning rate depend. The answer to this question has applied significance, since it allows one to pass from describing the learning process to recommendations on its organization and, later (Chapters 13 and 14), to the formulation of problems of learning control.

# CHAPTER 3. DESCRIPTIVE MODELS: AXIOMATICS AND INTUITION

This chapter opens the survey part of the book and is devoted to the simplest class of models of iterative learning – *descriptive* models, in which the exponential shape of the learning curve is obtained from abstract assumptions about the relations among variables that do not appeal to the construction of any real system. In axiomatic models such assumptions are postulated; in intuitive models they rest on common sense.

The logic of the chapter is a movement from the simplest hypothesis to its successive complications. Model 3.1 postulates that the rate of change of the mismatch is proportional to its current value; Model 3.2 (R. Bush, F. Mosteller, W. Estes) introduces a probabilistic interpretation and allows the mismatch both to grow and to decline; Model 3.3 adds a nonlinear “braking term” to the right-hand side, which immediately turns the exponential into a logistic curve; Model 3.4 presents C. Hull's classical system of postulates; Model 3.5 (Yu.G. Antomonov) shows how the same equation arises from optimality considerations. Thus already in this chapter a structure is revealed that recurs throughout the book: the shape of the learning curve is determined by the formal properties of the equation of the variables' dynamics, whatever the substantive interpretation of the variables.

By *descriptive* we shall mean models of iterative learning in which no explicit analogies are drawn with the principles of construction and operation of particular systems, and the exponential shape of the LC is obtained by introducing rather abstract, unjustified assumptions about the laws and rules of interaction of the elements of the learning system (in axiomatic models it is sometimes directly postulated that the learning curve is described by an exponential – expression (1.1)). In most cases the assumptions introduced in descriptive models rest on intuition and appeal to common sense, and the conclusions drawn from analyzing the dynamics of the LC often underlie higher-level models [25, 333].

Model 3.1.

**D.** The change of the system's mismatch over time.

**H(C, F).** The rate of change of the mismatch is proportional to its current value, the proportionality coefficient being independent of time. That is,

(3.1) $\dot{x}(t) = -\gamma\, x(t)$.

where $\dot{x}(t) = \frac{dx(t)}{dt}$ is the derivative of $x(t)$ with respect to time $t$. The conclusion is obvious – the solution of this differential equation is the exponential – expression (1.1).

**A.** A substantial share of axiomatic models assume, in one way or another, proportionality between the change of the mismatch per unit time and its current value. Clearly, with a constant proportionality coefficient such an assumption immediately yields an exponential LC, and to improve the learning outcome one must increase the *learning rate* – the value of the coefficient $\gamma$, which in the various models below will be interpreted as the amount of information processed by the learning system per unit time, the capacity of a communication channel, an objectively existing limit on the rate of change of the elements' parameters, and so on.

Analogous constructions (though with somewhat more artificial initial hypotheses) are given in [283]. In a discrete-time model, if $x_n - x_{n-1} = -\alpha x_n$, then

$$x_n = (1 - \alpha)^n x_0, \; n = 1, 2, \ldots ,$$

and the learning rate decreases as $\alpha$ grows ($\alpha \in (0; 1)$). If instead $x_n = \beta x_{n-1}$, then $x_n = \beta^n x_0$, $n = 1, 2, \ldots$ , and the learning rate increases as $\beta$ grows ($\beta \in (0; 1)$). ●

Model 3.2. (R. Bush, F. Mosteller, W. Estes [67, 96, 138, 139]).

**D.** The mismatch is the probability of a correct response (for example, in the well-known “rat in a maze” experiment) [26, 67, 306, and others]. The dependence of the mismatch on the number of repetitions is studied. If the probability of a correct response is $p$ (the probability of an incorrect response being $(1 - p)$), then it can increase by at most $(1 - p)$, reaching one, and decrease by at most $p$, reaching zero.

**H.** At each step, the increase of the mismatch is proportional to the possible increment, and the decrease is proportional to the possible decrement. The difference equation for the probability of a correct response is:

(3.2) $x_n = x_{n-1} + \alpha_n (1 - x_n) - \beta_n x_{n-1}, \; n = 1, 2, \ldots ,$

where $\alpha_n, \beta_n > 0$.

**F(C)**. With initial point $x_0$ and constant coefficients $\alpha$ ($\alpha_n = \alpha$) and $\beta$ ($\beta_n = \beta$) we obtain

$$x_n = x_0 (1 - \alpha - \beta)^n + \alpha \sum_{k=0}^{n} (1 - \alpha - \beta)^k.$$

The continuous “analogue” of this solution has the form

$$x(t) = x^\infty + (x^0 - x^\infty) \, e^{-(\alpha + \beta) t},$$

where $x^\infty = \alpha / (\alpha + \beta)$.

**A.** Compared with the previous model, the model considered here introduces a complication – the possibility of both an increase and a decrease of the mismatch (cf. (3.1) and (3.2)), although it amounts to a “probabilistic” modification of Model 3.1. The constancy of the coefficients makes the solution exponential, and the learning rate $\gamma = \alpha + \beta$ is, as before, determined by the coefficients $\alpha$ and $\beta$.

A considerable number of works, especially by foreign authors, are devoted to statistical models of learning. In most of them IL is understood as “… a systematic change in the probability of a response” [96, p. 395]. Here is one set of requirements imposed on statistical models:

1. “The dynamics of the averaged learning indicator is described by a curve that is negatively accelerated in its final phase and approaches a constant asymptote” (note that this item requires decelerating asymptoticity only in the final phase; a plateau, for instance, is thus allowed – D.N.).

2. “The smooth mean curve is the result of averaging …, and the asymptote of the observed LC represents merely a point of statistical equilibrium” [96, p. 397].

It should be noted that the solution obtained for equation (3.2) agrees well with the results of experiments with many animals (in most cases rats) [67, 235], with humans [6, 115, and others], and with probabilistic automata [312, and others].

The exponential shape of the LC is due to the linearity of the dependences (3.1) and (3.2) and to the constancy (stationarity) of the coefficients $\alpha$ and $\beta$. In the next model this dependence is taken to be nonlinear. ●

Model 3.3. (R. Bush, F. Mosteller, and others [67]).

**D.** The change of the system's mismatch (for example, the dependence of the probability of a correct response on the number of repetitions) over time.

**H.** At each step, the change of the mismatch is proportional to the current value of the mismatch and to the difference between some final mismatch $\alpha$ and the current one. The dynamics of the mismatch satisfies the Bernoulli differential equation

(3.3) $\dot{x}(t) = \beta\, x(t)\, (\alpha - x(t))$,

where $\alpha$ and $\beta$ are constants.

**F(C).** With initial point $x$ the solution is the logistic curve:

$$x(t) = \alpha\, x^0 / (x^0 + (\alpha - x^0)\, e^{-\alpha \beta t}).$$

**A.** The presence of the “braking term” in (3.3) compared with (3.1) and (3.2) makes the LC logistic rather than exponential: an inflection point appears. The learning rate, unlike in the previous models, depends not only on the coefficient of proportionality between the rate of change of the mismatch and its current value, but also on the magnitude of the final mismatch. ●

Model 3.4. (C. Hull [107, 129, 130]).

**D.** A classical axiomatic model of iterative learning is C. Hull's well-known system of postulates for the behaviorist *S-R-S* model (learning is based on the strengthening of stimulus–response bonds).

**H(*A*, C).** The law of habit formation (Postulate IV) states that if reinforcements follow one another uniformly (uniformity of trials is an important characteristic of iterative learning) and everything else (the external conditions and the goals of training) remains unchanged, then the habit strength $x(n)$ will increase with the number of trials according to the equality [130]:

$$x_n = 1 - 10^{-\gamma n}.$$

**A**. Note that the forgetting curve, according to Postulate VIII, is also an exponential curve [130]. ●

Model 3.5. (Yu.G. Antomonov [15, 17]).

**D.** A “generalized model of training” (for example, the training of a human operator). The variable is $x$ – the probability that the learning system has formed an adequate model of the external environment.

**H.** From an analogue of the principle of least action (see also the models of Chapter 5 of this book) it follows (though why is entirely unclear) that the change of the probability satisfies the differential equation [17]:

(3.4) $\dot{x}(t) + \alpha \, x(t) = \beta.$

Note that equations of type (3.4) are sometimes called the “reinforcement law of statistical learning theory.” In [97] this law is written as

$$x_n = x_{n-1} + \alpha \, (1 - x_{n-1}),$$

which corresponds to $\beta = \alpha$ (or to (3.2) with $\beta = 0$; in that case, if $x^0 = 0$, then $x^\infty = 1$ [15]).

**F(C, A)** – see Model 3.2. ●

Many researchers postulate the decelerating-asymptotic shape of the LC from the outset and use it subsequently in quantitative analysis, in formulating various recommendations, and so on [283, 184, 296, and others].

In virtually all the models of this section it is assumed that the system's mismatch satisfies a linear differential equation with constant coefficients. Linearity and stationarity of the coefficients are sufficient (but not necessary) conditions for the solution to be exponential.

**Brief conclusions.** What unites all the descriptive models considered is that the system's mismatch satisfies a linear differential (difference) equation with constant coefficients. Linearity and stationarity of the coefficients are sufficient, but not necessary, conditions for the solution to be exponential; introducing nonlinearity yields the logistic curve, while abandoning stationarity yields the broader class of curves considered in Chapters 10 and 11.

The explanatory power of descriptive models is small: they restate the empirical observation as an equation, while the question of why the proportionality coefficient is constant remains outside the model. The subsequent chapters will endow this coefficient with substantive meaning – the amount of information processed per unit time, the capacity of a communication channel, the probability of mastering the next situation, and so on. In this respect the descriptive models provide the minimal formal apparatus that is filled with content in all the other classes of IL models.

# CHAPTER 4. MODELS BY ANALOGY WITH PHYSICAL PHENOMENA AND CYBERNETIC SYSTEMS

This chapter is devoted to models of iterative learning built by analogy with physical phenomena and with the operating principles of technical and cybernetic systems. Unlike the descriptive models of Chapter 3, here the assumptions are borrowed from fields where they are firmly established; the question, however, is whether such borrowing is legitimate (whether the analogy used is justified).

The chapter falls into two parts. The first considers analogies with physical phenomena: a neuron's process as an RC circuit (Model 4.1), the decline of the number of untrained elements by the law of radioactive decay (Model 4.2), a regulator with constant relative error (Model 4.3), first- and second-order aperiodic lag elements (Model 4.4), and, finally, the derivation of the exponential from an analogue of the principle of least action (Model 4.5).

In the second part, the objects of consideration are systems created by humans in the first place: extremum-seeking methods (Models 4.6, 4.7), learning automata and automata with variable structure (Models 4.8, 4.9), artificial neural networks (ANNs) and their training algorithms (Model 4.10).

The division matters. In the first case the researcher advances the hypothesis that a living system is constructed like a physical one, and this hypothesis may in principle prove false. In the second case the system behaves in strict accordance with the algorithm built into it by its creator, and the question shifts from the adequacy of the analogy to the properties of the algorithm itself.

Model 4.1. (S. Deutsch [85]).

**D.** In some models of the nervous system, the brain is treated as a technical pattern-recognition system whose parameters depend on the electrical characteristics of nerve fibers.

**H.** A neuron's process is a long RC circuit (an RC line consisting of a capacitor and a resistor).

**F.** If $U_{in}$ is the voltage at the input of the RC circuit and $U_{out}(t)$ is the voltage at the output, then the relation between them, by Kirchhoff's laws, is described by the differential equation:

$$C \frac{dU_{out}(t)}{dt} = \frac{U_{in} - U_{out}(t)}{R},$$

where $C$ is the capacitance of the capacitor and $R$ is the resistance.

**C.** The output voltage changes exponentially. Since the temporal characteristics of the processes of signal transmission and propagation in the nervous system are determined by exponential transfer functions with characteristic time $\tau = R\,C$, the quantity $\gamma = 1 / \tau$ determines the rate of the transient (adaptation) processes in the system – that is, they are described by an exponential dependence.

**A.** The discrimination of signal (stimulus) amplitude in this model is described by a law practically coinciding with the Weber–Fechner law [85, 333]. The output voltage of the circuit – the model's main characteristic – satisfies a linear differential equation. ●

Model 4.2.

**D(H).** By analogy with the mechanisms of radioactive decay in physics, suppose that the mismatch of the learning system is determined by the mismatches of its elements, each of which can have either a certain initial mismatch or a certain final mismatch. The system's mismatch is a function of the number of elements with nonzero mismatch; the reduction of the mismatch, which for each element occurs abruptly, is a probabilistic process characterized by a constant (independent of time and of the number of elements) probability $\gamma$ of an element's mismatch being “zeroed” per unit time.

**F.** The number of elements $N(t)$ with nonzero mismatch at time $t$ satisfies the equation

$$N(t + \Delta t) = N(t) - \gamma\, N(t)\, \Delta t.$$

Passing to the limit in $\Delta t$, we obtain the differential equation

(4.1) $\frac{dN(t)}{dt} = -\gamma\, N(t)$.

**C.** The solution of equation (4.1) has the form

(4.2) $N(t) = N_0\, e^{-\gamma t}$,

where $N_0$ is the number of elements in the system (at time zero all elements had the maximum (initial) mismatch).

**A.** The constant $\gamma$, which characterizes the half-life, characterizes the learning rate. The greater the probability of an element's mismatch decreasing per unit time, the higher the learning rate.

Note that the assumption that the “decay” probability is the same for all elements and stationary is essential.

It also seems important that the above equation for $N(t)$ is satisfied not only by the mechanisms of radioactive decay but also by processes of bacterial growth, by pharmacokinetic processes, by most kinetic schemes of chemical reactions (including the law of mass action), and others. The time dependence of the macroscopic characteristics in all these cases turns out to be exponential simply because the behavior of any element is probabilistic, with the statistical characteristics of the processes (decay, growth, entering into reaction, etc.) independent of time and of the system's history. This stationarity claim, which underlies the description and explanation of the class of processes mentioned, is an assumption consistent with the experimental data. ●

Model 4.3.

**D.** Each element of the learning system has its own regulator striving to reduce its mismatch. The mismatch of the system as a whole is a monotone function of the elements' mismatches.

**H.** Each regulator is characterized by a constant relative error (requiring constancy of the absolute error would seem illogical, since the regulator must be universal [23]). At the $n$-th step the regulator randomly moves the element from state $x_{n-1}$ to a state $x_n$ uniformly distributed in the $\delta = \delta(x_{n-1})$-neighborhood of zero mismatch.

**F(C, A).** For sufficiently large $n$, the learning curve – the mean mismatch of the elements – is a decreasing exponential function. The shape of the LC is due to the constancy of the regulator's relative error and to the assumption about the probability distributions (cf. the change of information when measuring quantities with error [61, 62]). ●

Model 4.4.

**D(H, F, C).** The learning system is a set of first-order regulators (i.e., first-order aperiodic lag elements regulating by the value of the variable and its rate of change), analogous to those used in automatic control. The transfer function (the response to an impulse input) of the $i$-th element is:

$$h(t) = 1 - \exp(-\gamma_i t).$$

**A.** It is interesting to note that a second-order aperiodic lag element (regulating by the value of the variable and its first two derivatives), which can be viewed as a series connection of two first-order aperiodic elements, has a logistic transfer function. Within this model, logistic learning curves can be regarded as the LCs of a hierarchical system consisting of two subsystems, the iterative learning outcomes of each of which are described by an exponential curve – see also the self-learning models in Section 10.2 below. ●

Model 4.5. (Yu.G. Antomonov [16]).

**D.** The probabilities of the system being in particular states are studied. Suppose the learning system has two possible structural states $s_1$ and $s_2$. Denote the probabilities of the system being in these states $p = \text{Prob } \{s_1\}$ *and* $q = \text{Prob } \{s_2\}$; $q = 1 - p$; $\dot{p} = \frac{dp(t)}{dt}$.

**H.** By analogy with mechanical systems, suppose the system is described by two functions of time, one of which we shall conventionally call the level of organization (the “potential”) of the system:

(4.3) $V(t) = \alpha \, p^2(t)$,

and the second the “kinetic energy” of the system:

(4.4) $T(t) = \beta \int \dot{p} \, d\tau$.

Note that $V(t)$ and $T(t)$ correspond to the potential and kinetic energy of a mechanical system whose phase variable is $p(t)$. The function $K = T - V$ is the “total energy of the system.” Next, the following assumption is introduced: “For the dynamic process of change in the system's level of organization, due to internal causes or the actions of the environment, to be optimal, it must apparently obey a principle analogous to the principle of least action” [16]. The construction is elegant but, in our view, unjustified.

**F.** Substituting (4.3) and (4.4) into the Lagrange equation and solving it, we obtain

(4.5) $p(t) = 1 - e^{-\gamma t}$,

where

(4.6) $\gamma = \alpha / \beta$.

**C.** “The optimality of living systems consists in exponential laws of change of probabilities …” [16].

**A.** It must be acknowledged that the model of IL described above is, to this day, one of the most graceful and beautiful (if such terms can apply to mathematical models).

Without in the least diminishing the model's merits and significance, let us try to reconstruct its author's line of reasoning.

First, it is known from experiments that probabilities in the course of IL change, in most cases, according to an exponential law. Second, general laws of the functioning of living systems must exist. Since the principle of least action possesses sufficient generality (at least for mechanical systems), let us carry it over to living systems as well.

The rest is a matter of technique: we write down the corresponding equations and investigate what the structure of the “potential” and “kinetic energy” must be for the solution to satisfy (4.5). It turns out that the only construction leading to the required result is (4.3) and (4.4). It should be noted, though, that the choice of initial conditions and of (4.3)-(4.4) is not trivial. Moreover, substantive interpretations of (4.6) as the learning rate are also difficult.

This model demonstrates very well the simultaneous application of the direct method of constructing IL models (assumptions are introduced and a conclusion coinciding with the experimental data is drawn from them) and the inverse method (in which one searches for the assumptions and hypotheses about the mechanisms of the studied system's functioning that lead to the required result). ●

Thus, the models of iterative learning considered above, built by analogy with the principles and laws of functioning of physical and technical systems, employ “generalizations” of a number of physical laws. As a rule, the assumption is introduced that laws (in most cases conservation laws) formulated for a certain class of systems of living and non-living nature (and valid for describing learning systems at a certain micro-level of consideration) remain valid for the “macroscopic” description of these systems as well. Unfortunately, in most cases the validity of this assumption has not yet received experimental confirmation.

**Cybernetic systems.** The models of iterative learning considered in this section differ from those described above in their objects of study: cybernetic systems (automata, algorithms, ANNs, and the like) in place of living systems, whose investigation rests on hypothetical analogies and assumptions about the dependence between the parameters of the elements and of the learning system. In other words, in constructing mathematical models of the iterative learning of biological systems above, analogies with physical phenomena and various intuitive assumptions were used. In models that are analogies of cybernetic systems (abstract-logical models, not physically embodied, unlike technical ones), the operating principles of the latter are, on the one hand, transferred (as hypotheses) to the modeled systems, while, on the other hand, many cybernetic systems themselves use analogies with systems of living nature.

This division has a reason. For example, finite automata and neural networks have become widespread in control theory, applied mathematics, and other fields of science not only as models of living systems but also as objects deserving independent study, used in the synthesis of control systems, in pattern recognition, and so on [237, 254]. To this same class of models we also assign models that use analogies with optimization methods: there is a whole series of IL models in which it is assumed that nature “uses” one algorithm or another to reduce, say, the value of the mismatch. On the other hand, if we want, on the basis of an analysis of the behavior of, say, a neural network during its training [113], to draw conclusions about the behavior of humans and animals in iterative learning, we must understand what relation the cybernetic system under study bears to the network of neurons in the human brain.

It must be clearly understood, however, that artificial systems behave solely in accordance with the rules and algorithms built into them by the human being – the system's creator.

The first use of extremum-seeking methods in analyzing and modeling the behavior of biological systems is, apparently, the ravine method [106], in which all variables (parameters of the system) are divided into two qualitatively different classes – essential and inessential. Some are characterized by the fact that changing them changes the value of the function being minimized rather quickly (descent along the slope of the “ravine” – the surface of the function), while the others produce a rather slow change of the minimized function (descent along the sloping bottom of the ravine). Accordingly, to reach the minimum as quickly as possible, one should move as fast as possible along the bottom of the ravine (note that here and in what follows we shall not discuss the locality of the algorithms, their convergence, and so on [341], confining ourselves to a qualitative analysis).

Model 4.6.

**D(H, F, C)**. Suppose the mismatch-minimization algorithm uses the bisection method for finding a root (of some function $f(x)$ on the interval $[a; b]$). An upper bound on the mismatch (as a function of the number of iterations) is given by the expression $x_n \leq (b - a) / 2^n$, that is, $x_n \leq \alpha \, e^{-\gamma n}$, where

$$\alpha = \exp (\log_2 (b - a) \ln 2), \gamma = \ln 2.$$

**A.** Approximately exponential convergence (for sufficiently “nice” functions – see, e.g., [199, 341] for more detail) is exhibited not only by dichotomous root-finding methods but by many others as well. ●

Model 4.7.

**D(H).** Suppose the system's mismatch at time $n$ is defined as the arithmetic mean of the current mismatches of all $N$ elements.

Let the mismatches of all elements at the initial time equal one, be nonnegative at any time, and let the mismatch of the $i$-th element $x_i(n)$ at time $n$ take, with equal probability, any value smaller than $x_i(n - 1)$.

**F(C).** Then, defining the mismatch of the whole system as $X_N(n) = \frac{1}{N} \sum_{i=1}^{N} x_i(n)$, we find that, if the number of elements is large enough, the system's mismatch is $X_n \approx X_{n-1} / 2 \, n$, $n = 1, 2, \ldots$, $X_0 = 1$.

**A.** The assumption that the elements' mismatches do not increase agrees well with the well-known principle “do not lose what has been achieved” [23, 24]. At the same time, using the arithmetic mean as the system's mismatch and assuming that the admissible values of the elements' mismatches are equiprobable seem poorly justified. In certain respects this model is close to Models 4.1 and 6.4. ●

Model 4.8. (A.M. Uttley [308]).

**D.** A technical system whose adjustable characteristics are probabilities (of certain actions, states, responses, etc.).

**H.** Depending on “success” or “failure” at step $n$, at step $n + 1$ the probability $p_{n+1}$ is determined as follows:

$$p_{n+1} = \begin{cases} p_n + \alpha\,(1 - p_n) \\ p_n - \beta\, p_n \end{cases}.$$

**F(C)**. Suppose that if at the $n$-th step the correct action is chosen (with probability $p_n$), then the probability of “success” is $p$ (and of “failure,” $(1 – p)$). If an incorrect action is chosen (with probability $(1 – p_n)$), then the probability of “success” is $q$. Then the expectation of “success” at the $(n + 1)$-th step is: $L_{n+1} = L_n (p_{n+1}\, p + (1 – p_{n+1})\, q)$.

Substituting the law of probability change, we find that $L_n$ changes exponentially with time (see Model 3.2).

**A.** The exponential shape of the curve reflecting the change of the expected “success” is due to the linear change of the probability. In the 1950s–60s, during the rapid development of cybernetics, a considerable number of the most varied learning machines were built: conditional probability machines [308], learning matrices [281], C. Shannon's “mouse” (a maze model), H. Zemanek's “tortoise,” G. Walter's “machina speculatrix” (an analogue of the unconditioned reflex) and “CORA” (an analogue of the conditioned reflex) [324], and others. Most of them used linear laws of variable change (unlike, say, the nonlinear laws used in W.R. Ashby's homeostat [23]). Moreover, in studying the general regularities of adaptation and learning processes in automatic systems, many learning laws (for example, linear algorithms of optimal learning) were likewise chosen linear [304, 305]. •

A large class of learning automata is formed by the so-called finite probabilistic automata with variable structure. A finite automaton is understood as an object that has certain internal states, whose input can receive external influences, and whose output parameter can take one of a finite number of values [312-314]. The automaton's internal states change with changes in the input parameters, and the outputs change with changes in the internal states. What matters for our analysis is the automaton's ability to change its structure “on its own” – the mappings “input” → “internal state” and “input, internal state” → “output” (naturally, the automaton changes these laws not at its own discretion but in accordance with the algorithm built into it) – while operating in a nonstationary environment. This ability allows one to speak of adaptive behavior, of effects of collective behavior (games of automata, hierarchical learning automata [152, 153]), and of the presence of a kind of learning (understood here as the accumulation and processing of information about the external environment and the development of expedient laws of behavior under the given specific conditions [301]). In this sense the probabilistic automata of the 1970s are “richer” than many modern models of reinforcement learning – see [285] and Section 17.5.

Model 4.9. (V.I. Varshavsky, V.Yu. Krylov, and others [153, 312]).

**D.** At time $t$ a probabilistic automaton performs the $i$-th action (chooses the $i$-th output state) with probability $p_i(t)$, $i = \overline{1, k}$, where $k$ is the finite number of output states. The automaton's goal is to maximize its payoff, which depends on its actions and on the state of the environment. The “variability” of its structure means the possibility of changing the probabilities. Clearly, if under the given conditions (the given state of the environment) the “correct” action was chosen, yielding a positive payoff, then the probability of choosing this action should be increased, and the probabilities of choosing the other actions correspondingly decreased, since the normalization condition must hold (cf. the “maze” Model 3.2).

**H.** Suppose the probabilities of choosing actions $i$ and $j$ change according to a law $\Delta_{\pm} p_i(t)$ such that:

$$p_i(t + 1) = p_i(t) \pm \Delta_{\pm} p_i(t),$$

$$p_j(t + 1) = p_j(t) \pm \Delta_{\pm} p_j(t), \; j \neq i,$$

with

$$\Delta_{\pm} p_i(t) + \sum_{j \neq i} \Delta_{\pm} p_j(t) = 0.$$

**F(C, A).** If the law of change $\Delta_{\pm} p_i(t)$ is linear in $p_i(t)$, we obtain an exponential sequence. In the general case, of course, a purely exponential curve will not be observed; however, in most simulation studies approximately exponential decelerating-asymptotic curves were observed for, say, the dependence of the mean payoff on the number of plays [312, 313]. ●

Another extensive class of cybernetic systems claiming to model phenomena and processes occurring in biological systems is the so-called artificial neural networks (ANNs).

Learning algorithms for neural networks can be roughly divided into deterministic algorithms and random-search algorithms. In fact, training a neural network is the problem of minimizing a multi-extremal function of many variables [124]. The number of different training methods (minimization algorithms) and diverse network designs (architectures) known today amounts to at least several dozen. We shall consider some general approaches to training neural networks without going into details for now.

Model 4.10.

**D.** A neural network consists of several layers of neurons with logistic or other sigmoid transfer functions [124, 161]. The outputs of the neurons of each layer are fed to the inputs of the neurons of other layers with certain weights. The weight of the “link” $(i, j)$ is the number by which the output signal of the $i$-th neuron is multiplied before summation at the input of the $j$-th neuron. Training a neural network consists in selecting (successively changing) the neurons' weights to suit the problem being solved (signal recognition, function minimization, etc.). Training proceeds as follows: certain signals are fed to the network's input, the network's output signals are compared with the target values, and the weights are corrected on the basis of this comparison.

**H(F)**. Fairly common weight-update algorithms are the backpropagation algorithm (BP – backpropagation neural network) – first the weights of the last (output) layer are changed, then those of the next-to-last, and so on [258] – and the so-called random multistart (more precisely, its modifications: a starting point is chosen; the next point is obtained by adding to it, say, a Gaussian random vector and an “inertia term”; the values of the error function at these points are compared; and so on [31]).

**C(A).** In fairness, it must be stated that in general the weights of individual neurons and their errors do not always change in a decelerating-asymptotic manner. However, the total error, which is most often computed as the mean of the neurons' errors, in most cases changes approximately exponentially (in particular, when gradient descent is used [31]). Clearly, the dynamics of the error depends both on the learning method used and on the specifics of the function being minimized [31]. For example, in [146] a polynomial function is proposed to approximate the training time of a BP network. The rate of convergence to the minimum of the error function (the learning rate of the neural network) depends on the weight-update algorithm, which is in turn set by the designer – see Chapter 17. •

Thus, in the training of cybernetic systems, the exponential character of the corresponding LCs is due, as a rule, to a linear law of change of the system's internal parameters and/or to the large number of its constituent elements.

**Brief conclusions.** In the training of systems built by analogy with physical and technical ones, the exponential character of the learning curve is due, as a rule, to one of two circumstances: a linear law of change of the system's internal parameters, or a large number of constituent elements, each of which changes its state abruptly with a constant, time-independent probability. The second circumstance is substantially broader than the first: the same equation is satisfied by radioactive decay, bacterial growth, the kinetic schemes of chemical reactions, and the training of a perceptron – simply because the behavior of an individual element is probabilistic and the statistical characteristics of the process are stationary. This thesis will receive a general formulation in Chapter 6 and its precise content in Chapters 8 and 9.

Model 4.5 deserves special mention as an exemplar of the joint application of the direct and inverse methods of model construction: the exponentiality of the solution is known in advance from experiment, and one searches for those expressions for the “potential” and “kinetic energy” under which the Lagrange equation yields the required result. The elegance of the construction should not, however, obscure its hypothetical character: the claim that biosystems obey the principle of least action remains an assumption.

This chapter has considered the training of “classical” cybernetic systems, and the corresponding results belong to the twentieth century. In the twenty-first century a new surge has come from machine learning systems, above all deep learning. These questions are addressed in a separate chapter (the seventeenth) of this work.

# CHAPTER 5. INFORMATION-THEORETIC MODELS

This chapter is devoted to the most numerous class of models of iterative learning – *information-theoretic* models, in which the learning process is described as the processing, by the learning system, of information arriving from the external environment.

The logic of the chapter is a movement from particular descriptions to a generalizing one. First the basic notions are introduced: bound and free information, entropy as a measure of disorder, and the principle that the complexity of the system must be adequate to the complexity of the environment (Model 5.1). Then come models of information flows in the assimilation and storage of information (Models 5.2–5.4), models of human-operator activity (Models 5.5, 5.6), a model of perceptron training (Model 5.7), and a model of information transmission over a noisy channel (Model 5.8). The chapter concludes with the entropy Model 5.9, in which learning is treated as a reduction of the number of admissible states of the system's elements and which includes most of the preceding models as special cases.

A substantial share of the models of iterative learning described in the literature are models based on the consideration of information-processing in learning systems. What unites these information-theoretic models is that virtually all of them assume that the learning system's capabilities for transmitting and processing information (the amount of information transmitted, processed, assimilated, etc., per unit time) are limited [59, 145, 160, 188, and others]. For example:

“… the average time required to grasp the meaning of some signal clearly and to react to it correctly grows in proportion to the average information contained in that signal. Proceeding from this, one may suppose that in the case of sufficiently regularly occurring events characterized by a certain statistical stability, a message about the occurrence of such an event is transmitted through the sense organs and the central nervous system, on average, in a time proportional to the information contained in that message. … the transmission of messages in a living organism proceeds in such a way that, on average, the same amount of information is transmitted in the same time” [335, p. 115].

A special case of the assumption that human information-processing capabilities are limited is the well-known Hick's law, which establishes pro-portionality (within a certain range) between the amount of information processed and the uncertainty of the signal; when the latter exceeds a certain threshold, the amount of information processed remains constant.

Two types of information are distinguished – bound information (the initial, a priori information embedded in the system's structure) and free information. The learning process can then be interpreted as follows: “… free information gradually turns into bound information; a process of ‘learning' takes place – a raising of the system's initial organization, a growth of the volume of bound information” [343, p. 15]. Learning can also be understood as “… the development of a system without an increase in its element composition, a raising of the value of information by establishing additional links” [88, p. 193], with modifications of the goal structure in most cases producing only quantitative rather than qualitative changes [151, 189].

The information arriving at the input of the system or its subsystem can be used, in particular, in the following ways:

1) an immediate response;

2) memorizing previous situations in order to select the most successful responses of the immediate type;

3) memorizing external influences in order to extrapolate them and identify a rational response to the extrapolated external influence;

and, finally, the most general fourth case – building models of the external world and obtaining forecasts from the operation of those models [168].

Virtually all the models of iterative learning considered in this chapter rest on the propositions stated above.

Model 5.1. (Yu.G. Antomonov [16]).

**D.** In [322] an approach was proposed to defining the notion of a system's organization and its complexity [71] through entropy. The correspondence between the complexity and organization of the system and the complexity and organization of the environment is established by the adequacy principle.

Various formulations of the adequacy principle are known [13, 14, 344]. For example: the capabilities (complexity, capacity, etc.) of the controlling system determine the limits of “controllability” of the controlled object, however great the latter's own capabilities (the converse relation is extremely rare in biology). In other words, “for a system to function successfully in an environment, its complexity and organization must be adequate to the complexity and organization of the environment” [15].

In [15] the principle of dynamic adequacy was proposed: “… when the complexity and organization of the environment change, the biosystem constantly strives to reach a new level of adequacy in complexity and organization with the environment while minimizing time and the expenditure of matter and energy.”

**H.** In particular, [15] introduces the following assumption (used in one form or another in virtually all information-theoretic models of IL): the change of entropy in the learning system (the amount of information processed, received, transmitted, etc., by the system) is proportional to the change of entropy of the environment.

**F(C, A).** The proportionality coefficient depends on the system's capabilities – the capacity of its information transmission channels, the maximum admissible rate of change of the elements' parameters, and so on; moreover, if the proportionality coefficient and the amount of information arriving per unit time are constant (independent of time), the system's dynamics is obviously described by an exponential (see below for more detail). If learning is regarded as a process of receiving information, then a stage-by-stage elimination of uncertainty takes place in the learning system owing to the information arriving from the external environment [185, 299, 332, 344].

<u>Model 5.2.</u> (Yu.V. Rublev, G.N. Vostrov [257]).

**D.** The process of information processing by the learning system.

**H.** Suppose the information flows satisfy the equation

(5.1) $\frac{dI}{dt} = \alpha \frac{dJ}{dt} + \beta J,$

where $I$ is the amount of incoming information, $J$ is the amount of assimilated information, and $\alpha$ and $\beta$ are constants characterizing the learning system and determining the learning rate.

Equation (5.1) indicates that the rate of assimilation of information is proportional to the rate of its arrival and decreases (also proportionally) as the information already received grows.

Suppose the amount of information arriving per unit time is constant:

(5.2) $I(t) = \theta t.$

**F(C).** The solution of (5.1) under this assumption has the form

(5.3) $J(t) = \delta (1 - e^{-\gamma t})$

where

(5.4) $\delta = \theta / \beta, \gamma = \beta / \alpha.$

**A.** Assumptions about the constancy (or boundedness) of the amount of information arriving at, or processed by, the learning system per unit time are used in virtually all information-theoretic models of iterative learning, and in most of them they have the form (5.2). In the present model, obtaining expression (5.3) required a rather specific hypothesis about the relation between incoming and assimilated information. Note also that the learning rate, determined by the constants $\alpha$ and $\beta$, is set solely by the parameters of the learning system itself; the rate of information arrival $\theta$, an external parameter, does not enter it. ●

Model 5.3. (V.F. Prisnyakov, L.M. Prisnyakova [127, 240, 241]).

**D.** The memorization and storage of information in human memory.

**H.** The information flows obey the relation

(5.5) $\frac{dJ}{dt} = \frac{dI}{dt} - (J - J^{\infty}) / T$,

where $J$ is the amount of assimilated information, $\frac{dJ}{dt}$ is the rate of assimilation, $\frac{dI}{dt}$ is the rate of information presentation, $T$ is the time constant (the characteristic time determining the learning rate) of the information-processing by human memory, and $J^{\infty}$ is the limiting value of assimilated information (cf. (5.1)).

**F(C, A).** Under the assumption $\frac{dI}{dt} = \theta = \text{const}$ (constancy of external conditions), the solution of (5.5) has the form

(5.6) $J(t) = \delta (1 - e^{-\gamma t})$,

where $\delta = J^{\infty} + \theta T$, $\gamma = 1 / T$ (cf. (5.3)). ●

Model 5.4. (O.F. Shlensky, B.V. Bode [274]).

**D.** The process of information accumulation and forgetting.

**H.** With a constant amount of information arriving per unit time, an “ideal memory” memorizes all the information. In a real memory, the amount of information memorized per unit time decreases as the information already memorized grows (decelerating asymptoticity). After training ends, the ideal memory retains information indefinitely, whereas in a real memory the amount of information after the end of training decreases monotonically (forgetting), the current forgetting rate being proportional to the volume of information available at the moment, $I(t)$ (decelerating asymptoticity, see Figure 7).

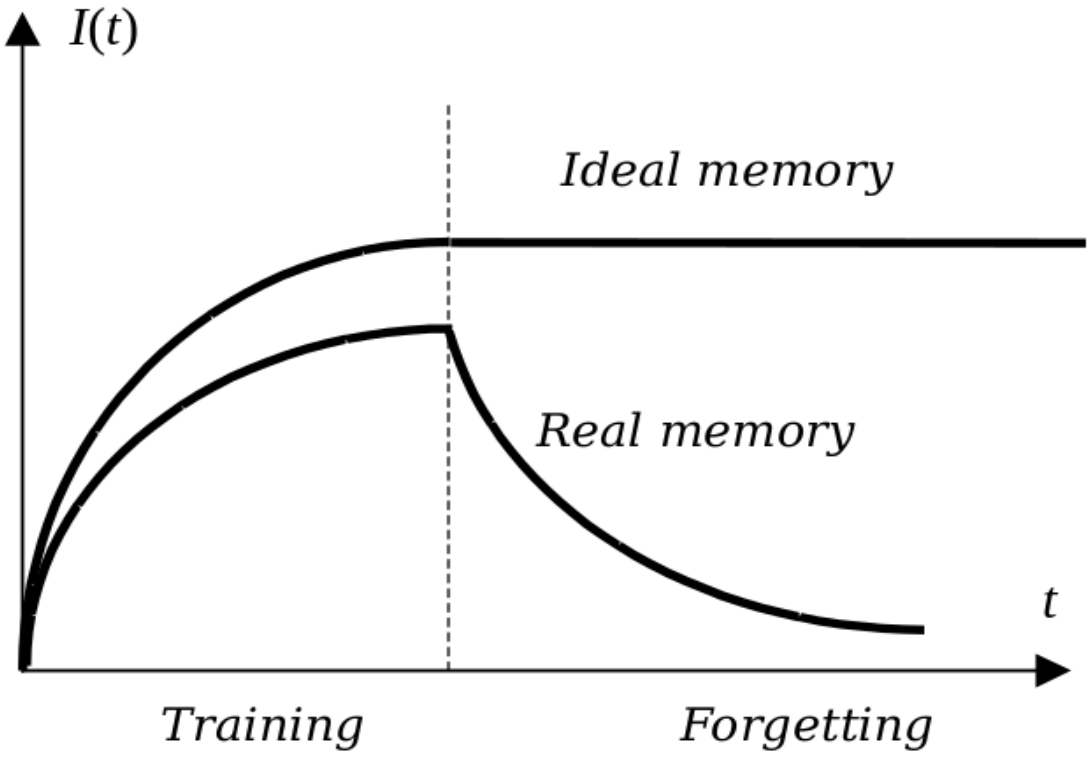

*Fig. 7. The amount of memorized information*

**F(C, A).** If the “memory equation” is represented by a linear integral equation, the qualitative conclusion is the same as when equations (5.1) and (5.5) are used in Models 5.2 and 5.3 [274]. ●

Model 5.5. (V.A. Trapeznikov [297, 298]).

**D.** Information processing by a human operator.

**H(F, C, A).** The exponential dependence of the operator's performance quality on training time is postulated. ●

Model 5.6. (G.P. Shibanov [271]).

**D.** Information processing by an operator (in a human–machine system) during training and in the course of professional activity.

**H.** The amount of information $I$ processed by the operator in the course of his activity corresponds to the change of his entropy: $I = \Delta H$. Consequently, the disorder of the operator's activity $W$ (the number of possible states of the learning system, whose logarithm defines the entropy) depends on time as follows:

(5.7) $W(t) = W_0 \, e^{-\beta t}$.

Suppose $I(t) = \alpha \, t$, where $t$ is the operator's training time and $\alpha$ is a constant characterizing the training system. Define the operator's performance quality as

$$Q(t) = Q_{\max} (1 - W(t)).$$

F(C). Then

(5.8) $Q(t) = Q_{\max} (1 - W_0 \, e^{-\gamma t})$,

where $\gamma = \alpha \, \beta$.

**A.** The exponential character of the LC is due to the choice of entropy and information as characteristics of disorder, to the specific (in particular, linear) dependences of the operator's activity characteristics on the disorder, and to the assumption of a linear increase in the amount of accumulated information. In this model the learning rate depends both on the rate of information arrival during training and on the characteristic time of change of the disorder.

It should be noted that [271] distinguished three stages of training:

1. The initial “running-in” of the human operator to the given operating mode.

2. The “working-out” of the outcome characteristics within a fixed mode (the iterative learning stage proper).

3. Activity characterized by statistically stable characteristics.

The dependence of the error on time can in this case be schematically represented by the curve shown in Figure 8. ●

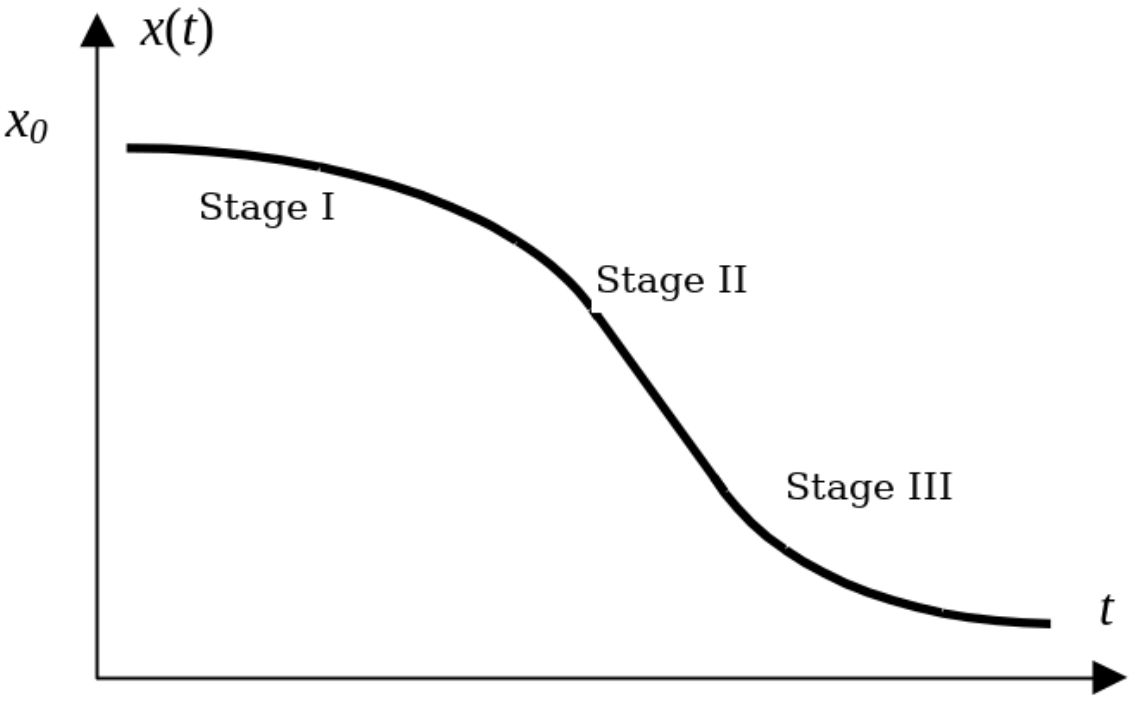

*Fig. 8. The operator's error as a function of time*

<u>Model 5.7.</u> (V.M. Glushkov [110]).

**D.** Information processing in the training of a perceptron (a pattern-recognition system that can be regarded as a model of memorization and learning in living systems).

**H.** For the $i$-th image to be recognized correctly, it is necessary and sufficient that it be shown to the perceptron at least once during training.

**F.** With $n$ random (equiprobable) presentations of images, the probability of one of the $N$ patterns appearing is

$$(1 - 1 / N)^n \cong \exp( - n / N).$$

**C.** Then the overall training effectiveness (the probability of correct recognition as a function of the duration of the learning stage) is

$$p_n = 1 - e^{-\gamma n}.$$

where $\gamma = 1 / N$.

**A.** Let us compare this with Model 4.2. In this model, as in 4.2, the probability of an element's mismatch decreasing (each element is “responsible” for memorizing one image) is characterized by a constant probability $\gamma$ of its mismatch being “zeroed” per unit time (the probability that the corresponding image has been shown and memorized). The learning system is assumed to be rather passive, so the learning rate is inversely proportional to the number of possible variants $N$. ●

Model 5.8.

**D.** The learning system has a communication channel through which information arrives from the external environment during learning; the more information the system has received, the smaller the mismatch.

**H.** The communication channel, whose capacity is limited, contains noise [267]. At each step all the information not yet received by the system is sent, and each time the system receives undistorted only some fixed fraction of it.

**F.** Suppose that for successful learning the system must receive the complete information $I$. At the first step all the information is sent, and $\gamma I$ ($\gamma < 1$) arrives undistorted.

At the second step, information in the amount $(1 - \gamma) I$ is sent, of which the system receives $\gamma (1 - \gamma) I$, and so on. The amount of information received by the system after $n > 2$ steps is given by

(5.9) $J_n = (1 + (1 - \gamma) + (1 - \gamma)^2 + ... + (1 - \gamma)^{n-1}) \gamma I$,

that is, $J_n = \gamma I (1 - (1 - \gamma)^n)$.

Other interpretations are possible. Suppose, for example, that at each step all the information $I$ is sent. Then the amount of received information changes with time as follows:

(5.10) $J(t + \Delta t) = J(t) + \gamma (I - J(t)) \Delta t$.

**C.** The solution of (5.10) has the form

(5.11) $J(t) = I (1 - e^{-\gamma t})$.

**A.** This form of the solution is due to the proportionality of the amount of new information received by the system to the amount of information remaining to be transmitted. In other words, this property (assumption) can be interpreted as follows: the system's ability to assimilate (memorize) information decreases in proportion to the amount of information memorized and processed.

What is essential here (for the solution to have the form coinciding with (5.11)) is that the proportion between the received part of the information and the part already accumulated remains constant over time. Note that within this model the mere assumption of a limited channel capacity would lead to entirely different conclusions (the amount of accumulated information would grow linearly, etc.). The learning rate in this model is determined by the channel capacity $\gamma$: the larger the fraction of information that arrives without distortion, the higher the learning rate. ●

<u>Model 5.9.</u>

**D.** Let us represent a complex learning system as a set of elements (their number denoted $N$) whose joint actions lead to the attainment of some fixed goal.

Suppose each element is characterized by a finite set of its admissible states $S_i(t)$ (the number of elements of the set $S_i$ is $n_i(t)$), in one of which it can be at time $t$, $i = \overline{1, n}$. The number of independent states of the system as a whole (described by listing the states of its non-interacting elements) equals the product of the numbers of admissible states of all elements.

**H.** Suppose that learning consists in reducing the number of admissible states of each element to some minimum – that is, in retaining one or several fixed states corresponding to the task being solved. The goal of training for the system is to minimize the number of its admissible states. The reduction of the number of admissible states of each element occurs as it receives information.

The entropy of the $i$-th element (its disorder):

(5.12) $H_i(t) = \ln n_i(t)$.

The amount of control information $\xi_i(t)$ received by the $i$-th element at time $t$ goes toward reducing the uncertainty:

(5.13) $\frac{dH_i(t)}{dt} = -\xi_i(t)$, $t > 0$.

Suppose there is an absolute limit on the amount of regulating information arriving at each moment: $\xi_i(t) \leq \gamma_i$, $\forall\, t \geq 0$. In general, at time $t$, $\xi_i(t)$ belongs to the interval $[0; \gamma_i]$ ($\xi_i(t) \equiv 0$ corresponds to the $i$-th element not being trained at time $t$).

**F.** Let us investigate how the number of admissible states of the elements changes with time. Substituting (5.12) into (5.13) and solving the corresponding differential equation, we obtain

(5.14) $n_i(t) = n_i^0 \exp(-\int_0^t \xi_i(\tau)d\tau)$, $i = \overline{1, n}$, $t > 0$,

where $n_i^0$ is the number of admissible states of the $i$-th element before learning begins. The integral in the exponent corresponds to the information accumulated by the element, $I_i(t) = \int_0^t \xi_i(\tau)d\tau$.

**C.** Consider how the number of admissible states of the system as a whole – which, by the assumption introduced above, reflects the effectiveness of learning – behaves over time:

(5.15) $n(t) = \prod_{i=1}^{n} n_i(t) = n^0 \exp(-I(t))$,

where $n^0 = \prod_{i=1}^{n} n_i^0$,

(5.16) $I(t) = \sum_{i=1}^{n} I_i(t)$.

If we assume that the elements' characteristics and the rate of information arrival are constant – that is, the amount of information processed by each element per unit time is constant: $I_i(t) = \theta_i t$ – then (5.15) passes into the classical exponential with exponent $I(t) = t \sum_{i=1}^{n} \theta_i$.

**A.** The hypothesis of a monotone decrease in the number of admissible states does not reduce the generality of the above reasoning, since in the case of their growth one obtains an expression of the form

$$n(t) = n^{\infty} (1 - e^{-I(t)}),$$

with roughly the same intermediate derivations.

The results of Models 5.2, 5.3, 5.5, 5.6, and 5.8 can be regarded as special cases of Model 5.9.

In all the models of this section the learning rate is determined by the amount of accumulated information, so to increase the learning rate within this model it is expedient to choose as high a rate of information transmission as possible. One should bear in mind, however, that in real systems exceeding a certain threshold (for the learning system) of incoming information may have a negative effect and reduce the effectiveness of learning (an analogue of the skill-interference effect). ●

**Brief conclusions.** In information-theoretic models, the exponential character of learning curves is due to the constancy of the amount of information processed, transmitted, or assimilated by the system's elements per unit time. This conclusion does not depend on the specific interpretation of the information flow: it holds for human memory as much as for the operator of a human–machine system or for a pattern-recognition system.

The most general model in the chapter is the entropy Model 5.9: learning is treated in it as a reduction of the number of admissible states of the learning system's elements under the influence of incoming information, and the results of Models 5.2, 5.3, 5.5, 5.6, and 5.8 turn out to be its special cases. The applied conclusion – the higher the rate of information arrival, the higher the learning rate – holds only up to a certain limit: exceeding the threshold volume of information for the learning system reduces the effectiveness of learning, which agrees both with the experimental data and with the adequacy principle.

The first model including other models as special cases was formulated in the language of information theory. Chapter 5 thus represents a methodological prototype of the construction of Chapters 7–9, where the role of the “amount of information” will be played by the share of the states of the external environment (values of the uncertainty factor) mastered by the subject.

# CHAPTER 6. MODELS OF COLLECTIVE BEHAVIOR

This chapter concludes the survey part of the book and is devoted to models of iterative learning that rest either on experimental observations of the interaction of members of a collective or on analogies with formal models of collective behavior. The main interest here is the passage from the description of individual elements to the description of the system as a whole – the aggregation procedure that will later prove decisive.

The logic of the chapter is a successive raising of the level of generality. First, substantive models are considered: W.R. Ashby's homeostat (Model 6.1), its application to the group activity of operators (Model 6.2), and the parameters of self-organization in a small group (Model 6.3). Then the formal apparatus of the theory of collective behavior is introduced: the elements' goal functions, procedures of collective behavior, equilibrium, and the indicator-behavior hypothesis. On this basis Model 6.4 is built, which uses the properties of normal systems of differential equations, and Model 6.5, in which the stabilization of the mismatch estimate as the number of elements grows is proved.

The chapter concludes with a general model of collective behavior that uses almost no assumptions about the laws of interaction of the elements or the structure of the system. It contains the main result of the survey part of the book.

Model 6.1. (W.R. Ashby [24]).

One of the first models of the adaptive interaction of elements is Ashby's homeostat, which serves as a good illustration of the possibilities of using ultrastable dynamical systems in modeling the properties of the nervous system. It must be admitted that, since the study of the homeostat focuses on the adaptivity of behavior, its “learning curves” are in a number of cases not decelerating-asymptotic. Since this model is well known and thoroughly studied, we confine ourselves to a reference to the original source [24]. •

Model 6.2. (M.A. Novikov [221]).

**D.** The homeostat model can be used to analyze the group activity of operators. In effect, the difference from the previous model is that the compensation of influences (external with respect to a particular operator) is carried out by the purposeful activity of each operator, who takes the actions of the others into account, rather than by physical feedback (the design of the device).

**H(F,C,A).** The matrix equation of the “homeostat” has the form [221]: $\chi = A\ U$, where $U$ is the matrix of control-knob positions, $\chi$ is the matrix of instrument-needle positions, and $A$ is a matrix characterizing the structure of the “homeostat” and the magnitudes of the mutual coupling coefficients (the readings of each instrument are a linear combination of the control-knob positions). The difficulty of the tasks solved is determined by the way the operators are connected (a ring, a star, a chain, etc., were used) and by their number.

**A.** Under different structures, the difficulty of the task solved depends substantially on the number of operators. The linearity assumption for the interconnection simplifies the model considerably. At the same time, again because of adaptivity, the system's dynamics is not always described by a decelerating-asymptotic curve. ●

Model 6.3. (A. Rapoport [243]).

**D.** The parameters of self-organization in a group of three subjects.

**H.** Denote by $H_{\max}$ the maximum value of the system's entropy, by $H(t) \le H_{\max}$ the current value of the entropy, and by $h = H_{\max} - H$ the amount of accumulated information. Suppose that the rate of information accumulation (the increment of information per iteration or per error) is constant (see Chapter 5) and that the residual entropy is uniformly distributed among the objects being recognized.

**F(C).** In accordance with the accepted assumptions, if $x(t)$ denotes the total number of errors up to time $t$, then $\frac{dx}{dt}$ is the probability of an error at time $t$, $\frac{dH}{dt} = \gamma$, $H(t) = -M \ln(1 - \frac{dx}{dt})$ (where these expressions come from is, as the translator of [243] justly observed, not very clear). If $x(0) = 0$, then $H = \gamma\ x$. The result is the following equation of the theoretical cumulative-error curve:

$$x = H_{\max} / \gamma - M / \gamma\ [\exp(H_{\max} / M - 1) \exp(-\gamma\ t / M) + 1].$$

**A.** The validity of a number of assumptions made by the author of this model is not obvious, and some claims (especially the formal ones) call for explanation. Nevertheless, [243] is considered one of the classic works on the experimental and formal study of self-organization processes in collectives. Note that the expression obtained gives the dependence of the accumulated error on time. The curve of the current value of the mismatch will be logistic. ●

In our view, sufficient generality is possessed by game-theoretic models of iterative learning – more precisely, by models drawing on the results of the theory of *collective behavior*.

Before considering specific models, let us describe the general principles. Let the system consist of $n$ elements, each of which at time $t$ can be in a state $s_i(t) \in \Omega = [s_i^-; s_i^+]$. Suppose the state of the whole system is unambiguously described by the vector of the elements' states: $s(t) = (s_1(t), s_2(t), ..., s_n(t))$, $s(t) \in \Omega = \prod_{i=1}^{n} \Omega_i$, $\forall\, t \geq 0$.

The quantity $h(\tau) = \{s(t) \in \Omega \mid \tau < t\}$ – that is, the information about the strategies of all elements chosen before time $\tau$ – will be called the history of the game.

Consider how the elements will behave. Suppose there exist certain functions $\varphi(\cdot) = \{\varphi_i(s)\}$, which we shall call the elements' *goal functions*, reflecting the elements' interests (each element strives to maximize the value of its goal function). Note that in general the goal function of each element depends not only on its own *state* (the strategy it chooses or is assigned by a “control device”) but also on the states of the other elements – that is, a game of the elements takes place (for example, each element may strive to minimize an indicator function [174, 176]). We shall assume this game to be non-cooperative: each element chooses its strategy independently, with no opportunity to make agreements with the other elements.

By successively changing their strategies, the elements strive to reach some equilibrium point. Several concepts of *equilibrium* exist in game theory. If we regard the game of the elements as noncooperative, it is expedient to consider the Nash equilibrium (a profile of strategies such that a unilateral deviation from it is unprofitable for any element). For our analysis, the principles of the elements' behavior matter more than the equilibrium concept. By the *behavior principle* of the $i$-th element we shall mean the rule by which it chooses its strategy at time $t$, knowing its own goal function and admissible set, knowing (or sometimes not knowing, or knowing only partially) the goal functions and admissible sets of the other elements, and knowing (or sometimes not knowing, or knowing only partially) the history of the game $h(\tau)$. That is,

(6.1) $s_i(t) = F_i(\Omega, \varphi, h(t), t)$, $i = \overline{1, n}$, $t > 0$.

Anticipating possible objections to endowing the elements of a learning system with certain “interests,” we note that in *active systems* [209] (for example, a group of interacting operators) the functions $\{\varphi_i, F_i\}$ do indeed reflect the interests of the system's elements, whereas in passive systems $F_i(\cdot)$ is simply the law (sometimes unknown to the researcher) of change of the elements' states, satisfying physical, biological, and other constraints.

Clearly, having accepted one hypothesis or another about the elements' behavior and interaction, one can compute the trajectory of each of them. As the dimension of the system grows, the expediency of this method becomes problematic, and one is tempted to describe the behavior of the system as a whole (perhaps somewhat averagely and not quite precisely) without going into a detailed description of each element.

Intuitively, such an aggregated description will in a number of cases become ever more accurate as the dimension of the system grows.

In a special case, (6.1) turns into the dynamical system

(6.2) $\dot{s}_i = f_i(s(t)), i = \overline{1,n}, t > 0,$

or, if time is discrete, the system of difference equations:

(6.3) $s_i(k + 1) = f_i(s(k)), i = \overline{1,n}, k = 0, 1, 2, ... .$

In the latter two cases, the problem of studying the dynamics of collective behavior reduces to studying the properties of a dynamical system [227, 229]. In particular, one must determine whether an equilibrium point exists (sometimes this is equivalent to studying the existence of an equilibrium position of the dynamical system) and whether it is stable, whether the system's trajectories converge to this equilibrium (what the attraction domains of the various equilibrium points are), what the rate of convergence is, and so on. No answers to these questions exist today in the general case, and most studies have concentrated on particular models.

Model 6.4.

**D(H).** The states of the system's elements satisfy a normal system of differential equations:

(6.4) $\dot{s}_i = f_i(s(t), t), i = \overline{1,n}, t > 0.$

Let the functions $\{f_i\}$ be continuous and Lipschitz (satisfying a certain growth-rate constraint) in the entire admissible region.

**F(C).** For any admissible initial point, the solution of system (6.4) exists and is unique. Moreover, if the solution of (6.4) is asymptotically stable, the equilibrium position is reachable only in infinite time (a group property).

If $\{f_i\}$ are linear functions and all eigenvalues of the corresponding matrix have negative real parts, then there exist two exponential functions bounding the trajectory of system (6.4) from above and from below. Introducing the additional assumption that the right-hand side of system (6.4) is monotone yields the decelerating-asymptotic shape of the trajectories of its solution.

**A.** The Lipschitz property of the right-hand side of the system of differential equations can be interpreted as a bound on the rate of possible changes of the elements' states (and hence of the mismatch), which makes the equilibrium position (zero error) unreachable in finite time. To rule out inflection points, a rather strong monotonicity assumption on the right-hand side must be introduced. ●

One of the most widespread and well-studied assumptions about the rational behavior of the elements of an active system is the *indicator-behavior hypothesis* [175, 227]. According to this hypothesis, at each iteration every element takes a step toward the strategy that would be optimal if all the other elements chose the same strategies as at the previous step. In this case, define the goal position of the $i$-th element:

$$w_i(s_{-i}) = \arg \max_{s_i \in \Omega_i} \varphi_i(s_i, s_{-i}),$$

where $s_{-i} = (s_1, s_2, ..., s_{i-1}, s_{i+1}, ..., s_n)$ is the environment of the $i$-th element.

Then the indicator-behavior hypothesis can be written as

$$s_i(k+1) = s_i(k) + \gamma_i^k (w_i(s_{-i}(k)) - s_i(k)), i = \overline{1,n}, k = 0, 1, 2, ... ,$$

where the parameters $0 \leq \gamma_i^k \leq 1$ determine the “step sizes.” A detailed study of systems in which the elements behave in accordance with the indicator-behavior hypothesis is carried out in [225-226, 227].

As the number of elements grows, with their influence on the system as a whole being “roughly equal,” it turns out that the system's behavior is determined by a certain “averaged” element. There is then no need to study all the elements: the values of the indicators characterizing the whole system prove stable over a fairly wide region of the elements' parameter values [4, 228]. The possibility of such “averaging” (without a substantial loss of descriptive accuracy) appears quite attractive, since the number of elements in real iteratively learning systems is, as a rule, extremely large (and it does not matter, in principle, what is meant by an “element” – a neuron of the brain, a degree of freedom of the arm, etc.) [224]. An example of the use of asymptotic aggregation methods in the study of collective behavior (within the indicator-behavior hypothesis) is the model given below.

Model 6.5. [213].

**D.** Consider a system of $n$ interconnected elements operating in discrete time. The state of the system at time $k$: $s^k = (s_1^k, s_2^k, \ldots, s_n^k) \in \Omega \subseteq \Re^n$ is determined by the states of the elements $s_i^k \in \Omega_i$, $k = 1, 2, \ldots$ , where

$$- \infty < s_i^- < s_i^+ < + \infty, i = \overline{1,n}.$$

**H.** Suppose the system's behavior satisfies the indicator-behavior hypothesis: at each moment of time, each element changes its state in the direction of the current goal position, i.e., is described by an iterative procedure of the type

(6.5) $s_i^{k+1} = s_i^k + \gamma_i^k [w_i(s_{-i}^k) - s_i^k]$, $k = 1, 2, \ldots$ , $i = \overline{1,n}$.

where $w_i(s_{-i}^k)$ is the current goal position of the *i*-th element, which depends on the states of the other elements, and the parameters $\gamma^k = (\gamma_1^k, \gamma_2^k, \ldots, \gamma_n^k)$, chosen by the elements, determine the step sizes (the learning rate) and have arbitrary distributions in the unit cube.

Suppose that the equilibrium point of the system $c = (c_1, c_2, \ldots, c_n)$, $c_i \in [s_i^-; s_i^+]$, $i = \overline{1,n}$, exists and is unique, and that the trajectories of (6.5) converge to this point (the corresponding conditions are given, e.g., in [174, 227]).

As a measure of the system's current “distance” from the equilibrium position, take the mismatch

$$(6.6)\ \Delta_n^k = ||c - s^k|| = \frac{1}{n} \sum_{i=1}^{n} |c_i - s_i^k|,$$

i.e., the $L_1$-distance between the points $s$ and $c$ in the space $\Re^n$.

**F.** Using (6.5), we obtain:

$$(6.7)\ \Delta_n^{k+1} = \frac{1}{n} \sum_{i=1}^{n} |(c_i - s_i^k)(1 - \gamma_i^k) + \gamma_i^k (c_i - w_i(s_{-i}^k))|.$$

Obviously, $\Delta_n^{k+1} \leq \widetilde{\Delta}_n^{k+1}$, where

$$(6.8)\ \widetilde{\Delta}_n^{k+1} = \frac{1}{n} \sum_{i=1}^{n} |c_i - s_i^k|(1 - \gamma_i^k) + \frac{1}{n} \sum_{i=1}^{n} \gamma_i^k |c_i - w_i(s^k)|.$$

For sufficiently large $n$, the mismatch estimate $\widetilde{\Delta}_n^{k+1}$ should differ little from the “mean value”

$$(6.9)\ \overline{\Delta}_n^{k+1} = (1 - \overline{\gamma}_n^k)\ \Delta_n^k + \overline{\gamma}_n^k \frac{1}{n} \sum_{i=1}^{n} |c_i - w_i(s^k)|,$$

where $\overline{\gamma}_n^k = \frac{1}{n} \sum_{i=1}^{n} \gamma_i^k$. Let us give a correct formulation and justification of this claim. We define what is meant by the closeness of $\widetilde{\Delta}_n^{k+1}$ and $\overline{\Delta}_n^{k+1}$. Following [224, 228], a sequence of functions $\widetilde{\Delta}_n^{k+1}(\gamma^k)$ stabilizes on the unit cubes $K_n = [0;1]^n$ if there exists a numerical sequence $\overline{\Delta}_n^{k+1}$ such that

$$(6.10)\ \Pr\{|\widetilde{\Delta}_n^{k+1} - \overline{\Delta}_n^{k+1}| \geq \varepsilon\} \to 0,\ n \to +\infty$$

for any preassigned $\varepsilon > 0$.

To judge the stabilization, let us estimate the difference of the values of the function $\widetilde{\Delta}_n^{k+1}(\cdot)$ at the following points: $\gamma^k \in K_n$ and $\delta^k = (\delta_1^k, \delta_2^k, \ldots, \delta_n^k) \in K_n$:

$$\begin{aligned} |\widetilde{\Delta}_n^{k+1}(\gamma^k) - \widetilde{\Delta}_n^{k+1}(\delta^k)| = |\frac{1}{n} \sum_{i=1}^{n} |c_i - s_i^k|(\delta_i^k - \gamma_i^k) + \\ + \frac{1}{n} \sum_{i=1}^{n} (\gamma_i^k - \delta_i^k)|c_i - w_i(s_{-i}^k)||. \end{aligned}$$

Denoting $\alpha = \max\limits_i (s_i^+ - s_i^-)$, we obtain

$$|\widetilde{\Delta}_n^{k+1}(\gamma^k) - \widetilde{\Delta}_n^{k+1}(\delta^k)| \leq \frac{2\alpha}{n} \sum_{i=1}^{n} |\gamma_i^k - \delta_i^k|,$$

i.e., $\Delta_n^k(\cdot)$ is a Lipschitz function with a Lipschitz constant of order $1 / n$.

By Theorem 2 of [224], for any distributions of $\gamma^k$ on $K_n$ the variance $D\{\Delta_n^k(\cdot)\} \to 0$, $n \to +\infty$; consequently, by Chebyshev's inequality, (6.10) holds.

**C.** The stabilization of the sequence $\widetilde{\Delta}_n^k$ allows us to state the following conclusion. As the number of the system's elements grows, the estimate (6.8) of the mismatch (6.6) converges in probability to (6.9); that is,

$$(6.11)\ \Pr\{\Delta_n^{k+1} > (1 - \overline{\gamma}_n^k)\,\Delta_n^k + \overline{\gamma}_n^k \frac{1}{n} \sum_{i=1}^{n} |c_i - w_i(s_{-i}^k)|\} \underset{n \to +\infty}{\to} 0.$$

Some special cases of this claim are considered below:

- if the system moves monotonically toward the equilibrium position (if $s_i^k \geq c_i$, then $s_i^k \geq w_i(s^k) \geq c_i$ and, correspondingly, if $s_i^k \leq c_i$, then $s_i^k \leq w_i(s^k) \leq c_i$, $i = \overline{1,n}$, $k = 1, 2, ...$), then (6.7) converges in probability to (6.9);

- if the elements of the system do not interact, or there exists $\delta > 0$: $|c_i - w_i(s^k)| \sim o(n^\delta)$, $i = \overline{1,n}$, $k = 1, 2, ...$ , then (6.7) converges in probability to $(1 - \overline{\gamma}_n^k)\,\Delta_n^k$. □

**A.** The study of the model allows the following qualitative conclusion: if

- the elements do not interact, or
- the goal positions do not change over time (for example, $w_i = c_i$), or
- the mean change of the goal positions relative to the equilibrium points for each element at each step is sufficiently small:

$$|c_i - w_i(s^k)| << |c_i - s_i^k| \ \forall\ i = \overline{1,n},\ k = 1, 2, ... ,$$

then the mean mismatch can be approximated with sufficient accuracy by an exponential curve.

What is essential in this model is the assumption that the indicator-behavior hypothesis holds and the choice of the mismatch in the form (6.6). Moreover, the assumption that the goal positions are stationary in effect reduces this model to Model 3.1. ●

In models of collective behavior, the decelerating-asymptotic character of the LC is a consequence of a large number of the system's elements, and/or of the absence or boundedness of their interaction, and/or of the constancy of the goal positions.

**A general model of “collective behavior.”** As has been noted repeatedly above, iterative learning is characterized by the constancy of the external conditions and of the goals of learning – that is, by the stationarity of the parameters external to the learning system (its operating conditions). Let us show that to explain the decelerating-asymptotic (exponential) character of iterative learning curves, it suffices to introduce an assumption of stationarity of certain parameters of the learning system itself (its internal operating conditions). Moreover, this assumption suffices to explain a far wider range of phenomena and processes than IL alone – from a number of physical and chemical regularities to processes of self-organization and adaptation in complex biological and cybernetic systems.

Consider the following model, which generalizes virtually all the models considered above in the following sense: we shall introduce no assumptions about the character, laws, etc., of the elements' interaction or about the structure of the system, assuming only that there exist certain characteristics of the elements (their mismatches) that determine the system's mismatch.

**D.** Consider a system of $n$ elements. Denote the mismatch of the $i$-th element by $x_i(t)$, $i = \overline{1,n}$. Without loss of generality, if the system learns, we may assume: $x_i(0) = 1$, $x_i(t) > 0 \ \forall \ t > 0$, $\lim\limits_{t \to \infty} x_i(t) = 0$, $i = \overline{1,n}$.

Any curve of this type can be represented in the form

(6.12) $x_i(t) = e^{-\xi_i(t)})$, $i = \overline{1,n}$.

where $\xi_i(0) = 0$, $\xi_i(t) \underset{t \to \infty}{\to} +\infty$, $i = \overline{1,n}$. Let us conventionally call the *learning rate* of the $i$-th element the logarithmic derivative of its mismatch (the “relative rate” – $\dot{x}_i / x_i$), that is, the quantity $\gamma_i(t) = \frac{d\xi_i(t)}{dt}$ (in each specific case one must have a clear idea of what constitutes an element of the modeled system and what the substantive interpretations of its learning rate are).

As a rule, the trajectories of real physical and biological systems are sufficiently smooth, so in most cases the corresponding derivative is defined. If $\xi_i(\cdot)$ are absolutely continuous functions (representable, up to a constant, as the integral of their derivative), then (6.12) takes the form

(6.13) $x_i(t) = \exp \{ -\int_0^t \gamma_i(\tau) d\tau \}$, $i = \overline{1,n}$.

**H.** The mismatch of the system as a whole is some function of the elements' mismatches: $x(t) = F(x_1(t), x_2(t) ..., x_n(t))$.

It is natural to assume that the function $F(\cdot)$ is nonnegative, monotone in each variable, and vanishes if and only if the mismatches of all elements vanish. For example, $F(\cdot)$ may be a norm in the space $\Re^n$. It is known that in finite-dimensional spaces (in this model the dimension of the space is determined by the number of elements of the learning system, which is always finite) all norms are equivalent; that is, for any two norms $F_1(\cdot)$ and $F_2(\cdot)$ there exist constants $\alpha$ and $\beta$ such that for any $x \in \Re^n$ we have:

(6.14) $\alpha \, F_2(x) \leq F(x) \leq \beta \, F \, (x)$.

Let the mismatch $F(\cdot)$ be the geometric mean of the elements' mismatches:

(6.15) $x(t) = \left[\prod_{i=1}^{n} x_i(t)\right]^{1/n} = \exp\left\{-\int_0^t \frac{1}{n} \sum_{i=1}^{n} \gamma_i(\tau) d\tau\right\}.$

If the arithmetic mean of the elements' mismatches is chosen as the system's mismatch: $F(x_1(t), x_2(t) ..., x_n(t)) = \sum_{i=1}^{n} |x_i(t)|$, then for sufficiently large $n$ the arithmetic mean “coincides” (up to a multiplicative constant) with the geometric mean (a rigorous justification is given in [224, 228]).

Thus, for (6.15) to be an estimate of the system's mismatch in the sense defined in [228] (see (6.14)), the number of the system's elements must be large.

**F(C).** Now let us use the hypothesis of the stationarity of the elements' characteristics. More precisely, we shall assume that the elements' learning rates are independent random variables with arbitrary stationary distributions.

Then the integrand in (6.15) is asymptotically constant [224]; that is, for large $n$:

(6.16) $\frac{1}{n} \sum_{i=1}^{n} \gamma_i(t) \approx \text{const}, \forall\, t \geq 0.$

Denoting this constant (the learning rate) by $\gamma$, from (6.15) and (6.16) we obtain:

(6.17) $x(t) \approx e^{-\gamma t}.$

**A.** Thus, within this model the exponential dependence of the system's mismatch on time is a consequence of the stationarity of the external and internal parameters (operating conditions) and of the large number of the system's elements.

The presence of a large number of elements is essential: the “learning curves” of individual elements may be far from exponential. Roughly speaking, the larger the number of the system's elements and the “more stationary” their characteristics, the more accurately (6.17) approximates the system's learning curve.

It should be noted that the proposed model is far from perfect. For example, an attentive reader may ask: why we used this particular representation (6.12) for the “learning curve” of an individual element? (if one assumes stationarity of the derivatives $\{\dot{x}_i(t)\}$, one obtains a linear function that does not satisfy the asymptoticity condition); what is the function $\xi_i(t)$, and why is it the distribution of its derivatives that is stationary? Similar objections can be raised against the justification of the assumptions about the properties of the function $F(\cdot)$, the independence of the elements' characteristics, and so on.

The following reasoning may serve as justification. Suppose a system is characterized by an exponential LC with learning rate $\gamma$, whose value in effect distinguishes one LC (one learning system) from another. In building a model of IL, the researcher is forced to introduce certain assumptions when considering the interaction of the system's elements. As the above analysis shows, there is a whole multitude of assumptions leading to the required conclusion about the exponential dynamics of the system's behavior. Therefore, the criterion for comparing IL models (which model is “better”) must be the assumptions introduced. From this point of view, the proposed model is “better” than those considered above (it is more general – that is, it includes most known models as special cases). The process of generating models can and should be continued. It is unlikely, that assumptions about the stationarity and/or boundedness of certain parameters of the system, and/or about the multiplicity of its constituent elements, can be abandoned entirely. •

Let us now show that the “general” model given above does indeed generalize the models considered in the preceding sections.

A large number of elements of the learning system proves essential in Models 4.2, 5.2, 5.3, 6.1, 6.7, 6.10, 7.2, 7.5, 8.5.

Stationarity of the characteristics of the systems' elements is present and plays a central role:

- in Models 3.1, 3.5, 4.1, 4.4, 5.5, 6.2, 6.3, the logarithmic derivative of the mismatch is constant – that is, the coefficient of proportionality between the rate of change of the mismatch and its current value is constant (clearly, even for $n = 1$ this assumption immediately yields an exponential mismatch curve);
- in Models 3.2, 4.9, 4.10, the proportionality coefficients in the expressions for the probability increments are constant;
- in Model 4.2, the “decay” probability does not depend on time or on the number of “decayed atoms”;
- in Model 4.3, the relative error of each regulator is constant;
- in Model 4.5, the variation of the system's organization is constant (equal to zero);
- in Models 5.2, 5.3, 5.6, the amount of information assimilated, received, or processed by the learning system per unit time is constant;
- in Model 5.7, the probabilities of showing the various images are equal;
- in Model 5.9, the proportion between transmitted and received information does not depend on time or on the amount of accumulated information;

- Model 5.10 (like 5.2) is very close to the model considered in this section;
- in Model 4.7, the proportion of the partition intervals is constant;
- in Model 4.8, the elements' mismatches are uniformly distributed at every moment of time;
- in Model 6.4, the boundedness of the rate of change (the Lipschitz property) of the right-hand sides of the normal system of differential equations proves sufficient for the asymptoticity of the system's trajectory;
- in Model 6.5, the non-interaction of the elements or the constancy of the goal position yields an exponential mismatch curve.

At the same time, it should be noted that in iterative learning with non-stationary internal characteristics of the system, non-exponential learning curves (logistic, with an intermediate plateau, etc. – see Chapter 1) can be, and have repeatedly been, observed in experiments.

Thus, in the models above, the conclusion that the learning curve is exponential rests either on assumptions about the multiplicity and homogeneity of the system's elements (see also the remark in Chapter 1 on the need to average individual LCs) together with the stationarity of certain characteristics of the elements (multiplicity under “weak” stationarity makes it possible to “average” and obtain “strong” stationarity “on average”; intuitively, “slight nonstationarity” yields “approximate exponentiality”), or on the stronger assumption of stationarity itself.

Hence the following conclusion: if the number of elements of the learning system is sufficiently large, and its characteristics and operating conditions (internal and external) are stationary, then the corresponding learning curve will be exponential. Moreover, the model presented in this section proves adequate not only to iterative learning but also to processes of self-organization and adaptation in large systems satisfying the stationarity assumptions.

Note that in this chapter, as throughout the book, we have confined ourselves mainly to iterative learning proper. Therefore, such more complex kinds of learning as, among others:

– linear [75] and threshold [60] models of collective behavior (including social learning);

– learning in games [104, 339], where the agents are capable of strategic behavior [183, 209];

– informational and strategic reflexion of agents [76],

remain outside our consideration.

**Brief conclusions.** The main result of this chapter, and of the entire survey part of the book, is that if the number of elements of the learning system is sufficiently large, and its characteristics and operating conditions are stationary, then the learning curve of the system as a whole will be exponential regardless of how the individual elements are constructed and how they interact. The corresponding justification rests on representing an element's mismatch through its logarithmic derivative and on the asymptotic constancy of the mean of stationary random variables when the number of summands is large.

This result explains why such different models in Chapters 3–6 lead to one and the same answer: each of them contains one or another of the two assumptions indicated – a multiplicity of homogeneous elements, or stationarity of their characteristics, and/or linearity of the dynamic dependences. The corresponding summary is given above and shows that the models listed largely duplicate one another, differing only in the substantive interpretation of the same formal constructions.

At the same time, the result delineates the limits of the survey part. It explains only the exponentiality of *averaged* curves; the individual curves of separate elements can be anything at all, and nonstationarity of the system's internal characteristics generates logistic curves, curves with plateaus, and nonmonotone dependences. Furthermore, more complex kinds of learning remain outside consideration – threshold and linear models of collective behavior, learning in games with strategically behaving agents, and informational and strategic reflexion (except for self-reflection, considered below in Chapter 16).

To obtain a constructive description of the shape of the learning curve beyond its asymptotics, one must pass to a model in which both the subject's activity and the structure of the external environment are described explicitly. Such a model is constructed in the next chapter.

# CHAPTER 7. A GENERAL MATHEMATICAL MODEL OF ACTIVITY

This chapter opens the second, main part of the book and is based on the results of [43, 44]. It constructs a general mathematical model of activity, with respect to which all the models of iterative learning considered above will turn out to be special cases. The logic of the transition is as follows: the survey Chapters 3–6 showed that the shape of the learning curve is determined by the stationarity of characteristics and the multiplicity of elements, yet none of the models considered describes explicitly either what the learner does or what it encounters in doing so. These two constituents – activity and the external environment – are introduced below.

The structure of the chapter follows the sequence of notions introduced. First, activity, complex activity, and the structural element of activity are defined, along with active systems and their active and passive elements. Then the order of functioning of an active system in discrete time is described, and the complex uncertainty factor is introduced. Next, the active choice of actions by active elements is described, along with the dynamics of the passive elements' characteristics given by the technology function, and the corresponding multi-step optimization problem is formulated. The notion of the experience of an active element, introduced here, is central to the entire book: experience determines the feasibility of performing particular elements of complex activity, and its dynamics describes learning. The substantive analysis of experience and the models of its formation are the subject of Chapters 8 and 9.

**Activity.** *Activity* is the active interaction of a human being with the surrounding reality, in the course of which the human acts as a *subject* purposefully influencing an *object* [81, 206].

Activity is a form of activeness (*activeness* is a universal characteristic of living beings, their own dynamics as the source of the transformation or maintenance of their vitally important links with the surrounding world) of a human being, directed at the cognition and transformation of the surrounding world, of oneself, and of the conditions of one's existence.

Activity is studied by *methodology* – the discipline concerned with the organization of activity.

By *elementary* activity is meant activity whose goals, technologies, and result have no internal structure of their own[3].

[3] *In the case of elementary activity there is no need to consider the subject and the object together with the activity proper – they serve as an understood context (during*

By contrast, activity that is not elementary was proposed in [39] to be called complex. That is, *complex activity* (CA) is activity possessing a nontrivial internal structure, with multiple and/or changing goals, subject, technology, and role of the object in its goal context.

In the monograph [39], within the development of the *methodology of complex activity* (MCA), the notion of a *structural element of activity* (SEA) was introduced – see Fig. 9 – which includes, besides the activity itself (2), its subject (1) and its object (3).

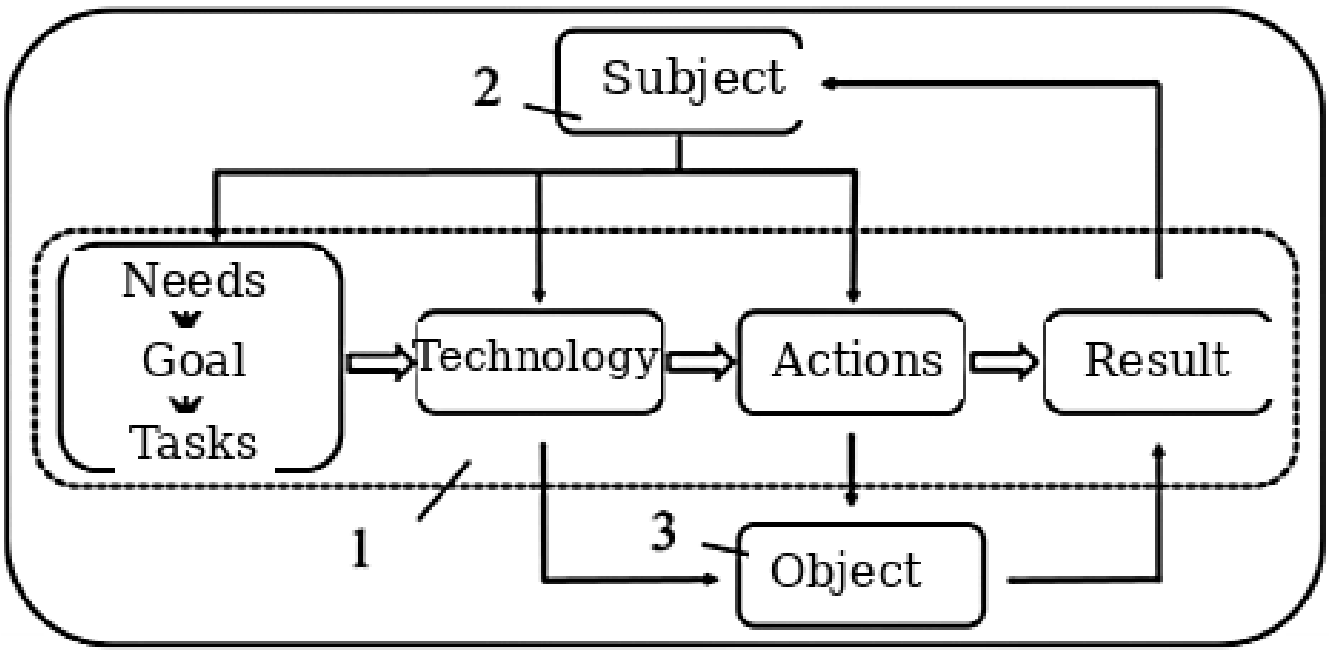

*Fig. 9. The structural element of activity [39]*

**Active systems.** Let us single out two classes of systems that include humans (borrowing the terminology of [66, 209], we shall call such systems *active systems*, AS):

– *natural* systems, which exist or arise “on their own,” in the absence of an external subject shaping or setting the goal of their activity. Such systems perform goal-setting themselves; their global goal is development (which requires preservation and, perhaps, adaptation and reproduction). In systems-engineering terms, active systems with internal goal-setting are *systems of systems* (SoS) of the collaborative or virtual classes;

– *artificial* systems, created by some subject for the attainment of its goals. In systems-engineering terms, active systems with external *goal-setting* are directed or acknowledged systems of systems (directed SoS, acknowledged SoS).

Depending on whether an explicitly identifiable subject is present, one can distinguish *subject-bearing* systems (which carry out their own activity,

---

*the period of activity, only its object evolves, in accordance with the technology used by the subject).*

described uniformly by the methodology of complex activity for any kind of such systems) and *subjectless* systems (the latter carry out no activity of their own; more precisely, their “activity” is the totality of the activities of the elements of the corresponding collective subject).

Natural systems include, as their constituents, natural systems (for example, any social community includes individuals) and artificial systems (for example, a market). Artificial systems may also, in general, include as their constituents both natural systems (for example, the individuals and their groups working at an enterprise) and artificial systems (for example, the subsystems of an enterprise). In the general case, an active system (AS) may include individuals and other ASs – see Fig. 10.

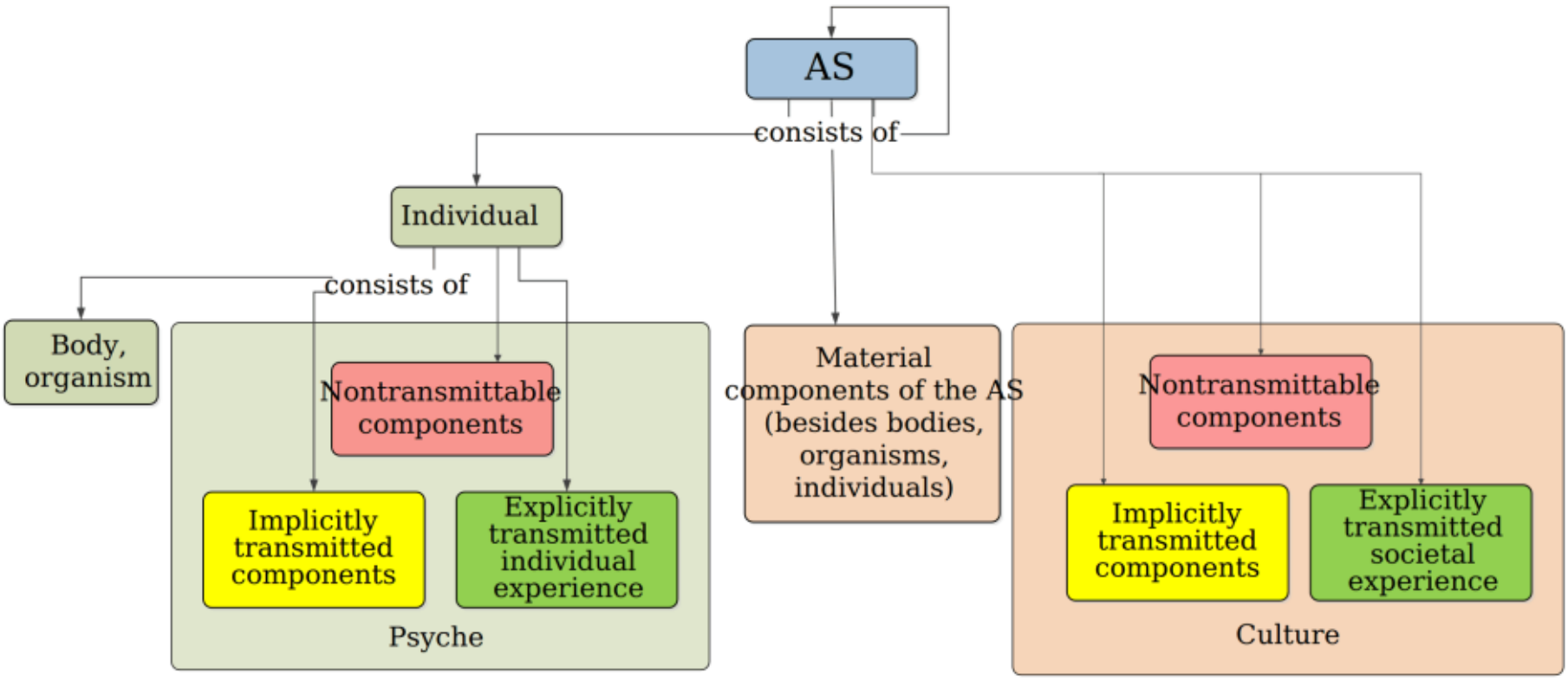

*Fig. 10. The structure of an active system [43]*

Let us consider the model of a multi-element dynamic active system with uncertainty described in [41, 42, 44], introducing into it, first, the notion of *experience* as a characteristic of an *active element* (AE) that determines its ability to perform complex activity (CA), and, second, *passive elements* (PEs), which play the role of resources, of the AE's state, and/or of the object of the CA (the state of the object of the CA characterizes its result). That is, on the one hand, the result of an AE's complex activity depends on the characteristics of the AE's experience and the properties of the PEs; on the other hand, the result of an AE's CA consists, among other things, in changes to its experience and to the characteristics of the PEs.

**The composition of the AS and the order of functioning.** Consider the functioning of an *active system* (AS) consisting of a finite number $n$ of *active elements* (AEs – elements of the active system, which may be individuals or, in turn, ASs) and a finite number of “*passive*” *elements* (PEs) – material, informational, financial, and other objects not possessing the property of active choice.

Suppose that in the course of the system's functioning the active elements exercise active choice – they choose their *actions* (a special case of choice being the non-performance of actions), after which, under the influence of *uncertainty factors* (UFs), the *result* of the AE's activity is realized. We shall assume that the set of possible actions of each AE is finite[4], and that the result of an AE's activity depends, in general, on its action, the realized values of the UFs, the characteristics of the AE's *experience* and the properties of the PEs, as well as on the actions and experience of the other AEs. The result of an AE's activity may include, among other things, changes to the experience and to the characteristics of the PEs.

We shall consider the functioning of the AS in discrete time, denoting the period number by $t$ and starting the count from period $t = 0$.

We adopt the following *basic order of functioning of the AS* in each period (Fig. 11):

1. At the beginning of each period $t$, each AE chooses its action for the current period independently of the other AEs, without knowing their choices.
2. The uncertainty factors take their current values, which become known to the AEs.
3. The results of the AEs' activity are formed, which is reflected in changes to the characteristics of experience and of the PEs (the AE's state, the characteristics of resources, and the result of the activity – the state of the object of that activity) as of the end of the period. The results obtained depend on the characteristics of experience and of the PEs at the beginning of the period, on the chosen actions, and on the values of the UFs.
4. The system passes to the next period $t + 1$.

[4] *Dropping the assumption that the sets of the AEs' possible actions are finite would mean replacing summation with integration over the corresponding measure in the expressions of the general AS model.*

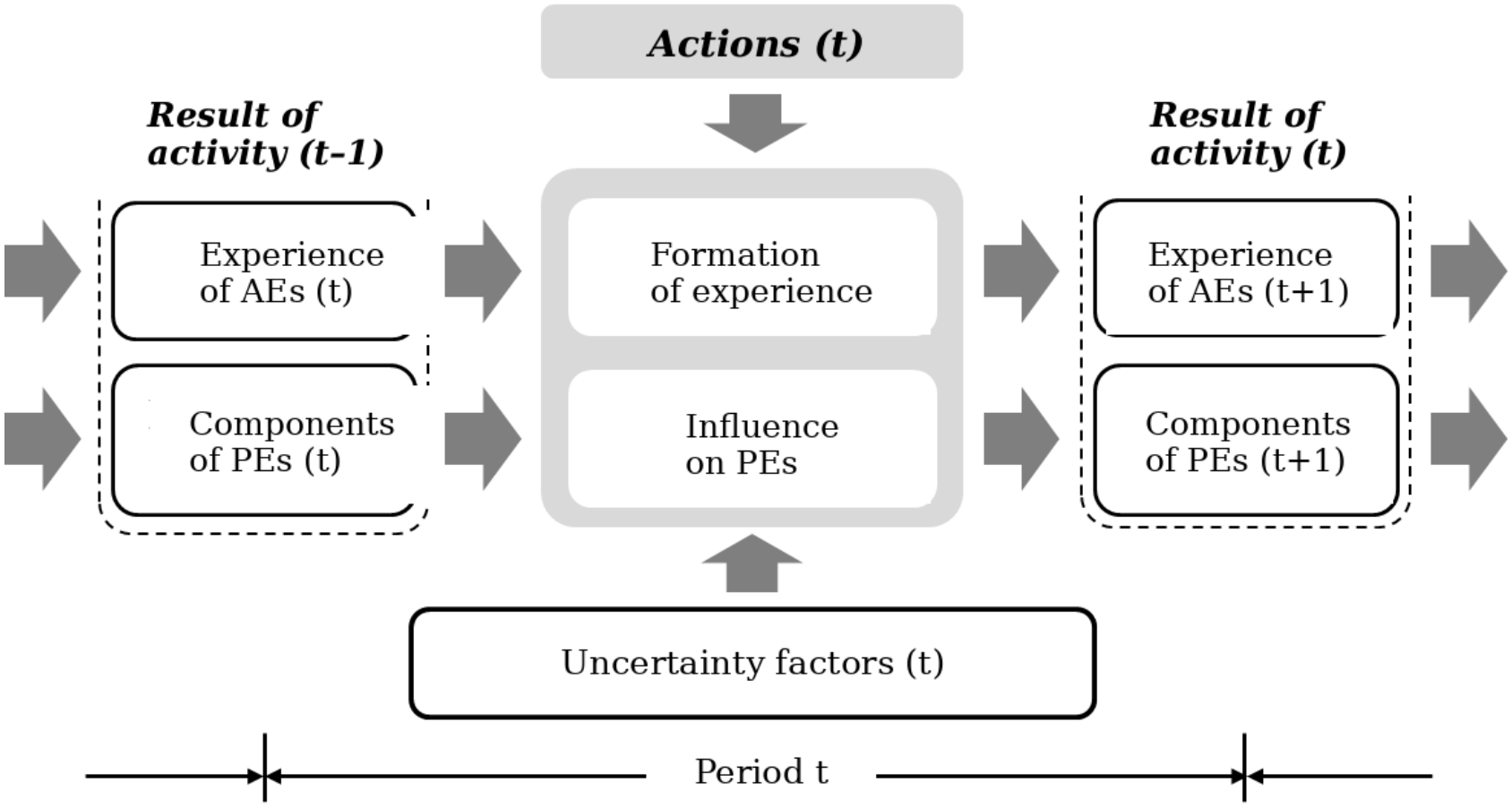

*Fig. 11. The functioning of an AS*

For each AE there are given: a utility function for each period, depending in general on the AE's actions, the characteristics of experience and of the PEs at the beginning of the period, and the values of the UFs; and a goal function over the time horizon under consideration, as a composition of the utility functions of the corresponding periods. In making decisions, the active elements strive to maximize their goal functions.

Specific assumptions or restrictions concerning the AEs' awareness at the moment they make decisions will be considered in the corresponding particular problems.

**Uncertainty.** We shall assume that in each period each AE encounters one of a finite number $K$ of possible values of the UF. In general, the UF states observed by different AEs differ from one another. Let us introduce the notion of the *complex state of the UF*, which we shall characterize by the totality of the UF states encountered by all AEs in period $t$.

We represent the complex state of the UF by a vector $\omega^T(t) = (\omega_1(t), \omega_2(t), …, \omega_l(t), …, \omega_{nK}(t))$ with binary elements whose values are formed by the following rule. Suppose that in the current period $t$ the UF for the $i$-th AE took state $k(i)$; then the elements $\omega_j(t)$ with numbers $K(i - 1) + k(i)$, $i = \overline{1, n}$, take the value one, and the remaining elements take the value zero. That is, the vector $\omega(t)$ is formed of $n$ blocks of $K$ elements each, and each block reflects the UF state encountered by the particular AE: the element $\omega_j(t)$ whose ordinal number within the block corresponding to that AE equals the number of the UF state takes the value one, while the other elements of the block are zero. Obviously, the vector $\omega(t)$ can take one of $K^n$ values and possesses the properties $\sum_{l=1}^{nK} \omega_l(t) = n$ and $\sum_{l=(i-1)K}^{iK} \omega_l(t) = 1$, $i = \overline{1,n}$.

We denote by $\Omega$ the set of possible values of the complex UF (it obviously consists of $K^n$ elements). The vectors – elements of the set $\Omega$ – will be denoted by $\omega$, and we shall assume that the current state $\omega(t)$ occurs independently of the previous ones and that all the probabilities $\{p_\omega(t)\}$ of the occurrence of states $\omega$ are common knowledge among the AEs; obviously, $\sum_{\omega \in \Omega} p_\omega(t) = 1$.

A special case is that in which the UF states observed by each AE are independent of one another; denoting by $p_{ik}(t)$ the probability that the $i$-th AE observes the $k$-th UF state ($\sum_{k=1}^{K} p_{ik}(t) \equiv 1, \; i = \overline{1,n}$), we then have $p_\omega(t) = \prod_{i=1}^{n} p_{ik(i)}(t)$.

**Experience.** The definition of experience is given in [203] (the main definitions in this work follow [81]) and is considered in detail in Chapter 8 below.

Suppose each AE in each period can choose and perform one of $J$ elements of CA, for each of which there exists a *technology* known to the AE (a system of conditions, criteria, forms, methods, and means for the successive attainment of a set goal [39, 40, 206]).

The *experience* of the $i$-th AE as of the end of the $t$-th period will be characterized by an ordered collection of quantities whose elements are the binary variables $v_{ijk}(t)$, which characterize the creation and/or mastering by the $i$-th AE of the technology of the $j$-th element of CA under the $k$-th UF state. The experience of all AEs will be described by the collection $v(t) = \{v_{ijk}(t); i = \overline{1,n}; j = \overline{1,J}; k = \overline{1,K}\}$, whose elements are labeled by a triple index; $v_{ijk}(t)$ takes the value 1 if by the beginning of the $t$-th period the $i$-th AE has created and/or mastered the technology of the $j$-th element of CA under the $k$-th UF state, and $v_{ijk}(t) = 0$ otherwise. We denote by $V$ the set of possible collections $v(t)$ (obviously, $V$ consists of $2^{nJK}$ elements). All possible collections of $n \; J \; K$ binary quantities (all $2^{nJK}$ possible combinations of 0s and 1s) constituting the set $V$ will be denoted by $v$, and their elements by $v_{ijk}$, $i = \overline{1,n}; j = \overline{1,J}; k = \overline{1,K}$. We also write $q_{ijk}(t) = \Pr(v_{ijk}(t) = 1) = E[v_{ijk}(t)]$ and $q(t) = \{q_{ijk}(t); i = \overline{1,n}; j = \overline{1,J}; k = \overline{1,K}\}$. Then, a posteriori, the *experience of all AEs* as a whole will be characterized by the *experience* of each of them – the collection $v(t)$ – and the assessment of the characteristics of possible future experience by the collection $q(t)$.

Similarly, the *characteristics of all PEs* will be described by a vector $\rho^T(t) = (\rho_1(t), \rho_2(t), \ldots, \rho_M(t))$ of dimension $M$, on whose elements we impose no restrictions, and the assessment of future characteristics – the probability distribution of the states of all PEs by the beginning of period $t$ – will be described by $q^*(s, t) = \Pr(\rho(t) \in s)$, where $s$ is some subset of the set of admissible values of the vector $\rho(t)$.

**Active choice.** We shall assume that before the beginning of each period the $i$-th AE exercises *active choice*: it chooses an action – the number of the element of CA that it will perform – and, possibly, certain parameters of the given technology for the coming period. The action $y_i(t)$ is chosen from the set of admissible actions

$$A_i(\{y(\cdot), \omega(\cdot) \mid 0; t - 1\}, \{v(\cdot), \rho(\cdot) \mid 0; t\}, t) : y_i(t) \in A_i(\cdot),$$

which depends on time and on the previous values of the actions $y(\cdot)$, the experience $v(\cdot)$, the PE characteristics $\rho(\cdot)$, and the UFs $\omega(\cdot)$. Here and below, the notation $\{x(\cdot) \mid t_1; t_2\}$ denotes the ordered set of values of one or several quantities $x(\cdot)$, possibly vector-valued, over the span of periods numbered from $t_1$ to $t_2$, inclusive of the boundary periods.

For now we introduce no assumptions about the nature of the elements of the sets $A_i(\cdot)$.

Denote the number of the chosen element of CA by $j(y_i(t))$, the vector of all chosen actions by $y^T(t) = (y_1(t), \ldots, y_n(t))$, and the set of all vectors by $A(\{y(\cdot), \omega(\cdot) \mid 0; t - 1\}, \{v(\cdot), \rho(\cdot) \mid 0; t\}, t)$; that is, $y(t) \in A(\{y(\cdot), \omega(\cdot) \mid 0; t - 1\}, \{v(\cdot), \rho(\cdot) \mid 0; t\}, t)$ and $A(\cdot) = A_1(\cdot) \times A_2(\cdot) \times \ldots \times A_n(\cdot)$.

Let the AE with number $i$ have a utility function $\varphi_i(y(t), v(t), \rho(\cdot), \omega(t), t)$ taking nonnegative values, a distribution of foresight $\delta_i(t)$, and the goal function[5]

(7.1) $\Phi_i(\{y(\cdot), v(\cdot), \rho(\cdot), \omega(\cdot) \mid 0; t\}) =$

$$= \sum\nolimits_{\tau=1}^{t} \delta_i(\tau)\, \varphi_i(y(\tau), \rho(\tau), v(\tau), \omega(\tau), \tau).$$

We assume that in choosing $y_i(t)$ the AE strives to maximize the value $\Phi_i(\cdot)$ of its goal function (7.1), taking into account (within the limits of its awareness) its current actions and experience, the current state of the PEs, and information about the properties of the UFs and about the choices of actions and the experience of the other AEs.

The choice of $y_i(t)$ takes place under uncertainty, which must be eliminated. In this work we eliminate uncertainty in decision making by the method of computing expected utility; however, the results obtained can also be based on other methods – for example, the guaranteed-result method – with the corresponding adjustments to the formal relations.

[5] *This book numbers formulas independently within each chapter. The chapter number precedes the formula number, separated by a period.*

As noted above, specific assumptions or restrictions concerning the AEs' awareness at the moment they make decisions are considered in the corresponding particular problems.

A special case of any AE's decision is refusal to participate in the AS in the given period – the choice of the action $y_i(t) = y^0$; in this case $\varphi_i(y^0, v(t), \rho(t), \omega(t), t)$ corresponds to the *reservation utility*, which depends on time and on the previous values of the actions $y(\cdot)$, the experience $v(\cdot)$, the PE characteristics $\rho(\cdot)$, and the UFs $\omega(\cdot)$, analogously to the set of possible actions.

Under all other decisions $y_i(t) \neq y^0$, the AE performs the $j(y_i(t))$-th element of CA, following the corresponding technology.

**The activity of active elements.** After choosing its action in period $t$, the $i$-th AE encounters the $k$-th UF state – that is, $\omega_{\underline{l}}(t) = 1$, and between $l$ and the pair $<i; k>$ there is a one-to-one correspondence $l = (i - 1) K + k$ (by the definition of the vector $\omega(t)$).

Suppose the state of the PEs evolves under the influence of the performance of CA by each AE, depending on the PE state $\rho(t)$, the chosen actions $y(t)$, the experience $v(t)$, and the UF values $\omega(t)$, and this dependence is described by the *aggregated technology function of the whole AS* $R(\cdot)$:

$$(7.2)\ \rho(t + 1) = R(\rho(t), y(t), v(t), \omega(t), t) =$$

$$= (R_1(\cdot), \ldots, R_m(\rho(t), y(t), v(t), \omega(t), t), \ldots, R_M(\cdot))^T,$$

where $R_m(\rho(t), y(t), v(t), \omega(t), t)$ are known functions.

That is, $\rho(t + 1)$ is, figuratively speaking, “the result of the CA of all AEs during period $t$.”

Denote the set of possible values of the vector $\rho(t)$ after each period $t$ by $\Xi(t)$.

The vector function $R(\cdot)$ defines a mapping $\Xi(t) \times A(\cdot) \times V \times \Omega \to \Xi(t+1)$; then for each value of the vector $\rho(t + 1)$ there exists its preimage on $\Xi(t) \times A(\cdot) \times V \times \Omega$ – the product of the sets of possible values of the arguments of the vector function $R(\cdot)$; we denote the preimage by $R^{-1}(\cdot)$, that is,

$$(7.3)\ R^{-1}(\rho, t + 1) = \{s \in \Xi(t), y \in A(\cdot), v \in V, \omega \in \Omega \mid R(s, y, v, \omega, t) = \rho\}.$$

On the basis of the probabilistic models of the UFs and of the performance of CA introduced above, and of the model of PE dynamics (7.2)-(7.3), we write the recurrence relation for the probability distribution of the PE states:

$$(7.4)\ q^*(s, t + 1) = \sum\nolimits_{\{\rho;\, y(t);\, v;\, \omega\} \in R^{-1}(s; t+1)} p_\omega(t)\, \pi(v, q(t))\, q^*(\rho, t) =$$

$$= Q^*(y(t), q(t), q^*(\rho, t)).$$

where the summation is over the preimage of $s$ – all the collections $\{\rho; y(t); v; \omega\} \in R^{-1}(s, t + 1)$, $\pi(v, q)$ is the probability that the binary collection takes the value $v$ when the mastering probabilities equal $q$, and

$$\pi(v, q) = \prod_{\substack{\alpha=1 \ldots n; \beta=1 \ldots J; \\ \gamma=1 \ldots K}} (v_{\alpha\beta\gamma} \, q_{\alpha\beta\gamma} + (1 - v_{\alpha\beta\gamma}) (1 - q_{\alpha\beta\gamma})).$$

In effect, expression (7.4) defines an operator $Q^{*}(\cdot)$ that transforms the distribution $q^{*}(\rho, t)$ into $q^{*}(s, t + 1)$, whose parameters are the AEs' choice $y(t)$ and their experience $q(t)$; that is, $q^{*}(s, t + 1) = Q^{*}(y(t), q(t), q^{*}(\rho, t), t)$.

The law of PE evolution defined in this way substantively reflects both the expenditure of resources and their creation/accumulation, as well as other effects, including their destruction if a conflict of AEs is being modeled.

**Experience formation – the creation and mastering of technologies.** Suppose that simultaneously with, and independently (in the probabilistic sense) of, the success of the performance of CA during period $t$, each $i$-th AE forms experience – creates/masters or loses/forgets technologies – under various values of the UF. The mastering and forgetting of the technologies of different elements of CA occur independently (in the probabilistic sense) both of one another and of the success of the performance of CA:

1. for the technology of any $j$-th element of CA not mastered under the $k$-th UF value ($v_{ijk}(t) = 0$), mastering occurs ($v_{ijk}(t + 1) = 1$) with probability $0 \leq w_{ijk}(y(t), \rho(t), \{v(\cdot)| \, t - \tau; t\}, \omega(t)) \leq 1$, which depends in general on the AEs' actions, the state of the PEs, on time, and on the current $v(t)$ and the $\tau$ previous states of the AEs' experience, while with probability $1 - w_{ijk}(\cdot)$ mastering does not occur ($v_{ijk}(t + 1) = 0$);
2. for the technology of any $j$-th element of CA mastered under the $k$-th UF value ($v_{ijk}(t) = 1$), forgetting occurs ($v_{ijk}(t + 1) = 0$) with probability $0 \leq u_{ijk}(y(t), \rho(t), \{v(\cdot)| \, t - \tau; t\}, \omega(t)) \leq 1$, which depends in general on the AEs' actions, the state of the PEs, on time, and on the current $v(t)$ and the $\tau$ previous states of the AEs' experience, while with probability $1 - u_{ijk}(\cdot)$ forgetting does not occur ($v_{ijk}(t + 1) = 1$).

The semantics of this model reflects the possibility of an active element's mastering a technology, of the transfer of experience from some elements to others, and of the forgetting and/or obsolescence of experience – including through the evolution of the external environment and the repeated adaptation of the AS to changes in it.

The mastering–forgetting process of a technology for each UF state by each AE is assumed to be binary (states = <mastered | not mastered>) and random, which reflects the uncertainty of the mastering–forgetting process. The mastering–forgetting events for different AEs and different UF states occur independently of one another. It is assumed that no more than one event – mastering or forgetting – can occur within a single period. At the same time, the dependence of the mastering and forgetting probabilities on the current and previous characteristics of the experience of all AEs within the AS makes it possible to reflect rather complex regularities of the AS's behavior. For example, observing one UF state, an AE can in general master (through the transfer of experience from other AEs) the technology of activity corresponding to another UF state.

Let us write the evolution equations of the mastering probabilities $q_{ijk}(\cdot)$ and of the expected levels of mastering of experience/technology, using the total probability formula:

$$q_{ijk}(t + 1) = \Pr(v_{ijk}(t + 1) = 1 \mid v_{ijk}(t) = 0) \; \Pr(v_{ijk}(t) = 0) + \Pr(v_{ijk}(t + 1) = 1 \mid v_{ijk}(t) = 1) \; \Pr(v_{ijk}(t) = 1) =$$

$$= W_{ijk}(y(t), q(t)) \, (1 - q_{ijk}(t)) + (1 - U_{ijk}(y(t), q(t))) \, q_{ijk}(t) =$$

$$= W_{ijk}(y(t), q(t)) + [1 - W_{ijk}(y(t), q(t)) - U_{ijk}(y(t), q(t))] \, q_{ijk}(t).$$

where the functions $W_{ijk}(\cdot)$ and $U_{ijk}(\cdot)$ have the meaning of the probabilities $w_{ijk}(\cdot)$ of mastering and $u_{ijk}(\cdot)$ of forgetting, averaged over the UF states with allowance for their probabilities $p_{\omega}(t)$ and for the probabilities of the AE and PE states in the current and previous periods, i.e.,

(7.5) $q_{ijk}(t + 1) = W_{ijk}(y(t), q(t)) + [1 - W_{ijk}(y(t), q(t)) - U_{ijk}(y(t), q(t))] \, q_{ijk}(t),$

or in difference form

$$\Delta q_{ijk}(t + 1) = W_{ijk}(y(t), q(t)) - [W_{ijk}(y(t), q(t)) + U_{ijk}(y(t), q(t))] \, q_{ijk}(t),$$

where

(7.6) $W_{ijk}(y(t), q(t)) = \displaystyle\sum_{\substack{z(t),\ldots z(t-\tau) \in X \\ z_{ijk}(t)=0}} \sum_{\omega \in \Omega} \sum_{\rho \in \Xi(t)} w_{ijk}(y(t), \rho, \{z(\cdot) | \, t - \tau; \; t\}, \omega) \, q^{*}(\rho, t) \, p_{\omega}(t) \, \pi(\{z(\cdot), q(\cdot) | \, t - \tau; \; t\}, \; < ijkt >^{-}),$

(7.7) $U_{ijk}(y(t), q(t)) = = \displaystyle\sum_{\substack{z(t),\ldots z(t-\tau) \in X \\ z_{ijk}(t)=1}} \sum_{\omega \in \Omega} \sum_{\rho \in \Xi(t)} u_{ijk}(y(t), \rho, \{z(\cdot) | \, t - \tau; \; t\}, \omega) \, q^{*}(\rho, t) \, p_{\omega}(t) \, \pi(\{z(\cdot), q(\cdot) | \, t - \tau; \; t\}, \; < ijkt >^{-}).$

where $\pi(\{z(\cdot), q(\cdot) | t - \tau; t)\}, <ijkt>^{-})$ are the conditional probabilities that the collections of binary elements after the periods $\{t - \tau; t\}$ took the values $z(\cdot)$ and the mastering probabilities were equal to $q(\cdot)$, given that the element $z_{ijk}(t)$ took a specific known value after the $t$-th period. The probabilities $\pi(\cdot)$ are computed by formula (7.8), where the product is taken over all tuples $<\alpha; \beta; \gamma; s>$ except the tuple $<\alpha; \beta; \gamma; s> = <i; j; k; t>$.

(7.8) $\pi\left(\{z(\cdot), q(\cdot) \mid t - \tau; t\}, <ijkt>^{-}\right) =$

$$= \prod_{\substack{\alpha=1 \ldots N(t); \beta=1 \ldots I; \\ \gamma=1 \ldots K; s=t-\tau \ldots t \\ <\alpha;\beta;\gamma;s> \neq <i;j;k;t>}} (z_{\alpha\beta\gamma}(s)\, q_{\alpha\beta\gamma}(s) + (1 - z_{\alpha\beta\gamma}(s))\, (1 - q_{\alpha\beta\gamma}(s))).$$

Thus, expressions (7.5)-(7.8) define an operator $Q(\cdot)$ that transforms the experience characteristics $q(t)$ into $q(t + 1)$, whose parameters are the AEs' chosen actions $y(t)$ and the distribution of the PE characteristics $q(t)$; that is, $q(t + 1) = Q(y(t), q(t), q^*(\rho, t))$.

Combining (7.4) and (7.5)-(7.8), we shall say that $Q^*(\cdot)$ and $Q(\cdot)$ jointly define an operator $\{Q^*(y(t), q(t), q^*(\rho, t), t), Q(y(t), q(t), q^*(\rho, t), t)\}$ characterizing the evolution of the AS in terms of the experience and actions of the active elements and the characteristics of the passive elements.

**The optimization problem.** Relations (7.4)-(7.8) describe the evolution of the probability distributions of the experience characteristics of the active elements and of the characteristics of the passive elements as functions of the decisions (chosen actions) $y(t)$ made by each active element. The goal functions of each AE on the set of possible AE actions and PE characteristics are given by (7.1). This allows the expected values of the goal functions (7.1) of each AE to be computed recurrently for given initial values $v_0$ and $\rho_0$ of the processes $v(t)$ and $\rho(t)$ (or their initial probability distributions $q(0)$ and $q^*(r, 0)$):

(7.9) $\Phi^*_i(\{y(\cdot) \mid 1; t\}) = E\{\Phi_i(\{y(\cdot), v(\cdot), \rho(\cdot), \omega(\cdot) \mid 1; t\})] =$

$$= \sum_{\tau=1}^{t} \delta_i(\tau) E[\varphi_i(y(\tau), v(\tau), \rho(\tau), \omega(\tau), \tau)],$$

where

$E[\varphi_i(y(\tau), v(\tau), \rho(\tau), \omega(\tau), \tau)] =$

$$= \sum_{v \in V; \rho \in \Xi(\tau); \omega \in \Omega} \varphi_i(y(\tau), v, \rho, \omega, \tau)\, p_\omega(\tau)\, q^*(\rho, \tau)\, \pi(v,\ q(\tau)),$$

and the distribution $q^*(s, t)$ and the mastering probabilities $q_j(t)$ are described by (7.4) and (7.5).

Relations (7.9) (together with (7.4)-(7.8)) make it possible to formulate and solve, in various settings, a multi-step problem of the following form:

(7.10) $\Phi^*_i(\{y(\cdot) \mid 1; t\}) =$

$$\sum_{\tau=1}^{t} \delta_i(\tau) \sum_{v \in V; \rho \in \Xi(\tau); \omega \in \Omega} \varphi_i(y(\tau), v, \rho, \omega, \tau) \, p_\omega(\tau) \, q^*(\rho, \tau) \, \pi(v, \, q(\tau)) \rightarrow \max_{\{y(\cdot)| \, 1; \, t\}};$$

subject to

$$q(t + 1) = Q(y(t), q(t), q^*(\rho, t)); \; q^*(s, t + 1) = Q^*(y(t), q(t), q^*(\rho, t)).$$

Problem (7.10) is multicriterial ($i = \overline{1, n}$), so what is meant by its solution must be specified further. Various options are possible – finding a Pareto-optimal trajectory of the AEs' actions, finding an equilibrium of their game of one type or another, and so on. Some of these options are considered below.

A special case of the general model is the situation in which the vector $(z, r, d)$ is taken as the vector of PE characteristics $\rho$, its components being the result of activity $z$, the state of the AE $r$, and the characteristics of resources $d$. Again, a special case is given by the dynamics equations of these factors (cf. expression (7.2)):

(7.11) $z(t + 1) = R_z(y(t), v(t), z(t), r(t), d(t), \omega(t), t),$

(7.12) $r(t + 1) = R_r(y(t), v(t), z(t), r(t), d(t), \omega(t), t),$

(7.13) $d(t + 1) = R_d(y(t), v(t), z(t), r(t), d(t), \omega(t), t).$

The order of functioning of Fig. 11 then takes the form shown in Fig. 12.

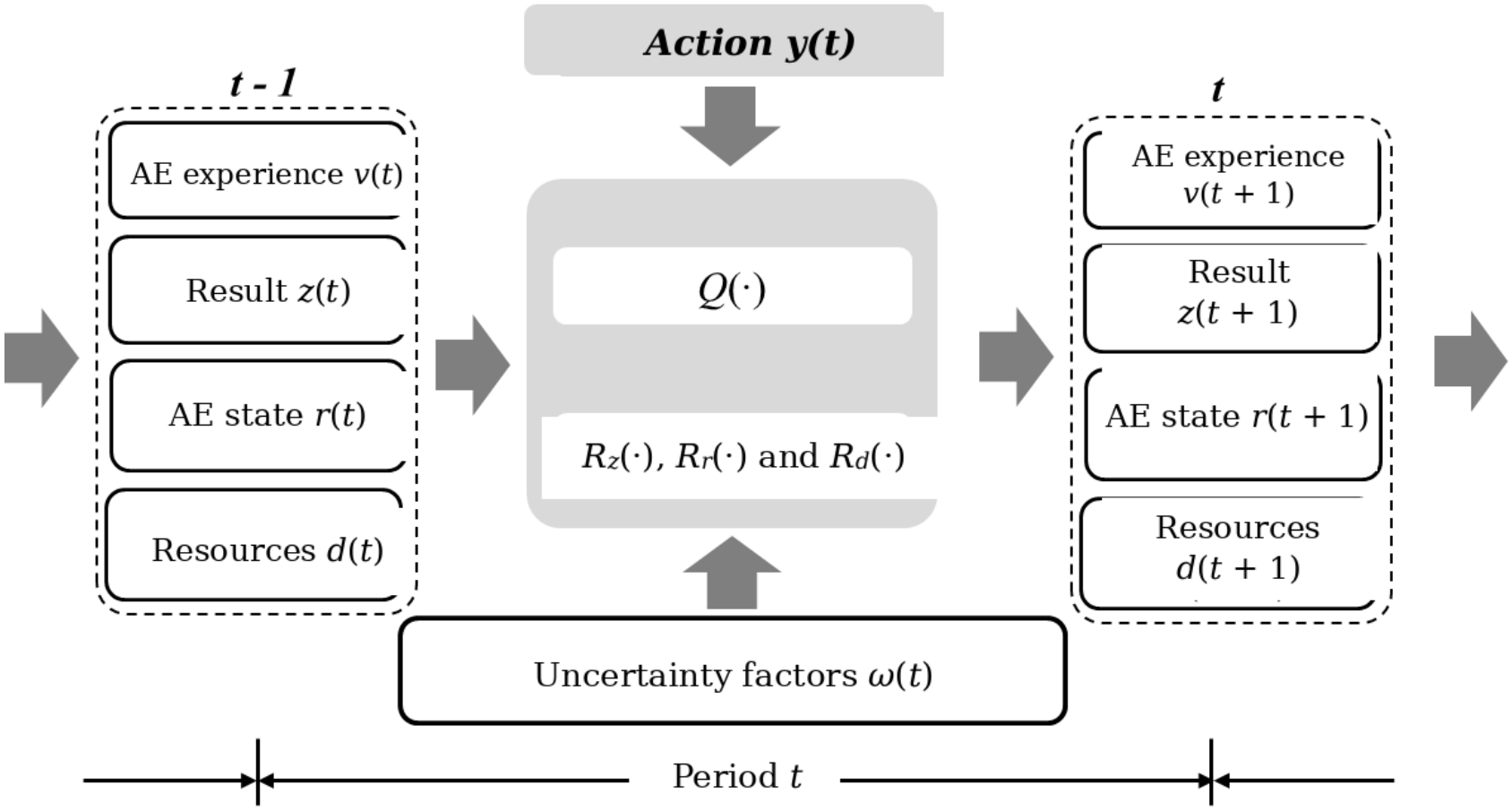

*Fig. 12. The functioning of an AS in terms of factors*

Specific models of CA differ in the form of the AEs' goal functions and experience models, and in the concretization of the components $R_z(\cdot)$, $R_r(\cdot)$, and $R_d(\cdot)$ of the technology function appearing in expressions (7.11)-(7.13).

The model described in this section is maximally general (M31 in the general classification of activity models given in [43]); that is, it contains a minimum of assumptions but also does not allow analytical and/or constructive conclusions to be drawn. On the other hand, all the remaining 30 models considered in the work cited are its special cases.

**Brief conclusions.** The general model of activity considered in this chapter covers the description of the joint activity of several AEs making decisions (choosing their actions) synchronously in each period.

The parameters of the general model are:

– the set of AEs $N$;

– the sets $\{A_i\}$ of admissible AE actions, $i \in N$;

– the probability distribution $p_{\omega}(t)$ of the complex uncertainty factors;

– the AEs' utility functions $\{\varphi_i(y(t), v(t), \rho(t), \omega(t), t), i \in N\}$ and the distributions $\{\delta_i(t), i \in N\}$ of their foresight;

– the technology functions $\{R_m(\rho(t), y(t), v(t), \omega(t), t), m = \overline{1, M}\}$.

The “inputs” of the general model are:

– the initial moment of time $t^0$ (above, for simplicity, it was taken to be zero);

– the duration (number of periods) of functioning $T$;

– the initial values of the experience characteristics $v(t^0)$ of the active elements;

– the initial values of the characteristics $r(t^0)$ of the passive elements.

The “outputs” of the general model are the dynamics equations for the periods of time belonging to the *activity-period set* $\boldsymbol{T}(t^0, T) = \{t^0 + 1, t^0 + 2, \ldots, t^0 + T\}$ of the AS under consideration:

– of the characteristics of the passive elements (7.2)-(7.4);

– of the **experience** characteristics (7.5)-(7.8) of the active elements;

– of the actions of the active elements (7.10).

The basic model covers as special cases (see the models and examples in [41, 43, 47]):

– the model of the simplest structural element of activity [39], consisting of a single elementary operation;

– individual decision making under probabilistic uncertainty;

– game-theoretic noncooperative interaction of AEs;

– models of the formation and mastering of experience (Chapter 8 of this book);

– models of creative activity;

– models of the joint dynamics of the external and internal components of activity.

A study of a number of particular models is given in [43]. In the present work, however, we shall be interested mainly in the dynamics of the experience of active elements, to whose description we now turn.

The general model of activity considered here is maximally general in the sense that it contains a minimum of assumptions; the price of this generality is the impossibility of obtaining constructive analytical conclusions within it. Its value is that it provides a coordinate system in which each of the known models of learning can be unambiguously located as the result of concretizing three groups of objects – the probability distribution of the states of the uncertainty factor, the probabilities of mastering and forgetting, and the technology functions.

Essential for the subsequent exposition is the introduction of experience as an independent characteristic of an active element, evolving in parallel with the characteristics of the passive elements but according to its own laws. Thanks to this, learning becomes one of the components of the dynamics of an active system and no longer requires a separate model. All the further content of the book is a study of special cases of the operator describing the evolution of experience.

# CHAPTER 8. MODELS OF EXPERIENCE

This chapter, based on [43, 44], introduces and investigates the central notion of the entire book – *experience* – and constructs a general model of its formation, of which all the models of learning curves considered further turn out to be special cases.

The logic of the chapter is a movement from substantive analysis to a formal model and then to its classification. First, definitions of experience and its kinds are given: individual, collective, and societal; explicitly transmittable, implicitly transmittable, and non-transmittable. The relation of experience to adjacent categories – education, technologies, and culture – is discussed; the formation of experience in one's own activity is distinguished from the mastering of “others'” experience in learning activity, which corresponds to the distinction between unsupervised and supervised learning. Then the general model of experience formation is constructed: the state of the active system is described by a matrix of binary variables, each indicating whether the given active element has mastered the technology under the given state of the uncertainty factor, and the dynamics is given by the probabilities of mastering and forgetting.

Central here is the definition of the learning-level criterion as the probability that a value of the uncertainty factor that has already been encountered, successfully mastered, and not forgotten is realized, together with its collective analogues. This definition later makes it possible to derive the shape of the learning curve rather than postulate it. The chapter concludes with a classification of experience models on ten grounds, which sets the order of exposition of Chapter 9.

**The definition and classification of experience.** In subsystems (ASs or individuals) let us distinguish a material constituent (for an individual, for example, the body and the material means of activity) and a non-material one (for an individual, the *psyche*; for a collective subject, *culture*) – see Fig. 10. A substantial part of the non-material components is experience, which is the subject matter of learning theory.

By ***experience*** is meant [203]:

1) The totality of practically assimilated knowledge, skills, abilities, and habits (individual experience);

2) The reflection in human *consciousness* of the objective world and of social practice aimed at changing the world (both socio-historical experience and the individual experience of each particular person).

Depending on the ways and means of fixing and transmitting experience (or even more broadly – in the case of an individual – the components of the psyche, if broadly construed experience is taken to include a person's representations, convictions, attitudes, worldview, etc.), one can distinguish (see Fig. 10):

– *explicitly transmittable experience* (explicit experience; its form of transmission is, as a rule, text; examples – knowledge, technologies);

– *implicitly transmittable experience* (tacit experience, tacit knowledge; transmitted, as a rule, in non-verbalizable and non-textual forms; examples – convictions, worldview);

– *non-transmittable components*, which may indeed be transmitted “biologically” (examples – the biopsychic properties of a person; the specifics of individuals' physiology conditioned by climate, landscape, and way of life), but so slowly that within the present consideration they may be regarded as unchanging.

The category of experience is closely linked to such categories as education, technologies, and culture – see [203] and Fig. 13.

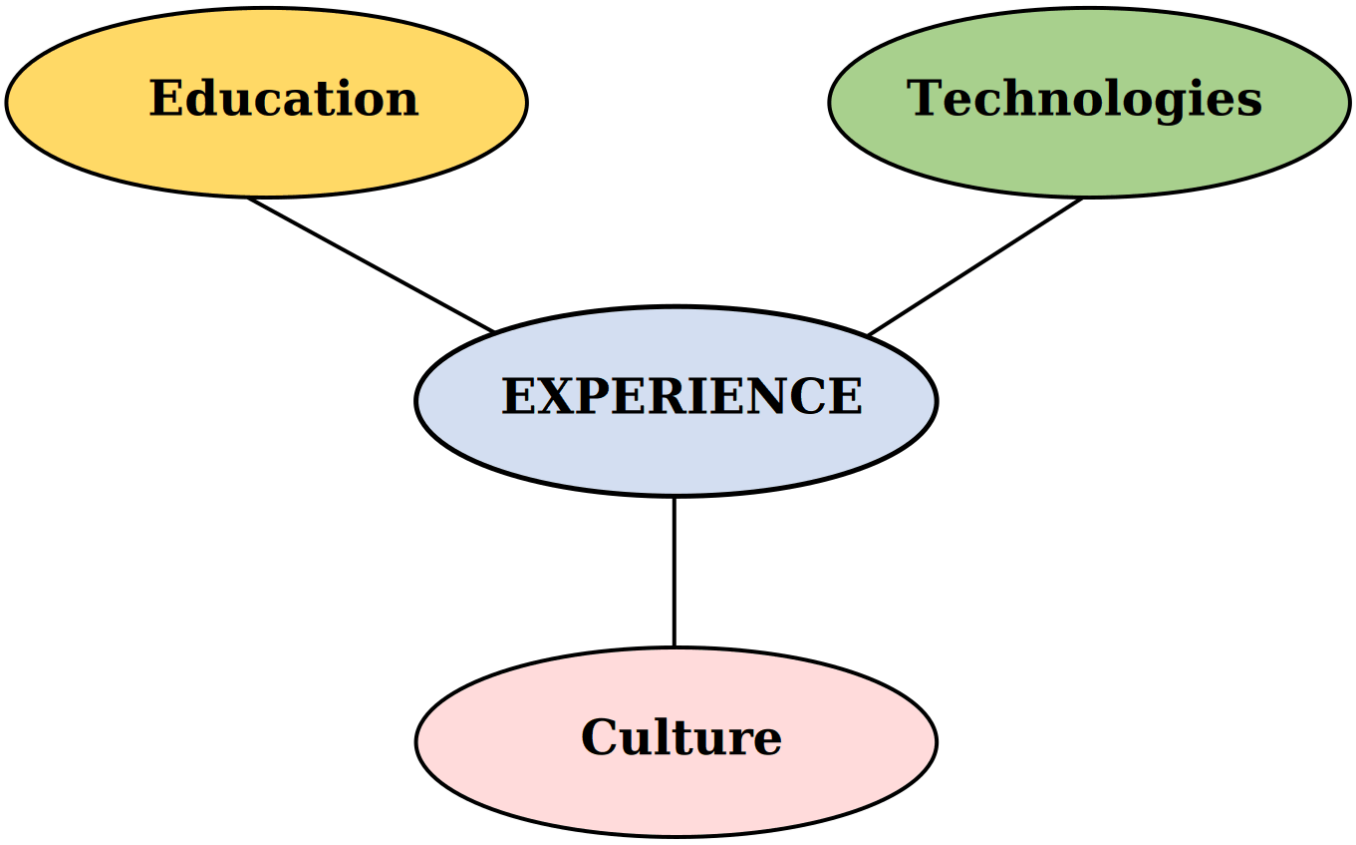

*Fig. 13. Experience and adjacent categories*

Indeed, *education* is the development of experience and includes learning (*learning* being the process and result of acquiring individual *experience*).

*Technologies* are the operational reflection of the experience of practical activity, tested by mass practice and systematized.

*Culture* includes:

– first, the objective results of people's activity (machines, technical structures, the results of cognition (books, works of art, norms of law and morality, etc.)) – the first component of culture;

– second, the subjective human powers and abilities realized in activity (sensations, perceptions, knowledge, abilities, production and professional skills, the level of intellectual, aesthetic, and moral development, worldview, the ways and forms of people's mutual communication, etc.) – the second component of culture.

The objectified results of humanity's activity (the first component of culture) are reflected in the forms of social consciousness: language (understood broadly – both the natural native language and foreign languages, and artificial languages), everyday consciousness, political ideology, law, morality, religion (or anti-religion – atheism), art, science, philosophy.

The second component of culture is subjective human powers and abilities. They are expressed in personal knowledge – including imagistic and sometimes tacit knowledge that cannot be conveyed in words (concepts) – in abilities and skills, in the development of particular individual capacities, in each person's worldview, and so on.

*Culture* is:

– “the totality of genetically non-inherited information in the domain of human behavior” (Yu.M. Lotman);

– the totality of stable forms of human activity (*organizational culture*);

– the totality of accepted standard norms of activity (a way of standardizing and regulating behavior) and of the corresponding results. The main function of culture is the reproduction and construction/development of activity.

Thus culture can be regarded as generalized experience tested by social practice [203] – see Fig. 10.

*The formation of experience* can occur through its independent acquisition by a subject (individual or collective) in the course of its own activity, or through the mastering of “others'” experience in the course of learning activity – see Fig. 14.

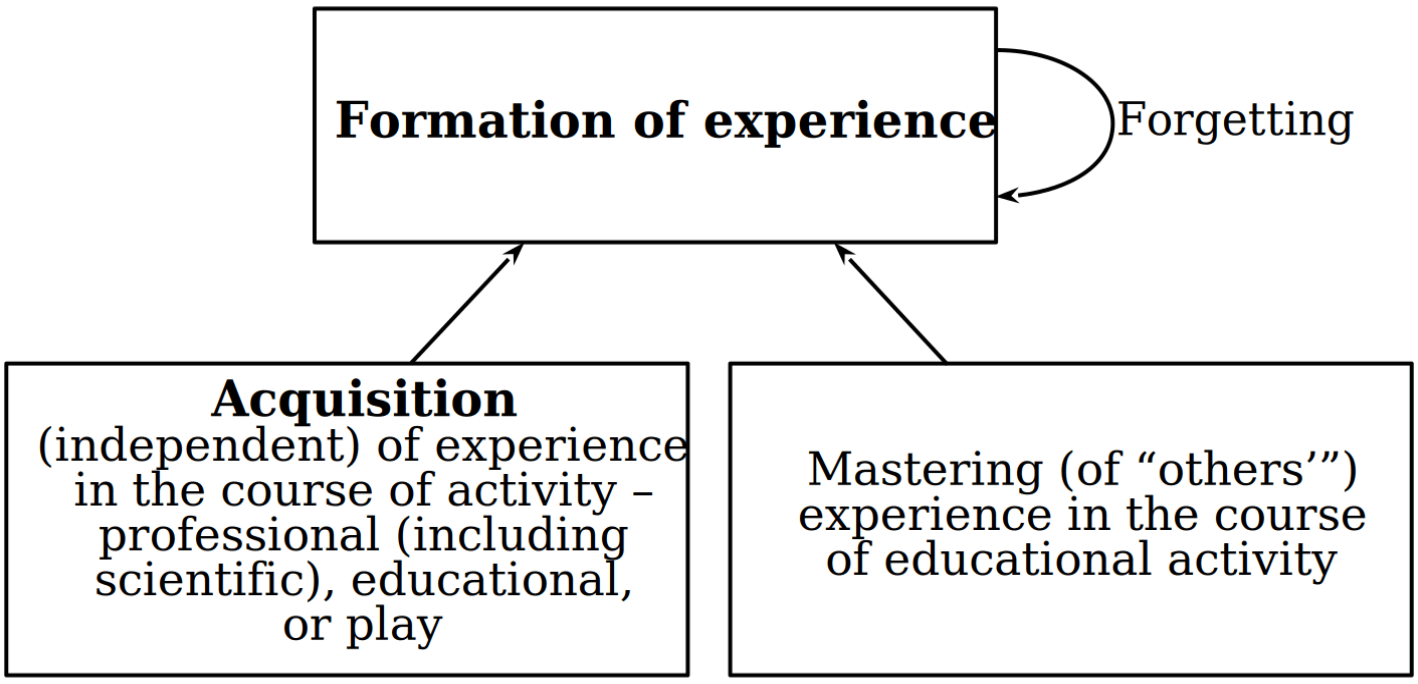

*Fig. 14. The formation of experience*

*The kinds of experience* are listed in Table 1.

*Table 1. Kinds of experience*

| Level | Experience |
| --- | --- |
| Social system | Societal |
| Group | Collective |
| Individual person | Individual |

In the course of its activity, a subject can participate in (see Fig. 15):

1) the mastering of societal experience;
2) the formation/acquisition of individual experience;
3) the mastering of collective experience;
4) the formation of collective experience;
5) the formation of societal experience.

The mastering of societal and/or collective experience can conventionally be regarded as “supervised learning,” and the formation of individual experience as “unsupervised learning.”

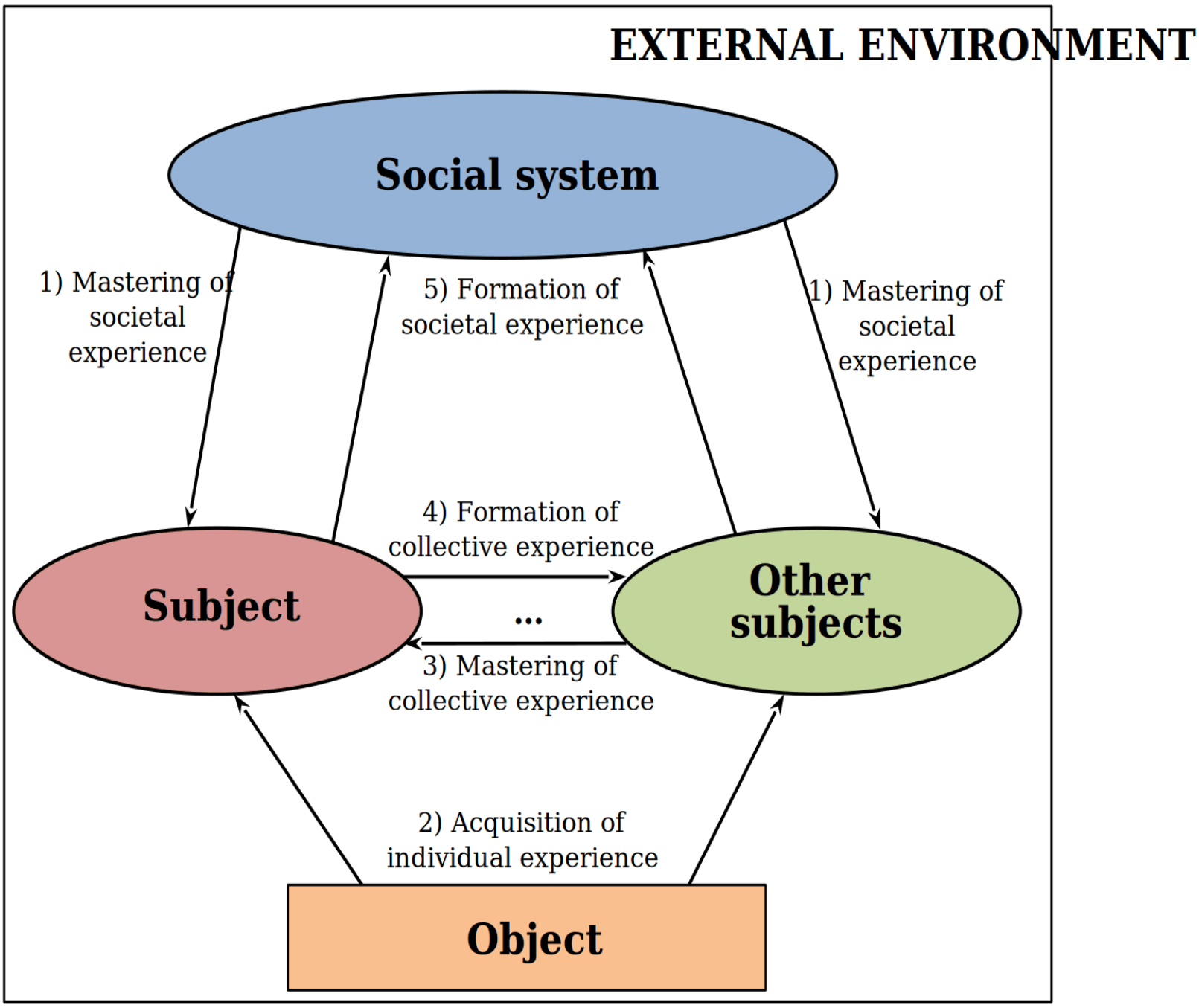

*Fig. 15. Individual, collective, and societal experience*

In [40, 43] a **general model of experience formation was proposed (see also below) which (or whose special cases), first, would cover the known models and, second, would adequately and uniformly describe all the variants of the formation and mastering of individual, collective, and societal experience, transmitted explicitly or implicitly at various levels of activity of any classes of systems**.

Special mention should be made of the aspects of the creativity of activity (not only scientific or artistic but any practical activity; a synonym is creative work), closely connected with the acquisition and mastering of experience, for which neither an adequate conceptual theory nor, still less, mathematical models have been developed to date (see the discussion in [43]).

**The general model of experience formation**. Within the general model of activity (see Chapter 7), let us extend the model given in Section 3.3.4 of the book [41] with the effects of environmental variability leading to the obsolescence of experience – or, equivalently, the forgetting/loss of experience – and with a more complex formation of experience allowing for the mastering of experience by other subjects and for the subjects' interaction[6]. The model described in this subsection was proposed by Dr. Sci. M.V. Belov.

Let the AS consist of a known set $N = \{1, \ldots, n\}$ of active elements (AEs – elements of the active system, which may be individuals or lower-level ASs).

We shall assume that in each period each AE observes one of $K$ possible values of the *uncertainty factor* (UF); in general, the values observed by different AEs differ from one another. Let us introduce the notion of the “*complex uncertainty factor*,” whose current state we characterize by the totality of all the states encountered by all AEs in period $t$.

We represent the complex UF by a matrix $\omega(t) = ||\omega_{ik}(t)||$ with binary elements ($\omega_{ik}(t) \in \{0; 1\}$). Suppose that in the current period $t$ the UF for the $i$-th AE took state $k(i)$; then the elements $\omega_{ik(i)}(t)$ take the value one, and the remaining elements take the value zero. Obviously, the matrix $||\omega_{ik}(t)||$ has the property $\sum_{k=1}^{K} \omega_{ik}(t) = 1, \; i = \overline{1, n}$.

Denote the set of all such matrices by $\mathbf{\Omega}$ (its cardinality is obviously $K^n$). On the set $\mathbf{\Omega}$ we then define a time-dependent probability distribution of the states of the complex UF of the environment, $\{p_{\omega}(t)\}$, and assume that the current state $\omega(t)$ occurs independently of the previous ones. We define the numbering function $\iota(\omega)$ of the elements of the set as follows: $\iota(\omega) = \sum_{i=1}^{n} \sum_{k=1}^{K} k \, n^{i-1} \, \omega_{ik}$.

Then $\sum_{\omega \in \Omega} p_{\omega}(t) \equiv \sum_{\omega \in \Omega} p_{\iota(\omega)}(t) \equiv 1$.

[6] *In the proposed model, we will not separate the effect of the physiological forgetting of experience from the effect of abandoning previously assimilated experience upon the appearance of new technologies. Separating these two effects – generally different in nature and in speed: (1) the objective change of technologies and the resulting hard or soft (given the distribution of AE parameters) abandonment of experience, and (2) the subjective physiological effect of its forgetting and, more broadly, the regular trend of age-related changes in the parameters of the AEs' cognitive characteristics – would make it possible (by varying the characteristics of the two speeds) to analyze a number of social effects (the cultural interaction of generations, the decline of collective experience (including culture) in revolutionary periods, etc.). These effects may become a subject of further research.*

A special case is that in which the states observed by each AE are independent of one another; denote by $p_{ik}(t)$ the probability that the *i*-th AE observes the *k*-th state ($\sum_{k=1}^{K} p_{ik}(t) \equiv 1, \; i = \overline{1,n}$), and by $k(i)$ the number of the state observed by the *i*-th AE; then

$$p_{\omega}(t) = \prod_{i=1}^{n} p_{ik(i)}(t).$$

Let us describe the state of the AS by a matrix $v(t) = ||v_{ik}(t)||$ whose elements are binary variables characterizing the *formation of experience* (the mastering of the technology – within the mathematical model we shall use this term hereinafter) by the AEs for the various UF states. The element $v_{ik}(t)$ takes the value 1 if after the *t*-th period the *i*-th AE has formed/mastered the experience for the *k*-th UF state.

We assume the following mechanism of AS evolution during period $t+1$.

Suppose the complex UF took state $\boldsymbol{\omega}(t+1)$, the *i*-th AE thereby encountering the *k*-th UF state. Then (see Fig. 16):

1. for any UF state $l$ not mastered by the *i*-th AE ($v_{il}(t) = 0$), *experience formation* occurs ($v_{il}(t+1) = 1$) with probability $0 \leq w_{ikl}(\{\boldsymbol{v}(\cdot) \mid t - \tau; t\}) \leq 1$, which depends in general on time and on the current $\boldsymbol{v}(t)$ and the $\tau$ previous states of the AS, while with probability $1 - w_{ikl}(\{\boldsymbol{v}(\cdot) \mid t - \tau; t\})$ experience formation does not occur ($v_{il}(t+1) = 0$). Here and below, the notation $\{\boldsymbol{v}(\cdot) \mid t_1; t_2\}$ denotes the *history* – the ordered set of values of the quantities $\boldsymbol{v}(\cdot)$ over the span from period $t_1$ to $t_2$, inclusive of the boundary periods (if $t_2 = t_1$, there is no dependence on the history);

2. for any UF state $l$ mastered by the *i*-th AE ($v_{il}(t) = 1$), *forgetting of experience* occurs ($v_{il}(t+1) = 0$) with probability $0 \leq u_{ikl}(\{\boldsymbol{v}(\cdot) \mid t - \tau; t\}) \leq 1$, which depends in general on time and on the current $\boldsymbol{v}(t)$ and the $\tau$ previous states of the AS, while with probability $1 - u_{ikl}(\{\boldsymbol{v}(\cdot) \mid t - \tau; t\})$ forgetting does not occur ($v_{il}(t+1) = 1$).

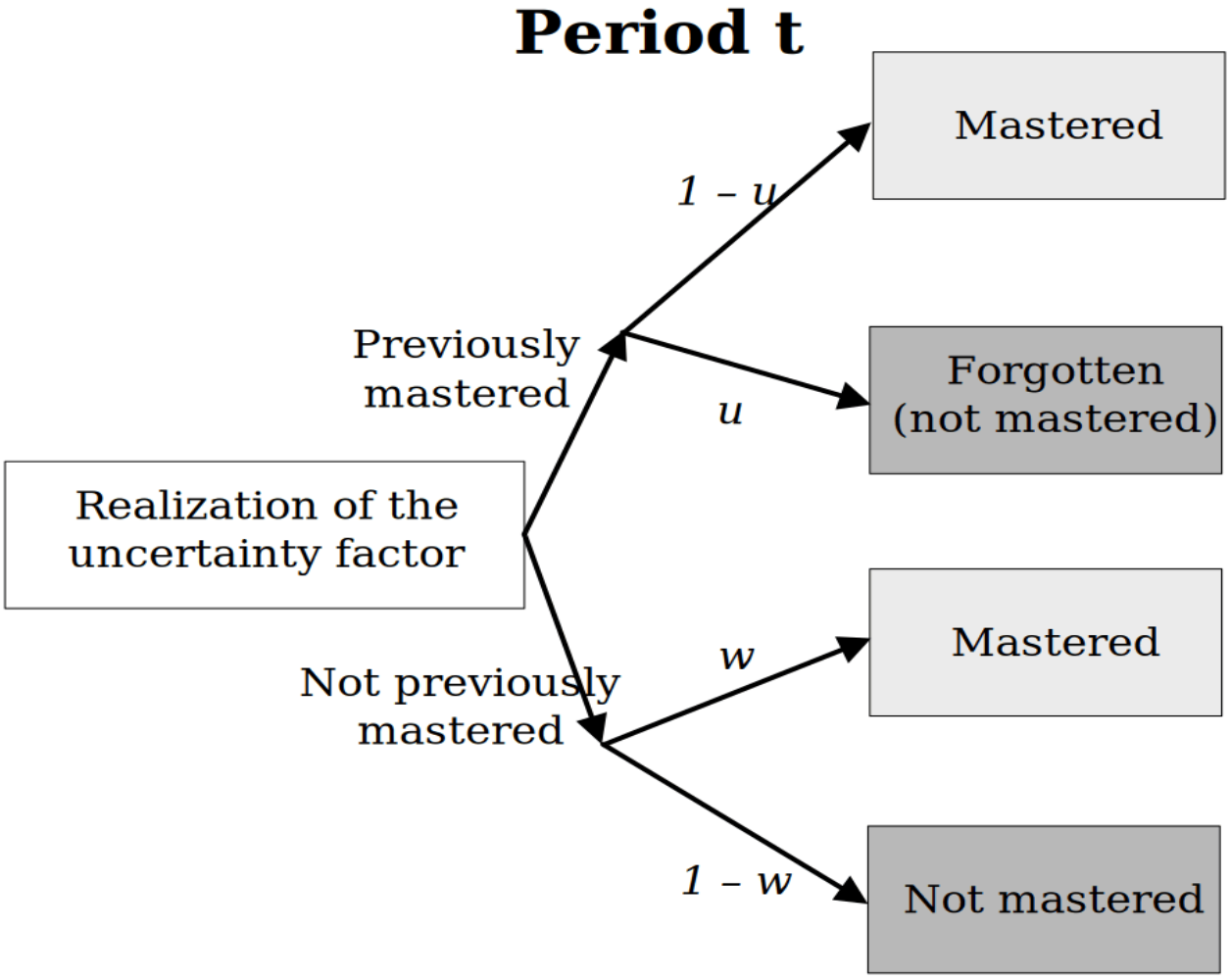

*Fig. 16. The alternatives in period t*

The semantics of this model reflects the possibility of experience formation – including an active element's mastering of the technology, the transfer of knowledge from some elements to others, and the forgetting and/or obsolescence of knowledge, in particular through the evolution of the external environment and the repeated adaptation of the AS to changes in it, reflected in the realized UF values.

The formation–forgetting process of experience for each UF state by each AE is assumed to be binary (states = <mastered | not mastered>) and random, which reflects its uncertainty. The transitions from one state to another for different AEs and different UF states occur independently of one another. It is assumed that no more than one event – the formation of experience or its forgetting – can occur within a single period. At the same time, the dependence of the transition probabilities on the current and previous states of all AEs within the AS makes it possible to reflect rather complex regularities of the AS's behavior. For example, observing one state, an AE can in general form (through the transfer of experience from other AEs) the experience corresponding to another UF state.

Let us write equations (8.1)-(8.6) for the evolution of the mastering probabilities and the expected levels of experience formation (see also expressions (7.5)-(7.8)). Denote $\boldsymbol{q}(t) = ||q_{ik}(t)||$, where the probability that the $k$-th UF state has been mastered by the $i$-th AE after the $t$-th period is $q_{ik}(t) = \Pr(v_{ik}(t) = 1) = E[v_{ik}(t)]$; then, by the total probability formula:

$$
\begin{aligned}
(8.1)\ q_{ik}(t+1) &= \Pr(v_{ik}(t+1) = 1 \mid v_{ik}(t) = 0)\ \Pr(v_{ik}(t) = 0) + \\
&+ \Pr(v_{ik}(t+1) = 1 \mid v_{ik}(t) = 1)\ \Pr(v_{ik}(t) = 1) = \\
&= W_{ik}(\boldsymbol{q}(t))\ (1 - q_{ik}(t)) + (1 - U_{ik}(\boldsymbol{q}(t)))\ q_{ik}(t) = \\
&= W_{ik}(\boldsymbol{q}(t)) + [1 - W_{ik}(\boldsymbol{q}(t)) - U_{ik}(\boldsymbol{q}(t))]\ q_{ik}(t).
\end{aligned}
$$

where the functions $W_{ik}(\boldsymbol{v}(t))$ and $U_{ik}(\boldsymbol{v}(t))$ have the meaning of the probabilities $w_{ikl}\{\cdot\}$ of mastering and $u_{ikl}\{\cdot\}$ of forgetting, averaged over the UF states with allowance for their probabilities $p_m(t)$ and for the probabilities of the AS states in the current and previous periods:

$$
(8.2)\quad W_{ik}(\boldsymbol{q}(t)) = \sum_{m=1}^{K^n} p_m(t) \sum_{\substack{z(t) \ldots z(t-\tau) \\ z_{ik}(t)=0}} w_{imk}(\{\boldsymbol{z}(t) | t - \tau;\ t\})\ \pi(\{\boldsymbol{z}(\cdot), \boldsymbol{q}(\cdot) | t - \tau;\ t\},\ i^-,\ k^-),
$$

$$
(8.3)\quad U_{ik}(\boldsymbol{q}(t)) = \sum_{m=1}^{K^n} p_m(t) \sum_{\substack{z(t) \ldots z(t-\tau) \\ z_{ik}(t)=1}} u_{imk}(\{\boldsymbol{z}(t) | t - \tau;\ t\})\ \pi(\{\boldsymbol{z}(\cdot), \boldsymbol{q}(\cdot) | t - \tau;\ t\},\ i^-,\ k^-),
$$

where $\pi(z(\cdot), q(\cdot) | t - \tau; t), i^-, k^-)$ are the conditional probabilities that the AE states after the periods $\{t - \tau; t\}$ took the values $z(\cdot)$ and the mastering probabilities were equal to $q(\cdot)$, given that the mastering of the technology under the $k$-th UF state after the $t$-th period took a specific known value. The conditional probabilities $\pi(\cdot)$ are computed by formula (8.4), where the product is taken over all tuples $<\alpha; \beta; \gamma>$ except the tuple $<\alpha; \beta; \gamma> = <i; k; t>$.

$$
(8.4)\quad \pi(\{z(\cdot), \boldsymbol{q}(\cdot) | t - \tau;\ t\},\ i^-,\ k^-) = \prod_{\substack{\alpha=1 \ldots n; \beta=1 \ldots K; \gamma=t-\tau \ldots t; \\ <\alpha;\beta;\gamma;s> \neq <i;k;t>}} (y_{\alpha\beta}(\gamma)\ z_{\alpha\beta}(\gamma) + (1 - y_{\alpha\beta}(\gamma))\ (1 - z_{\alpha\beta}(\gamma))).
$$

For the special case in which the UF states observed by each AE are independent, expressions (8.2) and (8.3) take the form

$$W_{ik}(\boldsymbol{y}(t)) = \sum_{\omega\in\Omega} \prod_{i=1}^{n} p_{ik(i)}(t) \sum_{\substack{z(t)\ldots z(t-\tau) \\ z_{ik}(t)=0}} w_{\iota(\omega)ik}(\{\boldsymbol{z}(t) | \, t-\tau;\ t\})\pi(\{\boldsymbol{z}(\cdot), \boldsymbol{q}(\cdot) | \, t-\tau;\ t\},\ i^-,\ k^-),$$

$$U_{ik}(\mathbf{q}(t)) = \sum_{\omega\in\Omega} \prod_{i=1}^{n} p_{ik(i)}(t) \sum_{\substack{\mathbf{z}(t)\ldots\mathbf{z}(t-\tau) \\ z_{ik}(t)=1}} u_{\iota(\omega)ik}\left(\{\mathbf{z}(t) \,|\, t-\tau;\ t\}\right) \pi(\{\mathbf{z}(\cdot), \mathbf{q}(\cdot) \,|\, t-\tau;\ t\}, i^-, k^-)$$

That is,

(8.5) $q_{ik}(t + 1) = W_{ik}(\boldsymbol{q}(t)) + (1 - W_{ik}(\boldsymbol{q}(t)) - U_{ik}(\boldsymbol{q}(t)))\ q_{ik}(t),$

or in difference form:

(8.6) $\Delta q_{ik}(t + 1) = W_{ik}(\boldsymbol{q}(t)) - (W_{ik}(\boldsymbol{q}(t)) + U_{ik}(\boldsymbol{q}(t)))\ q_{ik}(t).$

We have thus given the recurrence relations reflecting the dynamics of the expected levels of experience formation. To be able to compute their values at any moment of time, it remains to specify the matrix of initial values $\boldsymbol{q}(0)$. By default we shall assume that at the initial (zero) moment of time the AEs have formed no experience for any of the UF states.

As the value $L_i(t)$ of the ***criterion of individual experience*** (the “learning level”) of the $i$-th AE we shall take the probability that a UF value is realized that the AE has already encountered, successfully mastered, and not forgotten (the expected share of mastered values):

(8.7) $L_i(t) = 1 - \sum_{k=1}^{K} p_{ik}(t)\ (1 - q_{ik}(t)),\ i = \overline{1, n}.$

As the value of the *criterion of collective experience* we shall take either the probability $L_{\max}(t)$ that <u>for at least one of the AEs</u> a UF value is realized that it has already encountered, successfully mastered, and not forgotten:

(8.8) $L_{\max}(t) = 1 - \prod_{i=1}^{n} (1 - L_i(t)),$

or the probability $L_{\min}(t)$ that <u>for each of the AEs</u> a value of the UF is realized that it has already encountered, successfully mastered, and not forgotten:

(8.9) $L_{\min}(t) = \prod_{i=1}^{n} L_i(t).$

The sequence of values of the experience criterion, by analogy with the learning curve, will be called the *experience curve* or the *learning curve*.

The criterion of collective experience can be regarded as an aggregated characteristic of the results of experience formation by the collective as a whole.

**Passing to continuous time.** Let the AS and the AEs operate in continuous time: the formation and forgetting of experience occur as independent streams of elementary events whose intensities $w_{ikl}(\{v(\cdot) \mid t - \tau; t\})$ and $u_{ikl}(\{v(\cdot) \mid t - \tau; t\})$ depend in a known way on the history of the AS states in the current and previous moments of time $\{v(\cdot) \mid t - \tau; t\}$.

Let the UF change its states in some manner (whether in discrete or continuous time is immaterial), but independently of the AS, and let us know their evolution $\{p_{ik}(t)\}$.

Instead of the system of difference equations (8.5) describing the dynamics of the AS with known initial conditions, one can use a system of differential equations of the form:

(8.10) $dq_{ik}(t) / dt = W_{ik}(\boldsymbol{q}(t)) - (W_{ik}(\boldsymbol{q}(t)) + U_{ik}(\boldsymbol{q}(t)))\, q_{ik}(t)$.

**A classification of experience models.** Expressions (8.1)-(8.10) describe the process and result of the formation of individual and collective experience in the most general case (under minimal assumptions). To make an operational description and study possible, simplifications (additional assumptions about the structure and properties of the model) must be introduced. In [44] a system of classifications of experience models was introduced, whose grounds are the properties of the model's components (grounds 1–9 are independent).

1. The properties of the complex UF states observed by the AEs in each period of time. On this ground we shall for now distinguish the general case (considered above) and the special case in which at every moment of time all AEs observe one and the same realization of the UF state. The properties of the UF are then described not by the $n\,K$-dimensional distribution $\{p_{\omega}(t)\}$ but by the $K$-dimensional distribution $\{p_k(t)\}$, where $\sum_{k=1}^{K} p_k(t) = 1$.

2. The dependence of the complex UF states on time. Here the general case is the one considered above, with an arbitrary known time dependence of the probability distribution of the complex UF states, and the special case is a stationary (time-independent) distribution.

3. The dependence of the mastering probability on time. The general case is the one considered above, with an arbitrary known time dependence of the mastering probability; the special case is the mastering probability's independence of time.

4. The dependence of the forgetting probability on time. Fully analogous to item 3.

5. The dependence of the mastering probability on the history of the process. The general case is the one considered above, with a known dependence of the mastering probability on the $\tau \leq t$ previous states. We single out the cases $\tau = 0$ (a time-independent mastering probability) and $\tau = 1$ (the mastering probability depends only on the previous state).

6. The dependence of the forgetting probability on the history of the process. Fully analogous to item 5.

7. The dependence of the mastering probability for the $i$-th AE on the states of the other AEs. The general case is the one considered above, with a known dependence of the mastering probability on the states of all AEs. An “intermediate” case is that in which the mastering probability for the $i$-th AE depends on the states of its “neighbors” – the AEs from a known set $N_i(t)$. The special case is that in which, for each AE, its mastering probabilities depend only on its own states.

8. The dependence of the forgetting probability for the $i$-th AE on the states of the other AEs. Analogous to item 7.

9. The possibility of experience formation regardless of the realized UF state. The general case is that in which an AE forms experience both on the basis of the states it observes and through the transfer of experience from other AEs (that is, when a particular AE can form experience corresponding to a UF state different from the one it observes). The special case is that in which an AE forms experience corresponding only to the UF states it observes.

10. The number of AEs. The general case is a known number of AEs $n > 1$; the special case is $n = 1$.

Let us consider, in order of increasing complexity, a series of models (Models E1–E6 concern individual experience; Models E7–E12, collective and societal experience).

**Brief conclusions.** The definition of the learning level introduced here moves the question of the shape of the learning curve from the category of postulates to the category of consequences: the learning curve is the sequence of probabilities that the next value of the uncertainty factor has already been mastered and not forgotten, and its form is fully determined by the probability distribution of these values and by the probabilities of mastering and forgetting. This removes the main methodological defect of the models of Chapters 3–6, in which decelerating asymptoticity was either postulated or built into the assumptions of linearity of the right-hand side of the corresponding differential or difference equation.

The general model of experience formation uniformly describes individual, collective, and societal experience, as well as the transfer of experience between active elements and its loss through forgetting or obsolescence. Forgetting is introduced into the model from the outset and on an equal footing with mastering; as will be shown in Chapters 15 and 17, the nonzero probability of forgetting is responsible for all the qualitatively new effects – the nonmonotonicity of learning curves, the drop in the learning level after breaks, and catastrophic forgetting in neural networks.

The ten grounds of the classification of experience models – the properties and dynamics of the states of the uncertainty factor; the dependence of the mastering and forgetting probabilities on time, on the history, and on the states of other elements; the possibility of forming experience beyond one's own observations; the number of active elements – generate a lattice of models whose top element is the general model of this chapter and whose minimal elements are Models E1–E12 of Chapter 9. This lattice constitutes the content of the subsequent exposition. The closed-form solution of equations (8.5) used in the numerical study of this model is given in Section 18.1.

# CHAPTER 9. INDIVIDUAL AND COLLECTIVE EXPERIENCE

This chapter, based on [40, 43, 44], considers models of individual (Section 9.1) and of collective and societal (Section 9.2) experience. All the models considered in this chapter are direct special cases of the general model of experience considered above in Chapter 8. The description of each model begins with the assumptions specifying the particular case under consideration.

The logic of this chapter is one of successive complication: the models considered are ordered by the number of “special” positions in the classification of Chapter 8, so that each next model is obtained from the previous one by relaxing one of the restrictions. Section 9.1 is devoted to Models E1–E6 of individual experience: from the simplest case of a single subject with stationary parameters, a mastering probability of one, and no forgetting (Model E1) – to models with a mastering probability below one (E2, E3), with forgetting (E4), with a division of time between training and productive activity (E5), and to a deterministic continuous-time model (E6).

Section 9.2 is devoted to Models E7–E12 of collective and societal experience, corresponding to the five types of processes distinguished in Chapter 8: the mastering of societal experience (E7), the formation of individual experience (E8), the mastering of collective experience – that is, the exchange of experience between subjects (E9), the formation of collective experience (E10, E11), and the formation of societal experience (E12). For each model, the shape of the learning curve it generates is determined, and for several pairs of models exact equivalence relations and estimates of relative effectiveness are established.

## 9.1. Models of Individual Experience

**Model E1** (considered in [40, Section 2.2]), in which there is one AE, all parameters are stationary, the formation of experience corresponding to the UF state observed by the AE is effective (the mastering probability equals one), and there is no forgetting.

Denote by $p_k > 0$ the probability that at the next step the AE will be presented with the $k$-th UF state (obviously, $\sum_{k=1}^{K} p_k = 1$). Denote the vector of these probabilities by $P = (p_1, \ldots, p_K)$.

In this case $n = 1$ and $i = 1$; consequently, $m = l$. Since the mastering probability is identically equal to one, we take $\theta_{mj}(\{v(\cdot) \mid t - \tau; t\}) = 1$ for $m$ $= l$ and $\theta_{mj}(\{v(\cdot) \mid t - \tau; t\}) = 0$ for $m \neq l$, regardless of the history $\{v(\cdot) \mid t - \tau; t\}$. That is, $\theta_{mj}(\{v(\cdot) \mid t - \tau; t\}) = \delta_{mj}$, where $\delta_{mj}$ is the Kronecker delta. Since there is no forgetting, $\eta_{mj}(\{v(\cdot) \mid t - \tau; t\}) \equiv 0$, $H_j(q(t)) \equiv 0$. From expression (8.2) we obtain:

(9.1)

$$\Theta_j(q(t)) = \sum\nolimits_{m=1}^{K} p_m(t) \sum\nolimits_{\substack{z(t) \ldots z(t-\tau) \in X; \\ z_j(t)=0}} \theta_{mj}\left(\left\{z(t) \middle| t - \tau; \; t\right\}\right)$$

$$\pi(\{z(t) | t - \tau; \; t\}, j, q(t) = \sum\nolimits_{m=1}^{K} p_m(t) \sum\nolimits_{\substack{z(t) \ldots z(t-\tau) \in X; \\ z_j(t)=0}} \delta_{mj} = p_j(t).$$

Indeed, in the sum $\sum\nolimits_{\substack{z(t) \ldots z(t-\tau) \in X; \\ z_j(t)=0}} \delta_{mj}$ the Kronecker delta is taken only once, since the condition $z_j(t) = 0$ is present, and this condition reduces the sum to the single element for which $m = j$. We obtain:

$$q_j(t + 1) = p_j(t) + [1 - p_j(t)] \, q_j(t).$$

Since the probabilities are stationary, $q_j(t + 1) = p_j + (1 - p_j) \, q_j(t)$, or $\Delta q_j(t + 1) = p_j \, (1 - q_j(t))$, or $1 - q_j(t + 1) = (1 - p_j) \, (1 - q_j(t))$. From expression (8.7) we find that the value of the experience criterion is

(9.2) $L(t) = 1 - \sum\nolimits_{k=1}^{K} p_k \, (1 - q_k(t)) =$

$$= 1 - \sum\nolimits_{k=1}^{K} p_k \, (1 - p_k)(1 - q_k(t - 1)) =$$

$$= 1 - \sum\nolimits_{k=1}^{K} p_k \, (1 - p_k)^t.$$

**Model E2**. Suppose that under the conditions of Model E1 there is a single UF state ($K = 1$), but the mastering probability $w \in (0; 1]$ may be less than one. Omitting the index corresponding to the number of the UF state, by analogy with expression (9.1) we obtain: $\Theta(q(t)) = w$,

$$q_j(t + 1) = w + [1 - w] \, q_j(t)$$

or $1 - q_j(t + 1) = (1 - w) \, (1 - q_j(t))$. From expression (9.1) we obtain the experience curve (cf. (9.2) with $w = p_k = 1 / K$)

(9.3) $L(t) = 1 - (1 - w)^t$.

**Model E3.** Suppose that under the conditions of Model E1 the mastering probability $w(q) \in (0; 1]$ is the same for all UF states and does not depend on time explicitly. By analogy with expression (9.1) we obtain: $\Theta_j(q(t)) = w(q(t))\, p_j(t)$. Since the probabilities are stationary, from expression (8.5) we obtain $q_j(t + 1) = w(q(t))\, p_j + (1 - w(q(t))\, p_j)\, q_j(t)$, or $1 - q_j(t + 1) = (1 - w(q(t))\, p_j)\, (1 - q_j(t))$. Let the mastering probability be a known function $g(\cdot)$ of the current value of the experience criterion, i.e., $w(q(t)) = g(L(q(t)))$. Then from $1 - q_j(t + 1) = (1 - g(L(t))\, p_j)\, (1 - q_j(t))$ we obtain

$$1 - q_j(t) = \prod\nolimits_{\tau=0}^{t-1} (1 - p_j g(L(\tau)).$$

Denote $b_j(t) = 1 - q_j(t)$; then $b_j(t + 1) = (1 - g(L(t))\, p_j)\, b_j(t)$; consequently:

$$L(t) = 1 - \sum\nolimits_{k=1}^{K} p_k b_k(t) = 1 - \sum\nolimits_{k=1}^{K} p_k \prod\nolimits_{\tau=0}^{t-1} (1 - p_k\, g(L(\tau)), \Delta L(t)$$

$$= g(L(t)) \sum\nolimits_{k=1}^{K} p_k^2 \prod\nolimits_{\tau=0}^{t-2} (1 - p_k\, g(L(\tau)).$$

For the case of the uniform distribution ($p_j = 1 / K$, $i = \overline{1, n}$) we have $b_j(t) = b(t)$ and

$$L(t) = 1 - \sum\nolimits_{k=1}^{K} p_k b_k(t) = 1 - \sum\nolimits_{k=1}^{K} \frac{1}{K} b_k(t) = 1 - b(t) = q(t).$$

We obtain:

$$\Delta L(t) = \sum_{k=1}^{K} p_k\, (b_k(t - 1) - b_k(t)) =$$

$$= \sum_{k=1}^{K} \frac{1}{K} (b_k(t - 1) - (1 - \frac{1}{K} g(L(t - 1)))\, b_k(t - 1)) =$$

$$= \sum_{k=1}^{K} \frac{1}{K} (1 - 1 + \frac{1}{K} g(L(t - 1))\, b(t - 1)) =$$

$$= \sum_{k=1}^{K} \frac{1}{K} g(L(t - 1))\, b(t - 1)) =$$

$$= \frac{1}{K} g(L(t-1))\, b(t-1)) = \frac{1}{K} g(L(t-1))\,(1 - L(t-1)).$$

Whence

(9.4) $\Delta L(t) = \frac{1}{K} g(L(t-1))\,(1 - L(t-1))$.

Depending on the function $g(\cdot)$, the solutions of the difference equation (9.4) yield an exponential, logistic, or power-law learning curve:

| Mastering probability $g(\cdot)$ | Difference equation | Learning curve |
|---|---|---|
| $g(L) = \gamma\, K$ | $\Delta L(t) = \gamma\,(1 - L(t-1))$ | Exponential |
| $g(L) = \mu\, K\, L$ | $\Delta L(t) = \mu\, L(t-1)\,(1 - L(t-1))$ | Logistic |
| $g(L) = \eta K(1-L)^a$ | $\Delta L(t) = \eta\,(1 - L(t-1))^{a+1}$ | Power-law |

Substantively, for the exponential learning curve the “learning rate” $g(\cdot)$ is constant; for the logistic curve it grows (linearly) with the learning level; for the power-law curve it decreases.

**Model E4** (considered in [41, Section 3.3.4]) is the intersection of the special cases on all ten classification grounds given above. It differs from Model E1 in having stationary mastering and forgetting probabilities that in general differ from one and zero, respectively.

Suppose that at the first realization of the $k$-th UF state the corresponding experience is formed with a known probability $0 \leq w_k \leq 1$, where $w_k$ is the *mastering probability*, while with probability $1 - w_k$ mastering does not occur. Once the $k$-th component of experience has been formed, in each subsequent period of time it changes as follows:

– if a UF state other than the $k$-th is realized, the result of mastering the $k$-th state does not change;

– if the $k$-th UF state is realized again, then with the *forgetting probability* $0 \leq u_k \leq 1$ the $k$-th component of experience is “forgotten,” and with probability $1 - u_k$ it does not change.

The modeling of *forgetting* effects has a history of more than a century in psychology, and forgetting can be either exponential or power-law in character – see the surveys in [9, 256]; that is, it is one of the main factors of learning. A survey of experimental studies of the factors affecting skill decay can be found in [22].

Denote the vectors of mastering and forgetting probabilities by $W = (w_1, \ldots, w_K)$ and $U = (u_1, \ldots, u_K)$, respectively. Note that in general these vectors do not satisfy the normalization condition.

By analogy with expression (9.1), we obtain $\Theta_j(q(t)) = w_j \, p_j$, $U_j(q(t)) = u_j \, p_j$. Substituting into expression (8.5), we obtain

(9.5) $q_j(t + 1) = p_j \, w_j + (1 - p_j \, (w_j + u_j)) \, q_j(t)$.

Taking the initial conditions $q_j(0) = \alpha_j \in [0; 1]$, from expression (9.5) we obtain successively, in increasing $t$:

(9.6) $q_j(t) = \frac{w_j}{w_j + u_j} (1 - (1 - p_j(w_j + u_j))^t) + (1 - p_j(w_j + u_j))^t \alpha_j$.

Substituting (9.6) into expression (8.7), we find:

$$L(P, W, U, t) = \sum_{k=1}^{K} p_k \frac{w_k}{w_k + u_k} (1 - (1 - p_k(w_k + u_k))^t) +$$

(9.7)
$$+ \sum_{k=1}^{K} \alpha_k (1 - p_k(w_k + u_k))^t =$$

$$= \sum_{k=1}^{K} p_k \frac{w_k}{w_k + u_k} + \sum_{k=1}^{K} \left( \alpha_k - p_k \frac{w_k}{w_k + u_k} \right) (1 - p_k(w_k + u_k))^t .$$

If, when the $k$-th component of experience is successfully formed in some period, the AE receives in that period a reward $h_k$, then its total expected gain over $T_0$ periods (from forming experience in the course of work) is

$$F(P, W, U, T) = \sum_{t=1}^{T_0} \sum_{k=1}^{K} p_k h_k \frac{w_k}{w_k + u_k} (1 - (1 - p_k(w_k + u_k))^t).$$

Summing the geometric progression (over time), we obtain:

$$\begin{aligned} F(P, W, U, T_0) = \sum_{k=1}^{K} \frac{p_k h_k w_k}{w_k + u_k} \Big( T_0 - \big( 1 - p_k(w_k + \\ + u_k) \big) \frac{1 - (1 - p_k(w_k + u_k))^{T_0}}{p_k(w_k + u_k)} \Big). \end{aligned}$$

In the case of mastering probabilities $w_k = w$ and forgetting probabilities $u_k = u$ identical for all states – we shall call this case *homogeneous* – from (9.7) we obtain

(9.8) $L(P, w, u, t) = \frac{w}{w + u} \left( 1 - \sum_{k=1}^{K} p_k (1 - p_k(w + u))^t \right)$, $t = 0, 1, 2, \ldots$ .

The special homogeneous case ($w = 1$, $u = 1$) under the uniform distribution: $L(t) = \frac{1}{2} - \frac{1}{2} \left( 1 - \frac{2}{K} \right)^t$ (the asymptote of 0.5 is substantively explained by the fact that the forgetting is discovered upon the repeated realization of a mastered UF state).

Let us introduce the following assumption (the *learnability condition*) [41]: the probabilities $P$, $W$, and $U$ are such that

(9.9) $p_k \, (w_k + u_k) < 1$, $k = \overline{1, K}$.

It is shown in [41], first, that condition (9.9) can be violated for at most one UF state and, second, that under Assumptions I–VI:

– the initial value (at time zero) of the experience criterion is zero;

– the experience curve is nondecreasing and tends asymptotically to $\sum_{k=1}^{K} p_k \frac{w_k}{w_k+u_k}$, its growth rate decreasing monotonically.

Let us introduce a parameter $\rho \in [0; \frac{1}{K}]$. Denote by $P_{\rho, K} = \{P = (p_1, \ldots, p_K) \mid \sum_{k=1}^{K} p_k = 1, p_k \geq \rho, k = \overline{1, K}\}$ the set of $K$-dimensional probability distributions each of whose values is at least the *threshold* $\rho$.

It is proved in [40] that the maximum of the analogue of expression (9.7) over all probability distributions $P \in P_{\rho, K}$ is attained on the uniform distribution (see also Proposition 13 below). Let us try to obtain an analogous result for the model under consideration.

<u>Proposition 1.</u> If

(9.10) $w_k \in (0; 1]$, $u_k \in [0; 1)$, $k = \overline{1, K}$,

then $\forall \rho \in (0; 1/K]$ $\exists$ $t(\rho, W, U) = \frac{2}{\rho \min\limits_{k=\overline{1,K}} \{w_k+u_k\}} - 1$ such that $\forall\, \tau > t(\rho, W, U)$ the function (9.7) is strictly concave in $\{p_k\} \in P_{\rho, K}$.

Proof of Proposition 1. Denoting

$$\alpha_k = \frac{w_k}{w_k+u_k} \in (0; 1], \ \ \beta_k = w_k + u_k \in (0; 2), \ k = \overline{1, K},$$

we obtain:

(9.11) $x_t(P, W, U) = \sum_{k=1}^{K} \alpha_k p_k [1 - (1 - \beta_k p_k)^t]$.

By double differentiation of expression (9.11) it is easy to verify that the condition

$$t > \frac{2}{\rho \min\limits_{k=\overline{1,K}} \{\beta_k\}} - 1$$

guarantees the strict concavity of the function (9.11) in all the variables $\{p_k\} \in P_{\rho, K}$. •

<u>Corollary.</u> If

(9.12) $u_k = \sqrt{w_k} - w_k$, $k = \overline{1, K}$,

then the uniform distribution $p_k = 1/K$, $k = \overline{1, K}$ is the unique solution of the problem

(9.13) $x_\tau(P, W, U) \to \max\limits_{P \in P_{\rho, K}}$.

The validity of the corollary follows from the result of Proposition 1 and from the fact that under condition (9.12) the function (9.7) is symmetric in all the variables $\{p_k\} \in P_{\rho, K}$ (see also the proof of Proposition 10 in [40]).

Note that under condition (9.12) the learnability condition (9.9) always holds.

Thus, in the presence of forgetting and with mastering probabilities different from one, the uniform distribution is in general not optimal (in the sense of problem (9.13)); a sufficient condition for its optimality is condition (9.12), where $w_k \in (0; 1]$.

In the homogeneous case, for the uniform distribution to be optimal (in the sense of problem (9.13)) it suffices that $w + u = 1$, under which (9.9) always holds; a special case of this is the basic model (in which $w = 1$, $u = 0$).

Substituting the uniform distribution $p_k = 1/K$, $k = \overline{1, K}$ into (9.8), we obtain

$$x_t(K, w, u) = \frac{w}{w+u}\left(1 - \left(1 - \frac{w+u}{K}\right)^t\right) =$$

$$= \frac{w}{w+u} [1 - \exp(-\gamma(K, w, u)\ t)],$$

where $\gamma(K, w, u) = \ln(1 + 1/(K - (u + w)))$ is the *rate of experience formation*. Since $(w + u) \in (0; 2)$, for the learnability condition (9.9) to hold it suffices that $K \geq 2$.

**Model E5 (training and productive activity)**. Suppose the AE has foresight $T_0$. Of this horizon, the first $T \in \{0, 1, \ldots, T_0\}$ periods are occupied by training. At the initial moment the subject makes a decision $X = (X_1, \ldots, X_K)$ on the allocation (one and the same for all $T$ future periods of time) of its time among the $K$ possible kinds of activity, where $X_k$ is the share of time it spends on forming experience in the $k$-th kind of activity,

$$X \in \Delta^K = \{s \in \Re_+^K \mid \sum_{k=1}^{K} s_k = 1\}.$$

Suppose there is no forgetting; then from expression (9.6) we obtain the dependence of the expectation that the $k$-th component of the AE's experience has been successfully formed after period $t$:

(9.14) $q_k(X_k, t) = 1 - (1 - w_k X_k)^t$, $k = \overline{1, K}$.

The vector $q = (q_1, \ldots, q_K)$ in training models will be called the AE's *qualification*.

Having completed training, the AE proceeds to productive activity (we assume that no learning occurs in the course of productive activity). In each of its periods, the $k$-th UF state is realized with probability $p_k$, which compels the AE to perform the $k$-th kind of CA. If by that period the experience corresponding to the $k$-th kind of activity has been formed, the AE performs this kind of activity and receives the benefit $h_k$; if the experience has not been formed, the AE receives no benefit.

That is, in each period of time $t \in \{T + 1, \ldots, T_0\}$ of its productive activity of the $k$-th type, the AE receives the expected “income” $h_k\, q_k(T)$, equal to the expectation of receiving the reward $h_k$ upon the successful attainment of the result of the $k$-th activity (we assume that if the corresponding experience has been formed by the AE and not forgotten, the result is attained). The value of the AE's goal function at time $t$ equals (since no learning is assumed to occur during productive activity, the probabilities of successfully attaining the results are determined by the training results achieved by the end of training): $f(X, t) = \sum_{k=1}^{K} h_k p_k q_k(X_k, T)$, $t \in \{T + 1, \ldots, T_0\}$.

Consider the *problem of the AE's allocation of its time* with the aim of maximizing the future expected “income” per unit time of productive activity

(9.15) $\sum_{k=1}^{K} h_k p_k q_k(X_k, T) \rightarrow \max_{X \in \Delta^K}$.

Substituting (9.14) into (9.15), we write the latter problem in the form:

(9.16) $\sum_{k=1}^{K} h_k p_k (1 - w_k X_k)^T \rightarrow \min_{X \in \Delta^K}$.

$$h_k p_k w_k T (1 - w_k X_k)^{T-1} = \lambda; \; X_k = \frac{1}{w_k} (1 - \left( \frac{\lambda}{h_k p_k w_k T} \right)^{\frac{1}{T-1}});$$

$$\sum_{k=1}^{K} X_k = \sum_{k=1}^{K} \frac{1}{w_k} - \lambda^{\frac{1}{T-1}} \sum_{k=1}^{K} \frac{1}{w_k} \left( \frac{1}{h_k p_k w_k T} \right)^{\frac{1}{T-1}} = 1;$$

$$\lambda^{\frac{1}{T-1}} = \frac{\sum_{k=1}^{K} \frac{1}{w_k} - 1}{\sum_{k=1}^{K} \frac{1}{w_k} \left( \frac{1}{h_k p_k w_k T} \right)^{\frac{1}{T-1}}}.$$

Solving the constrained optimization problem (9.16), we obtain the following analytical expression for the AE's optimal allocation of training time:

(9.17) $X_k^* = \frac{1}{w_k} \left( 1 - \frac{\sum_{j=1}^{K} \frac{1}{w_j} - 1}{(h_k p_k w_k)^{\frac{1}{T-1}} \sum_{j=1}^{K} \frac{1}{w_j} (h_j p_j w_j)^{\frac{1}{1-T}}} \right)$, $k = \overline{1, K}$.

In the special case (with unit mastering probabilities and identical “incomes” from the various kinds of activity) we obtain:

(9.18) $X_k^* = 1 - \frac{K-1}{1 + (p_k)^{\frac{1}{T-1}} \sum_{\substack{j=1 \\ j \neq k}}^{K} (p_j)^{\frac{1}{1-T}}}$.

Having the solution (9.17)-(9.18) of problem (9.16) for fixed $T$, let us formulate the *problem of the optimal duration of the AE's training* (see also the problem of the optimal moment of transition from training to productive activity in Section 10.6). If at every moment of time during training the AE incurs constant costs $c \geq 0$, then the problem is to choose the moment of ending the training at which the difference between the expected income and the costs is maximal:

$$(9.19)\quad f(X^*, T + 1)\,(T_0 - T) - c\,T \rightarrow \max_{T \in [0;T_0]}.$$

Substituting (9.18) into (9.19), we obtain a scalar optimization problem:

$$(9.20)\quad (T_0 - T) \sum_{k=1}^{K} h_k p_k \left( 1 - \right.$$

$$\left. - \frac{\left( \sum_{j=1}^{K} \frac{1}{w_j} - 1 \right)^T}{(h_k p_k w_k)^{\frac{T}{T-1}} \left( \sum_{j=1}^{K} \frac{1}{w_j} (h_j p_j w_j)^{\frac{1}{1-T}} \right)^T} \right) - c\,T \rightarrow \max_{T \in [0;T_0]}.$$

The solution of problem (9.20) gives the AE's expected gain under sequential training and productive activity. The alternative is ***learning in the course of work*** (*learning by doing*), when during all $T_0$ periods various UF states are realized and the AE forms the corresponding experience of activity in practice, attaining a positive result (and receiving a “reward” for it) upon successful mastering. We shall assume that in learning by doing the AE incurs costs $c$ in each period; then, in the absence of forgetting, by virtue of expression (9.15) its total expected gain equals:

$$(9.21)\quad F(P, W, T_0) - cT_0 = \sum_{k=1}^{K} p_k h_k [T_0 - (1 - p_k w_k)(p_k w_k)^{T_0 - 1}] - cT_0.$$

Comparing the values of expressions (9.20) and (9.21) makes it possible, in each specific case (for each set of model parameter values), to answer the question of which strategy – sequential training followed by productive activity, or learning by doing – is more advantageous for the AE (in the sense of the total expected gain). Extensive empirical material on learning by doing can be found in [158, 292].

Example 9.1. With unit mastering probabilities, identical “incomes” from the various kinds of activity, and a uniform probability distribution, from expression (9.18) we find: $X_k^* = \frac{1}{K}$. From expression (9.20) we obtain the problem: $(T_0 - T)h\left(1 - (1 - \frac{1}{K})^T\right) - c\,T \to \max\limits_{T \in [0;T_0]}$ (see the concave curve in Fig. 17, illustrating the dependence of this problem's criterion on $T$).

The AE's total expected gain under learning by doing (see expression (9.21)) equals in this case (see the horizontal line in Fig. 17) $h\left[T_0 - \left(1 - \frac{1}{K}\right)\left(\frac{1}{K}\right)^{T_0 - 1}\right] - cT_0$.

Let $K = 10$, $T_0 = 100$, $h = 4$; then for $c = 2$ there exists an optimal training time, equal to 18 periods, at which sequential training and productive activity yield a larger total expected gain (about 242.8) than learning by doing (whose total expected gain is about 200.0). If the costs per unit time decrease – e.g., $c = 1$ – then learning by doing becomes optimal (cf. a) and b) in Fig. 17).

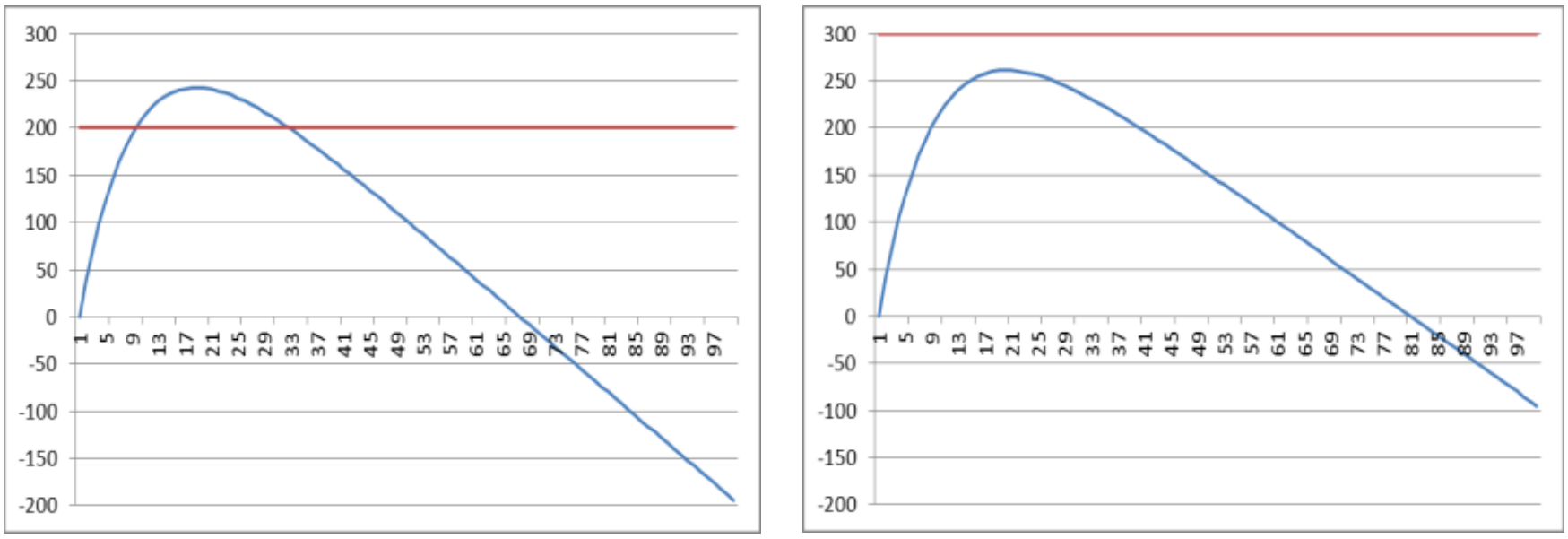

*a*) *b*)

*Fig. 17. The AE's expected total gains in Example 9.1 for: a) $c = 2$, b) $c = 1$ (the horizontal axis is the training time $T$)*

An analogous model can also be built for nonzero initial conditions for $\{q_j\}$, yielding the dependence of the optimal solution on the AE's initial experience.

**Model E6 (a deterministic model with a single subject).** Suppose that under the conditions of Model E1 there is a single UF state ($K = 1$), realized with probability one, and the mastering probability $w(q, t) \in [0; 1]$ does not depend on the history explicitly. By analogy with expression (9.1), omitting the index corresponding to the number of the UF state, we obtain: $\Theta(q(t), t) = w(q(t), t)$. From expression (8.5) we obtain the difference equation

$$q(t + 1) = w(q(t), t) + (1 - w(q(t), t))\, q(t),$$

to which, in accordance with (8.10), corresponds the differential equation

(9.22) $\dot{q}(t) = w(q, t)\,(1 - q)$.

The family of differential equations (9.22) with initial condition $q(0) \in [0; 1]$ and with a parameter – a Lipschitz function $w(\cdot, \; \cdot) \in [0; 1]$ – has the following properties:

– the solution of equation (9.22) exists and is unique;

– the experience curve $q(t)$ is strictly monotonically increasing and $\forall t \geq 0 \;\; \dot{q}(t) \leq 1$, i.e., its growth rate is bounded;

– the experience curve $q(t)$ is *decelerating-asymptotic*, i.e.,

$$\lim_{t \to +\infty} q(t) = 1, \quad \lim_{t \to +\infty} \dot{q}(t) = 0.$$

If the possibility of forgetting is allowed, we obtain by analogy the family of the following differential equations with initial condition $q(0) \in [0; 1]$ and with two parameters – Lipschitz functions $w(\cdot,\cdot) \in [0; 1]$ and $u(\cdot,\cdot) \in [0; 1]$:

(9.23) $\dot{q}(t) = w(q, t) \, (1 - q) - u(q, t) \, q.$

Let us study the differential equation (9.23). In particular, we characterize its family of solutions and answer the question: for which functions of time $q(t) \in [0; 1]$ can Lipschitz functions $w(\cdot,\cdot) \in [0; 1]$ and $u(\cdot,\cdot) \in [0; 1]$ be chosen so that $q: [0, +\infty) \to [0; 1]$ is a solution of (9.23)?

Proposition 2[7]. For a continuously differentiable function $q: [0, +\infty) \to [0; 1]$, such that the function $\dot{q}$ is Lipschitz, to be a solution of (9.23) for some Lipschitz functions $w(\cdot,\cdot) \in [0; 1]$ and $u(\cdot,\cdot) \in [0; 1]$, it is necessary and sufficient that the relations

(9.24) $\forall \, t \geq 0 \quad -q(t) \leq \dot{q}(t) \leq 1 - q(t).$

hold. Proof of Proposition 2. Conditions (9.24) follow from the condition $q(t) \in [0; 1]$ and the constraints on the values of the functions $w(\cdot,\cdot)$ and $u(\cdot,\cdot)$. Conversely, let the function $q(t)$, satisfying the conditions of the proposition, be a solution of (9.23). Set

(9.25) $w(t) := \dot{q}(t) + q(t), \;\; u(t) := 1 - \dot{q}(t) - q(t), \, t \geq 0.$

We have:

$$w(t)(1 - q(t)) - u(t)q(t) \equiv$$

$$(\dot{q}(t) + q(t))(1 - q(t)) - (1 - \dot{q}(t) - q(t))q(t) \equiv \dot{q}(t).$$

Moreover, it follows from relation (9.25) that $w(t) \in [0,1]$ and $u(t) \in [0,1]$ for all $t \geq 0$. •

## 9.2. Models of Collective and Societal Experience

[7] *This proposition is due to Prof. S.E. Zhukovskiy.*

**Model E7 (the mastering of societal experience** – see arrow 1 in Fig. 15). A subject's mastering of societal experience can be described by the above general model of experience formation (see Chapter 8) with the following modification. Suppose there is no forgetting. Conventionally, one may assume that “societal experience” contains all the necessary information about the optimal actions under any UF values and “controls” the training of the subject, to whom the UF states are presented sequentially (say, in the order of their numbering), each state being repeated until the probability that the corresponding component of experience has been formed (see also expression (9.3))

$$q_k^1(t) = 1 - (1 - w_k)^t, \; t = 0, 1, 2, \ldots ,$$

reaches the required value $q^*$. The time required for this (the mean number of repetitions) equals

$$t_k^1(q^*) = \frac{\ln(1-q^*)}{\ln(1-w_k)}.$$

Consequently, to reach the required value $q^*$ for all $K$ possible UF values, the following time is needed: $t^1(q^*) = \sum_{k=1}^{K} \frac{\ln(1-q^*)}{\ln(1-w_k)}$. In the homogeneous case, $t^1(q^*) = \frac{\ln(1-q^*)^K}{\ln(1-w)}$.

**Model E8 (the formation of individual experience** – see arrow 2 in Fig. 15). In general, the formation of individual experience is described by all of Models E1–E6. Here we consider a special case: in the absence of forgetting, with a uniform probability distribution ($p_k = 1 / K$) of the realization of the various UF states, the formation of experience is described by the following expression (a special case of expressions (9.6)-(9.7))

$$L_t^2(W) = 1 - \frac{1}{K} \sum_{k=1}^{K} \left(1 - \frac{w_k}{K}\right)^t, \; t = 0, 1, 2, \ldots .$$

In the homogeneous case, $L_t^2 = 1 - \left(1 - \frac{w}{K}\right)^t$. Consequently, reaching the required value $q^*$ takes time $t^2(q^*) = \frac{\ln(1-q^*)}{\ln(1-\frac{w}{K})}$.

Proposition 3. The ratio $\frac{t^2(q^*)}{t^1(q^*)} = \frac{\ln(1-w)}{\ln(1-\frac{w}{K})^K} \geq 1$, characterizing the relative effectiveness of mastering societal experience as compared with forming individual experience, does not depend on $q^*$ and is monotone in $w$ and $K$.

**Model E9 (the mastering of collective experience** – see arrow 3 in Fig. 15). The joint activity of subjects within collectives (a special case of a collective being a *team* [215]) implies the possibility of the subjects exchanging the experience acquired in the course of activity.

Suppose there is no forgetting; the team includes $n$ AEs, for each of which, in each period of discrete time, some UF state (one and the same for all subjects) is realized in accordance with the distribution $P$; the subjects form the experience of activity in that state independently, within model (9.7), and then exchange all the information they have (that is, the formation of experience for some UF state by at least one member of the team suffices for the experience of activity in that state to be considered formed for all members of the team). The elements of the matrix $\boldsymbol{W} = ||w_{ik}||$ can be interpreted as the effectiveness of “learning from one's own and others' experience” for the various subjects under the various UF states.

Then the $k$-th UF state will remain unmastered by the $i$-th member of the team after $t$ periods with probability $(1 - p_k w_{ik})^t$, and the probability that it remains unmastered by every member of the team equals $\prod_{i=1}^{n}(1 - p_k w_{ik})^t$. We obtain the following expression for the experience curve of the team as a whole and of each of its members (the probability that no member of the team encounters a UF state new to the team):

(9.26) $L_t^3(P, \boldsymbol{W}) = 1 - \sum_{k=1}^{K} p_k \prod_{i=1}^{n}(1 - p_k w_{ik})^t$, $t = 0, 1, 2, \ldots$ .

In the case of homogeneous AEs and a uniform probability distribution, expression (9.26) takes the form: $L_t^3 = 1 - \left(1 - \frac{w}{K}\right)^{n\,t}$. Reaching the required value $q^*$ takes time $t^3(y^*) = \frac{\ln(1-q^*)}{n \ln(1-\frac{w}{K})}$. We have found that $t^3(q^*) = \frac{1}{n} t^2(q^*)$.

<u>Proposition 4.</u> A full exchange of experience among the subjects shortens the time of individual experience formation by a factor equal to the number of AEs participating in the exchange.

This conclusion holds under a constant mastering probability $w$. A decreasing dependence of the mastering probability $w(n)$ on the number of interacting subjects appears more realistic. Also promising is the consideration of models with coefficients $w_{ij}$ that depend not on the UF states but on the pairs of AEs – the one receiving ($i$) and the one transmitting ($j$) the experience.

**Model E10 (the formation of collective experience** – see arrow 4 in Fig. 15). Suppose that for $n$ subjects, in each period of discrete time, some UF state (one for all subjects) is realized in accordance with the distribution $P$. We assume that forgetting is present and reflect it by the matrix $\boldsymbol{U} = ||u_{ik}||$. Let us introduce the intermediate notation $\pi_{ikt}$ – the probability that the $k$-th UF state will be mastered by the $i$-th member of the team after $t$ periods.

According to expression (9.6) $\pi_{ikt} = \frac{w_{ik}}{w_{ik}+u_{ik}}(1 - (1 - p_k(w_{ik} + u_{ik}))^t)$, whence we find that the $k$-th UF state remains unmastered by the $i$-th member of the team after $t$ periods with probability

$$1 - \pi_{ikt} = 1 - \frac{w_{ik}}{w_{ik} + u_{ik}}(1 - (1 - p_k(w_{ik} + u_{ik}))^t) =$$

$$= \frac{u_{ik}}{w_{ik} + u_{ik}} + \frac{w_{ik}}{w_{ik} + u_{ik}}(1 - p_k(w_{ik} + u_{ik}))^t.$$

Then the probability that it remains unmastered by every member of the team equals

$$\prod_{i=1}^{n}(1 - \pi_{ikt}) = \prod_{i=1}^{n}\left(\frac{u_{ik}}{w_{ik}+u_{ik}} + \frac{w_{ik}}{w_{ik}+u_{ik}}(1 - p_k(w_{ik} + u_{ik}))^t\right).$$

We obtain the following expression for the experience curve – the expectation of the probability that, for the next UF state realized in period $t + 1$, the experience will have been formed by at least one subject (see expression (8.7)):

(9.27) $$L_{\max}(P, \boldsymbol{W}, U, t) = 1 - \sum_{k=1}^{K} p_k \prod_{i=1}^{n}\left(\frac{u_{ik}}{w_{ik}+u_{ik}} + \frac{w_{ik}}{w_{ik}+u_{ik}}(1 - p_k(w_{ik} + u_{ik}))^t\right), \quad t = 0, 1, 2, \ldots .$$

As noted above, the value of the group/collective experience criterion can be taken to be either the probability $L_{\max}(t)$ that <u>at least one</u> of the AEs will be presented with a UF state it has already encountered, successfully mastered, and not forgotten – see expression (9.27) – or the probability $L_{\min}(t)$ that <u>each</u> of the AEs will be presented with a UF state it has already encountered, successfully mastered, and not forgotten (see expression (8.8)):

(9.28) $$L_{\min}(P, \boldsymbol{W}, U, t) = \sum_{k=1}^{K} p_k \prod_{i=1}^{n}\left(\frac{w_{ik}}{w_{ik}+u_{ik}}(1 - (1 - p_k(w_{ik} + u_{ik}))^t)\right), \quad t = 0, 1, 2, \ldots .$$

Substantively, the formation of societal/collective experience differs from the formation of individual experience in that, for ways of acting effectively under a given UF state to be “consolidated,” a multitude of subjects must encounter that state repeatedly – which within the model can be reflected, among other things, by a low mastering probability (see Model E12 below).

For the homogeneous case of identical AEs ($u_{ik} = 0$, $w_{ik} = w$) and a uniform probability distribution, assuming that the mastering probability is below one and that there is no forgetting, expressions (9.27) and (9.28) take, respectively, the form (see also expression (9.26)):

$$L_{\max}(n, w, t) = 1 - \left(1 - \frac{w}{K}\right)^{nt}, \; t = 0, 1, 2, \ldots ,$$

$$L_{\min}(n, w, t) = (1 - \left(1 - \frac{w}{K}\right)^{t})^{n}, \; t = 0, 1, 2, \ldots .$$

From the results of Model E8 we obtain the expression for the experience curve of a single AE with a unit mastering probability for all UF states and no forgetting (see also expression (9.3)):

$$L_t^2(w = 1) = 1 - \left(1 - \frac{1}{K}\right)^{t}, \; t = 0, 1, 2, \ldots .$$

From the condition $L_{\max}(n, w, t) = L_t^2$, after simple transformations, we obtain the validity of the following proposition.

Proposition 5. In the absence of forgetting, for $w(n) = K - K\,(1 - \frac{1}{K})^{\frac{1}{n}}$, the formation of collective experience with mastering probability $w(n)$ is equivalent to the formation of individual experience by an AE with a unit mastering probability.

An alternative formulation of Proposition 5: in the absence of forgetting, for

$$n(w) = \frac{\ln(1 - \frac{1}{K})}{\ln(1 - \frac{w}{K})}$$

the formation of individual experience by an AE with a unit mastering probability is equivalent to the formation of experience by a collective of $n(w)$ AEs with the same mastering probability $w$.

**Model E11 (a deterministic model with several interacting subjects**).

Suppose there is a single UF state ($K = 1$), realized with probability one, and the mastering and forgetting probabilities do not depend explicitly on the history (see also Model E6). Then from expression (8.5) we obtain the system of difference equations:

(9.29) $q_i(t + 1) = W_i(\boldsymbol{q}(t), t) + [1 - W_i(\boldsymbol{q}(t), t) - U_i(\boldsymbol{q}(t), t)]\, q_i(t)$,

to which corresponds the system of differential equations

$$\dot{q}_i(t) = w_i(\boldsymbol{q}, t)\,(1 - q_i) - u_i(\boldsymbol{q}, t)\, q_i, \; i = \overline{1, n},$$

with initial condition $y(0) \in [0; 1)^n$ and with two parameters – Lipschitz vector functions $\boldsymbol{w}: [0; 1]^n \times \Re_+^1 \to [0; 1]^n$ and $\boldsymbol{u}: [0; 1]^n \times \Re_+^1 \to [0; 1]^n$.

The difference equation (9.29) has a quite specific structure (with given constraints on the values of the functions in the right-hand side), so it is not possible to write directly in its terms, for example, the *linear models* (see the survey in Section 3.2 of the book [80], and also [75]):

(9.30) $\Delta q_i(t+1) = \sum_{j \in M_i(t)} a_{ij}(q_j(t) - q_i(t))$,

where $\sum_{j \in M_i(t)} a_{ij} \leq 1$, or the *threshold-behavior models* [60]:

(9.31) $q_i(t+1) = I\left(\frac{1}{|M_i(t)|}\sum_{j \in M_i(t)} q_j(t) \geq \delta_i(t)\right)$,

where $M_i(t) \in 2^N$ is the set of “*neighbors*” of the $i$-th AE in period $t$, and $\delta_i(t) \in [0;\ 1]$ is its “*threshold*.”

We therefore proceed as follows: the influence of the other AEs is applied to the mastering probability rather than directly to the state of the given AE (its state being the expected value of the experience q). Suppose the mastering probability can be represented as the sum of two functions

(9.32) $W_i(\boldsymbol{q}(t), t) = d_i(q_i) + D_i(q_{-i})$, $i = \overline{1,n}$,

each taking values from zero to one, but with their sum not exceeding one, where $q_{-i} = (q_1, \ldots, q_{i-1}, q_{i+1}, \ldots, q_n)$ is the environment of the $i$-th AE.

Substantively interpretable examples of such dependences are the “linear model” ($L$ – linear; cf. (9.30))

(9.33) $W^L{}_i(\boldsymbol{q}(t)) = \alpha_i + \beta_i \sum_{j \in M_i(t)} a_{ij} q_j(t)$,

or the “threshold model” ($T$ – threshold; cf. (9.31))

(9.34) $W^T{}_i(\boldsymbol{q}(t)) = \alpha_i + \beta_i\, I\left(\frac{1}{|M_i(t)|}\sum_{j \in N_i(t)} q_j(t) \geq \delta_i(t)\right)$,

with constants $\alpha_i + \beta_i \leq 1,\ i = \overline{1,n}$.

The first summand in the right-hand sides of expressions (9.32), (9.33), and (9.34) can be interpreted as reflecting *explicitly transmitted* experience (passed directly to the subject and mastered by it) – see Chapter 8 – and the second summand as *implicitly transmitted* experience (received and mastered by the subject indirectly, through interaction with other subjects).

“*Natural selection*” (competition) can be accounted for in this class of models by assuming, for example, that $W_i(\boldsymbol{q}(t), t) \rightarrow 0$ as $q_i(t) \ll \frac{1}{|M_i(t)|}\sum_{j \in M_i(t)} q_j(t)$.

Example 9.2. Suppose there are two AEs with the same stationary forgetting probability $u$ and with mastering probabilities $W_i(\boldsymbol{q}(t), t) = \gamma_i \frac{q_i(t)}{q_i(t) + q_{3-i}(t)}$, $i = \overline{1,2}$. Substantively, the AEs compete for a quantity of resource that is constant in each period and is distributed between them in proportion to their experience. The mastering probability in each period is proportional to the amount of resource received in the previous period, and the proportionality coefficient $\gamma_i$ can be interpreted as reflecting the AE's individual learning abilities.

Suppose the AEs differ in their initial experience values: $q_1(0) = 0.1$, $q_2(0) = 0.2$ (the first AE corresponds to the solid curve in Fig. 18, the second to the dashed one), but the first AE, though starting from worse “initial conditions,” is the more capable: $\gamma_1 = 0.2;\ \gamma_2 = 0.1$.

In the absence of forgetting, both AEs learn successfully and, over a sufficiently long time horizon, split the resource in half (see Fig. 18a). In the presence of forgetting ($u = 0.2$), the first AE wins the competition and, over a sufficiently long time horizon, receives the entire resource (see Fig. 18b).

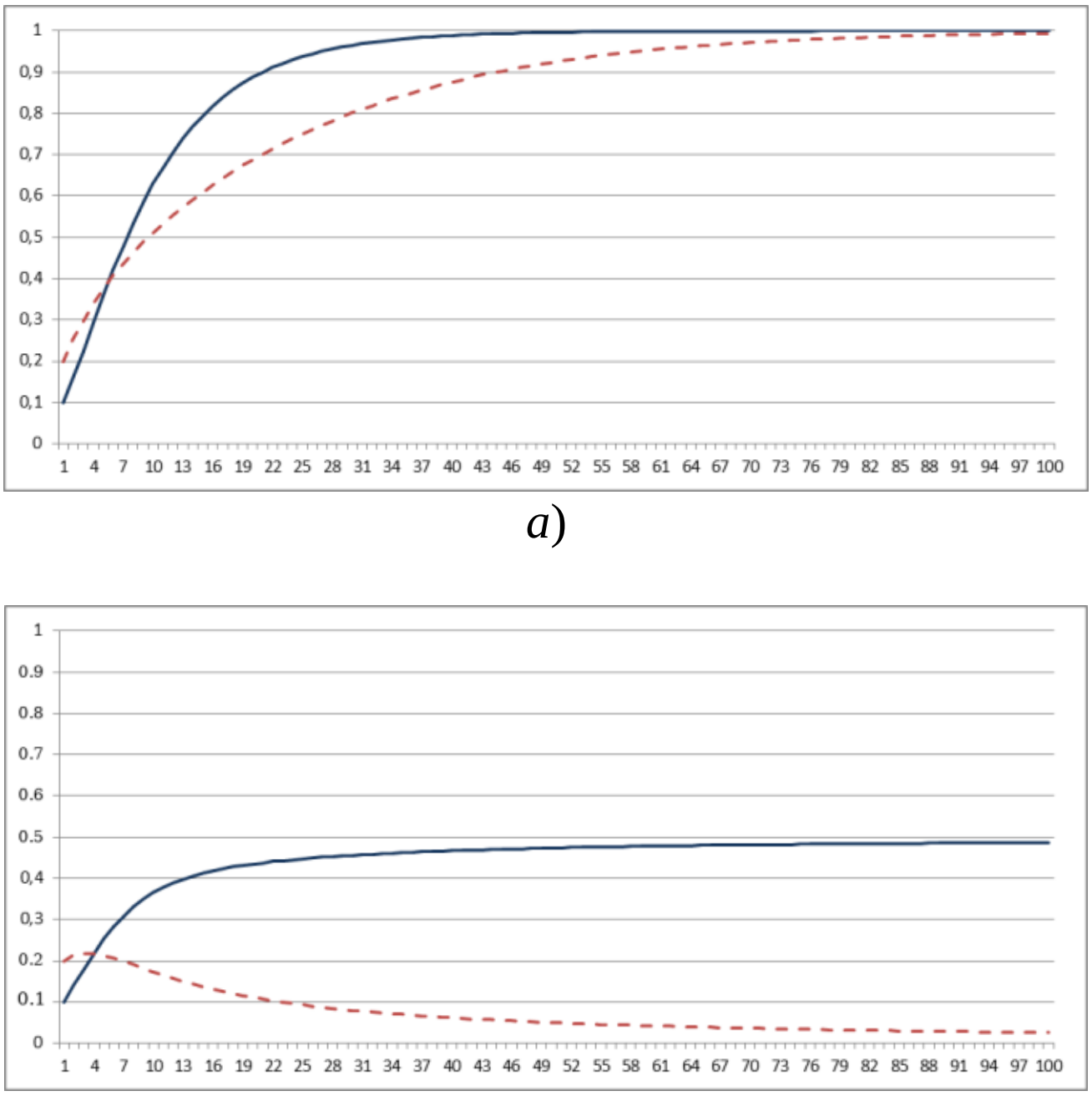

*b*)

*Fig. 18. The dynamics of the AEs' experience in Example 9.2 for:*
*a) $u = 0$, b) $u = 0.2$ (the horizontal axis is time)*

**Model E12 (the formation of societal experience** – see arrow 4 in Fig. 15). In Model E10 it was assumed that for collective experience to be formed it suffices that the experience be formed by at least one member of the collective. In the present model we shall assume that for societal experience to be formed, the experience must be formed by all its members.

Under this approach the experience criterion is multiplicative over subsets: under the conditions of Model E10, for the homogeneous case of identical AEs and a uniform probability distribution, if the society consists of two subsets $N = N_1 \cup N_2,\; N_1 \cap N_2 = \emptyset,\; |N_1| = n_1,\; |N_2| = n_2$, then

$$L_{\min}(n, w, t) = L_{\min}(n_1, w, t)\, L_{\min}(n_2, w, t).$$

From the expressions $L_{\max}(n, w, t) = 1 - \left(1 - \frac{w}{K}\right)^{nt}$ and $L_{\min}(n, w, t) = (1 - \left(1 - \frac{w}{K}\right)^{t})^{n}$, $t = 0, 1, 2, \ldots$ , one can estimate the behavior of the expected time needed to reach a given level $q^*$ of collective experience as a function of the number of AEs:

(9.35) $t(n, q^*) \sim \frac{\ln(1-(q^*)^{1/n})}{\ln(1-\frac{w}{K})}$.

It can be seen that the time (9.35) grows rather slowly with the number of AEs (approximately linearly in the logarithm of the number of AEs). But since collective experience grows linearly in the number of AEs, we find that the following proposition holds.

Proposition 6. Societal experience is formed approximately $n \ln(n)$ times more slowly than collective experience.

From the condition $L_{\min}(n, w, t) = L_t^2$, after simple transformations, we obtain the validity of the following proposition.

Proposition 7. In the absence of forgetting, for $w(n, t) = K\left\{1 - [1 - (1 - \left(1 - \frac{1}{K}\right)^{t})^{n}]^{\frac{1}{t}}\right\}$, the formation of societal experience with a unit mastering probability is equivalent to the formation of individual experience by a single AE with mastering probability $w(n, t)$.

By virtue of Proposition 7, societal experience can be regarded as the experience of a single integral virtual collective subject.

**Brief conclusions.** This chapter has shown that the classical exponential learning curve follows as a direct consequence of the general model of experience formation under a uniform probability distribution of the states of the uncertainty factor and stationary mastering and forgetting probabilities, so that it need not be postulated. In the presence of forgetting, the learning curve remains decelerating-asymptotic, but its asymptote becomes strictly less than one and is determined by the ratio of the mastering and forgetting probabili-ties; the “physiological limit” of learning, introduced in the models of Chapters 3–6 as an external parameter, thereby receives a constructive explanation.

For collective and societal experience, a number of propositions have been obtained that admit a transparent substantive interpretation. A full exchange of experience among subjects shortens the time of individual experience formation by a factor equal to the number of subjects participating in the exchange (Proposition 4). The formation of collective experience, for which mastering by at least one member of the collective suffices, is equivalent to individual learning with an increased mastering probability (Proposition 5). Societal experience, which requires mastering by all members of the collective, is formed approximately $n \ln n$ times more slowly than collective experience (Proposition 6) and can nevertheless be regarded as the experience of a single integral virtual subject (Proposition 7). Thus collective and societal learning are described in the same terms as individual learning, differing only in parameter values.

The models considered remain, however, within the assumption of a uniform occurrence distribution of situations and of the stationarity of all parameters. Abandoning the first of these assumptions generates power-law learning curves (Chapters 11 and 12); abandoning the second, logistic curves, curves with plateaus and with forgetting (Chapter 10), and the models of fatigue and rest (Chapter 15).

# CHAPTER 10. LEARNING CURVES IN MODELS OF TECHNOLOGIES

In this chapter, based on [40, 45, 46], the general model of experience formation is applied to describing the development and mastering of *technologies* of complex activity. This transition is substantively natural: a technology is the operational reflection of experience tested by practice, so its creation and mastering are learning processes, and the level of development of the technology is the subject's learning level.

The chapter moves from description to control. Section 10.1 studies the integration of the particular components of a technology – conjunctive, disjunctive, sequential, and parallel with information exchange – and introduces the model of “learning to learn,” in which the mastering intensity is itself described by some learning curve. Sections 10.2 and 10.3 show that different forms of this dependence yield the logistic and hyperbolic learning curves, as well as “complex” curves – with an intermediate plateau and with forgetting; thus the entire set of textbook curves of learning theory turns out to be generated by a single model of self-learning. Section 10.4 studies the entropy of the learning process.

Sections 10.5–10.7 are devoted to control problems. Technology networks are considered, along with the allocation of resources among their nodes under sequential and parallel technology development; the problem of the moment of transition from developing a technology to its productive use is posed and solved; finally, the problem of choosing an optimal set of *standard solutions* – a partition of the set of possible states of the external environment into a finite number of situations the subject distinguishes – is studied.

## 10.1. Models of the Integration of Technology Components

Let us analyze the properties of the processes of *integration* of the particular *components of a technology*, each described within the basic model:

A) sequential,

B) parallel conjunctive,

C) parallel disjunctive,

D) parallel with full information exchange,

E) “learning to learn.”

To this end, consider the process of managing several components of a technology with the corresponding combining of results. The states of the particular processes form Markov chains (and possess the properties considered above). The behavior of the complex process is then also a Markov chain on the set of states equal to the product of the state sets of the particular processes.

Analogously to what was done above, we introduce an $\widetilde{K}$-dimensional process (where $\widetilde{K} = \sum_{m=1}^{M} K^m$) $\tilde{x}_t = (x_{1t}, x_{2t}, \ldots, x_{kt}, \ldots, x_{Kt})$, each element of which, $x_{kt}$, takes the values 0 or 1 and reflects the fact of checking the corresponding state of the external environment, as well as a process $\tilde{y}_t$ reflecting the number of the state of the process $\tilde{x}_t$. Both processes $\tilde{x}_t$ and $\tilde{y}_t$ are Markov chains; the transition probability matrix $\tilde{y}_t$ is (upper) triangular; and for $\tilde{y}_t$ the proposition on the asymptotic behavior of the probability distribution of states and the proposition on the mean time to reach a given learning level hold [40].

**A.** If the goal of the complex process is to create all the particular components of the technology (the conjunction of all $M$ particular components), then the level $L_t^{1 \ldots M}$ of learning – of the development of the complex technology – equals the probability that at the next trial no as-yet-unchecked state of the external environment is obtained in any of the particular processes; that is, it equals the product of the development levels of the particular technologies. And this probability, in turn, equals the product of the probabilities $L_t^m$ of all the particular components of the technology; that is: $L_t^{1 \ldots M} = \prod_{m=1}^{M} L_t^m$ and

$$(10.1)\ E[L_t^{1 \ldots M}] = \prod_{m=1}^{M} E[L_t^m] = \prod_{m=1}^{M} [1 - \sum_{k=1}^{K} p_k^m (1 - p_k^m)^t].$$

The formula for the mean time to reach the required learning level for one component is easily extended to the case of $M$ elements:

$$(10.2)\ \overline{t}_{\mathrm{A,rch}} = \sum_{t=0}^{\infty} \Pr(t_{\mathrm{A,rch}} > t) = \sum_{t=0}^{\infty} \Pr\left(\max_{m}\{t_{m\mathrm{rch}}\} > t\right) =$$

$$= \sum_{t=0}^{\infty} \left(1 - \prod_{m=1}^{M} (1 - e_0 \Pi_m^t r_m)\right).$$

If the characteristics of the processes of developing the technology components are identical, then

$$\overline{t}_{\mathrm{A,rch}} = \sum_{t=0}^{\infty} (1 - (1 - e_0 \Pi^t r)^M) =$$

$$\sum_{t=0}^{\infty} \left(\sum_{m=1}^{M} C_M^m (-1)^{m-1} (e_0 \Pi^t r)^m\right) = M \sum_{t=0}^{\infty} e_0 \Pi^t r +$$

$$\sum_{t=0}^{\infty} \left(\sum_{m=2}^{M-1} C_M^m (-1)^{m-1} (e_0 \Pi^t r)^m\right) + (-1)^{M-1} \sum_{t=0}^{\infty} (e_0 \Pi^t r)^M.$$

Considering the sequence of quantities $\overline{t}_{\text{A,rch}}$ for various increasing $M$, it is easy to obtain expressions for the first differences $\Delta \overline{t}_M = \sum_{t=0}^{\infty} e_0 \Pi^t r (1 - e_0 \Pi^t r)^{M-1}$ and the second differences $\Delta^2 \overline{t}_M = -\sum_{t=0}^{\infty} (e_0 \Pi^t r)^2 (1 - e_0 \Pi^t r)^{M-2}$. It is seen from these that $\overline{t}_{\text{A,rch}}$ grows as $M$ increases, but the growth rate in $M$ decreases. The first differences are also bounded above and below:

$$\overline{t}_{\text{rch}} - \sum_{t=0}^{\infty} (e_0 \Pi^t r)^2 = \sum_{t=0}^{\infty} e_0 \Pi^t r (1 - e_0 \Pi^t r) \leq \Delta \overline{t}_M <$$

$$< \sum_{t=0}^{\infty} e_0 \Pi^t r = \overline{t}_{\text{rch}}.$$

**B.** If all the particular processes are realized independently and in parallel, and the goal of the complex process is to create at least one of the particular components (the disjunction of $M$ particular components), then the share of “undevelopedness” of the complex technology equals the share of unchecked states of the “complex” external environment; accordingly, $1 - L_t^{1 \ldots M} = \prod_{m=1}^{M} (1 - L_t^m)$ and

$$(10.3) \quad E[L_t^{1 \ldots M}] = 1 - \prod_{m=1}^{M} \left[ \sum_{k=1}^{K} p_k^m (1 - p_k^m)^t \right].$$

The mean time to reach the required learning level for $M$ elements in this case is:

$$(10.4) \quad \overline{t}_{\text{B,rch}} = \sum_{t=0}^{\infty} \Pr\left( t_{\text{B,rch}} > t \right) = \sum_{t=0}^{\infty} \Pr\left( \min_m \{ t_{m\text{rch}} \} > t \right) =$$

$$= \sum_{t=0}^{\infty} \left( \prod_{m=1}^{M} e_0 \Pi_m^t r_m \right).$$

If the characteristics of the particular processes are identical, then

$$\overline{t}_{\text{B,rch}} = \sum_{t=0}^{\infty} \left( \prod_{m=1}^{M} e_0 \Pi_m^t r_m \right) = \sum_{t=0}^{\infty} (e_0 \Pi^t r)^M.$$

For cases A and B of the parallel realization of several identical particular processes we obtain the following relations:

$$\overline{t}_{\text{A,rch}} = M \overline{t}_{\text{rch}} + \sum_{t=0}^{\infty} \left( \sum_{m=2}^{M-1} C_M^m (-1)^{m-1} (e_0 \Pi^t r)^m \right) +$$

$$+ (-1)^{M-1} \overline{t}_{\text{B,rch}},$$

where $\overline{t}_{\text{rch}}$ is the mean completion time of a particular process, $\overline{t}_{\text{A,rch}}$ is the mean time to complete the development of all $M$ particular processes, and $\overline{t}_{\text{B,rch}}$ is the mean time to complete at least one of the $M$ particular processes. We also obtain the estimates:

$$M \overline{t}_{\text{rch}} - (M - 1) \overline{t}_{\text{B,rch}} \leq \overline{t}_{\text{A,rch}} < M \overline{t}_{\text{rch}}.$$

Note that for cases A and B of the parallel realization of two identical particular processes, $\overline{t}_{\mathrm{A,rch}} = 2\overline{t}_{\mathrm{rch}} - \overline{t}_{\mathrm{B,rch}}$; that is, the mean times are related as $\overline{t}_{\mathrm{rch}} = (\overline{t}_{\mathrm{A,rch}} + \overline{t}_{\mathrm{B,rch}})/2$.

**C.** Suppose two components of a technology are carried out sequentially, the second beginning immediately after the completion of the first. This case is described by two independent Markov chains, the second chain starting from a known state at the moment when the state of the first reaches a given region. The probability distribution of the completion time of the creation of such a complex technology (consisting of two elements, where the creation of the second can begin only after the completion of the first) – the time for the second chain to reach the given region – equals the convolution of the time distributions of the two chains. Using this regularity, one can compute the “integral” learning curve and obtain the mean development time as the sum of the mean development times of the particular technologies.

**D.** Suppose the creation of one component of a technology is carried out in parallel and independently within several ($M$) processes with full information exchange. Then $M$ independent checks are performed per period of time, so in this case

(10.5) $E[L_t^{1||M}] = 1 - \sum_{k=1}^{K} p_k (1 - p_k)^{Mt}$.

In this case the mean time to reach the required learning level for $M$ elements equals:

(10.6) $\overline{t}_{\mathrm{rch}} = \sum_{t=0}^{\infty} \Pr(t_{\mathrm{rch}} > t) = \sum_{t=0}^{\infty} e_0 \Pi^{mt} r = e_0 (E - \Pi^m)^{-1} r$.

It is not difficult to show that analogous propositions hold for all the cases of learning curves – (10.1), (10.3), and (10.5).

**E.** “**Learning to learn**.” Consider the process of mastering a technology simultaneously with its very creation – that is, when the intensity of the process of checking the states of the external environment changes according to some other learning curve.

Let the process $L_t = \sum_{k=1}^{K} x_{kt} p_k$ characterize the development/mastering of a new technology, and let the process $\tilde{L}_t = \sum_{j=1}^{J} x_{jt} q_j$ describe the management of the technology of creating this new technology (“*learning to learn*”). We shall consider the processes $L_t$ and $\tilde{L}_t$ statistically independent of each other.

That is, at each moment of time $t$ the checking of the states of the external environment is performed with probability $\tilde{L}_t$, while with probability $1 - \tilde{L}_t$ the moment $t$ turns out to be “missed” for the creation of the technology: the state is not tested and the processes $x_{kt}$ do not change state:

$$E[x_{kt+1}|x_{kt}] = \begin{cases} x_{kt} \text{ with probability } 1 - \sum\limits_{j=1}^{J} \tilde{x}_{jt} \;\; q_j\,, \\ x_{kt} + (1 - x_{kt})p_k \text{with probability } \sum\limits_{j=1}^{J} \tilde{x}_{jt} \;\; q_j\,, \end{cases}$$

where the symbolic notation $E[\cdot\,|x_{kt}]$ denotes conditional expectations for known values of $x_{kt}$.

Then $E[x_{kt+1}|x_{kt}] = x_{kt} + \Gamma_t p_k(1 - x_{kt})$, where $\Gamma_t = E\left[\sum_{j=1}^{J} q_j x_{jt}\right] =$

$= 1 - \sum_{j=1}^{J} q_j(1 - q_j)^t$.

Passing from conditional expectations to unconditional ones, we obtain a difference equation allowing $E[x_{kt}]$ to be computed successively for all $t \geq 0$

(10.7) $E[x_{kt+1}] = E[x_{kt}] + \Gamma_t \; p_k \; (1 - E[x_{kt}])$.

Denote by $\Psi_t = 1 - E[x_{kt}]$ (or $E[x_{kt}] = 1 - \Psi_t$); then, with the notation introduced,

$$E[x_{kt+1}] = 1 - \Psi_{t+1} = \Psi_t \Gamma_t p_k + 1 - \Psi_t, \;\; \Psi_{t+1} = \Psi_t(1 - \Gamma_t p_k).$$

Since $\Psi_0 = 1$, we obtain $\Psi_t = \prod_{\tau=0}^{t-1}(1 - \Gamma_\tau p_k)$, and as a result:

$$E[x_{kt}] = 1 - \prod_{\tau=0}^{t-1}(1 - \Gamma_\tau p_k) =$$

$$= 1 - \prod\nolimits_{\tau=0}^{t-1} \left(1 - p_k + p_k \sum\nolimits_{j=1}^{J} q_j(1 - q_j)^\tau\right).$$

The resulting learning curve is then:

(10.8) $E[L_t] = \sum_{k=1}^{K} p_k E[x_{kt}] = \sum_{k=1}^{K} p_k \left(1 - \prod_{\tau=0}^{t-1}(1 - \Gamma_\tau p_k)\right) =$

$$= 1 - \sum\nolimits_{k=1}^{K} p_k \prod\nolimits_{\tau=0}^{t-1} \left(1 - p_k + p_k \sum\nolimits_{j=1}^{J} q_j(1 - q_j)^\tau\right).$$

Let us examine expression (10.7). Computing the first differences $\Delta E[x_{kt}] = \Gamma_t p_k \Psi_t$, we note that for any values of $p_k$ we have $\Delta E[x_{kt}]|_{t=0} = 0$, since $\Gamma_0 = 0$, and also $\Delta E[x_{kt}] > 0$ for any $t > 0$. That is, $E[x_{kt}]$ grows for $t > 1$, which is intuitively obvious.

Let us compute and study the second differences:

(10.9) $\Delta^2 E[x_{kt}] = \Delta E[x_{kt+1}] - \Delta E[x_{kt}] =$

$$= \Gamma_{t+1} p_k (\Psi_t - \Psi_t \Gamma_t p_k) - \Gamma_t p_k \Psi_t = \Gamma_{t+1} p_k (1 - \Gamma_t p_k) \Psi_t - \Gamma_t p_k \Psi_t =$$

$$= p_k \Psi_t (\Gamma_{t+1} (1 - \Gamma_t p_k) - \Gamma_t).$$

First of all, $\Delta^2 E[x_{kt}]|t = 0 = p_k \Gamma_1 > 0$ holds. However, $\Gamma_t$ grows monotonically from 0, approaching 1 asymptotically as $t \to \infty$. Then $\Delta^2 E[x_{kt}]|t \to \infty = -p_k^2 \Psi_t < 0$ and $\Delta^2 E[x_{kt}]|t \to \infty \to 0 -$.

Since the learning curve $E[L_t] = \sum_{k=1}^{K} p_k E[x_{kt}]$ is a linear combination of the processes $E[x_{kt}]$ with strictly positive coefficients, the statements formulated for $E[x_{kt}]$ hold for the first and second differences of the learning curve. Namely:

1. $E[L_t]|_{t=0} = 0$;

2. $\Delta E[L_t]|_{t=0} = 0$ and $\Delta E[L_t] > 0$ for all $t > 0$; that is, the learning curve grows in $t$ from zero, approaching one asymptotically;

3. $\Delta^2 E[L_t]|_{t=0} > 0$, $\Delta^2 E[L_t]|_{t \to \infty} < 0$ and $\Delta^2 E[L_t]|_{t \to \infty} \to 0 -$; that is, for $t$ smaller than some value (the *inflection point*) the learning curve is strictly convex, and for larger $t$ it is strictly concave.

Consider an example of “learning to learn.” Suppose there are uniform probability distributions of the possible states of the external environment $P = \left\{ p_k = 1/K;\ k = \overline{1,\ K} \right\}$, and $Q = \left\{ q_j = 1/J;\ j = \overline{1,\ J} \right\}$. Then, denoting $\eta = J^{-1}$, we obtain:

$$G_t = E\left[ \sum_{j=1}^{J} q_j x_{jt} \right] = 1 - \sum_{j=1}^{J} J^{-1} (1 - J^{-1})^t =$$

$$= 1 - (1 - J^{-1})^t = 1 - (1 - \eta)^t.$$

The corresponding learning curve has the form:

(10.10) $E[L_t] = 1 - \prod_{\tau=0}^{t-1} (1 - \delta(1 - (1 - \eta)^\tau)).$

Using expression (18.3) for the second differences, one can obtain an estimate of the inflection point $\hat{t}$ of the learning curve (18.4) for “complex” technologies (those with $K \gg 1$, $J \gg 1$ and $K < J$):

$$\hat{t} \approx \sqrt{KJ + 0.25K^2} - 0.5K.$$

Let us write (10.10) in the form

$$E[L_t] = 1 - \exp\left[ \sum_{\tau=0}^{k-1} \ln(1 - \delta \exp(-\varphi\tau)) \right],$$

where $\varphi = \ln(1 + \frac{1}{J-1})$.

$$E[L_t] = E[L_{t-1}] + \delta(1 - (1 - \eta)^{t-1}) \prod_{\tau=0}^{k-2} (1 - \delta(1 - (1 - \eta)^\tau)) =$$

$$= E[L_{t-1}] + (1 - E[L_{t-1}])\delta(1 - (1 - \eta)^{t-1}) = \beta_t + (1 - \beta_t) E[L_{t-1}],$$

where $\beta_t = \delta(1 - (1 - \eta)^{t-1}) = \delta(1 - \exp(-\varphi(t - 1))$. That is, the learning curve (10.10) is a “generalization” of the exponential learning curve in which the coefficients $\{\beta_t\}$ of the corresponding difference equation depend on the number of the time period.

Let us consider several special cases of learning to learn – namely, processes in which the probability of successfully developing the technology for each newly encountered state of nature is not identically equal to one and depends on the learning level already attained in the process itself rather than on the state of an analogous “external” process (see expression (10.8)). Moreover, this dependence can be either increasing (see the logistic learning curve model below) or decreasing (see the hyperbolic learning curve model below). The corresponding class of learning processes *will conventionally be called **self-learning***.

## 10.2. The Logistic and Hyperbolic Learning Curves

Consider a special case of “learning to learn”: in a rather large number of practical situations the intensity of the process of checking the states of the external environment is proportional to the learning level, $\Gamma_t = \mu \, E[L_t]$. Indeed, almost always in the testing of new equipment – aerospace or transport equipment, say – or in the commissioning of new production complexes, at the first stages the article or complex is tested under a limited set of operating modes (bench and ground tests, idling, etc.). As experience accumulates, the range of modes expands to the full set of all possible modes and environmental conditions upon the transition to regular use, which corresponds to the formal assumption that the “learning rate” is proportional to the level attained.

This situation corresponds to a special case of the self-learning model – when the process of developing the technology $\hat{L}_t$ “coincides” with the process of its mastering $L_t$.

Let us rewrite the difference equation (10.7) in a slightly modified form and analyze it:

(10.11) $\Delta E[x_{kt+1}] = \Gamma_t p_k (1 - E[x_{kt}])$.

If all states of the external environment are equiprobable ($p_k = \delta = 1 / K$), then from (10.11) there follows a difference equation for the learning level:

$$\delta \, \Delta E[x_{kt+1}] = \Gamma_t \delta^2 (1 - E[x_{kt}]) = \Gamma_t \delta^2 - \Gamma_t \delta (\delta E[x_{kt}]).$$

Summing these expressions over $k$, we obtain

(10.12) $\Delta E[L_{t+1}] = \Gamma_t K \, \delta^2 - \Gamma_t \, \delta \, E[L_t] = \Gamma_t \, \delta \, (1 - E[L_t])$.

In the case $\Gamma_t = \mu \, E[L_t]$, the difference equation for the learning level takes the form (an analogous result for the continuous-time model was obtained in [156]):

(10.13) $\Delta E[L_{t+1}] = \mu \, \delta \, E[L_t] \, (1 - E[L_t])$.

Equation (10.13) is the difference analogue of the differential equation $dx/dt = \beta \, x \, (1 - x)$, where $\beta = \mu \, \delta$, whose solution is the *logistic curve*, classical for learning theory (see the survey in [218]); in discrete form the logistic curve is:

(10.14) $E[L_t] = \frac{1}{1 + \left(\frac{1}{\lambda} - 1\right) \exp(-\beta \, t)}$,

It increases monotonically from $\lambda > 0$ (at $t = 0$) to 1 (as $t \to +\infty$).

Since the solutions of analogous difference and differential equations are, as a rule, functions of different forms, the *logistic curve* in discrete form (10.14) is not a solution of (10.13) in the general case. We therefore study the function (10.14) and find the conditions under which the function (10.14) correctly approximates the solution of equation (10.13).

To simplify the local derivations, let us introduce the compact notation $x_t = \frac{1}{1 + ba^t}$ for the function (10.14).

First, let us show that as the time increment (denote it $\Delta t$) decreases without bound, the difference equation describing (10.14) passes into a differential equation of the form $dx/dt = \beta \, x \, (1 - x)$.

Taking the notation $x_{t+\Delta t} = \frac{1}{1 + ba^{t+\Delta t}}$ into account, we transform this expression. For $\Delta t \to 0$ (in fact, for $\ln(a)\Delta t \ll 1$) the following transformations are correct:

$$x_{t+\Delta t} = \frac{1}{1 + ba^{t+\Delta t}} \approx \frac{1}{1 + ba^t(1 + \ln(a)\Delta t)} = \frac{1}{1 + ba^t + ba^t \ln(a)\Delta t} =$$

$$= \frac{1}{1 + ba^t} \; \frac{1}{1 + ba^t \, (1 + ba^t)^{-1} \ln(a)\Delta t} \approx$$

$$\approx \frac{1}{1 + ba^t} (1 - ba^t(1 + ba^t)^{-1} \ln(a)\Delta t) =$$

$$= \frac{1}{1 + ba^t} - \frac{ba^t}{(1 + ba^t)^2} \ln(a)\Delta t = x_t + x_t(1 - x_t)\ln(a)\Delta t.$$

That is, $x_{t+\Delta t} = x_t + x_t(1 - x_t)\ln(a)\Delta t$ under the condition $\ln(a)\Delta t \ll 1$.

Whence $\frac{x_{t+\Delta t} - x_t}{\Delta t} = \ln(a)x_t(1 - x_t)$ follows directly, which proves the required claim.

Obviously, for $\ln(a) << 1$ and $\Delta t = 1$ all the transformations remain correct, so the difference equation describing the logistic curve in discrete form (10.14) is approximated by an expression of the form (10.13).

By the intermediate notation introduced, $\ln(a) = \beta = \mu\,\delta = \mu / K$, so the condition $\ln(a) << 1$ corresponds to $\mu / K << 1$. Thus, for a “large” dimension $K$ of the set of environmental states, the logistic curve (10.14) is approximated by the difference equation (10.13).

The *logistic learning curve* (10.14) is a textbook curve of learning theory [218]. At the same time, for the learning-to-learn model under consideration it is a special case, corresponding to a uniform distribution of the states of nature and to the proportionality of the intensity of the environmental-state checking process to the attained learning level, for a “large” dimension of the set of environmental states.

In the case when the learning curve is logistic – see (10.14) – the mean run length has the form $N_t = \lambda(1 - \lambda)^{-1}\exp(\beta\, t)$ and is generated by the very compact difference equation $N_{t+1} = \exp(\beta)\, T_t$.

**The hyperbolic (power-law) learning curve** (see also Chapter 12). In another special case of self-learning, the intensity of the environmental-state checking process may decrease as the learning level grows: $\Gamma_t = \mu\,(1 - E[L_t])^a$, where $a > 0$. In practice this can occur, for example, under the limited cognitive (including limited short-term memory) and/or “computational” capabilities of the learning subject.

Analogously to the case of the logistic learning curve considered above, for equiprobable states of the external environment we obtain a difference equation for the learning level. Expression (10.12) holds in this case too; substituting $\Gamma_t = \mu\,(1 - E[L_t])^a$ into it, we obtain:

(10.15) $\Delta E[L_{t+1}] = \Gamma_t\,\delta\,(1 - E[L_t]) = \mu\,\delta\,(1 - E[L_t])^{1+a}$.

Equation (10.15) is the difference analogue of the differential equation $dx/dt = \beta\,(1 - x)^{1+a}$, where $\beta = \mu\ \delta$, whose solution is the *hyperbolic learning curve* as a function of continuous time, classical for learning theory (see the survey in [218] and the pioneering works [293, 294]).

In discrete form the hyperbolic curve is

(10.16) $E[L_t] = 1 - \frac{1}{(1 + a\beta\, t)^{1/a}}$.

It increases monotonically from zero (at $t = 0$) to 1 (as $t \to +\infty$).

As in the example with the logistic curve, introducing the compact notation $x_t = 1 - \frac{1}{(1 + a\beta\, t)^{1/a}}$, it is easy to carry out analogous derivations for $\beta << 1$ and $a\beta << 1$ and obtain as a result $x_{t+1} = x_t + \beta(1 - x_t)^{a+1}$.

The condition $\beta << 1$ is equivalent to $\mu \, \delta = \mu / K << 1$, so the hyperbolic curve is a solution of the difference equation (10.15) for a “large” dimension $K$ of the set of environmental states.

The mean run length in this case equals $N_t = (1 + a \, \beta \, t)^{1/a} - 1$.

The difference equation for the mean run length:

$$N_{t+1} = [(N_t + 1)^a + a \, \beta]^{1/a} - 1.$$

In particular, for $a = 1$ the equation has the form $N_{t+1} = N_t + \beta$.

Thus, the hyperbolic learning curve (10.16) (its difference analogue: $E[L_t] = E[L_{t-1}] + \beta \, (1 - E[L_{t-1}]^{1+a})$ is, for this model, a special case of “learning to learn,” corresponding to a uniform distribution of the states of nature and to a decrease of the intensity of the environmental-state checking process as the attained learning level grows.

**Self-learning**. Consider the self-learning model in continuous time – the differential equation for the learning level $z(t) \in [0; \, 1], \; t \geq 0$:

(10.17) $\dot{z}(t) = \gamma(1 - z)p(z)$.

Here $z(0) \in [0; 1)$, and the remaining assumptions about the model's parameters and functions are the same as above (see the corresponding formulation).

From the assumptions introduced it follows that:

a) the solution of equation (10.17) exists and is unique;

b) the dependence $z(t)$ is strictly monotonically increasing:

$$\forall t \geq 0 \;\; \dot{z}(t) \leq \gamma;$$

c) if $z(0) = 0$, then $\forall t \geq 0 \;\; z(t) \leq 1 - \exp(-\gamma A \, t)$ (see also the bounds in Chapter 14);

d) the dependence $z(t)$ is decelerating-asymptotic, i.e.,

$$\lim_{t \to +\infty} z(t) = 1, \;\; \lim_{t \to +\infty} \dot{z}(t) = 0.$$

By varying $\tilde{p}(z)$, one can obtain various self-learning curves. Special cases include many of the classes of learning curves considered above, namely:

1) The *exponential curve* (the “degenerate case” – there is no self-learning: $\tilde{p}(z) \equiv 1$, ordinary learning takes place):

$$\lambda = 0; \; \dot{z}(t) = \gamma \, (1 - z); \; z(t) = 1 - \exp(-\gamma \, t).$$

2) The *logistic curve*:

$$\tilde{p}(z) = z, \; \lambda > 0; \; \dot{z}(t) = \gamma \, z(1 - z); \; z(t) = \frac{1}{1 + \left(\frac{1}{\lambda} - 1\right) \exp(-\gamma \, t)}.$$

3) The *hyperbolic curve*:

$$\tilde{p}(z) \equiv (1 - z)^a, \; a > 0, \; \lambda = 0; \; \dot{z}(t) = \gamma(1 - z)^{1+a}; \; z(t) = 1 - \frac{1}{(1 + a \, \gamma \, t)^{1/a}}.$$

Fig. 19 shows the graphs of these three learning curves with parameters $\gamma = 0.1$; $a = 1$.

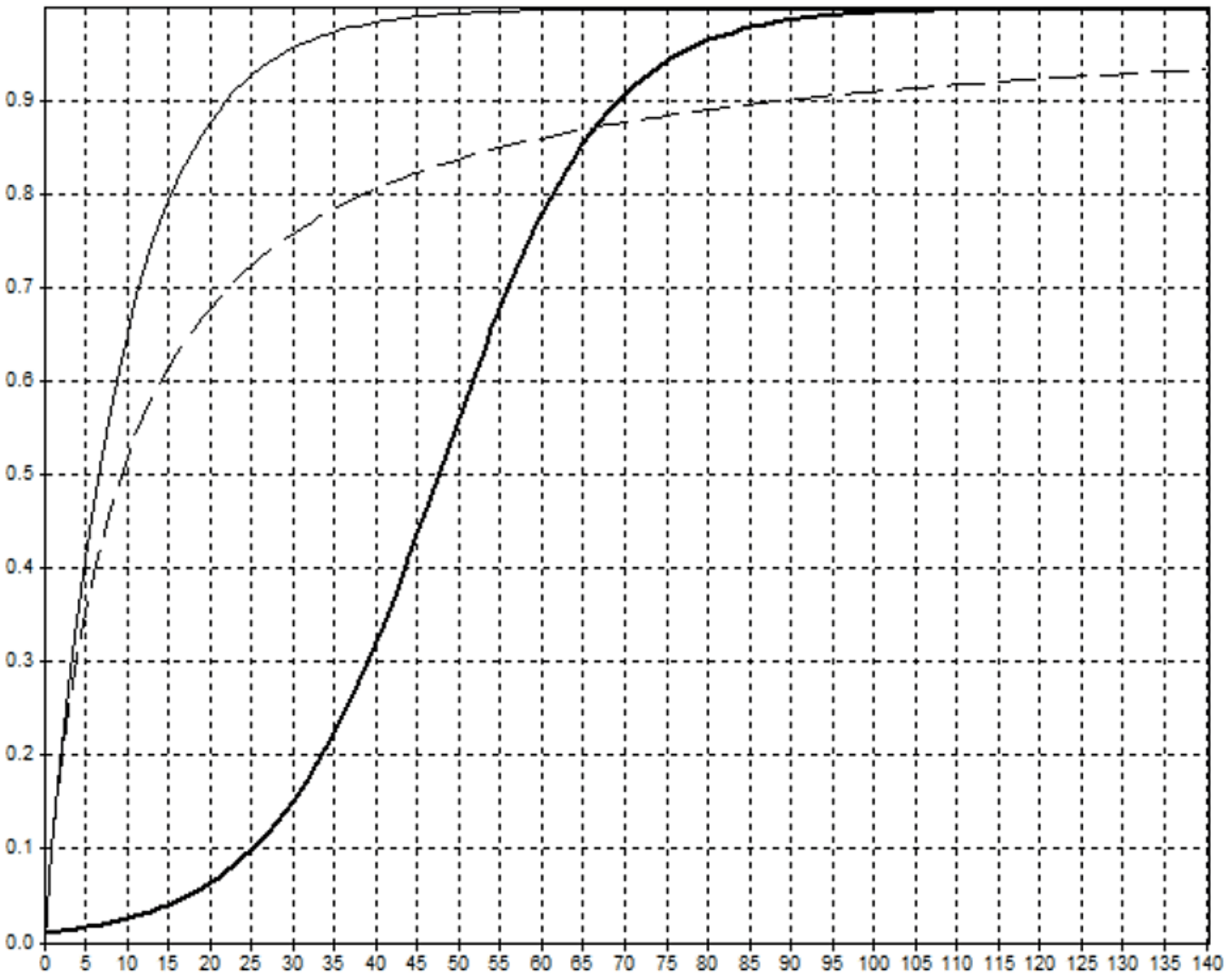

*Fig. 19. An example of three learning curves (exponential – the solid curve, logistic – the bold one, hyperbolic – the dashed one)*

## 10.3. Complex Learning Curves

On the one hand, the binary character of the mastering of the components of activity corresponding to a given value of the uncertainty factor is a substantial limiting factor. On the other hand, this shortcoming is “corrected” by self-learning models, in which the learning level in one process is a condition of learning for another process (see the general expression (10.7) and its consequences). Moreover, one can consider, by analogy, three or more levels of interacting learning processes. As a result, the model can represent *skill transfer*, *skill interference*, *relearning*, or the presence of a *plateau* as a period of skill restructuring, as well as generalization – that is, those phenomena which in the psychology of learning are considered decisive for skill formation, and which in machine learning are called generalization ability and constitute a substantial part of that discipline's subject matter. For this it suffices to introduce a structure on the set of values of the uncertainty factor – a metric, a hierarchy, or a partition into classes – under which the mastering of one value raises or lowers the probability of mastering nearby ones.

Let us give some examples.

Within the self-learning model (10.17) one can also construct so-called “complex learning curves” [204, 218] – for example, curves with a plateau. Fig. 20 shows the graph of a learning curve described by the equation $\dot{z}(t) = \gamma(1 - z)\tilde{p}(z)$, where $\tilde{p}(z) = 1 + \frac{1}{2}\mathrm{Sin}(6\ t)$, with parameter $\gamma = 0.1$. The second summand in the right-hand side can conventionally reflect the change of productivity during the working day (for example, warm-up effects, fatigue, etc.).

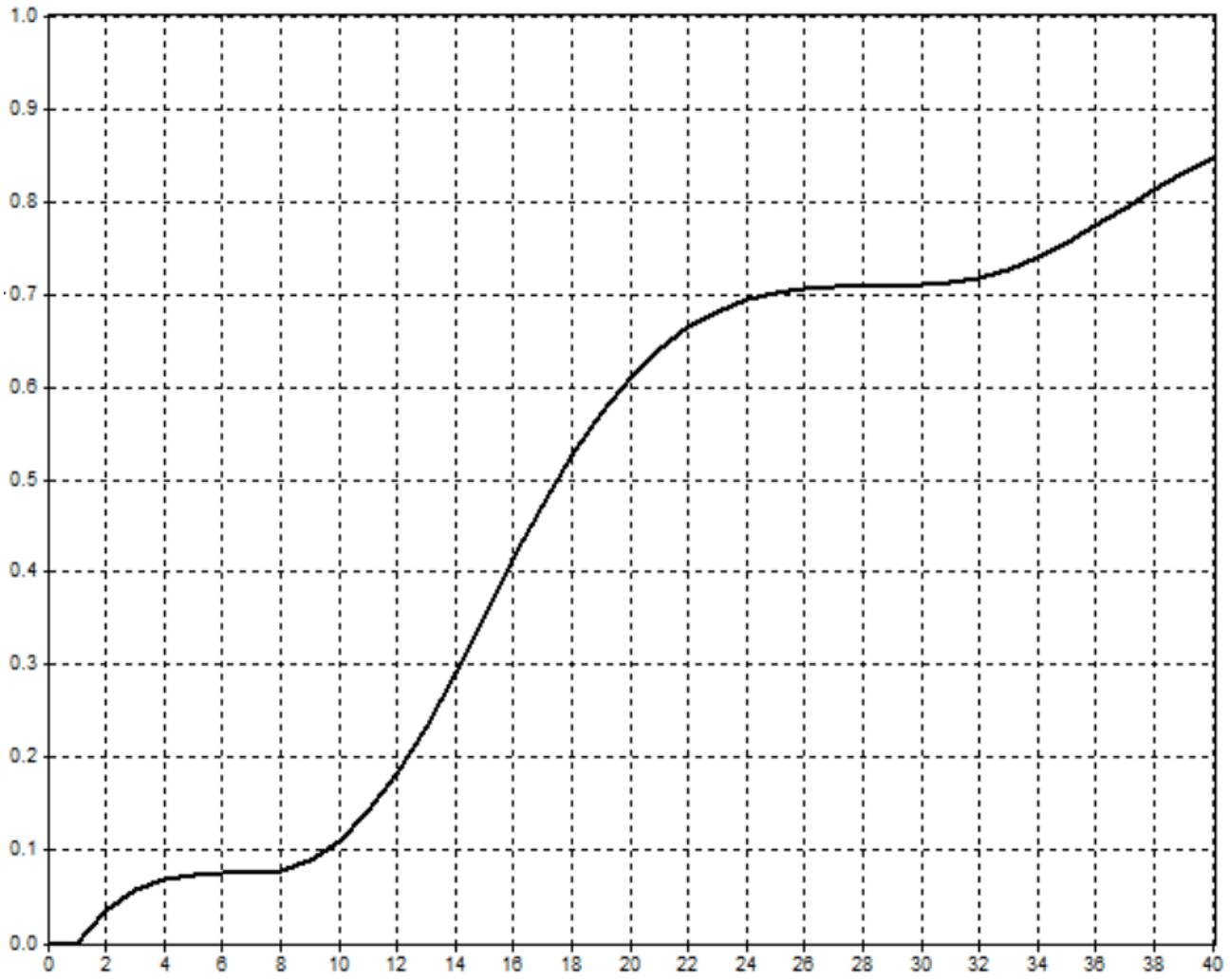

*Fig. 20. An example of a learning curve with a plateau*

As noted above in Chapter 1 and in [84, 249, 250], the presence of a plateau on the LC can be substantively explained by a change of strategy, a transition to the mastering of other components of activity, and so on.

**Forgetting effects**. The general self-learning model (10.17) can also reflect forgetting effects (for this, admittedly, one must allow the function $\dot{z}(\cdot)$ to take negative values – the effects of relearning or skill interference). Suppose learning proceeded up to time $T_0$, after which the attained learning level began to decline – for example, in accordance with the following dependence (see also the fatigue and forgetting effects in Chapter 15):

$$\tilde{p}(z) = \begin{cases} 1, \; t \le T_0, \\ -\dfrac{1}{2} z^2, \; t > T_0. \end{cases}$$

Fig. 21 shows the graph of the corresponding learning curve with parameters $\gamma = 0.1$, $T_0 = 40$.

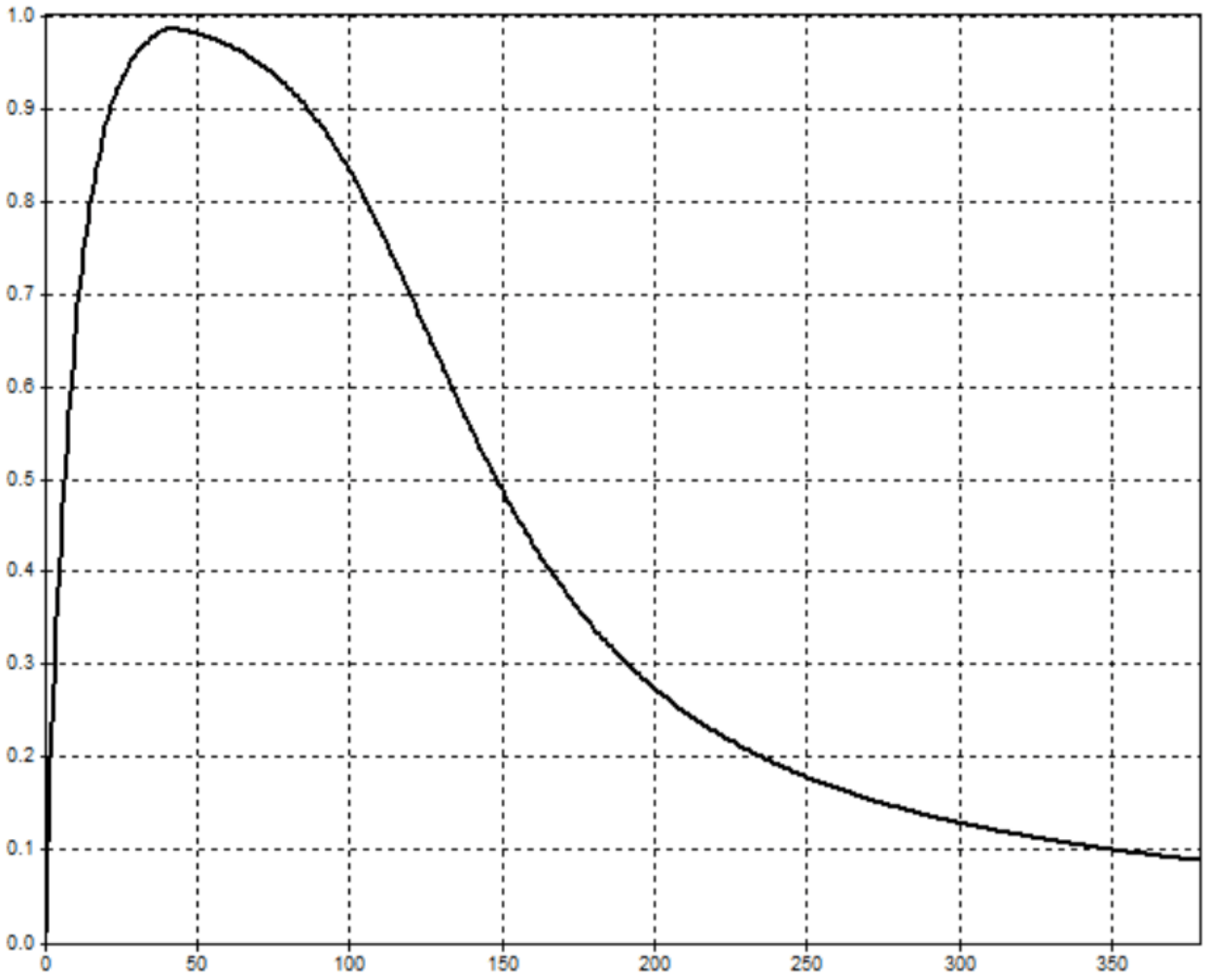

*Fig. 21. An example of a learning curve with forgetting*

**Some generalizations**. The self-learning model (10.17) admits a number of extensions – the transition to models of learning in the course of work (see also Chapter 13) and to models of group learning.

To conclude this section, let us describe in self-learning terms the process of *group learning* [215, 216].

So far, in considering an agent's learning it was assumed that the agent learns only “from its own experience.” Nevertheless, in collectives an exchange of experience takes place, and agents, observing the activity of others (their successes and difficulties), can also acquire experience (see the models in [215, 216]). To reflect this effect, one may assume that the “experience” $\tilde{p}$ accumulated by an agent depends on the learning levels of the other agents.

Suppose there are $n$ agents. Denoting by $i$ the agent's number, by $z_i$ its learning level, and by $\boldsymbol{z} = (z_1, z_2, \ldots, z_n)$ the vector of learning levels, we write for each agent the analogue of equation (10.17):

(10.18) $\dot{z}_i(t) = \gamma_i \, (1 - z_i) \, \tilde{p}_i \, (\boldsymbol{z}), \; i = \overline{1, n}.$

The agents' influence on one another in model (10.18) can vary:

– if $\frac{\partial \tilde{p}_i(\boldsymbol{z})}{\partial z_j} > 0$, the $i$-th agent adopts the experience of the $j$-th agent;

– if $\frac{\partial \tilde{p}_i(\boldsymbol{z})}{\partial z_j} < 0$, the experience of the $j$-th agent “hinders” the $i$-th agent;

– if $\frac{\partial \tilde{p}_i(\boldsymbol{z})}{\partial z_j} \equiv 0$, the acquisition of experience by the $j$-th agent does not affect the $i$-th agent.

For model (10.18), the problem of the optimal joint learning of a group of agents can be posed and solved by analogy with what is done in [215, 216] and in Chapter 13.

Thus, we have considered above the models of the formation and mastering of the technology of complex activity – including the *integration models* of the particular components of a technology (see expressions (10.1), (10.3), (10.5), (10.7), (10.11), (10.12) and (10.2), (10.4), (10.6), describing the learning curves and the estimates of mean times, respectively); as well as the models of *learning to learn* and of *self-learning*.

The exponential curve, classical for learning theory (see the survey in Chapters 1–6 and [218]), as well as the logistic (10.13) and hyperbolic (10.16) curves, are special cases (for the models considered) of the self-learning model described above.

The fact that the “*mean run length*” indicator introduced in this work is, for the curves canonical to learning theory, described by linear difference equations probably deserves further study and reflection:

1. for the exponential, $N_{t+1} = \exp(\gamma)\, N_t + (\exp(\gamma) - 1)$;
2. for the logistic, $N_{t+1} = \exp(\beta)\, N_t$;
3. for the first-degree hyperbola, $N_{t+1} = N_t + \beta$.

The posing and solving of *control problems* for the formation and development of technologies on the basis of the models of the latter considered in this chapter appear promising. Some such control problems are considered in [45] and below in Chapters 12, 13, 16, and 17.

Next, following [40], we consider a suite of problems of managing the development and mastering of new technologies of complex activity, including the problems of choosing a partition $\{p_k\}$ that is “optimal” by one criterion or another. The first such criterion is entropy.

## 10.4. Entropy

We shall assume that at each moment of time two events can occur: a state of nature known or unknown to the agent is realized (the former with probability $L(\{p_k\}, t)$, given by the expression $L(\{p_k\}, \tau) = 1 - \sum_{k=1}^{K} p_k (1 - p_k)^{\tau}$ – see also (10.56)). For two possible events, the *entropy*

(10.19) $S(t, \{p_k\}) = - L(\{p_k\}, t) \ln (L(\{p_k\}, t)) - (1 - L(\{p_k\}, t)) \ln (1 - L(\{p_k\}, t)).$

Let us study the dependence of the entropy (10.19) on $\{p_k\}$, $K$, and $t$ – that is, consider the problem of minimizing the entropy at time $t$:

(10.20) $S(t, \{p_k\}) \to \min\limits_{\{p_k \ge \rho\}: \sum_{k=1}^{K} p_k = 1}.$

<u>Theorem 1 (on entropy) [40].</u> $\forall \rho \in (0;\ 1/K]\ \exists\, t(\rho) = \frac{2}{\rho} - 1$ such that $\forall \tau > t(\rho)$ the unique solution of problem (10.20) is the uniform partition.

The validity of Theorem 1 follows from the fact that the entropy (10.19) is minimal when one of the probabilities $L(\{p_k\}, t)$ or $(1 - L(\{p_k\}, t))$ is maximal. And, by Proposition 16 (see below), the uniform distribution maximizes the quantity (10.56).

The result of Theorem 1 is substantively nontrivial: the maximal diversity of initial states (the uniform probability distribution of the possible states of nature) minimizes the error and maximizes the learning level (see Proposition 13), and it also minimizes the entropy of the agent's “trainedness” states.

<u>Proposition 8.</u> The maximum value of the entropy (10.19) does not depend on the distribution $\{p_k\}$ and equals $\ln(2)$.

The validity of Proposition 8 follows from the fact that the maximum over time of expression (10.19) is attained at $L(\{p_k\}, t) = 1 - L(\{p_k\}, t)$, that is, when the realization of a known and of a new (to the agent) state of nature are equiprobable.

For the uniform distribution, the dependence (10.19) of the entropy on time and on the parameter $K$ has the form:

(10.21) $S(t, K) = \ln \left[ \frac{\left( \left( \frac{K-1}{K} \right)^t - 1 \right)^{\left( \frac{K-1}{K} \right)^t}}{1 - \left( \frac{K-1}{K} \right)^t} \right].$

The maximum of the entropy (10.21) is attained at time

(10.22) $t_S(K) = - \frac{\ln(2)}{\ln(1 - 1/K)}.$

Note that $t_S(K) \le t(\rho)$; that is, the uniform distribution is optimal at times far exceeding the characteristic time at which the entropy maximum is attained.

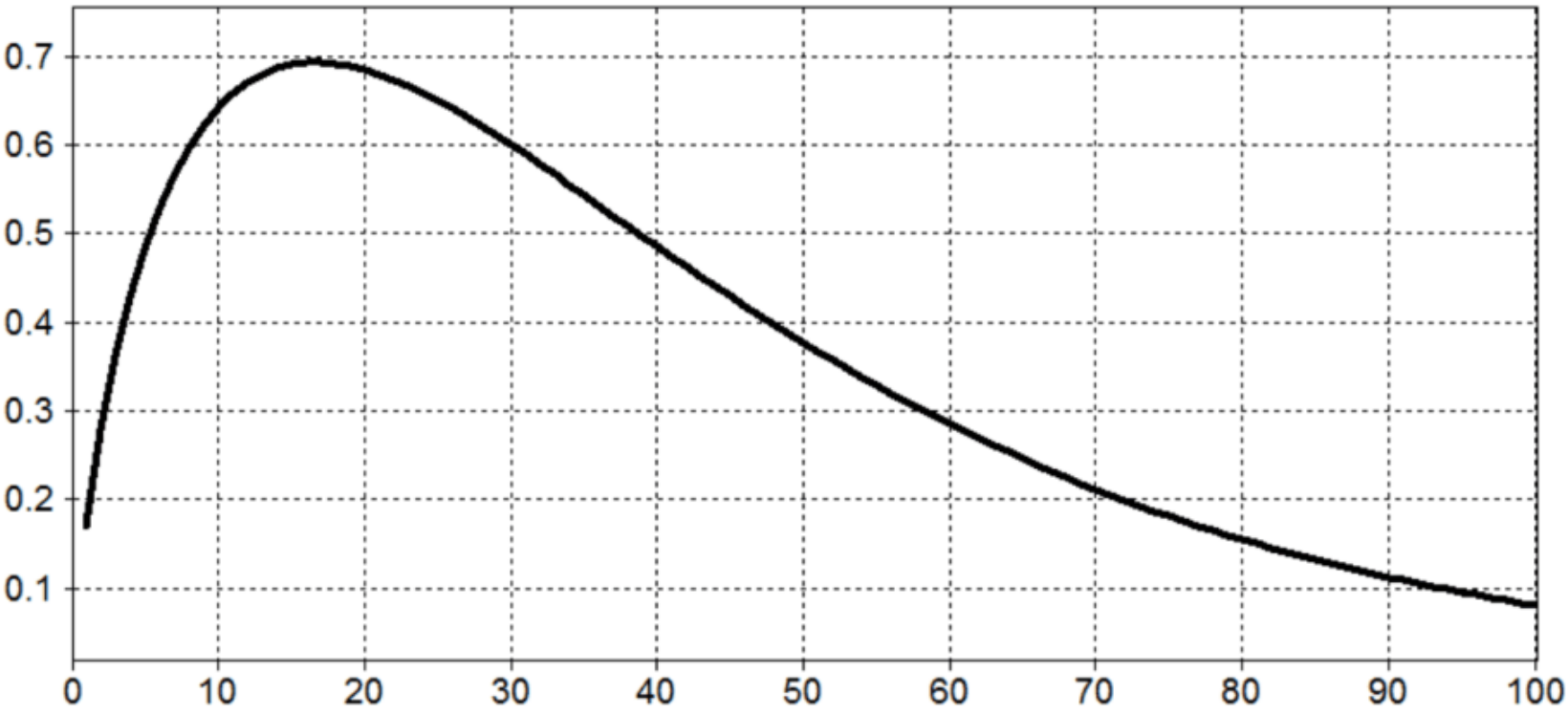

*Fig. 22. The graph of $S(K, t)$ for the uniform distribution with $K = 25$ ($t_S(K) \approx 17$)*

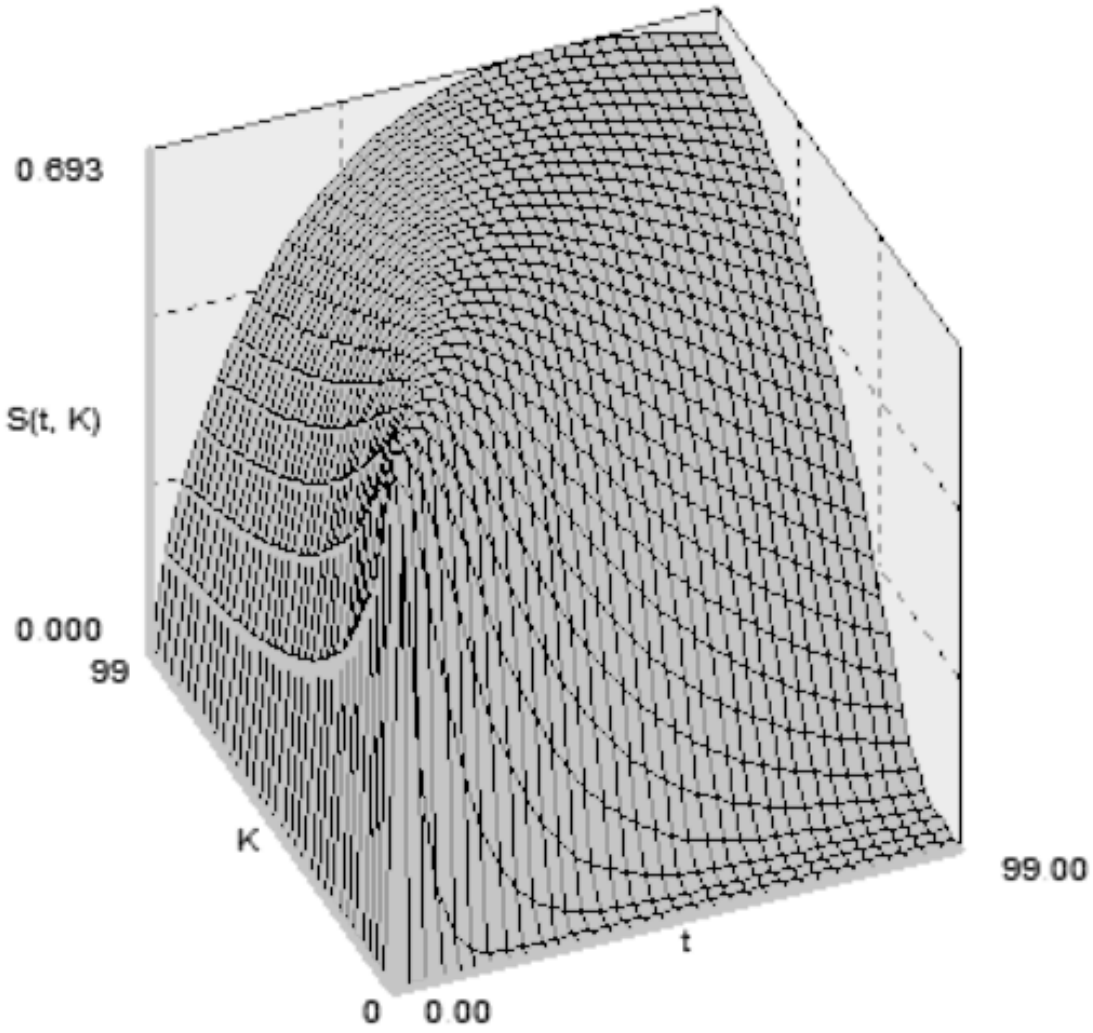

*Fig. 23. The graph of $S(K, t)$ for the uniform distribution*

In this model the general *principle of the necessary destruction of determinism* [15, 322] holds: there is a point of maximum entropy (at the initial moment the entropy is zero – the system is fully deterministic, and any state of nature realized at the first moment will be new to the agent; asymptotically the entropy also tends to zero).

Let us now consider the entropy $s(t, \{p_k\})$ of a system that can be in one of $2^K$ states (the state of this system at time $t$ is described by a $K$-dimensional binary vector whose $k$-th component equals one if up to and including the given moment the state of nature has taken the $k$-th value at least once; otherwise this component is zero).

$$(10.23)\ s(t, \{p_k\}) = \sum_{k=1}^{K} (1 - (1 - p_k)^t) \ln \left( \frac{1}{1-(1-p_k)^t} \right).$$

Consider the problem of minimizing the entropy at time $t$:

$$(10.24)\ s(t, \{p_k\}) \to \min_{\{p_k \geq \rho\}: \sum_{k=1}^{K} p_k = 1}.$$

<u>Proposition 9.</u> $\forall \rho \in \left(0; \frac{1}{K}\right]$ $\exists\, t(\rho)$ such that $\forall \tau > t(\rho)$ the unique solution of problem (10.24) is the uniform partition.

The proof of Proposition 9 follows the proof technique of Proposition 13 and Theorem 2 (in this case one must show the strict convexity in $p$ of the function $(1 - (1 - p)^t) \ln \left( \frac{1}{1-(1-p)^t} \right)$ for “sufficiently large” $t$) and is omitted.

## 10.5. Technology Networks

Let us return to the definition of technology. The *technology* of CA was defined above as a system of conditions, criteria, forms, methods, and means for the successive attainment of a set goal. The sequence of actions (the logical, temporal, and process structures of CA – see [39], i.e., “*technology networks*”) is traditionally described in the language of *graph theory* (a structural description (part–whole relations, etc., among elements), a cause–effect description, a functional description – the system's behavior, interaction with the outside world, and so on). Indeed, network models aptly express the “cause–effect” relations among the elements of CA: the descriptive and predictive function (from causes to effects), the explanatory function (from effects to causes), and the normative function (from causes to optimal effects, or the optimal causes leading to the required effects).

Among the classes of models reflecting the substantive properties of the “technological” structure one can single out:

– information-logical models of science and technologies [30];

– semantic, logical, and Bayesian networks: probabilistic logic networks (PLN) [35, 111], Markov logic networks [248], binary neural networks [150, 172, 173];

– knowledge models: production, network (semantic networks, ontologies), frame-based, and others – see the surveys in [57, 121];

– models of the development of science in terms of bibliometrics and citation networks [167];

– diffusion, innovation, and epidemic models for describing the development of scientific ideas [321].

Furthermore, within the concept of analyzing technology readiness levels (TRL) and integration readiness levels (IRL), problems of maximizing the systems readiness level (SRL) under constraints on TRL and IRL have recently been considered ever more often [261, 262].

All the classes of models listed still await their adaptation and application to the problems of managing the development and mastering of CA technologies. Let us analyze in more detail the possibilities of using models of network active systems for these purposes.

Consider a *network active system* (NAS) [47]: a finite set $N = \{1, 2, \ldots, n\}$ of *agents* (implementing “elementary technologies”), $n \geq 2$, and a *network* $G = (N, E)$ (a directed connected acyclic graph) whose nodes correspond to the agents and whose set of arcs $E \subseteq N \times N$ reflects the “logical” links among them, the numbering of the nodes being proper [65]. The “properness” of the numbering of the graph's nodes reflects a priori notions of the cause–effect relations among the results of the various agents' activity.

The network as a whole can be regarded as a model of some complex technology, and the subgraphs of this network as models of parts of the complex technology.

Denote by $L_i = \{j \in N | (j; i) \in E\}$ the set of immediate *predecessors* of the $i$-th agent in the network $G$, and by $R_i = \{j \in N | (i; j) \in E\}$, $i \in N$, the set of its immediate *successors*. Denote by $G_N$ the set of all possible properly numbered networks connecting the nodes of the set $N$.

We shall assume that the network $G$ has a single output – a node with no outgoing arcs (for the notation of inputs, predecessors, and successors, see the same source).

Denote $M^k = \cup_{j=0}^{k-1} M_k$, $k = \overline{1, m}$, and set $M^0 = \varnothing$. Denote by $S_0 = \{n\}$, $S_k \subseteq N$ the set of nodes of the graph $G$ from which arcs go only to nodes of the set $S_{k-1}$, $k = 1, 2, \ldots, k(n)$; by the connectedness of the graph $G$, $\cup_{k=0}^{k(n)} S_k = N$. Denote by $W_i$ the set of predecessors of the $i$-th agent, i.e., the nodes from which there is a path to node $i$. Again, by the connectedness of the graph $G$, we have $W_n = N \setminus \{n\}$. The rank of a node can be loosely interpreted as the readiness level of the corresponding technology.

Let the NAS be “*binary*” (a logic network in the terms of [236]); that is, the $i$-th agent is characterized by its binary *action* $y_i \in \{0; 1\}$ and *activity* *result* $z_i \in \{0; 1\}$ (the conventional reading: “0” – “the action is not performed” or “the result is not attained,” “1” – “the action is performed” or “the result is attained”). Denote by $y_D$ the vector of actions of the agents of a set $D \subseteq N$, and by $z_D$ the vector of the activity results of the agents of that set.

The relation of an agent's activity result to its action and to the results of other agents used by it in the course of that activity is determined by the logical “*technology function*” $Q_i$: $\{0; 1\}^{|N_i|} \to \{0; 1\}$, i.e., $z_i = y_i \, Q_i(z_{N_i})$; for $i \in M_0$ we have $N_i = \varnothing$, so we set $z_i = y_i Q_i(z_0)$, $z_0$ being the $l$-dimensional vector of the network's “*inputs*” ($l = |M_0|$). Suppose that choosing the action $y_i = 1$ requires of the $i$-th agent the costs $c_i \geq 0$.

The simplest examples of technology functions are the *conjunction* (when to obtain its result the agent needs the results of all its immediate predecessors): $Q_i^{\min}(z_{N_i}) = \min\limits_{j \in N_i} \{z_j\}$, and the *disjunction* (when to obtain its result the agent needs the result of at least one of its immediate predecessors): $Q_i^{\max}(z_{N_i}) = \max\limits_{j \in N_i} \{z_j\}$.

As noted in [47], if the subject managing the NAS (we shall call it the *principal*) knows the graph $G$, the technology functions $\{Q_i(\cdot)\}$, and the costs $\{c_i\}$ of all agents, it can implement the following algorithm – for each node $i$ of the graph $G$:

– find the function $Q^i(y_{W_i})$ determining the dependence of the activity result $z_i$ of the $i$-th agent on the vector $y_{W_i}$ of actions of all the $i$-th agent's predecessors (this function can loosely be considered the *aggregated technology* of the $i$-th agent; for the $n$-th agent it is the aggregated technology of the NAS as a whole);

– find the set

(10.25) $A_i = \{(y_{W_i}) \in \{0; 1\}^{|W_i|} \mid Q^i(y_{W_i}) = 1\}$

of vectors of the agents' actions ensuring the attainment of the $i$-th agent's result;

– find the set

(10.26) $A_i^* = \operatorname{Arg} \min\limits_{(y_{W_i}) \in A_i} \sum_{j \in W_i} c_j$

of vectors of the agents' actions ensuring the attainment of the $i$-th agent's result with the minimal total costs of the agents

(10.27) $C_i = c_i + \min\limits_{(y_{W_i}) \in A_i} \sum_{j \in W_i} c_j$.

In the case of conjunctive technology functions, the sets (10.25) and (10.26) have the form $A_n^* = A_n = N$. In the case of disjunctive technology functions, $A_n^*$ is the set of nodes of the graph $G$ lying on the shortest (by total costs) path from any of the network's inputs to its output, and the quantity $C_n$ equals the “length” of this path. In the general case one can use the results of graph theory and of network scheduling and management [65, 112, 178].

It is shown in [47] that the principal's allowance for the agents' interests, and the motivation of the latter to choose the required actions, are accomplished quite simply (within the results of the analysis of network organizational structures [217] and the theorems on the decomposition of the agents' game [47, 209]), so it makes sense to consider only the “planning” problem solved by the principal, which consists in finding the sets (10.26).

In addition, [47] gives sufficient conditions for the *aggregability* of a NAS – that is, for the possibility of an equivalent representation of the network structure by a single element with constructively determined properties (depending on the properties of the elements of the original network).

The NAS model described above presupposes the principal's complete knowledge of the network $G$ and of all the technology functions. However, the result of developing a technology consists, as a rule, in constructing a sequence of actions under a priori uncertainty both about the external conditions of the activity and about the knowledge of possible ways of attaining the *goal* (the value of the activity result of the corresponding agent) – that is, uncertainty about the cause–effect and/or logical relations among the various potential elements of technologies.

The process of developing a technology consists in eliminating this uncertainty (with allowance for the corresponding costs) through purposeful actions of the principal that change its notions of the structure of the NAS, and in synthesizing as a result the *optimal technology* – a NAS allowing the goal to be attained with minimal costs of developing the technology and implementing it (cost management over the life cycle).

Consider the *problem of optimal learning within a technology network*. Control (for a given “technology graph”) may consist in the fact that the number of states of nature analyzed by an agent per unit of physical time depends on the amount of resources allocated to it by the principal. Suppose the analysis time is the same for every state of nature.

In general form the problem looks as follows:

1. Construct the technology graph;
2. For each of its nodes, solve the problem of partitioning the set of possible states of nature into a finite number of disjoint subsets and estimate the probabilities of the realization of each subset (using the “optimal” – uniform – partition).

3. Fix the dependence of the learning characteristics of the node-agents on resources.

4. Find the dependence of the characteristics of the entire technology graph on resources (see, among others, expressions (10.25)–(10.27)).

5. Solve the control problem (the allocation of resources among the nodes).

Let us consider a number of models implementing the last item. Denote by $u \leq 1$ the “resource” – the share of the states of nature “checked” per unit time.

The dependence of the learning level on time and on the resource (for the case of a uniform probability distribution of the states of nature) has the form (see expression (10.44) and [46]):

(10.28) $L(t) = 1 - \exp(-u\,t)$.

As noted above, for the expectation of the time $\tau$ to reach a given learning level $L_{\text{req}} \in [0; 1)$ with $K \gg 1$, the following approximation holds

(10.29) $\tau(u) = -\dfrac{\ln(1-L_{\text{req}})}{u}$.

By analogy with Theorem 5.1 in [178], taking into account the convexity of (10.29) in $u$, one can show that the following proposition holds.

<u>Proposition 10.</u> For any time dependence of the resources there exists a constant value of them leading to a time to reach the required learning level that is no smaller.

Suppose the development/mastering of technologies requires of the agent the costs $c(u\,K)$, which we take to be a strictly monotonically increasing convex function of the number of states of nature “checked” per unit time (the latter quantity can be substantively interpreted as the productivity of the computing resources expended).

Consider two special cases – the sequential and the parallel development of technologies (see also the fifth section of [46]).

**Sequential development of technologies.** Suppose $n$ technologies, indexed by $i \in \overline{1,n}$, are developed sequentially (in the order of their numbering), and the required learning level $L_{\text{req}}$ is the same for all of them. Then the time needed to develop the whole suite of technologies equals the sum of the development times of the individual technologies:

(10.30) $T_{\max}(u_1, \ldots, u_n) = -\ln(1 - L_{\text{req}}) \sum_{i=1}^{n} \dfrac{1}{u_i}$.

The minimum necessary “costs” are then

(10.31) $c_{\min}(u_1, \ldots, u_n) = c(\max\limits_{i \in \overline{1,n}} \{u_i\,K_i\})$.

The solution of the problem of minimizing the time (10.30) under a given upper bound $C$ on the costs (10.31) has the form:

(10.32) $u_i = \dfrac{c^{-1}(C)}{\max\limits_{i \in \overline{1,n}} \{K_i\}}$,

that is, one and the same amount of resource is allocated to the development of each of the technologies.

From expressions (10.30) and (10.32) we find that a suite of sequential technologies is representable in aggregated form by a single technology with the following dependence of the development time on the amount of resource:

(10.33) $T(C) = - \ln(1 - L_{\text{req}}) \; n \; \dfrac{\max\limits_{i \in \overline{1,n}} \{K_i\}}{c^{-1}(C)}$.

The inverse problem – finding the minimal upper bound $C_{\min}$ on the costs that ensures the development of the suite of sequential technologies within a given time $T$ – has the following solution:

(10.34) $C_{\min} = c \left( \dfrac{-\ln(1 - L_{\text{req}}) \; n \; \max\limits_{i \in \overline{1,n}} \{K_i\}}{T} \right)$.

**Parallel development of technologies.** Suppose $n$ technologies are developed in parallel. Then the time needed to develop the whole suite of technologies equals the maximum of the development times of the individual technologies:

(10.35) $T_{\min}(u_1, \ldots, u_n) = \dfrac{-\ln(1 - L_{\text{req}})}{\min\limits_{i \in \overline{1,n}} \{u_i\}}$.

The minimum necessary “costs” are then

(10.36) $c_{\max}(u_1, \ldots, u_n) = \displaystyle\sum_{i=1}^{n} c(u_i \; K_i)$.

The solution of the problem of minimizing the time (10.35) under a given upper bound $C$ on the costs (10.36) has the form:

(10.37) $u_i = - T_{\min}^{*} \ln(1 - L_{\text{req}})$,

where $T_{\min}^{*}$ is the solution of the equation

(10.38) $\displaystyle\sum_{i=1}^{n} c(-\ln(1 - L_{\text{req}}) \; T_{\min}^{*} \; K_i) = C$.

Note that in the optimal solution (10.37) one and the same amount of resource is allocated to the development of each technology, and the development of all technologies ends simultaneously after time $T_{\min}^{*}$.

The solution of the inverse problem – finding the minimal upper bound $C_{\min}$ on the costs that ensures the development of the suite of parallel technologies within a given time $T$ – is given by expression (10.38), into which $T_{\min}^{*} = T$ should be substituted.

From expressions (10.35) and (10.37) we find that a suite of parallel technologies is representable in aggregated form by a single technology. An analytical expression for the dependence of the development time on the amount of resource is easily obtained in the case of a linear cost function $c(\ )$:

$$(10.39)\ T(C) = -\ln(1 - L_{\text{req}})\ \frac{\sum_{i=1}^{n} K_i}{C}.$$

Thus, in the case of a sequential–parallel network schedule of technology development, the schedule can first be decomposed into sequential and parallel elements admitting an analytical description of the optimal resource allocation and having an equivalent aggregated representation (see expressions (10.33) and (10.39)). As a result, the entire network schedule can be represented in a simple analytical aggregated form.

Sequential–parallel networks are called *aggregable* [64]. It is known (see Theorem 1 in [64]) that the criterion for a network's aggregability is the absence of “bridge”-type structures in it. Any network can be turned into an aggregable one by splitting a number of nodes into several nodes, and the solution of the time- or cost-minimization problem for the transformed (aggregable) network gives a lower bound for the original problem (Theorem 2 in [64]).

“Empirical” material for the problems of optimizing technology networks is provided by the results of [182] (where the exponent of the power-law curve is derived from the topology of the network of component interdependencies with allowance for their complexity and cost), and also of [154, 326], where models of science-and-technology forecasting incorporate LCs.

## 10.6. The Problem of Transition from Technology Development to Its Productive Use

Using the results obtained above on the properties of technology-management processes, let us consider the problem of deciding to complete the design stage and pass to the productive stage of the life cycle of complex activity (CA).

Suppose that during design the subject invests in creating the technology of its CA in order to obtain benefits from its use during implementation. In each period of the design phase, the effect of the CA for the subject is deterministic and negative: it incurs the costs $c_d$ regardless of the states of the external environment.

During period $t$ of the implementation phase, one of two possible outcomes can occur:

1. The external environment took one of the known states, for which the technology has already been developed; accordingly, the subject receives the benefit $v$; we shall conventionally denote such an outcome $\xi_t = 1$;

2. The external environment took an unknown state ($\xi_t = 0$), which required a modernization of the technology, and the subject incurs the costs $c_p$ without receiving any benefit (obviously, only the case $c_p > c_d$ makes sense; otherwise the design phase has no economic meaning).

The effect during the implementation phase of the CA is uncertain and depends on the state of the external environment $v\ \xi_t - c_p\ (1 - \xi_t) = (v + c_p)\ \xi_t - c_p$. Depending on the current level of development of the technology $L_{t-1}$ attained by period $t$, the expectation of the effect obtained in that period equals:

$$V(t) = \left(v + c_p\right)E[\xi_t] - c_p = \left(v + c_p\right)\Pr(\xi_t = 1) - c_p =$$
$$= (v + c_p)L_{t-1} - c_p.$$

A standard assumption in such problems is the additivity of the effect: the effect obtained over a time interval equals the sum of the effects obtained in each period of that interval.

The execution of the CA life cycle consists in the subject deciding, before each period, whether to carry out design and incur the costs $c_d$ or to implement the CA; in the latter case, depending on the state of the external environment, it receives the benefit $v$ or incurs the modernization costs $c_p$.

Let $d_t$ be an indicator function reflecting the CA subject's decisions in each period $t$ and taking the value “0” (carry out design) or “1” (implement the CA). Then $V(t_1, t_2)$ – the expectation of the effect obtained by the subject over the time interval from $t_1$ to $t_2$ – can be written as:

$$V(t_1,\ t_2) = \sum\nolimits_{\tau=t_1}^{t_2} [(v\ L_{\tau-1} - c_p\ (1 - L_{\tau-1}))\ d_\tau - c_d\ (1 - d_\tau)].$$

Then the problem of deciding to complete the design phase and pass to the implementation phase of the CA life cycle is posed as the search for decisions $\{d_t^*\}$ optimizing $V(t_1, t_2)$:

$$\{d_t^*\} = \underset{\{d_t\}}{\operatorname{argmax}} \sum\nolimits_{\tau=t_1}^{t_2} [(v\ L_{\tau-1} - c_p\ (1 - L_{\tau-1}))\ d_\tau - c_d\ (1 - d_\tau)].$$

Suppose the subject can make decisions sequentially in each period $t = \overline{1,T}$ independently of the decisions in previous periods; that is, all the $\{d_t\}$ are independent of one another. Then at the current moment $t$ the decision is made so as to optimize $V(t, T)$:

(10.40) $\max\limits_{\{d_t\}} V\left(t,\ T\right) =$

$$= \max_{\{d_t\}} \left\{ \sum\nolimits_{\tau=t}^{T} (v\, L_{\tau-1} - c_p\, (1 - L_{\tau-1}))\, d_\tau - c_d\, (1 - d_\tau) \right\}.$$

The maximum of the sum of effects equals the sum of the maxima of the effects, by the independence of the $\{d_t\}$ at different moments of time; then from expression (10.40) it follows that:

$$\max_{\{d_t\}} V(t, T) = \sum_{\tau=t}^{T} \max_{d_\tau} \{(v\, L_{\tau-1} - c_p\, (1 - L_{\tau-1}))\, d_\tau - c_d\, (1 - d_\tau)\} =$$

$$= \max_{d_t} \{(v\, L_{t-1} - c_p\, (1 - L_{t-1}))\, d_t - c_d\, (1 - d_t)\} + \max_{\{d_{t+1}\}} V(t + 1, T).$$

Performing the transformations and denoting

(10.41) $L_{\text{thr}} = \frac{c_{\text{p}} - c_d}{c_p + v}$,

we obtain:

$$\max_{\{d_t\}} V(t, T) = -c_d + (v + c_p) \max_{d_t} \{(L_{t-1} - L_{\text{thr}})\, d_{t_\tau}\} +$$

$$+ \max_{\{d_{t+1}\}} V(t + 1, T).$$

Whence the following proposition follows.

<u>Proposition 11 [40].</u> The optimal strategy (yielding the maximum possible total effect) is of the form:

(10.42) $d_t(L_{t-1}) = \begin{cases} 0, \text{if } L_{t-1} < L_{\text{thr}}, \\ 1, \text{if } L_{t-1} \geq L_{\text{thr}}. \end{cases}$

That is, the optimal strategy is (10.42) with a *single switching* of $d_t$ from 0 to 1 – from the design phase to the implementation phase – the transition condition being set by the attained level of development of the technology: as long as this level is below the threshold value ($L_{t-1} < L_{\text{thr}}$), it is advantageous for the subject to develop the technology (invest in its creation), while from the moment $t_{\text{rch}}$ at which the development level $L_{\text{thr}}$ is reached, it is expedient to use the technology to obtain benefits from carrying out the activity while raising the development level in parallel. At first the subject only develops the technology; then it continues the development – improvement in the course of carrying out the activity.

Based on Wald's identity and using the expressions (10.40) and (10.42) obtained above, we obtain an explicit expression for the a priori estimate of the maximum effect:

(10.43) $V^*(0, T) = (v + c_p) \sum_{\tau=t_{\text{rch}}+1}^{T} L_{\tau-1} - c_d\, t_{\text{rch}} - c_p\, (T - t_{\text{rch}})$,

where $t_{\text{rch}}$ is the mean time to reach the level $L_{\text{thr}}$ (an explicit expression for $t_{\text{rch}}$ is given in [46]).

Substituting the expression for $L_{\tau-1}$ – the expectation of the development level – into expression (10.43), we obtain:

$$V^*(0,\,T) = (v + c_p) \sum_{\tau = t_{\text{rch}}}^{T-1} \left(1 - \sum_{k=1}^{K} p_k (1 - p_k)^{\tau}\right) -$$

$$- c_d\, t_{\text{rch}} - c_p\,(T - t_{\text{rch}}).$$

Whence, finally:

$$V^*(0,\,T) = v\,T - (v + c_d)\, t_{\text{rch}} - (v + c_p) -$$

$$-(v + c_p) \sum_{k=1}^{K} [(1 - p_k)^{t_{\text{rch}}} - (1 - p_k)^T].$$

Note that the optimal strategy does not depend on the length of the interval $T$; only the value of the obtained effect $V^*(0,\,T)$ depends on it.

From (10.41) and the monotone-growth properties of the process $L_t$ (see Proposition 14 and its extensions to the various variants of integration) it follows that for any arbitrarily large costs $c_d$ and $c_p$ such that $c_d < c_p$, and for an arbitrarily small but nonzero benefit $v$, there exists a moment of time $T_{\text{payb}}$ starting from which the activity yields a positive effect; that is, $T_{\text{payb}}$ determines the break-even point of the CA life cycle. This moment of time can be found from the equation

$$a_1\, t + \sum_{k=1}^{K} (1 - p_k)^t = a_2\, t_{\text{rch}} + 1 + \sum_{k=1}^{K} (1 - p_k)^{t_{\text{rch}}}$$

with respect to $t$, where $0 < a_1 = v/(v + c_p) < 1$, $0 < a_2 = (v + c_d)/(v + c_p) < 1$. The monotone-growth property of the technology development level (see Proposition 14 and its extensions to the various variants of integration) makes it possible to show that the sequential strategy with a single switching is optimal among all sequential decision strategies $d_t$ (not only strategies with decisions independent in each period). Since the optimal sequential decision strategy is no worse than any a priori strategy, the following proposition can be stated.

<u>Proposition 12 [40]</u>. The sequential strategy (10.42) with a single switching is optimal among all possible ones. The effect (10.43) obtained thereby is the maximum attainable, and the payback period $T_{\text{payb}}$ is the minimum possible.

The problem of deciding on the transition from the design phase to the implementation phase under unknown but unchanging characteristics of the external environment (the dimension $K$ and the probabilities $\{p_k\}$) is considered in [40].

Above we have considered a suite of problems of managing the development and mastering of new technologies of complex activity. Within the problem of optimal learning it has been shown that the uniform partition of the set of possible states of nature is “asymptotically” optimal from the standpoint of minimizing the expected error and the entropy, and of maximizing the expected value of the learning level. For the resource-allocation problems in the case of aggregable technology networks, simple analytical algorithms of optimal resource allocation have been obtained. For the problem of choosing the strategy of switching from developing a technology to its productive use, an estimate of the optimal moment of the single switching has been obtained.

Promising directions of future research appear to be the derivation of analytical solutions to the problems of optimal resource allocation for the widest possible classes of network technology structures, as well as the posing and solving of optimal learning problems for more complex models of the latter (including those allowing for the nonstationarity of the probability distributions of the possible states of nature, their dependence on accumulated experience and on the agents' interaction, the possible dependence of costs on the realized values of the state of nature, and so on).

## 10.7. Optimal Standard Solutions in Learning Problems

Within the general model considered in Chapter 8, the process of implementing the various phases of the *life cycle of a technology* of CA is described by which values the state of the external environment has taken (and how many times), and which not yet. For this, the *learning level* indicator was introduced (LL; the sequence of learning-level values is called the *learning curve*). The LL at time $t$ was defined above as the share of the states of the external environment for which the technology has been checked or adapted within $t$ periods, or as the probability that in the next period $(t + 1)$ the state of the external environment will take one of the values it has already taken before:

(10.44) $L_t = 1 - \sum_{k=1}^{K} p_k (1 - p_k)^t$.

If the sequence (10.44) is a learning curve, then the sequence

(10.45) $Q_t = 1 - L_t = \sum_{k=1}^{K} p_k (1 - p_k)^t$

can be interpreted as the “*error curve*” (the probability that in the next period the state of the external environment will take one of the “new” values, i.e., those it has never taken before).

Note that the process of mastering a technology is properly regarded as a learning process of the subject of activity (see the numerous classical models (see [26, 67, 90, 130, 282, 293, 294, 296] and the survey in [218] and in Chapters 1–6) and the modern models of learning – see the surveys in [18, 87, 89, 135, 180, 289, 340], in which learning curves of the form (10.44) are standard).

In this chapter, on the basis of model (10.44), (10.45), *control problems* are posed and solved: the optimal learning problem – finding a partition of the set of possible states of nature into a finite number of subsets that minimizes the expected error and/or the entropy (see also Section 10.4) – and a number of related technology-management problems.

Consider a subject (an *agent*) who makes certain *decisions* in the course of its activity. Let the *effectiveness* of the agent's decisions $x \in [0;\ 1]$ be described by a function $f(x, \theta)$ depending on the realized value of the *state of nature* $\theta \in [0; 1]$; for simplicity, suppose $\arg\max\limits_{x \in [0;1]} f(x, \theta) = \theta$. An example of such a function is $f(x, \theta) = 1 - (x - \theta)^2$.

Suppose the agent distinguishes $K$ values of the state of nature, realized with probabilities $\{p_k\}$, $k = \overline{1, K}$. Let us partition the unit interval into $K$ consecutive subintervals $\Delta_k$ with lengths $\{p_k\}$ and endpoints $[\sum_{i=0}^{k-1} p_i; \sum_{i=0}^{k} p_i]$, setting $p_0 = 0$.

We shall consider a *learning process* of the following form: at each discrete moment of time some state of nature is realized; if some state of nature is realized repeatedly, the agent makes the decision $x^*(\theta)$ optimal for that state of nature ($x^*(\theta) = \arg\max\limits_{x \in [0;1]} f(x, \theta)$); if some (say, the $j$-th) state of nature is realized for the first time, the agent makes an arbitrary decision from the corresponding subinterval ($\Delta_j$). This decision principle, on the one hand, loosely corresponds to the model of R. Aumann, who in [27] distinguished making decisions optimal in the current situation (act-rationality) from making decisions in accordance with predefined rules (rule-rationality). On the other hand, the model reflects the ideology of *standard solutions* (see [211, 316]), widespread in situational and adaptive control, among other fields [238, 245].

Suppose the function $f(\cdot, \theta)$ is uniformly $l$-Lipschitz ($l > 0$; otherwise the effectiveness does not depend on the decisions) in the first variable for any states of nature; then the estimate of the maximum expected error (computed as the difference between the effectiveness of the decision made and the effectiveness of the optimal decision [211, 316]) of the agent's decisions at time $t$ has the form (see also expression (10.45)): $\sum_{k=1}^{K} p_k (1 - p_k)^t l \, p_k$.

Fixing an arbitrary integer $K \geq 1$ and a minimal *threshold* $\rho$: $0 < \rho \leq \frac{1}{K}$ for distinguishing the states of nature, let us formulate the problem of finding the optimal partition of the set of possible states of nature (the unit interval) into $K$ subsets:

(10.46) $Q(\{p_k\}, t) = \sum_{k=1}^{K} (p_k)^2 (1 - p_k)^t l \to \min\limits_{\{p_k \geq \rho\}: \sum_{k=1}^{K} p_k = 1}$.

Note that the introduction of a nonzero threshold $\rho$ is dictated by the need to avoid the trivial solution $p_1 = 1$, $p_j = 0$, $j = \overline{2, K}$.

In the case of the *uniform distribution* ($p_k = 1 / K$), the criterion of problem (10.46) takes the form

(10.47) $Q_0(K, t) = \frac{l}{K} (1 - \frac{1}{K})^t$.

Problem (10.46) can be interpreted as the problem of finding the optimal set of standard solutions minimizing the expected error of the decisions made at a given moment of time.

<u>Proposition 13.</u> $\forall \rho \in \left(0; \frac{1}{K}\right]$ $\exists t(\rho)$ such that $\forall \tau > t(\rho)$ the unique solution of the problem

(10.48) $Q(\{p_k\}, \tau) \to \min\limits_{\{p_k \geq \rho\}: \sum_{k=1}^{K} p_k = 1}$

is the uniform partition.

Proof of Proposition 13. Let us state an intermediate lemma.

<u>Lemma 1.</u> $\forall \rho \in \left(0; \frac{1}{K}\right]$ $\exists t(\rho)$ such that $\forall \tau > t(\rho)$ $Q(\{p_k\}, \tau)$ is a strictly convex function of its variables $\{p_k\}$.

Proof of Lemma 1. Fix an arbitrary $k = \overline{1, K}$ and (omitting the index $k$) let us show that $\forall \rho \in (0; 1/K]$ $\exists t(\rho)$ such that $\forall \tau \geq t(\rho)$ the function $G(p) = p^2 (1 - p)^t$ is convex in $p$. We compute the second derivative of the function $G(\cdot)$:

(10.49) $\frac{d^2 G(p)}{dp^2} = (1 - p)^{t - 2} [2 (1 - p)^2 - 4 p t (1 - p) + p^2 t (t - 1)]$.

As $t(\rho)$ let us take the root of the quadratic equation, maximal with respect to $t \geq 2$,

(10.50) $\forall p \in [\rho; 1 - \rho]$ $2 (1 - p)^2 - 4 p t (1 - p) + p^2 t (t - 1) = 0$.

Equation (10.50) has a nonnegative solution, since the coefficient of the term of the highest degree in $t$ (the quadratic one) is strictly positive.

Obviously, any $\tau \geq t(\rho)$ satisfies the system of inequalities: $\forall p \in [\rho;\ 1 - \rho]\ \frac{d^2G(p)}{dp^2} > 0$. Consequently, by the continuity in $t$ of the right-hand side of expression (10.49) $\forall p \in [\rho;\ 1 - \rho]$, $\forall \tau > t(\rho)\ \frac{d^2G(p)}{dp^2} > 0$.

Thus each summand $\sum_{k=1}^{K} (p_k)^2(1 - p_k)^t l$ is a convex function of $p_k$ (the Lipschitz constant is nonnegative by definition). Consequently, their sum is a convex function as well. Lemma 1 is proved.

Let us return to the proof of Proposition 13. Fix an arbitrary $t > 0$. Suppose $\{q_k\}$ is a solution of problem (10.48) for $t \geq t(\rho)$, and there exists a pair $i, j \in \overline{1, K}$ such that $i \neq j$ and $q_i \neq q_j$. For definiteness let $j > i$. By the strict convexity of the objective function

$$Q(\{q_k\}, t) > Q(q_1, \ldots, q_{i-1}, \frac{q_i+q_j}{2}, q_{i+1}, \ldots, q_{j-1}, \frac{q_i+q_j}{2}, q_{j+1}, \ldots, q_K, t),$$

which contradicts the assumption made. Consequently, in the optimal solution all the $\{q_k\}$ are identical. The uniqueness of this optimal solution follows from the strict convexity of the objective function. Proposition 13 is proved.

Note that the solution of problem (10.48) does not depend on the Lipschitz constant $l$.

Example 10.1. Let $K = 2$. The graph of the dependence $Q(p, t)$ is shown in Fig. 24.

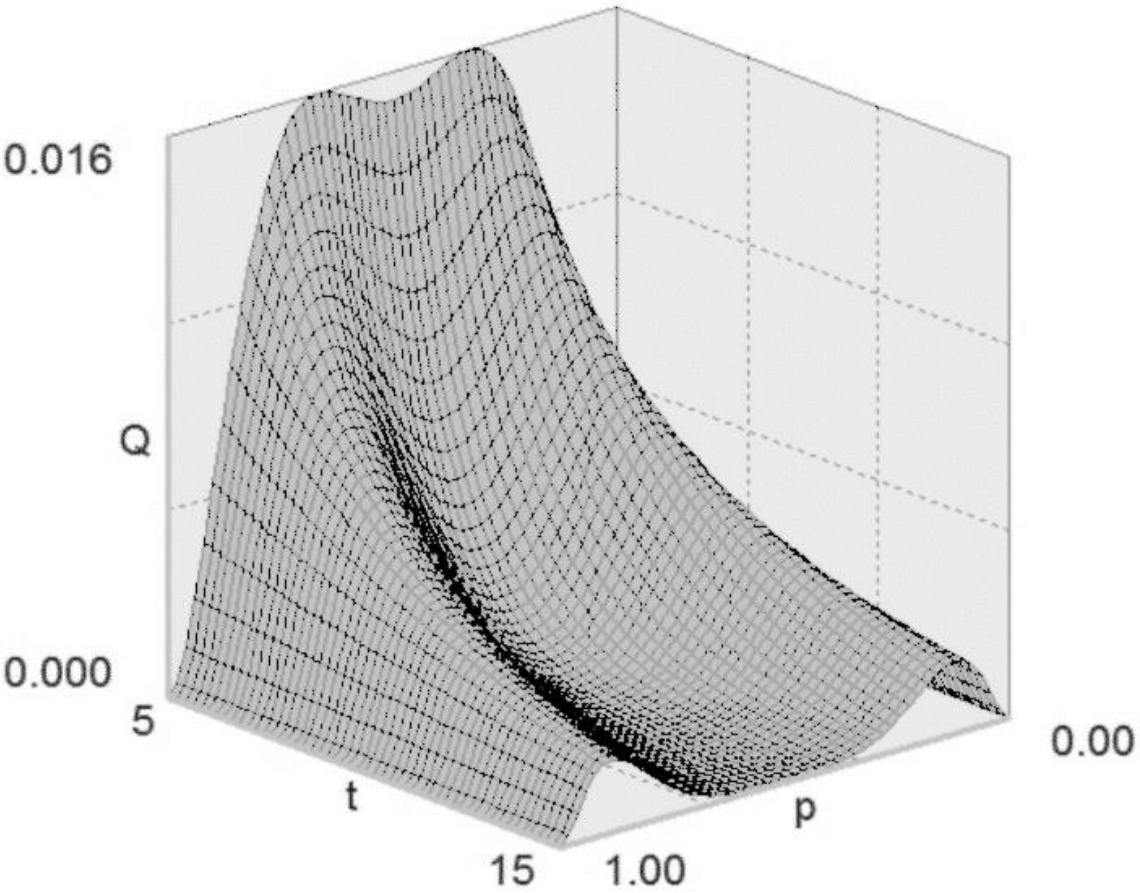

*Fig. 24. The graph of Q(p, t) in Example 10.1*

The result of Proposition 13 can be generalized to the following case. Let $C_k(p_k)$ be the agent's “losses” at the first realization of the $k$-th state of nature (the *costs* of finding the decision optimal in that situation). These “costs” can be defined as the computational complexity of finding the optimal decision in the corresponding situation. As shown in Chapter 4, the corresponding “computational costs” grow linearly or, as a rule, superlinearly in the “size” of the region over which the optimization is carried out.

Then the problem of finding the partition of the set of possible states of nature (the unit interval) into $K$ subsets that is optimal (in the sense of the minimum expected losses at time $t$) has the form

$$(10.51)\ Q_C(\{p_k\}, t) = \sum_{k=1}^{K} C_k(p_k) p_k (1 - p_k)^t \rightarrow \min_{\{p_k \geq \rho\}: \sum_{k=1}^{K} p_k = 1}.$$

<u>Corollary 1.</u> If the functions $C_k(\cdot)$ take strictly positive values and have bounded first and second derivatives, $k = \overline{1, K}$, then $\forall \rho \in (0;\ 1/K]\ \exists t(\rho)$ such that $\forall \tau > t(\rho)$ the unique solution of problem (10.51) is the uniform partition.

The proof of Corollary 1 differs from that of Proposition 13 only in that, instead of the function $G(p)$, one must study the function $G_C(p) = C(p)\ p\ (1 - p)^t$. We compute the second derivative of the function $G_C(\cdot)$:

$$(10.52)\ \frac{d^2 G_C(p)}{dp^2} = (1 - p)^{t-2}\ [C''(p)\ p\ (1 - p)^2 +$$

$$+ 2\ C'(p)\ (1 - p)\ (1 - p - p\ t + + C(p)\ p\ t\ (t - 1)].$$

By the conditions of Corollary 1, the coefficient of the term of the highest degree in $t$ (the quadratic one) in the right-hand side of expression (10.52) is strictly positive, and the remaining coefficients are bounded. The validity of Corollary 1 is proved.

Now suppose that at the repeated and subsequent realizations of the $k$-th state of nature the agent receives a “*payoff*” $H_k(p_k)$. The problem of finding the partition of the set of possible states of nature (the unit interval) into $K$ subsets that is optimal (in the sense of maximizing the expected utility – the “difference” between the “payoff” and the “costs” – at time $t$) has the form

53

$$= \sum_{k=1}^{K} p_k \{[1 - (1 - p_k)^t]\ H_k(p_k)\ -\ C_k(p_k)(1 - p_k)^t\ \} \rightarrow$$

$$\max_{\{p_k \geq \rho\}: \sum_{k=1}^{K} p_k = 1}.$$

<u>Theorem 2 (*on optimal standard solutions*) [40].</u> If the function $H_k(\cdot)$ is such that the function $x\ H_k(x)$ is strictly concave for $x \in [0;\ 1]$, and the function $C_k(\cdot)$ satisfies the conditions of Corollary 1, $k = \overline{1, K}$, then $\forall \rho \in (0;\ 1/K]$ $\exists t(\rho)$ such that $\forall \tau > t(\rho)$ the unique solution of problem (10.53) is the uniform partition.

Proof of Theorem 2. By the conditions of the theorem and Corollary 1, each of the summands in the efficiency criterion (10.53) is a strictly concave function (as the difference of a strictly concave and a strictly convex function). Consequently, $Q_{H,C}(\{p_k\}, t)$ is a concave function of $\{p_k\}$. Analogously to the proof of Proposition 13, one can show that identical values of $\{p_k\}$ are optimal. Theorem 2 is proved.

Proposition 13 states that for any threshold there is a moment of time starting from which the uniform probability distribution minimizes the expected error of the agent's decisions. A natural question is whether the “converse” claim holds: that for some sufficiently large moments of time there exists a threshold at which the uniform distribution is optimal. The following proposition answers this question in the affirmative.

Proposition 14. $\forall t \geq \left[2K - \frac{3}{2} + \sqrt{2(K^2 - K - 1)}\right] \exists \rho(t) \leq 1/K$ such that one of the solutions of the problem

$$(10.54)\ Q(\{p_k\}, t) \to \min_{\{p_k \geq \rho(t)\}: \sum_{k=1}^{K} p_k = 1}$$

is the uniform partition.

The proof of Proposition 14 is trivial, since it is easy to verify that under its conditions, for $\rho(t) = 1/K$, the “convexity condition” holds (see also expressions (10.49), (10.50), and (10.52)):

$$2\,(1 - K)^2 - 4\,t\,(1 - 1/K) / K + t\,(t - 1) / K^2 \geq 0.$$

So far the number $K$ of pairwise distinct states of nature has been fixed. Let us investigate how the expected error depends on this number – that is, consider the problem of finding the optimal value of $K$. By Proposition 13 and Theorem 2 it suffices to confine ourselves to the class of uniform distributions. From the analysis of expression (10.47) the validity of the following proposition follows.

Proposition 15. For any $t \geq 0$ there exists a unique worst (error-maximizing) value $K_*(t) = t + 1$.

Example 10.2. Fig. 25 shows the graph of the dependence (10.47) for $t = 50$; $K_* = 51$.

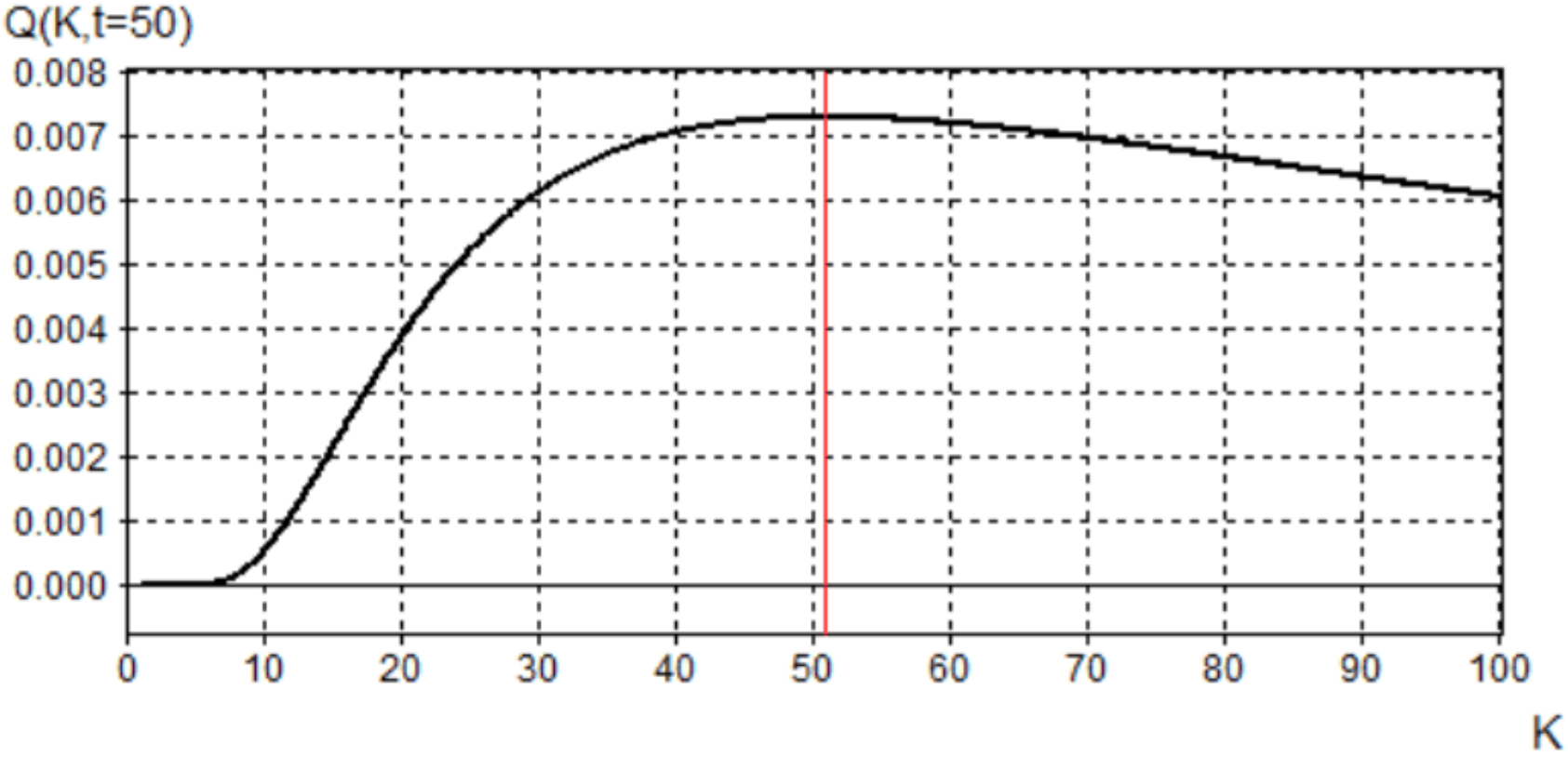

*Fig. 25. The graph of $Q(K, t = 50)$ in Example 10.2*

The minimum of the error (10.47) is attained either at small or at sufficiently large values of $K$; consequently, besides the magnitude of the error, additional criteria must be taken into account – for example, the limitations of the agent's cognitive capabilities, the dependence of the learning level on the number of states of nature, and others.

Indeed, so far we have used the expected error as the efficiency criterion (see the optimization criterion in problem (10.46)). Let us now take as the criterion the learning level – the probability that a state of nature already known to the agent is realized (see (10.44)).

<u>Example 10.3.</u> In the case of the uniform distribution, the dependence of the expected learning level on $K$ has the form:

(10.55) $L(K, t) = 1 - (1 - \frac{1}{K})^t$.

The graph of the dependence (10.55) is shown in Fig. 26.

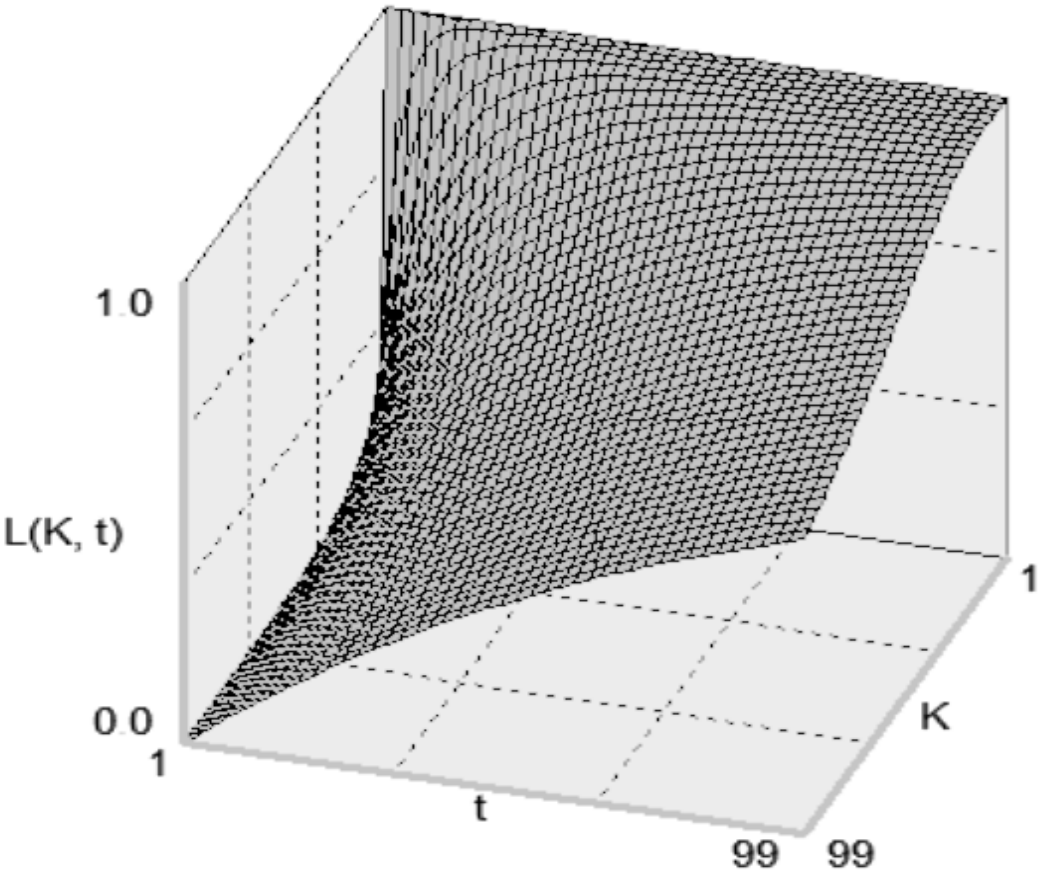

*Fig. 26. The graph of L(K, t) in Example 10.3*

For the problem of maximizing the expected learning level

$$(10.56)\ L(\{p_k\}, \tau) = 1 - \sum_{k=1}^{K} p_k (1 - p_k)^{\tau} \rightarrow \max_{\{p_k \geq \rho\}: \sum_{k=1}^{K} p_k = 1}$$

one can prove (by writing out the convexity conditions for the summands) the following analogue of Proposition 13.

<u>Proposition 16.</u> $\forall \rho \in \left(0; \frac{1}{K}\right]\ \exists\ t(\rho) = \frac{2}{\rho} - 1$ such that $\forall \tau > t(\rho)$ the unique solution of problem (10.56) is the uniform partition.

From expression (10.55) it follows that for any fixed moment of time the value of the learning level decreases as $K$ grows (see also Fig. 26), while the dependence of the error on this parameter has, by Proposition 15, a point of maximum. One might ask why not choose K = 1, that is, assume that only one state of nature is possible. Such an assumption, however, would remove any dependence of the studied system's behavior on the states of nature altogether. It therefore seems reasonable to assume that the number $K_0$ of <u>fundamentally different</u> states of nature (requiring qualitatively different reactions from the agent) is known a priori. This number, on the one hand, can be determined from objective regularities or retrospective data (in the case of measurable uncertainty about the states of nature), or determined heuristically/expertly (in the case of true uncertainty about the states of nature). On the other hand, this number explicitly imposes a lower bound on the possible value of the number of distinct states of nature: $K \geq K_0$, and must be consistent with the value of the “threshold” $\rho$: $\rho \leq \frac{1}{K_0}$.

Let us now analyze which factors may restrain an unbounded increase of the parameter $K$. The “natural” bounds on $K$:

– from $p_k \geq \rho$ it follows that $K \leq 1 / \rho$;

– from Proposition 13 it follows that $t(\rho) \geq 2K - 1$;

– if $\delta$ is the “threshold” of the agent's discrimination of goal-function values, then $K \leq l / \delta$.

Thus, the rational course is to partition the set of possible states of nature into a number of equiprobable “situations” (for which, within technology development, the agent seeks optimal or standard solutions) that exceeds the lower bound $K_0$, strikes a reasonable compromise between the expected error and the learning level (at the given moment of time), and satisfies the upper bounds listed above.

Consider an example of the formulation of an optimization (“managerial”) problem. Suppose that, for given $K_0$, $l$, and $\rho$, it is required to reach by time $\tau$ the required value of the learning level $L_{\text{req}}$ while keeping the expected error at most $\varepsilon$. Within Proposition 13, this system of requirements is consistent if there exists a positive integer $K$ satisfying the following system of inequalities (see also expressions (10.47) and (10.55)):

$$(10.57) \begin{cases} K_0 \leq K \leq \frac{1}{\rho}, \\ 1 - (1 - \frac{1}{K})^{\tau} \geq L_{\text{req}}, \\ \frac{l}{K} (1 - \frac{1}{K})^{\tau} \leq \varepsilon. \end{cases}$$

From the result of Proposition 15 it follows that for $K_0 \leq K_*(\tau)$ it suffices to check whether the value $K = K_0$ satisfies system (10.57) (choosing larger values of $K$ makes no sense, since that would both lower the learning level and increase the expected error); while for $K_0 > K_*(\tau)$ one must search for admissible values of the parameter $K$.

**Brief conclusions.** The main result of this chapter is that the exponential, logistic, and hyperbolic curves, classical for learning theory, are special cases of a single self-learning model, corresponding to different forms of the dependence of the mastering intensity on the attained learning level: a constant intensity yields the exponential; an intensity proportional to the learning level, the logistic curve; one decreasing as the learning level grows, the hyperbolic curve. The same model describes curves with an intermediate plateau and curves with forgetting, as well as group learning with the exchange of experience.

In learning-control problems, the central result is that the uniform partition of the set of possible states of the external environment is asymptoti-cally optimal: starting from a certain moment of time, this partition minimizes the expected error of the subject's decisions (Proposition 13), minimizes the entropy (Theorem 1), maximizes the learning level (Proposition 16), and remains optimal when the costs of developing standard solutions and the payoffs from their application are taken into account (Corollary 1 and Theorem 2). The result is nontrivial: the maximal diversity of initial situations turns out to be optimal. It has also been established that the worst (expected-error-maximizing) number of distinguished situations exceeds the number of the current period by one (Proposition 15), and that for any time dependence of the resources there exists a constant value of them leading to a time to reach the required learning level that is no greater (Proposition 10).

For the problem of the transition from developing a technology to its productive use, the optimality of a threshold strategy with a single switching has been proved: while the technology's development level is below the threshold value, design should continue, after which one should pass to implementation (Propositions 11 and 12); the optimal strategy turns out to be independent of the length of the planning horizon, which affects only the magnitude of the obtained effect. The problems of allocating resources among the nodes of a technology network admit an analytical solution for aggregable (sequential–parallel) networks; their generalization to networks of arbitrary structure remains a promising direction for further research.

# CHAPTER 11. EXPONENTIAL, LOGISTIC, AND GENERALIZED LEARNING CURVES

This chapter systematizes the kinds of learning curves generated by the general model of experience formation under various probability distributions of the states of the external environment, and studies the mean learning time. The logic of the chapter is the reverse of that of the survey Chapters 3–6, where the learning curve was postulated; here it is computed, and the starting object is the structure of the external environment.

Section 11.1 considers three cases in succession: the uniform distribution of the possible states of the external environment, which yields the classical exponential learning curve with the learning rate expressed explicitly through the number of distinguished states; a distribution with several highly probable and a multitude of uniformly low-probability states, which yields a two-phase curve that asymptotically passes into the exponential one; and a “noisy uniform” distribution on a large set of states, which yields a generalized curve whose behavior is determined by the degree of difference among the probabilities.

Section 11.2 is devoted to the mean time to reach the required learning level. The problem reduces to finding the mean time of the first attainment of a given set of states by a Markov chain; an expression of general form is obtained, valid for an arbitrary probability distribution of the states of the external environment, along with its explicit form for the uniform distribution.

## 11.1. Approximations of the Learning Curve

Let us consider the possible approximations of the learning curve $E[L_t]$ depending on the form of the distribution of the possible states of the external environment $P = \left\{p_k;\ k = \overline{1,\ K};\ \sum_{k=1}^{K} p_k = 1\right\}$.

A) **The uniform distribution** of the possible states of the external environment $P$. To simplify the derivations, denote $\delta = 1 / K$; then

$$
\begin{aligned}
(11.1)\ E[L_t] = 1 - \sum\nolimits_{k=1}^{K} p_k (1 - p_k)^t &= 1 - \sum\nolimits_{k=1}^{K} \delta (1 - \delta)^t = \\
&= 1 - (1 - \delta)^t = 1 - \exp(-\gamma t),
\end{aligned}
$$

where $\gamma = \ln(1 + 1 / (K - 1))$ is the rate of change of the learning level – the *learning rate* [46].

The *exponential learning curve* (11.1) (its difference analogue: $E[L_t] = E[L_{t-1}] + \gamma (1 - E[L_{t-1}]) = \gamma + (1 - \gamma) E[L_{t-1}]$) is a textbook curve of learning theory (see the survey in [218] and Chapters 1–6, as well as the pioneering work [130]). At the same time, for the model under consideration it is a special case corresponding to the uniform distribution of the states of the external environment. Moreover, as shown in [45] and in the previous chapter of this work, the uniform distribution of the states of nature (uncertainty factors) maximizes the expected value of the learning level.

The mean run length in the case of the uniform distribution grows exponentially, $N_t = \exp(\gamma t) - 1$, which is intuitively obvious: as the learning level grows and an ever larger share of the states of the external environment is “mastered,” obtaining new knowledge requires ever greater efforts to “search” for new states.

The difference equation for $N_t$ has the simple form $N_{t+1} = \exp(\gamma)N_t + (\exp(\gamma) - 1)$ – the mean run length grows multiplicatively.

For $K \gg 1$ the learning rate is

$$\gamma = \ln(1 + 1/(K - 1)) \approx 1/(K - 1) \approx 1/K,$$

and

(11.2) $E[L_t] \approx 1 - \exp(-t/K)$.

B) **The ($n$, $\delta$) distribution** – with several ($n$) equally highly probable states and the remaining ($K - n$) equally low-probability ($\delta \ll 1/K$) states:

(11.3) $P = \left\{p_k = (1 - \delta(K - n))/n,\ k = \overline{1,n};\ p_k = \delta,\ k = \overline{n+1,K}\right\}$.

It makes sense to consider the case in which the probabilities $(1 - \delta(K - n))/n$ of the first group of states are substantially greater than the probabilities $\delta$ of the second group; the case in which the probabilities differ insignificantly is approximated by the uniform distribution (see above). That is, $(1 - \delta(K - n))/n \gg \delta$, which means that $K\delta \ll 1$. Let us find the learning curve for this case:

$$E[L_t] = 1 - \sum_{k=1}^{K} p_k(1 - p_k)^t =$$

$$= 1 - \sum_{k=1}^{n} \frac{1-\delta(K-n)}{n}\left(1 - \frac{1-\delta(K-n)}{n}\right)^t - \sum_{k=n+1}^{K} \delta(1 - \delta)^t,$$

that is,

$$E[L_t] = 1 - (1 - \delta(K - n))\left(1 - \frac{1}{n} + \frac{(K-n)}{n}\delta\right)^t - (K - n)\delta(1 - \delta)^t.$$

For large $t$ (since $\delta \ll 1/K$ and $n < N$, we have $(1 - 1/n) < (1 - \delta)$), case (11.3) tends to the previous one (the uniform distribution):

$$E[L_t] \approx 1 - (K - n)\delta(1 - \delta)^t.$$

For small $t$, the following approximation is obtained:

$$E[L_t] \approx 1 - (1 - \delta(K - n)) \left(1 - \frac{1}{n} + \frac{(K-n)}{n}\delta\right)^t.$$

C) **The “noisy uniform” distribution** on a “large” set of regions of possible states of the external environment:

(11.4) $P = \left\{p_k;\ k = 1, 2, \ldots, K;\ \sum_{k=1}^{K} p_k = 1;\ p_k \ll 1;\ K \gg 1\right\}.$

For small $t$, the learning curve is approximated as follows:

(11.5) $E[L_t] = 1 - \sum_{k=1}^{K} p_k(1 - p_k)^t \approx 1 - \sum_{k=1}^{K} p_k(1 - tp_k) =$

$$= 1 - \sum_{k=1}^{K} p_k + t \sum_{k=1}^{K} p_k^2 = t \sum_{k=1}^{K} p_k^2,$$

that is, it grows linearly in time $t$ at the rate $\sum_{k=1}^{K} p_k^2$.

For large $t$, two variants of the learning curve's behavior are possible. If all the regions of possible states of the external environment are roughly equivalent and the probabilities differ insignificantly – that is, $p_k \approx 1/K;\ k = \overline{1, K}$ – then estimate (11.2), obtained for the uniform distribution, holds. If there is some number ($n$) of substantially different regions, then approximation B is adequate: $E[L_t] \approx 1 - \left(1 - \frac{n}{K}\right)\left(1 - \frac{1}{K}\right)^t$.

Note that the analytical expressions (11.1), (11.2), and (11.5), as well as the properties of the learning curve $E[L_t]$ in the described model, correspond in a certain sense to many known models of learning (see Chapters 1–6). However, the known models postulate the law of change of the learning curve, or the equations describing it, whereas the proposed model describes the learning–development process itself, and the equations and properties of the learning curve follow from the analysis of the model.

## 11.2. Mean Learning Time

Let us obtain an expression for the mean time to reach the *required level* $L_{\text{req}} \in (0; 1)$ of learning (of the readiness, the maturity of the technology) – that is, the mean value of the moment of time $t$ at which

$$L_t = \sum_{k=1}^{K} x_{kt} p_k \geq L_{\text{req}}.$$

To this end, we study the behavior of the Markov chain $y_t$ and the probability distributions of the states $q_{it} = \Pr(y_t = i)$. It was shown in [40] that the initial (at $t = 0$) distribution is $q_0 = (1, 0, \ldots, 0)$ and $q_t = q_{t-1}\Pi$ for any $t > 0$, $q_t = e_0 \Pi^t = (1, 0, 0, \ldots, 0)\ \Pi^t$.

The matrix $\Pi$ is (upper) triangular, whence several properties of the matrix $\Pi^t$ follow:

1. the determinant of the matrix $\Pi$ (denote it $\Delta\Pi$) is the product of the diagonal elements $\Delta\Pi = \prod_{i=1}^{I} \pi_{ii}$;

2. $\Pi^t$ is also (upper) triangular (this follows directly from the matrix multiplication formula);

3. the diagonal elements of the matrix $\Pi^t$ are the powers of the diagonal elements of the matrix $\Pi$, i.e., $\pi_{ii}^t = (\pi_{ii})^t$;

4. the determinant of the matrix $\Pi^t$ is the power of the determinant of $\Pi$, i.e., $\Delta\Pi^t = (\Delta\Pi)^t = \left(\prod_{i=1}^{I} \pi_{ii}\right)^t$.

Let us form a “mask” – a column vector $r$ of the same dimension as the row vector $q_t$ – by the following rule:

$$r_i = \begin{cases} 1, \text{if } \sum_{k=1}^{K} b(i,k)\, p_k < L_{\text{req}} \\ 0, \text{if } \sum_{k=1}^{K} b(i,k)\, p_k \geq L_{\text{req}} \end{cases}.$$

Such a mask vector “selects” the states of the process $y_t$ corresponding to learning levels below the required one. Then, at each moment of time, the probability that the learning level has reached or exceeded the given level equals $\Pr(L_t \geq L_{\text{req}}) = 1 - q_t\, r$ or $\Pr(L_t < L_{\text{req}}) = q_t\, r$. The probability that the moment $t_{\text{rch}}$ of reaching the required learning level exceeds the current one is $\Pr(t_{\text{rch}} > t) = q_t r$, or the probability that the level has already been reached is $\Pr(t_{\text{rch}} \leq t) = 1 - q_t r$. Obviously, $r_I = 0$; then, by monotonicity, the probabilities $\Pr(L_t < L_{\text{req}}) = \Pr(t_{\text{rch}} > t)$ are majorized by the function $t^{K-1}\nu^t$ for $t \to \infty$. We obtain:

$$\Pr(t_{\text{rch}} > t) = \sum_{i=0}^{I} r_i\, q_t < \sum_{i=0}^{I} r_i \alpha t^{K-1} \nu^t = \left(\alpha \sum_{i=0}^{I} r_i\right) t^{K-1} \nu^t.$$

We use the expression $q_t = e_0\, \Pi^t$; then $\Pr(t_{\text{rch}} > t) = q_t r = e_0 \Pi^t r$. Since $\Pr(t_{\text{rch}} > t - 1) = \Pr(t_{\text{rch}} = t) + \Pr(t_{\text{rch}} > t)$, we have $\Pr(t_{\text{rch}} = t) = \Pr(t_{\text{rch}} > t - 1) - \Pr(t_{\text{rch}} > t)$.

For the mean time the following expression holds:

$$\overline{t}_{\text{rch}} = \sum_{t=0}^{\infty} t \Pr(t_{\text{rch}} = t) =$$

$$= \sum_{t=0}^{\infty} t\, (\Pr(t_{\text{rch}} > t - 1) - \Pr(t_{\text{rch}} > t)).$$

Since $\Pr(t_{\text{rch}} > t)$ are majorized by $t^{K-1}\nu^t$ for $t \to \infty$, the series $t \Pr(t_{\text{rch}} > t)$ converges and its sum $\sum_{t=0}^{\infty} t \Pr(t_{\text{rch}} > t)$ is finite; then

$$\overline{t}_{\text{rch}} = \sum_{t=0}^{\infty} t \left(\Pr(t_{\text{rch}} > t-1) - \Pr(t_{\text{rch}} > t)\right) =$$

$$= \sum_{t=0}^{\infty} (t+1) \Pr(t_{\text{rch}} > t) - \sum_{t=0}^{\infty} t \Pr(t_{\text{rch}} > t) = \sum_{t=0}^{\infty} \Pr(t_{\text{rch}} > t)\,.$$

So we obtain:

(11.6) $\overline{t}_{\text{rch}} = \sum_{t=0}^{\infty} \Pr(t_{\text{rch}} > t) = \sum_{t=0}^{\infty} e_0 \Pi^t r = e_0 \left(\sum_{t=0}^{\infty} \Pi^t\right) r = e_0 (E - \Pi)^{-1} r$,

where $E$ is the identity matrix of the same dimension as the matrix $\Pi$. The existence of the inverse matrix $(E - \Pi)^{-1}$ follows from the fact that the matrix $(E - \Pi)$ is (upper) triangular, all its diagonal elements can be found from the expression for $\pi_{ij}$ above, and their product is greater than zero.

The above considerations substantiate the validity of the following proposition.

<u>Proposition 17 [40].</u> For any Markov chain, the mean time of the first attainment of a state from a given set equals $\overline{t}_{\text{rch}} = \sum_{t=0}^{\infty} \Pr(t_{\text{rch}} > t)$. If this series converges, then $\overline{t}_{\text{rch}} = e_0 (E - \Pi)^{-1} r$.

Expression (11.6) makes it possible to obtain the values of $\overline{t}_{\text{rch}}$ analytically in the general case, depending on the probability distribution of the possible states of the external environment $P = \{p_k;\ k = 1, 2, \ldots, K\}$ (the $p_k$ enter expression (11.6) through the matrix $\Pi$) and on the required learning level ($L_{\text{req}}$ is taken into account through the vector $m$). However, expression (11.6) is not transparent: neither the probabilities $p_k$ nor the level $L_{\text{req}}$ enter it explicitly. Moreover, the considerable dimension of the matrix $\Pi$ ($2^K \times 2^K$) hampers its practical use.

In a number of cases simpler and more transparent expressions can be obtained; let us consider one of them – the *uniform distribution* $P = \left\{p_k = 1/K = \delta;\ k = \overline{1, K}\right\}$ of the possible states of the external environment. In this case, instead of the Markov chain $y_t$ taking the values $i = 0, 1, \ldots, I$, we consider the chain $y_t$ whose values correspond to the number of states of the external environment for which the technology has already been checked; that is, $y_t$ takes values from 0 to $K$. Then $L_t = \delta y_t$, and the transition probabilities take the form:

$$\pi_{ij} = \begin{cases} 0 & \text{for } j < i \text{ or } j > i + 1 \\ 1 - \delta i & \text{for } j = i + 1 \\ \delta i & \text{for } j = i \end{cases} \quad \text{for } i = 0,1,\ldots,K.$$

Then the matrix $(E - \Pi)$ is (upper) triangular, banded, with elements:

$$\varepsilon_{ij} = \begin{cases} 0 \text{ for } j < i \text{ or } j > i + 1 \\ 1 - \delta i \text{ for } j = i \\ \delta i - 1 \text{ for } j = i + 1 \end{cases} \quad \text{for } i = 0,1,\ldots,K.$$

The inverse matrix $(E - \Pi)^{-1}$ is also (upper) triangular, with elements:

$$\varepsilon_{ij}^{-} = \begin{cases} 0 \text{ for } j < i \\ (1 - \delta i)^{-1} \text{ for } i \leq j < K \\ 1 \text{ for } j = K \end{cases} \text{for } i = 0,1,\ldots,K.$$

The operation $(1,0,0,\ldots,0)(E - \Pi)^{-1} r$ “cuts out” the first row of the matrix $(E - \Pi)^{-1}$ and sums those elements of this row for which $\sum_{k=1}^{K} x_k p_k < L_{\text{req}}$. In the case of the uniform distribution under consideration, the first $L_{\text{req}}/\delta = K\, L_{\text{req}}$ elements are summed; then the mean time to reach the required level $L_{\text{req}}$ equals:

$$\overline{t}_{\text{rch}} = \sum_{i=0}^{K L_{\text{req}}} (1 - \delta i)^{-1} = \sum_{i=0}^{K L_{\text{req}}} \frac{K}{K - i}.$$

Let us obtain a compact approximation of $\overline{t}_{\text{rch}}$ for $K \gg 1$:

$$\overline{t}_{\text{rch}} = \sum_{i=0}^{K L_{\text{req}}} \frac{K}{K - i} = K \sum_{i=0}^{K L_{\text{req}}} \frac{1}{1 - K^{-1} i} K^{-1} \approx K \int\limits_{0}^{K L_{\text{req}}} \frac{1}{1 - K^{-1} x} K^{-1} dx =$$

$$= | - K \ln(1 - K^{-1} x)_{0}^{K L_{\text{req}}} = -K \ln(1 - L_{\text{req}}),$$

i.e.,

(11.7) $\overline{t}_{\text{rch}} \approx -K \ln(1 - L_{\text{req}})$.

Note that expression (11.7) coincides with the approximate solution $\hat{t}$ of the equation (see expression (11.1)) $E[L_t] = 1 - (1 - \delta)^{\hat{t}} = L_{\text{req}}$, for which

$$\hat{t} = \frac{\ln(1 - L_{\text{req}})}{\ln(1 - \delta)} \approx -\frac{\ln(1 - L_{\text{req}})}{\delta} = -K \ln(1 - L_{\text{req}}).$$

So, in this and the preceding sections we have considered the properties of the process of developing/mastering a technology component, of the learning level, and of the learning time.

**Brief conclusions.** This chapter has established a correspondence between the structure of the external environment and the shape of the learning curve: to the uniform occurrence distribution of situations corresponds the exponential curve; to a distribution with a distinguished group of highly probable situations, a two-phase curve in which the rapid initial mastering of frequent situations gives way to the slow mastering of rare ones. At large times all the cases considered converge asymptotically to the exponential; the differences show up in the initial segment, where the bulk of experimental observations is concentrated.

An expression has been obtained for the mean time to reach the required learning level through the fundamental matrix of the corresponding Markov chain (Proposition 17), valid for an arbitrary probability distribution of the states of the external environment. For the uniform distribution it takes a simple explicit form coinciding with the approximate solution of the equation for the exponential learning curve, which provides an independent consistency check of the model.

The main difference of the results obtained from the classical ones is that the known models postulated the shape of the learning curve and identified its parameters from experimental data, whereas here both the shape of the curve and its parameters are derived from the characteristics of the external environment and the learner. This makes it possible to predict the shape of the learning curve before the experiment, from the structure of the activity being mastered; the corresponding program is carried out in the next chapter for the practically most important class – power-law learning curves.

# CHAPTER 12. POWER-LAW LEARNING CURVES: NATURE AND ORIGINS

This chapter is based on the results obtained in [118]. The logic of the chapter is determined by the following contradiction. The mastering of simple operations is described, as a rule, by exponential learning curves, whereas the mastering of complex activity – production, professional, scientific – is almost always approximated by power-law curves, from the classical work of T. Wright [334] up to the modern scaling laws of neural networks. The question is how a composition of exponential curves can yield a power law.

The chapter proposes two independent answers. Section 12.1 shows that a power-law learning curve is obtained as the expectation of exponential curves whose rates are gamma-distributed; the power-law curve thereby describes the mastering of *collective* activity, or averaging over heterogeneous learners. Section 12.2 shows that a power-law curve also arises for a single subject if the occurrence of the situations requiring the application of one simple skill or another follows a power-law distribution; in that case it describes the mastering of complex activity.

Sections 12.3–12.7 are devoted to the empirical verification of both hypotheses. The hypothesis of the gamma distribution of learning rates is tested on data on the formation of cognitive skills (the Lumosity platform) and motor skills (sequential key pressing, reaction to visual stimuli, competitive swimming). The hypothesis of the power-law occurrence distribution of simple operations is tested on the material of debugging, assembly, and repair activity – using data on the frequencies of error reports, the types of parts of industrial products, and the types of breakdowns of cars, household appliances, and utility meters.

In the psychological theory of activity developed by A.N. Leontiev, activity is regarded as an integral, motivated system whose structure includes *actions* and *operations* [157]. An *action* is a process subordinated to a conscious goal; it is the main “building block” of activity. An *operation* is a way of performing an action, determined by the specific conditions; operations are formed as a result of the automatization of actions or their inclusion in broader structures. Operations arise from actions by their decomposition and can be performed collectively. For example, in production activity a complex action may break down into a series of operations performed by different people (a collective action) or by a single subject (a complex action).

In the mathematical theory of activity [190], the formation of experience, or *learning*, is understood as a process in the course of which a system (biological, technical, or abstract-logical) optimizes its actions to attain a given goal. To the process of experience formation in the performance of operations corresponds *iterative learning* (IL) – a kind of learning based on the system's repeated trials and errors aimed at a fixed goal under constant external conditions [218]. Mathematical models of IL describe the dynamics of the learning level by means of so-called *learning curves* (LCs). For example, an LC may reflect the dependence of the share of successful operations on time or on the number of repetitions.

So, according to [157], an action (collective or complex) is composed of operations. Hence, drawing a parallel with the mathematical theory of activity, the process of experience formation for collective or complex actions can be described by some combination of IL models for the operations “entering into” that action. Thus, from the standpoint of quantitative description, a collective or complex LC can be obtained by combining the individual LCs reflecting the mastering of the separate operations.

As an illustrative example, consider learning to repair household appliances. The action “repair the appliance” is complex and includes the operations of diagnostics, component replacement, soldering, and so on. A technician who frequently encounters broken mobile-phone screens attains a high skill level in this operation (i.e., performs it faster and makes fewer errors). However, the overall skill of repairing a phone (the complex action) remains low if the other operations (say, chip replacement) have not been mastered. A second example is the assembly operations carried out in production, as a set of joinings and fixings of parts and assemblies to obtain an integral article. Thus, the learning curve for a complex action is determined by the set of curves for each operation with allowance for the occurrence frequencies of the latter.

The most widespread learning curves are the exponential, logistic, and power-law ones – see the survey in Chapters 1–7, as well as Chapters 8–11 and [40, 218]. Textbook examples of the latter occur in ***production activity*** (the experience curves of Wright, who analyzed the labor productivity of industrial workers, including on assembly lines – that is, the result was a complex article, the time expenditures of several workers[8] on whose production are described by a *power-law curve* (*power law of practice*) [98, 200, 232, 334]) and in *scientific activity*.

In scientific activity (since even for an individual subject it is complex in character), even the individual productivities of scientists (measured, say, by the number of their publications per unit time) are described by a power-law distribution (the Pareto [230] or Zipf–Pareto distribution).

[8] *A similar situation probably also occurs in the formation of complex motor skills in an individual.*

Power-law learning curves in production activity have been the subject of numerous studies, starting from the aforementioned work of T. Wright (1936) – including studies allowing for the specifics of various enterprises and industries [20], up to knowledge management in an organization and the optimization of its functioning [21, 83].

The task of this chapter is to describe the nature of power-law learning curves by constructively substantiating their emergence in complex activity as a composition of the learning curves describing the simpler operations that are the elements of that activity. The logic of the main results is presented in Fig. 27, where two branches of reasoning are considered (a third possible branch corresponds to the approach of [163], not considered by us in detail, where the power law was derived from solving the problem of minimizing retrievals of information from memory; a fourth – to Bayesian models of information “updating” or Kalman filtering models [37, 196]).

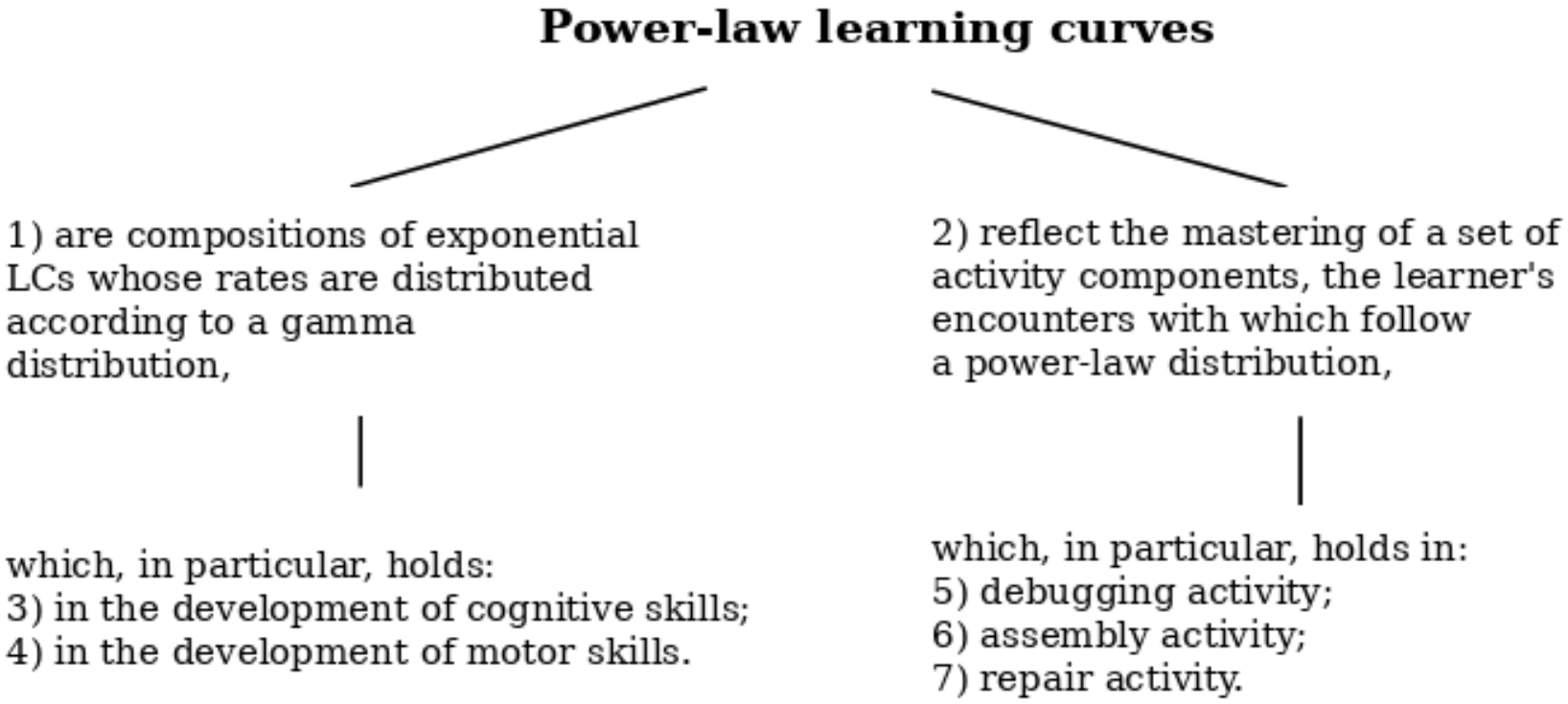

*Fig*. 27. *The logic of the main results* [118]

The seven items/claims given in Fig. 27 are successively substantiated and analyzed below. Items 1 and 2 of Fig. 27 require theoretical substantiation; items 3–7, the use of experimental data. Section 12.1 substantiates item 1; Section 12.2, item 2; Section 12.3 is devoted to substantiating items 3 and 4; Section 12.4, to substantiating items 5, 6, and 7.

## 12.1. The Power-Law Learning Curve as a Composition of Exponentials

From the standpoint of A.N. Leontiev's model, an action is a set of operations. Learning operations is, as a rule, described by exponential or (more rarely) logistic LCs, while the mastering of complex or collective activity is described by power-law ones. This is confirmed by many examples. However, the law by which a power-law LC can result from a set of exponential LCs is not obvious – see item 1 of Fig. 27.

Above we considered the following continuous-time learning model – the differential equation for the learning level $x(t) \in [0;\ 1],\ t \geq 0$:

(12.1) $\dot{x}(t) = \gamma(1 - x)\tilde{p}(x)$

with initial condition $x(0) = \lambda \in [0; 1)$, where $\gamma > 0$, $\tilde{p}(\cdot): [0; 1] \rightarrow (0; A]$ is a continuous function, with $0 < A < +\infty$ (if $\tilde{p}$ is interpreted as a probability, then $A = 1$).

The LC in learning models can be interpreted as the probability that by time $t$ the learner has mastered the technology component and will perform the “correct” action; it can also be interpreted as the cumulative distribution function of the (exponential) mastering time.

By varying $\tilde{p}(\cdot)$, one can obtain from (12.1) various learning curves as solutions of the corresponding differential equations. Consider the following special cases.

The *exponential learning curve* (the “degenerate case” – $\tilde{p}(x) \equiv 1$), i.e., (12.1) takes the form:

(12.2) $\dot{x}(t) = \gamma(1 - x)$,

and the corresponding LC for $\lambda = 0$:

(12.3) $x_E = 1 - e^{-\gamma t}$.

The *logistic learning curve* ($\tilde{p}(x) = x$, $\lambda > 0$), i.e., (12.1) takes the form:

(12.4) $\dot{x}(t) = \gamma x(1 - x)$,

and the corresponding LC:

(12.5) $x_L(t) = \frac{1}{1+\left(\frac{1}{\lambda}-1\right)e^{-\gamma t}}$.

The *power-law learning curve* ($\tilde{p}(x) = (1 - x)^a$ for $a > 0$), i.e., (12.1) takes the form:

(12.6) $\dot{x}(t) = \gamma(1 - x)^{1+a}$,

and the corresponding LC:

(12.7) $x_P(t) = 1 - \left[\frac{1}{\alpha\gamma t+\frac{1}{(1-x(0))^{\alpha}}}\right]^{\frac{1}{\alpha}}$,

in the special case (for $x(0) = 0$):

$$(12.8)\; x_P(t) = 1 - \frac{1}{(1 + a\,\gamma\,t)^{1/a}}.$$

Note that as $\alpha \to 0$ the nonlinear differential equation (12.6) “passes” into the linear equation (12.2), and the power-law learning curve (12.8) as $\alpha \to 0$ tends to the exponential learning curve (12.3). Thus, **the exponential learning curve is a “limiting case” of the power-law one**.

The exponential and power-law learning curves have substantially different qualitative and quantitative properties (see in [123] a survey of which experimental data are better approximated by which class of LCs). Nevertheless, there is an interrelation between them: **if one takes a mixture of exponential distributions using the gamma distribution as the mixing one, the result is a power-law distribution** (more precisely, the K. Lomax distribution [164]). This claim is proved in [192] (see also [10, 122, 193]).

Proposition 18. If the parameters $\gamma$ of the exponential LCs (12.3) are described by a gamma distribution with parameters $\alpha$ and $s$, then the power-law LC obtained as the expectation of the exponentials takes the form $1 - (s \cdot t + 1)^{-\alpha}$.

The proof of Proposition 18 is given in [118].

In the transition from the exponential to the power-law distribution considered here, a natural question arises as to why the parameter of the former should be described by the gamma distribution[9]? Several approaches to answering this question are possible.

The first: many individual characteristics of people (reaction time, the speed of performing elementary motor operations, etc.) are described rather well by the gamma distribution. For example, the data given in [12, pp. 354–355] for 121 lathe operators on the number of identical parts they machine per hour, and the data for 500 workers on the time in minutes they spend on an assembly operation, are approximated by the gamma distribution at the 95% significance level.

The second approach: in queueing systems the gamma distribution describes service or waiting times provided they are the sum of independent, identically distributed exponential random variables (for example, when the service process is divided into several successive stages, each obeying an exponential law). In reliability theory the gamma distribution describes failures occurring through the accumulation of faults. And so on.

[9] *If exponential distributions are mixed by a normal distribution, the result is a generalized gamma distribution rather than a power-law one.*

A third possible approach is to consider the general case. Let the parameter $\gamma$ in expression (12.3) have a continuous distribution $G(y)$ on the interval $[a; b]$ (it is known in psychology that the range of variation of people's individual characteristics is very limited – see the classical monograph [327]). Let us compute (integrating by parts) the mixture of distributions:

$$(12.9)\ P_{e_\gamma}(t) = \int_a^b (1 - e^{-yt})dG(y) = 1 - e^{-bt} - \frac{1}{t}\int_a^b G(y)\, e^{-yt}dy.$$

By the first mean value theorem, $\exists y_0 \in [a;\ b]$:

$$(12.10)\ Pe\gamma(t) = 1 - e^{-bt} - \frac{b-a}{t}G(y_0)\, e^{-y_0 t}.$$

Choose $\theta > 0$ and estimate the ratio $\frac{P_{e_\gamma}(\theta t)}{P_{e_\gamma}(t)}$. For small $t > 0$, expanding (12.10) in a Taylor series, it is easy to show that it has the asymptotics $\frac{1}{\theta}$. For large $t > 0$ (when $t$ is so large that the magnitude of the coefficient in the exponent plays no role [74]), this ratio also has the asymptotics $\frac{1}{\theta}$. This “homogeneity” of the distribution function $P_{e\gamma}(t)$ indicates that it is approximately power-law (“hyperbolic”) in character.

The qualitative conclusion is as follows:

1) the mastering characteristics of a “complex” activity (one engaging several skills or several subjects) are described by an “averaging” of the learning characteristics of its separate elements, which as a rule leads to a power-law learning/experience curve;

2) “simple” activity is a special case (corresponding to $\alpha \to 0$) of complex activity.

It remains to substantiate why the learning rates are described by the gamma distribution, which is done on the basis of extensive experimental material for various kinds of activity in Section 12.3.

## 12.2. The Power-Law Learning Curve under a Power-Law Distribution of the Uncertainty Factor

It was shown above that the learning curve has the form:

$$(12.11)\ L(t) = 1 - \sum_{k=1}^{K} p_k(1 - p_k)^t.$$

and it was also shown that if $\{p_k\}$ is the uniform distribution, this is an exponential curve.

Let us advance the hypothesis that if $\{p_k\}$ is a power-law distribution, then (12.11) is a power-law curve. Let us substantiate this hypothesis. The continuous analogue of the LC (12.11) is:

$$(12.12)\ L(t) = 1 - \int_0^{+\infty} p(x)[1 - p(x)]^t dx.$$

The power-law distribution with density

$$(12.13)\ p_{\beta}(x) = \begin{cases} 0, \ x < x_0, \\ \frac{\beta}{x_0} \left(\frac{x_0}{x}\right)^{1+\beta}, \ x \geq x_0, \end{cases}$$

has the distribution function $F_{\beta}(x) = \begin{cases} 0, \ x < x_0, \\ 1 - \left(\frac{x_0}{x}\right)^{\beta}, \ x \geq x_0. \end{cases}$

<u>Proposition 19.</u> If the UF values have the power-law distribution (12.13), then the learning curve (12.12) has the lower bound

$$(12.14)\ L(t) \gtrsim 1 - At^{-\alpha},$$

where the exponent $\alpha = \beta / (1 + \beta)$, and $A$ is *a constant*.

The proof of Proposition 19 is given in [118].

Let us generalize Proposition 19.

<u>Proposition 20.</u> If the UF values have a distribution given by a continuous, strictly decreasing convex function $p(x)$, $x \in [x_0; \ x_{\max}]$, then the lower bound of the LC (12.12) contains both a power-law and an exponential component.

The proof of Proposition 20 is given in [118].

Proposition 20 shows that estimate (12.14), too, can be refined (including with allowance for the discreteness of the distribution), which is a promising direction for future research. A numerical check of Propositions 18 and 19 and, more importantly, an analysis of the distinguishability of the curves they generate from data of limited volume and accuracy are contained in Section 18.2.

Thus, **the power-law learning curve reflects the mastering of a set of components of activity whose occurrence to the learner is described by a power-law distribution**. A direct check of this proposition on a learning system of known construction is carried out in Section 18.4.

Let us pass to the analysis of the empirical results confirming the theoretical conclusions drawn in Sections 12.1 and 12.2.

Actions are an organized set of elementary operations performed by a person or a group of people (a collective action – for example, the assembly of an article on a conveyor). The success of each such operation rests, in turn, on a skill formed and consolidated in the course of training. Thus, learning a complex or collective action can be regarded as the mastering of a number of specific skills, which, depending on their nature, fall into two basic categories: cognitive and motor.

*Cognitive skills* pertain to the sphere of the perception, processing, memorization, and application of information. Examples include performing arithmetic “in one's head” or reconstructing the arrangement of objects on a table. The main components of cognitive skills are memory, attention, perception, planning, decision making, and speech. *Motor skills* are the abilities to perform particular movements – such as running, throwing a ball into a basket, or typing a given sequence of symbols on a keyboard.

To confirm the conclusions of Section 12.1, let us cite examples of the results of numerous experiments on the formation of simple cognitive and motor skills, in which it turns out that the distribution of the participants' learning rates is described by the gamma distribution (by the “learning rate” we shall mean the value of the parameter $\gamma$ from formula (12.3) in the case of an exponential LC).

## 12.3. Cognitive Skills

Let us test the hypothesis about the distribution of learning rates using data on the development of cognitive skills by users of the Lumosity platform (https://www.lumosity.com/). This is an online program with games aimed at developing the brain's cognitive functions, such as memory, attention, cognitive flexibility, computation speed, and problem solving. LumosLabs conducts its own research, publishes papers, and actively collaborates with researchers. In [284], an analysis of individual differences and of the dynamics of skill formation was carried out to identify latent factors explaining how learning trajectories correlate across different tasks. The individual LCs of more than 36 thousand participants were considered. The experimental data from that study are freely available, and we made use of them.

The process of handling the open data on the Lumosity cognitive games (https://osf.io/g9zkf/overview) – from the analysis of individual LCs to the share of games for which the hypothesis about the distribution of learning rates over the whole sample is accepted – is described below.

The sample was formed from the data of games with at least 20 users, each of whom had made at least 100 attempts. The data of participants who had made fewer than 100 attempts were not considered. From several dozen to several thousand users took part in each game (see Appendix B in [118]).

1. Each user's data were smoothed by a moving average with overlap (the need for such smoothing has been discussed repeatedly in the literature (see, e.g., [105]), since individual learning curves may have outliers, steps, and so on). The window size is 8 points, the overlap 3, which gives a minimum of 20 points for each smoothed curve.

2. The individual game scores were approximated by the curve $q(t) = C - (C - q_0) \cdot e^{-\gamma t}$ (an analogue of Model 3 from [117]). An example is shown in Fig. 28.

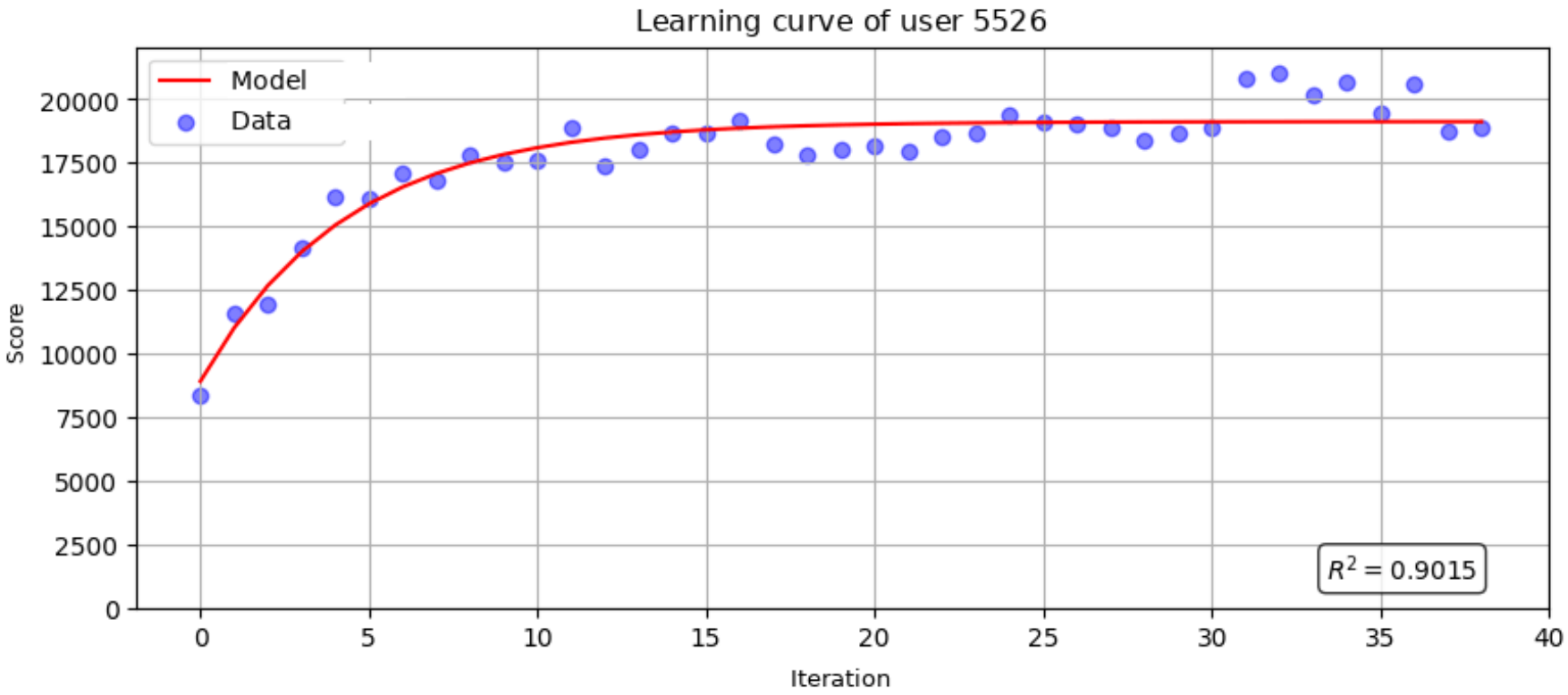

*Fig. 28. Approximation of the data of user ID-5526 in the game “Color Match 2”*

3. The data of participants with decreasing and non-exponential (with coefficient of determination $R^2 < 0.6$) LCs were filtered out, as were the 0.5% smallest and 2.5% largest learning rates. In total the sample comprised 30 of the 41 games (73%) in which at least 70% of the individual LCs are described by exponentials with $R^2 \geq 0.6$. The proportions of LC types are illustrated in Fig. 29.

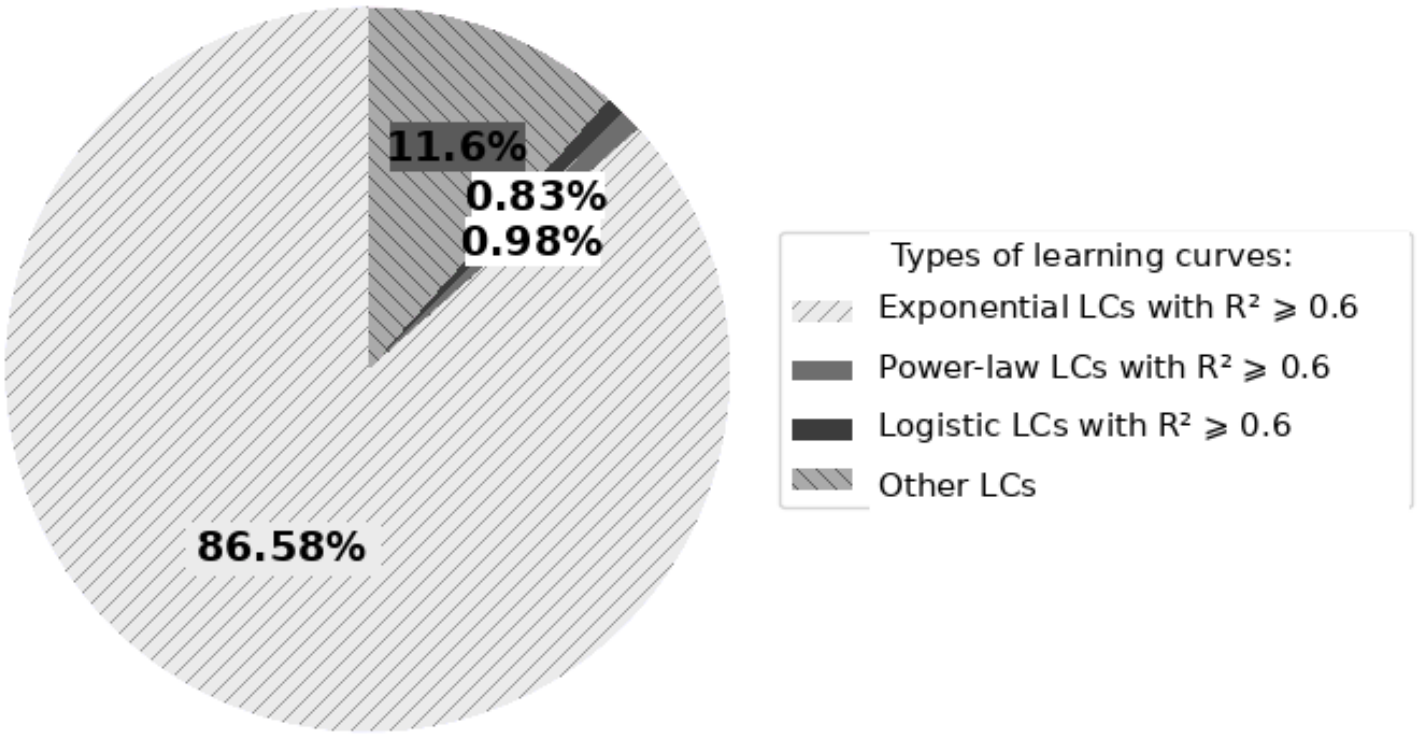

*Fig. 29. The types of learning curves across all cognitive games of the sample*

4. The learning rates of the remaining participants were checked for conformity to the gamma distribution visually (see the example in Fig. 30) and by the Kolmogorov–Smirnov test.

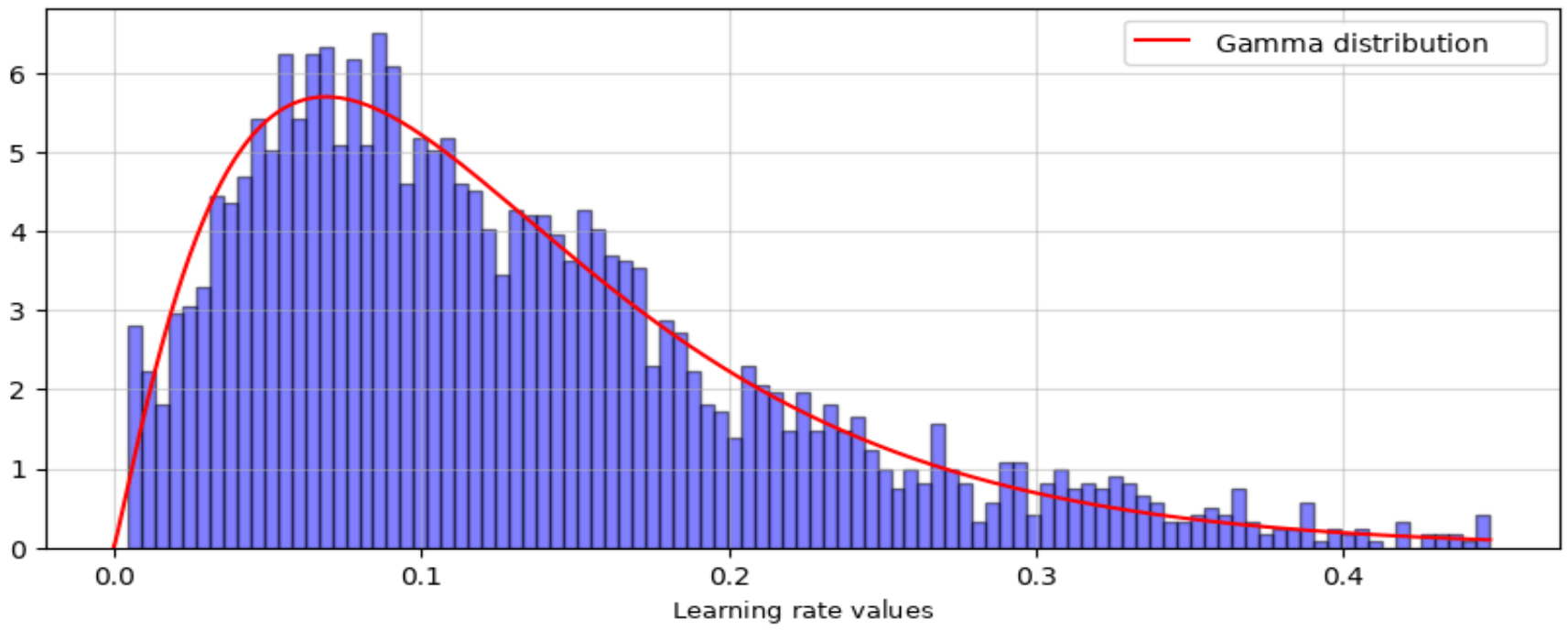

*Fig. 30. The distribution of learning rates*

The hypothesis that the distribution of learning rates in individual LCs in the mastering of simple cognitive skills is described by the gamma distribution is not rejected at the 0.05 significance level for 38 of the 41 games in the sample (93%). A detailed table with statistics for all games is given in Appendix B of the paper [118].

From the estimated parameters of the gamma distributions one can construct collective power-law LCs according to Proposition 18. These LCs approximate the participant-averaged learning curves with $R^2 \geq 0.95$ in 93% of the games. An example of such an approximation is given in Fig. 31.

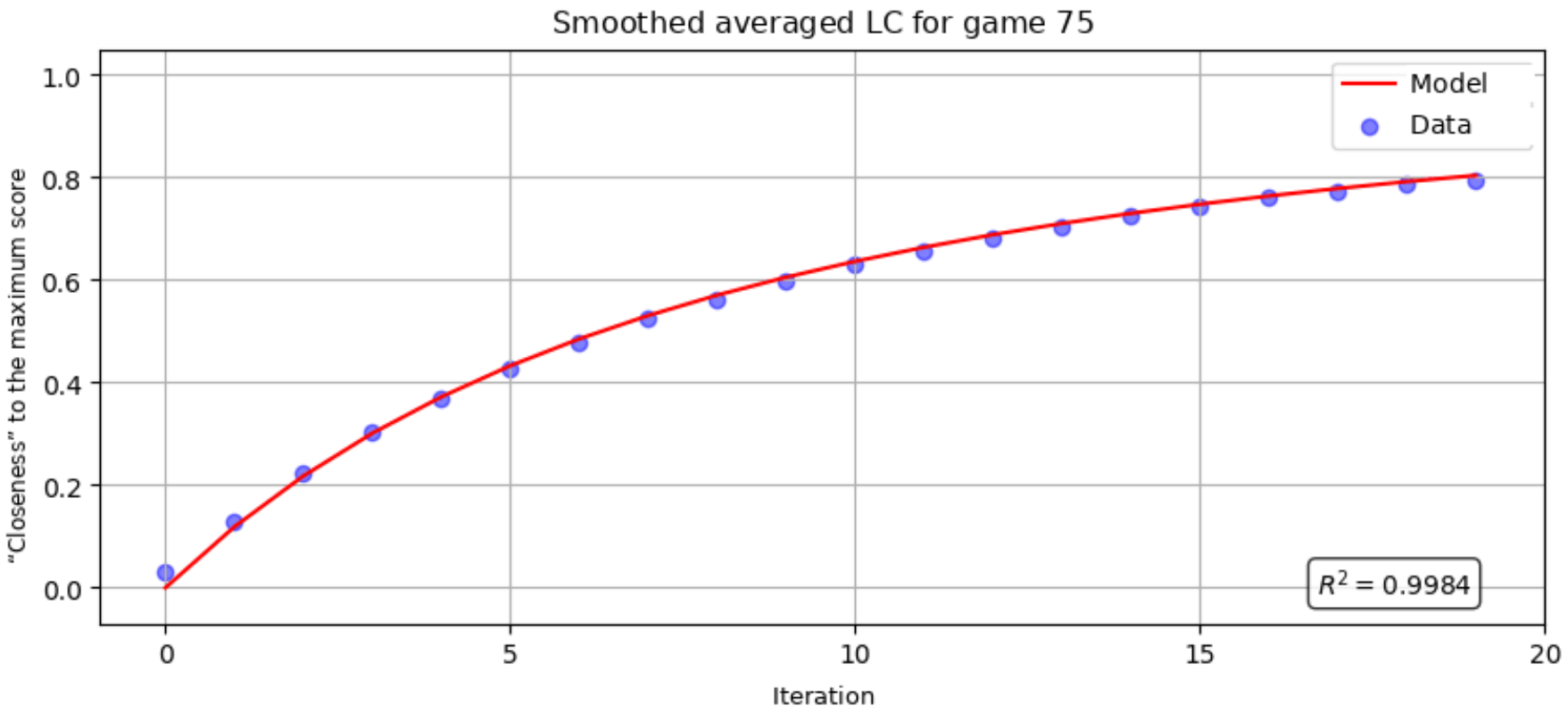

*Fig. 31. The participant-averaged LC in a game*

As can be seen, the power-law LC constructed by means of the model from Proposition 18 reproduces the participants' averaged indicators. The cases of lower accuracy (still at least 0.8) are explicable by the appearance of fluctuations at small sample sizes (for example, in the games with IDs 166 and 188 fewer than 20 participants remained after the filtering stages) and by the rejection of the gamma-distribution hypothesis for the game with ID 23.

Thus, the learning rates in the sample of users of the Lumosity cognitive-skills platform are described by the gamma distribution in the majority (93%) of cases. The collective learning curves obtained in accordance with Proposition 18 approximate the participants' averaged data with high accuracy ($R^2 \geq 0.95$).

In the experimental data we considered, the variation of the learning rates was rather large. This is not always the case (see, for example, the analysis of 27 datasets, about 7,000 learners, in [148], where the spread of the initial LC values proved large while the spread of the learning rates was extremely small). No general regularities have been established as yet; this is a promising direction of research.

## 12.4. Motor Skills

Let us now test the hypothesis that the learning rates are described by the gamma distribution for the case of the mastering of motor skills.

**12.4.1.** As experimental data we shall use the material of [2], whose aim was to determine whether future performance and the individual ability to learn a motor skill can be predicted from the participants' behavior at the initial stage of its acquisition.

The study involved users of the Amazon Mechanical Turk (MTurk) platform meeting the criteria: right-handed, residing in the USA, with high scores on previous tasks. After excluding those who did not follow the instructions, the final sample comprised 460 participants for the first session.

The experiment consisted of five sessions performed online:

- Three training sessions with a 24-hour interval between them. Each included 36 attempts.
- A session 7 days after the 3rd session. 9 attempts.

- A session to check long-term motor memory after 2–4 months. 36 attempts.

The duration of one attempt was 10 seconds. The task was a sequential key-pressing test: to reproduce the sequence 4-1-3-2-4 with the left (non-dominant) hand on the keyboard as quickly and accurately as possible.

The learning-level criterion was the total number of correct key presses in 10 seconds – the value of the column “trad_corrects_sum_win_session1” in the dataset. We shall consider only the records of the first session – the initial stage of skill acquisition, without allowance for breaks. We process the data analogously to Section 12.3, changing the smoothing window size to “3 with overlap 1” (which leaves 18 points in each LC).

As a result, for the 208 individual learning rates remaining after filtering, the gamma-distribution hypothesis is not rejected by the Kolmogorov–Smirnov test at the 0.05 significance level.

The same result can be obtained for the data of the experiment [166], in which the participants' task was to press a specified button quickly and accurately in response to an image appearing on the screen. There were 25 participants in total. As the learning-level criterion one can use the correct-reaction times to the visual stimulus (the column “final_RT”), averaged over blocks. An illustration of an individual LC with block averaging is presented in Fig. 32.

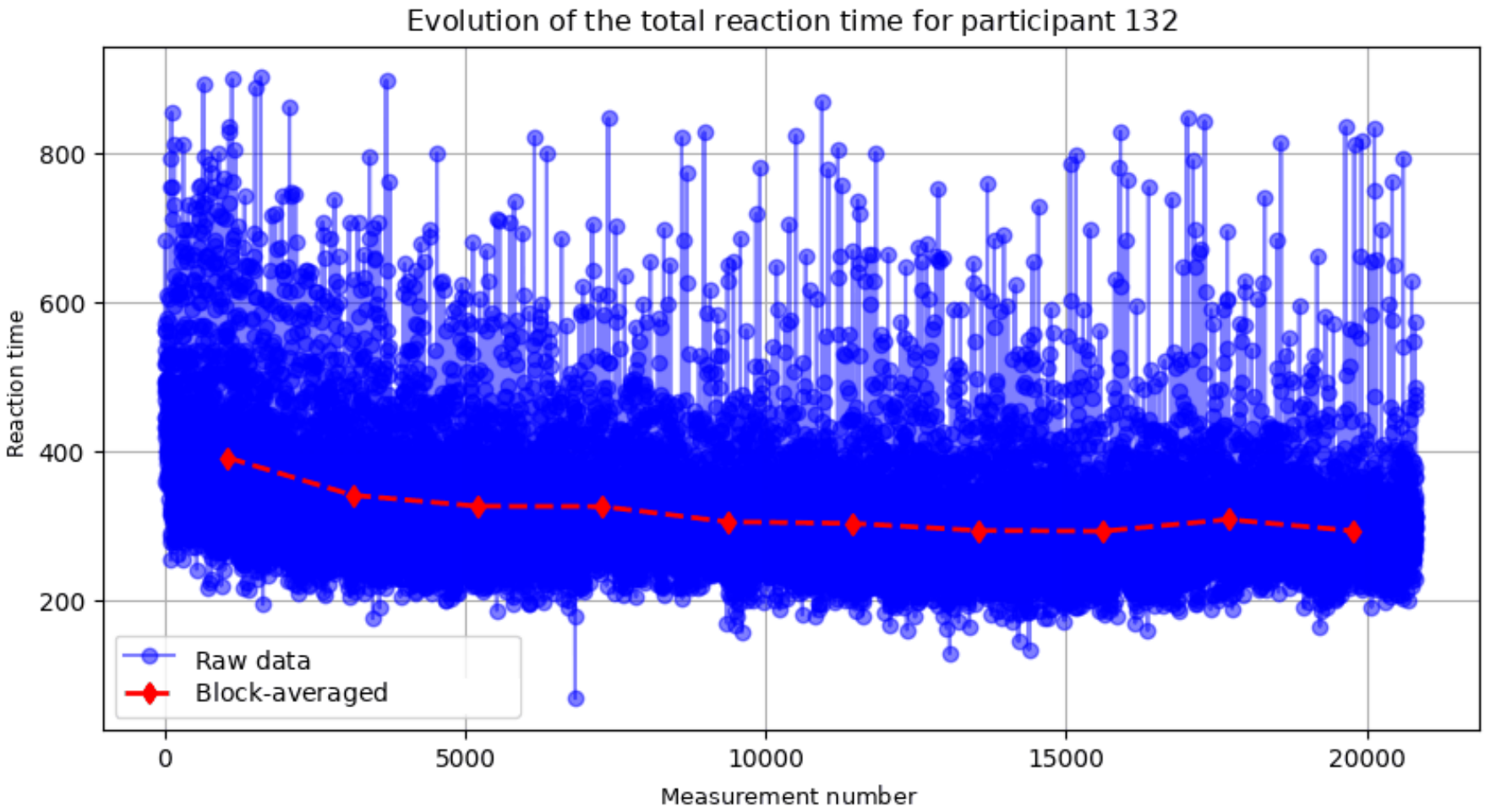

*Fig. 32. Reaction time to visual stimuli*

As can be seen from Fig. 32, the averaged reaction time improves from block to block. The dynamics of this indicator is likewise described by an exponential LC for each participant of the experiment, after which the distribution of the learning rates is checked. The hypothesis is not rejected at the 0.05 significance level.

**12.4.2.** Additionally, let us consider the open data on swimming competitions [287] (of course, one should bear in mind that an athletic career is not iterative learning under constant conditions). Since automatic downloading from the site is impossible, we use a limited sample: the butterfly stroke, 50 m races, the first 25 athletes with nondecreasing results and at least six record entries. As the learning-level criterion we use the race time with the normalization proposed in [117]. We approximate the data by analogy with Section 12.4.1, without smoothing and without filtering the smallest and largest rates. The resulting exponential LCs describe the data with $R^2 \geq 0.89$. The hypothesis that the distribution of learning rates conforms to the gamma distribution is not rejected at the 0.05 significance level.

The results of processing all the experiments considered on the formation of motor and cognitive skills are summarized in Table 2.

*Table 2. A summary of the results of processing the data of the experiments on the mastering of cognitive and motor skills*

| **Experiment** | **Skill type** | **Initial sample size, number of LCs** | **In the sample after filtering, number of LCs** | **Test statistic value** | **Hypothesis not rejected** | **Gamma-distribution parameters** | |
|---|---|---|---|---|---|---|---|
| | | | | | | $\alpha$ | $s$ |
| Lumosity games | Cognitive | 83821 | 66537 | - | Yes, in 93% of cases | [1.26; 3.77] | [0.05; 0.52] |
| Pressing a key sequence | Motor | 460 | 212 | 0.078 (crit. 0.093) | Yes | 1.24 | 0.51 |
| Reaction to visual stimuli | Motor | 25 | 25 | 0.236 (crit. 0.272) | Yes | 3.94 | 0.14 |
| Swimming competition results | Motor | 25 | 25 | 0.241 (crit. 0.272) | Yes | 0.52 | 0.49 |

According to the results obtained, the gamma-distribution hypothesis is not rejected in most cases. Moreover, it has been shown that the collective LCs approximate the participants' averaged data with high accuracy. Thus, the results presented argue in favor of the hypothesis stated in item 1 of Fig. 27.

## 12.5. Debugging Activity

Production activity is a set of heterogeneous simple operations united by a common goal (for example, assembling or repairing a device). The mastering of such a complex skill within the model of [290] is determined chiefly by how frequently each operation occurs in the process, and only secondarily by the learning rates for the individual operations. The question then arises of the statistical distribution of the frequencies with which the various operations are performed in the course of production activity.

It was shown earlier (see Proposition 19 above) that if this frequency distribution obeys a power law, then the LC of the complex skill will also be power-law in form – the classical case in describing the learning of production activity. It is known that numerous real phenomena and processes (in economics, telecommunications, geology, scientometrics, etc.) exhibit a power-law distribution – see the survey in [78]. To substantiate the claim of Section 12.2, let us give empirical confirmations of cases in which, in production activity, the states of the external environment are described by a power law. Below, to obtain the power-law distribution, we use the Zipf–Mandelbrot law:

(12.15) $p(x) = H(x + h)^{-(\beta+1)}$,

where $H$ is the normalization coefficient:

$$H = \left(\sum_{i=1}^{K} (i + h)^{-(\beta+1)}\right)^{-1}.$$

By *debugging activity* is meant the purposeful process of detecting, localizing, and eliminating anomalies (defects) in the operation of a technical system, aimed at achieving correspondence between its declared and actual behavior. The values of the uncertainty factor in this case are the specific anomalies or their kinds. A typical example of frequently occurring defects in computer programs is syntax errors, while integer overflow can be classed among the rarer ones.

[33] contains a survey of reliability-growth models for technical devices and software (in the general case, of the failures of repairable systems), including a power law for describing the distribution of the types of emerging faults and of the lengths of the time intervals between complex failures. In [242] it is shown that the distribution of errors by type in the creation and debugging of computer programs is power-law.

## 12.6. Assembly Activity

Depending on the technology, the simplest assembly operations are performed with different frequencies, and not only during fault elimination. *Assembly activity* is the process of joining standardized components into an article in accordance with a given process chart and diagram. In terms of the operations performed, its composition may include both frequently repeated operations – for example, driving nails – and single ones, such as installing a particular part or calibrating a sensor. As the values of the uncertainty factor we take the types of parts in the device's diagram, to which assembly operations are put in correspondence. Thus, seeing the number of screws in the component list, we know how many screwing operations there will be.

The distributions of the different types of operations in article-assembly processes may obey a power law – for example, as in [319]. It is shown there that some operations during the complex action – the assembly of a device – are performed more often than others.

A power law is also obeyed by the types of parts of various articles – for example, the aircraft gearboxes “MDS-21-02.46.01.00.00 SP,” “OKM 04.03.00.00,” and “8SD 01.06.029”; the VAZ 2109 gearbox; and items of furniture such as a chest of drawers and a cabinet-chest (see Fig. 33), which allows one to judge the distribution of operations in their assembly as well.

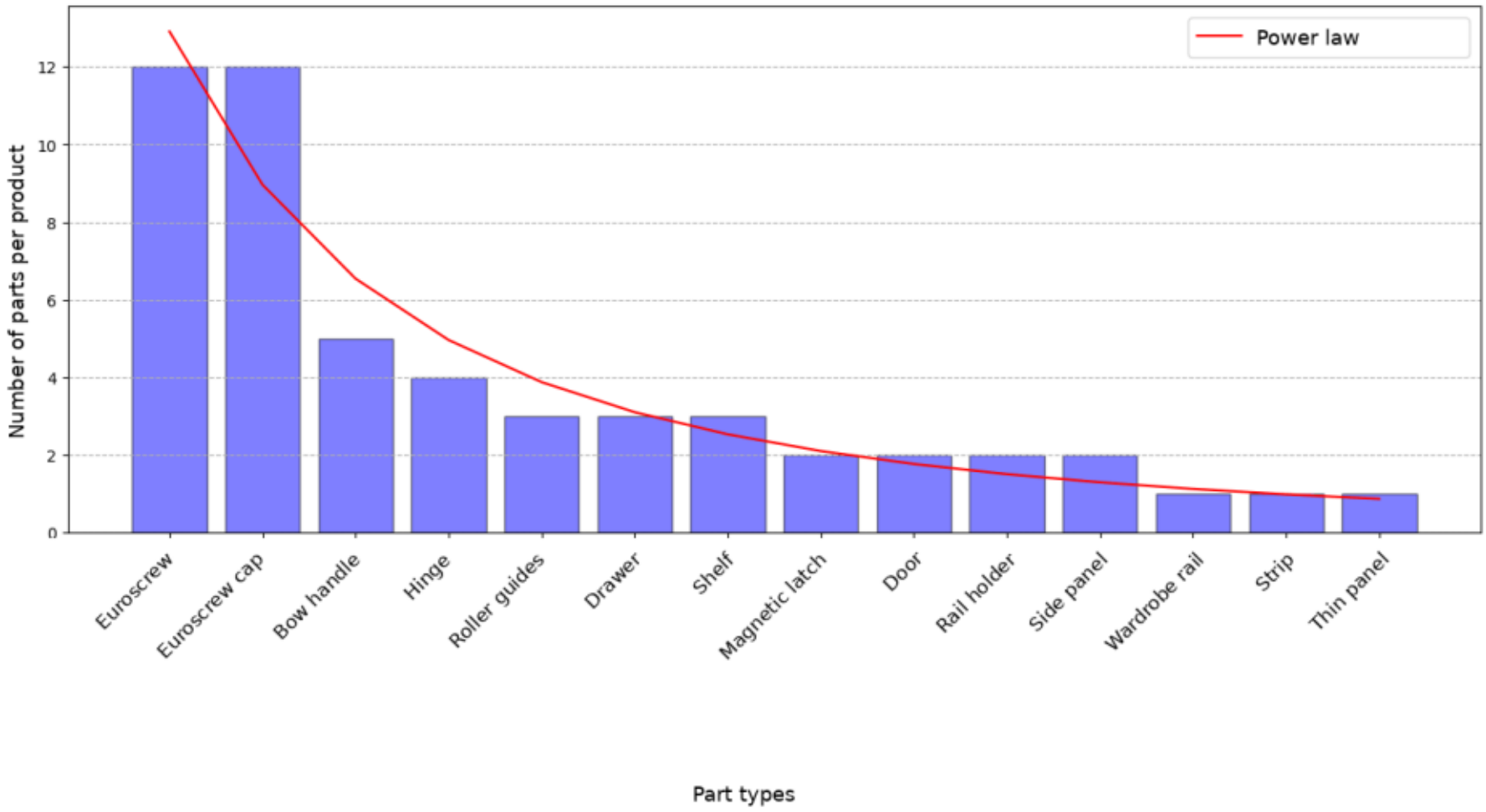

*Fig. 33. The types of parts for a cabinet-chest*

From Fig. 33 it can be seen that some components are used far more often than others, and their occurrence conforms to a power law (for all the articles listed above the distribution is power-law (15) at the 0.05 significance level; see Table 3).

## 12.7. Repair Activity

A power-law regularity is also observed in the distribution of breakdowns by kind. Repair activity is a set of operations for restoring a device's working capacity, including the diagnostics and replacement (or restoration) of defective elements. The UF values are taken to be the kinds of faults or the specific parts of the device with which they are associated. Some breakdowns occur more frequently – for example, for mobile phones, cracked screens – whereas the volume buttons are damaged more rarely.

**12.7.1.** The power law manifests itself in the distribution of the kinds of car breakdowns. In [190], data are given from an analysis of the demand for groups of FIAT spare parts on the Italian market, which also allow one to judge the frequencies of fault types. Their distribution is power-law at the 0.05 significance level by the chi-square test.

**12.7.2.** The situation is analogous for household appliances: for printers and tablets [132], and for washing machines and dishwashers [290], the power-law hypothesis is not rejected at the 0.05 significance level. An example of the relation between the observed and theoretical breakdown frequencies is shown in Fig. 34.

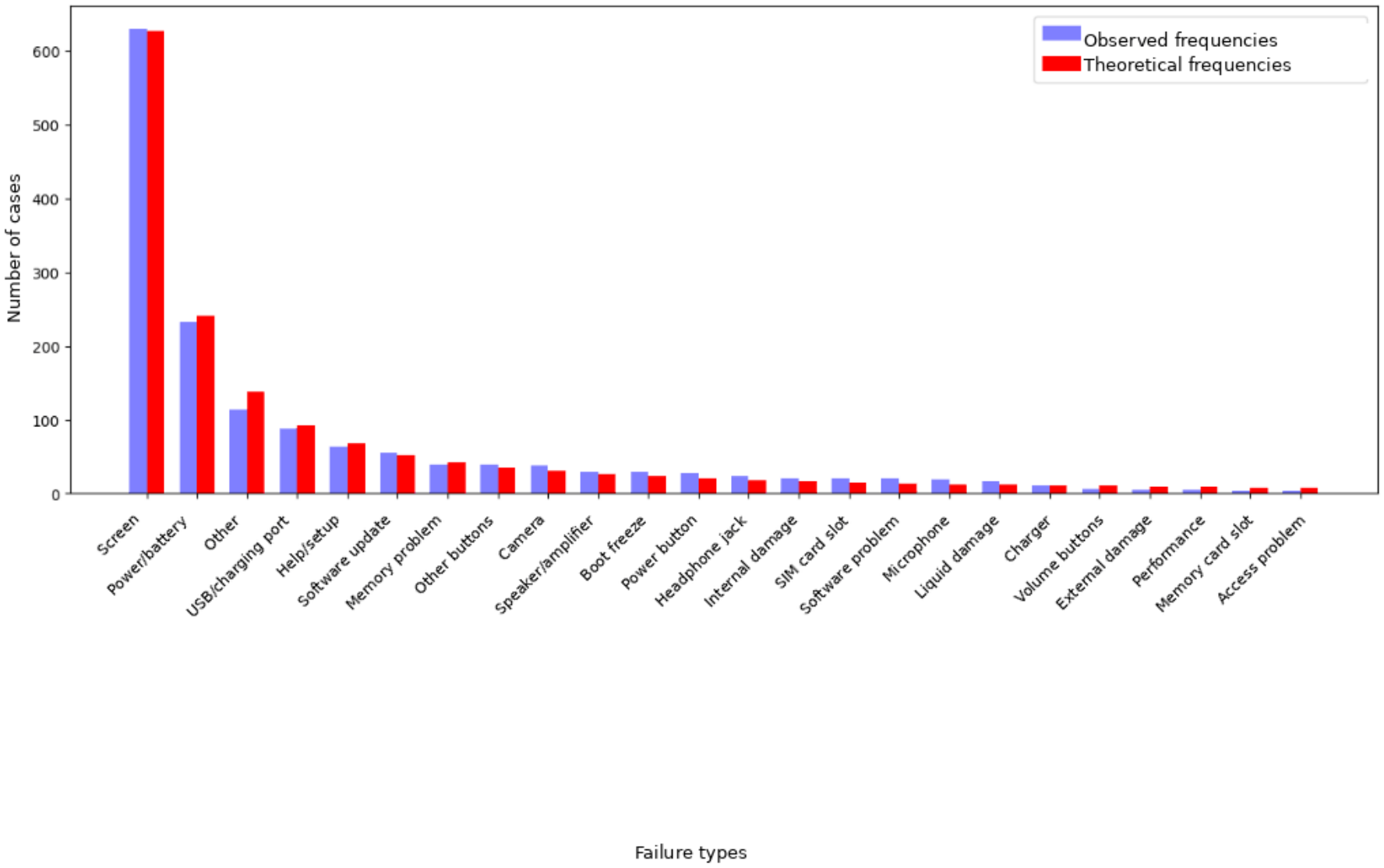

*Fig. 34. The observed and theoretical frequencies of breakdown types*

**12.7.3.** At the same significance level, the hypothesis of a power-law distribution of the probabilities of the different types of “smart meter” breakdowns is not rejected for the data of a Chinese regional power grid [159], if one assumes that faulty meters make up about 0.1% of their total number.

Information on the verification of all the articles mentioned above is presented in Table 3.

*Table 3. The results of testing the hypotheses on the frequency distribution of simple operations*

| **Article** | **Skill category** | **Sample size** | **Significant simple operations** | **Test statistic value** | **Hypothesis not rejected** | **Power-law parameters** | |
| --- | --- | --- | --- | --- | --- | --- | --- |
| | | | | | | $\beta$ | $h$ |
| Gearbox MDS-21-02.46.01.00.00 SP | Assembly | - | 35 | 19.64 | Yes | 0.66 | 1.19 |
| Gearbox OKM 04.03.00.00 | Assembly | - | 50 | 38.06 | Yes | 0.69 | 2.71 |
| Gearbox MDB-20-03 01.02.00.00 SP | Assembly | - | 28 | 8.83 | Yes | 0.01 | 0.00 |
| Gearbox 8SD 01.06.029 | Assembly | - | 37 | 5.02 | Yes | 0.01 | 0.59 |
| VAZ 2109 gearbox | Assembly | - | 25 | 2.28 | Yes | 0.01 | 1.71 |
| Chest of drawers | Assembly | - | 15 | 1.54 | Yes | 0.16 | 1.23 |
| Cabinet-chest | Assembly | - | 14 | 2.48 | Yes | 1.23 | 4.64 |
| FIAT car | Repair | 1000 | 22 | 16.08 | Yes | 2.02 | 21.00 |
| Mobile phone | Repair | 1540 | 23 | 28.80 | Yes | 0.38 | 0.00 |
| Printer | Repair | 544 | 17 | 23.79 | Yes | 0.57 | 1.99 |
| Tablet | Repair | 516 | 17 | 9.89 | Yes | 3.37 | 13.04 |
| Laptop | Repair | 2531 | 19 | 39.41 | No | 2.83 | 18.00 |
| Vacuum cleaner | Repair | 2711 | 17 | 134.14 | No | 3.68 | 16.00 |
| Meter | Repair | 893 | 6 | 6.08 | Yes | 2.71 | 5.00 |
| Dishwasher | Repair | 275 | 14 | 5.70 | Yes | 0.44 | 4.38 |
| Washing machine | Repair | 524 | 16 | 2.82 | Yes | 1.60 | 11.35 |

The parameter $\beta$ of the power law, according to the data of Table 3, has a mean value of 1.27 and a standard deviation of 1.27.

According to the data given in Table 3, the hypothesis of a power-law distribution of the frequencies of simple operations is not rejected by the chi-square test for 88% of the articles. Checking the correspondence of the model LCs to real ones is not possible at present, owing to the absence, in the experiments considered, of data on the mastering of complex skills with individual indicators recorded.

The examples given in this section argue in favor of the validity of the hypothesis of item 2 of Fig. 27.

This chapter has considered the two main approaches to substantiating the nature and origins of power-law learning curves in the quantitative description of the process of mastering complex or collective activity.

On the one hand, it has been shown that the mastering characteristics of a “complex” activity, usually approximated by a power-law learning curve, are described by an “averaging” (mixing by means of the gamma distribution) of the learning characteristics of its separate elements. Examples have been given of mass experiments on the formation of simple cognitive and motor skills, illustrating that the individual learning rates obey the gamma distribution.

On the other hand, a power-law learning curve is realized under a power-law occurrence distribution of the situations (values of the uncertainty factor) in which one simple skill or another must be applied. The validity of the hypothesis of a power-law distribution of the values of the uncertainty factor in the formation of a complex skill is illustrated by numerous examples from debugging, assembly, and repair activity.

Both approaches provide a way of obtaining the power-law curve from the characteristics of the activity: from the parameters of the distribution of learning rates in collective activity, and from the power law in complex activity.

**Brief conclusions.** The nature of power-law learning curves has been explained in two independent ways. First: mixing exponential learning curves over a gamma distribution of their rates yields exactly a power-law curve (Proposition 18); the famous “law of practice” thereby turns out to be, to a considerable extent, an artifact of averaging over heterogeneous learners or over the heterogeneous components of one subject's activity. Second: a power-law occurrence distribution of the values of the uncertainty factor generates a power-law learning curve, the curve's exponent being expressed through the distribution's exponent by an explicit formula (Proposition 19); it has also been shown that for a wider class of decreasing convex distributions the bound on the learning curve contains both power-law and exponential components simultaneously (Proposition 20).

Both hypotheses have received empirical confirmation. The hypothesis of a gamma distribution of individual learning rates is not rejected at the 0.05 significance level in 93% of the cognitive tasks considered, and the collective power-law curves constructed from the estimated parameters reproduce the participant-averaged data with high accuracy; an analogous result has been obtained for motor skills. The hypothesis of a power-law distribution of the frequencies of simple operations is not rejected for 88% of the articles and kinds of activity considered.

The substantive upshot of the chapter is that a power-law learning curve is a sign of the complexity of the activity being mastered rather than of a special learning mechanism – of its being composed of heterogeneous operations with substantially different occurrence frequencies. From this, however, a caution also follows: the two mechanisms indicated generate curves indistinguishable in shape, so from an observed power-law curve one cannot judge which of them is at work in a particular case. This limitation is inherent in the problem and will be confirmed once more in Chapter 17 on the material of the scaling laws for ANNs.

# CHAPTER 13. THE PROBLEM OF OPTIMAL ITERATIVE LEARNING

This chapter, based on [43, 44, 215, 216, 220], considers the problem of the optimal training of a collective of agents – the choice of the amounts of work they perform in particular intervals of time.

The logic of this chapter is the transition from descriptive models to normative ones. Until now the learning curve was constructed and studied as a given; now it becomes a constraint of an optimization problem, and the control variable is the distribution of the amounts of work (or of the learning intensity) over time and among the members of the collective. Substantively, this concerns learning in the course of work, when the amount of work already performed reflects the accumulated experience.

The structure of the chapter follows a successive complication of the setting. Section 13.1 formulates three variants of the problem – the time-optimal problem, the problem of optimal training under fixed resources, and the problem of minimizing the total amount of work. Sections 13.2–13.4 consider, respectively, a single agent, several independent agents, and a collective whose members exchange experience by observing one another's activity. Section 13.5 abandons the assumption that the learning curve is exponential and considers logistic curves. Section 13.6 carries the problem over to continuous time and formulates it in its most general form.

## 13.1. General Problem Statement

The members of a collective (agents), in the course of *joint activity*, consciously or unconsciously acquire the experience of both individual and joint activity – that is, their learning takes place (learning being understood as “the process and result of acquiring individual experience” [1]). Learning is a special case of instruction – the process of acquiring knowledge, abilities, and skills [291].

As a rule, iterative learning is characterized by decelerating-asymptotic learning curves approximated by exponential curves (see Chapters 1–7):

(13.1) $L(t) = L^{\infty} + (L^{0} - L^{\infty}) \, e^{-\gamma t}$, $t \geq 0$,

or by the discrete sequence

(13.2) $L_k = L^{\infty} + (L^{0} - L^{\infty}) \, e^{-\gamma k}$, $k = 1, 2, \ldots$,

where $t$ is the learning time, $k$ is the number of iterations (trials, attempts) since the start of learning, $L(t)$ ($L_k$) is the *agent's type* (skill level, qualification) at time $t$ (at the $k$-th iteration), $L^{0} > 0$ is the initial qualification, $L^{\infty}$ is the “final” value, $L^{\infty} \geq L^0$, and $\gamma$ is a nonnegative constant determining the rate of change of the type, called the learning rate [218].

## 13.2. Training a Single Agent

Consider the model of the learning of a single agent. Denote by $y_k \geq 0$ the amount of work it performs in the $k$-th period of time. If the agent's type $L_k \in [0; 1]$ is interpreted as the share of the agent's successful actions, then, performing the amount of work $y_k$ in period $k$, the agent attains the result $z_k = L_k \, y_k$. Then the agent's result – the total amount of work successfully performed by the agent over $k$ periods of time – equals

(13.3) $Z_k = \displaystyle\sum_{l=1}^{k} L_l \, y_l$.

On the other hand, the agent has performed a larger amount of (successful and unsuccessful) work:

(13.4) $Y_k = \sum_{l=1}^{k} y_l$.

This amount of work can conventionally be considered the “experience” the agent has acquired – that is, its “effective internal time” (elapsed since the start of training and spent on learning) – and substituted into the exponent of (13.2). We obtain:

(13.5) $L_k = 1 - (1 - L^0) \exp(-\gamma Y_{k-1})$, $k = 2, 3, \ldots$ .

Denote $y_{1,t} = (y_1, y_2, \ldots, y_t)$, $t = 1, 2, \ldots$, and agree that $y_0 = 0$. Combining (13.4) and (13.5), we obtain the following expressions for, respectively, the amounts of successfully performed work and the agent's types:

(13.6) $Z_k = \sum_{l=1}^{k} y_l \, \{1 - (1 - L^0) \exp(-\gamma \sum_{m=1}^{l-1} y_m)\}$,

(13.7) $L_k = 1 - (1 - L^0) \exp(-\gamma \sum_{m=1}^{l-1} y_m)$, $k = 2, 3, \ldots$ .

Note that for a fixed total amount of work the agent's type is determined by expression (13.5) unambiguously and does not depend on how the amounts of work are distributed over the periods of time. Therefore, within this model, the problem of maximizing the agent's type for a fixed total amount of work is meaningless.

Three “macro-parameters” figure in the model: the total amount of work $Y$, the number of periods $T$, and the result $Z$. The sought variable is the “training trajectory” $y_{1,T}$. Optimal training problems may consist in extremizing one of the variables with the others fixed[10]. The following formulations are worth considering.

[10] *In a more general case, there may be some functional to be extremized (e.g., training costs, training quality, etc.), additional constraints may be taken into account, several variables may be varied simultaneously, and so on.*

**1.** Fix the total amount of work $Y$ that the agent can perform and the result $Z$ that must be attained. It is required to find the trajectory minimizing the time to attain the result (the time-optimal problem):

(13.8) $T \to \min$ subject to $Y_T \leq Y$, $Z_T \geq Z$.

**2.** Fix the total amount of work $Y$ and the training time $T$. It is required to find the trajectory maximizing the result $Z$ (the problem of the optimal training of the agent):

(13.9) $Z_t \to \max$ subject to $Y_t \leq Y$, $t \leq T$.

Since expression (13.6) is monotone in the sum of the agent's amounts of work, problem (13.9) can be written as:

(13.10) $\sum_{l=1}^{T} y_l \exp(-\gamma \sum_{m=1}^{l-1} y_m) \to \min$ subject to $\sum_{t=1}^{T} y_t = Y$.

Expression (13.10) no longer involves the agent's initial qualification $L^0$; that is, the following proposition holds.

Proposition 21. The solution of the optimal training problem (the distribution of work over time) does not depend on the agent's initial qualification.

**3.** Fix the training time $T$ and the result $Z$ to be attained. It is required to find the training trajectory minimizing the total amount of work:

(13.11) $Y_T \to \min$ subject to $t \leq T$, $Z_t \geq Z$.

Each of problems (13.8)–(13.11) can be reduced to a dynamic programming problem (or a set of such problems).

Example 13.1. Let us solve problem (13.10) for the case of two periods. If $T = 2$, we have two variants. In the first, $t = 1$, i.e., $y_1 = Y$, so $Z_1 = L^0 Y$. In the second, $t = 2$, and, taking into account that $y_2 = Y - y_1$, we obtain:

$$Z_2(y_1) = Y - (1 - L^0) [y_1 + (Y - y_1) \exp(-\gamma y_1)].$$

It is easy to see that the maximum of this expression over $y_1 \in [0; Y]$ does not depend on $L^0$. Moreover, the larger $\gamma$, the smaller the optimal amount of work performed in the first period: the higher the agent's learning rate, the larger the amount of work it should perform in the last period.

Example 13.2. Let us solve problem (13.10) for the case $T = 11$, $L^0 = 0.1$, $\gamma = 0.5$, $Y = 10$. The dynamics of the agent's types is presented in Fig. 35, and the dynamics of the optimal amounts of work in Fig. 36.

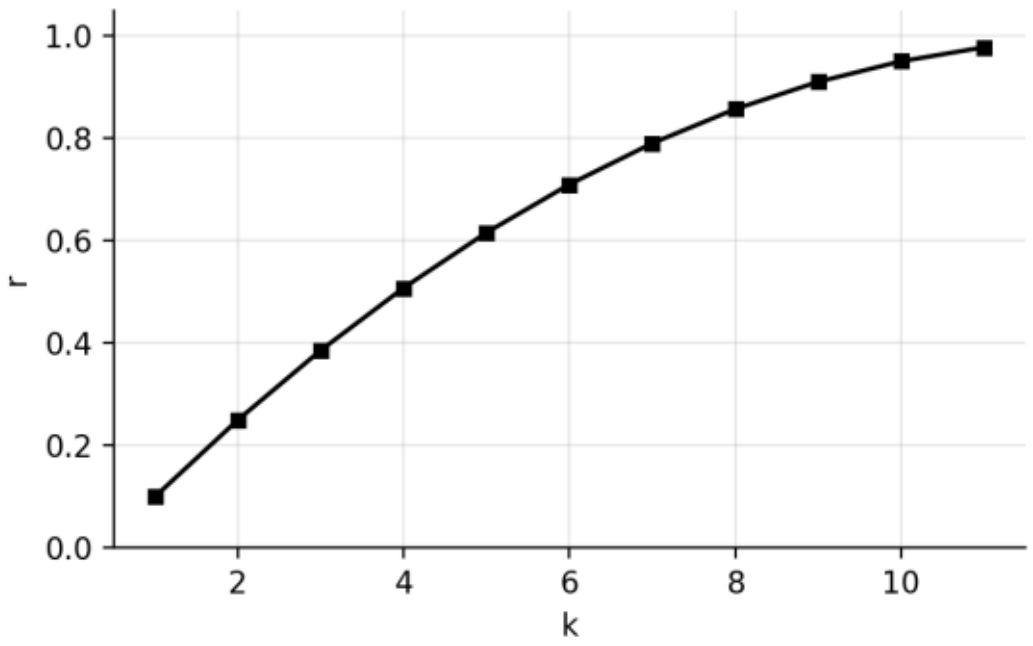

*Fig. 35. The dynamics of the agent's types in Example 13.2*

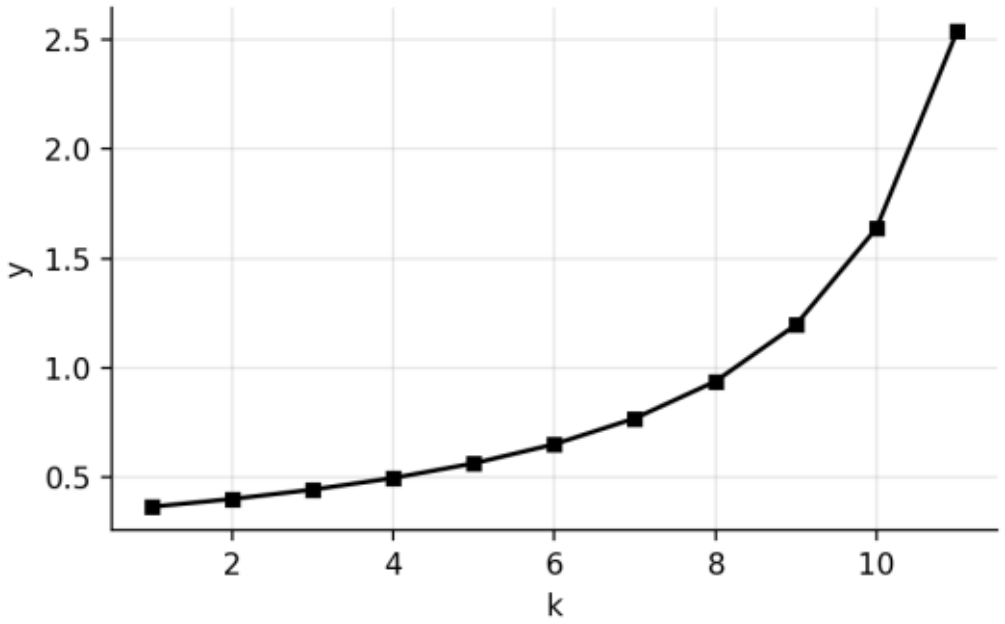

*Fig. 36. The dynamics of the optimal amounts of work in Example 13.2*

The optimal training strategy in the example is to increase the agent's amount of work over time; the higher the learning rate, the more “convex” the optimal training trajectory.

## 13.3. Training Several Independent Agents

Let us generalize the results obtained to the case of several simultaneously working agents, first considering the situation in which the agents are fully independent (each one's results and type do not depend on the results and types of the others). Consider a collective – a set $N = \{1, 2, \ldots, n\}$ consisting of $n$ agents. By analogy with (13.6)–(13.7) we obtain the following expressions for, respectively, the amounts of successfully performed work and the agents' types:

(13.12) $Z_k^i = \sum_{l=1}^{k} y_l^i \{1 - (1 - L_i^0) \exp(- \gamma_i \sum_{m=1}^{l-1} y_m^i)\}$,

(13.13) $L_k^i = 1 - (1 - L_i^0) \exp(- \gamma_i \sum_{m=1}^{l-1} y_m^i)$, $k = 2, 3, \ldots$, $i \in N$.

If the collective's result is the sum of the results of its member agents, $Z_k = \sum_{i=1}^{n} Z_k^i$, then the problem of the optimal training of the collective (cf. (13.9)) takes the form:

$$\sum_{i=1}^{n} \sum_{t=1}^{T} y_l^i \{1 - (1 - L_i^0) \exp(-\gamma_i \sum_{m=1}^{l-1} y_m^i)\} \to \max \tag{13.14}$$

subject to $\sum_{i=1}^{n} \sum_{t=1}^{T} y_t^i = Y$.

Problem (13.14) can be solved by dynamic programming. It is easy to see that the optimal solution of problem (13.14) depends, in general, both on the agents' individual learning rates $\{\gamma_i\}$ and on their initial qualifications $\{L_i^0\}$.

<u>Proposition 22.</u> If the agents' learning rates are identical, the optimal allocation of work is for the whole amount of work to be performed by the agent with the maximum initial qualification. If the agents' initial qualifications are identical, the optimal allocation of work is for the whole amount of work to be performed by the agent with the maximum learning rate.

<u>Example 13.3.</u> Consider problem (13.14) for the case of two agents with $T = 11$, $L_1^0 = 0.1$, $L_2^0 = 0.3$, $\gamma_1 = \gamma_2 = 0.75$, $Y = 10$. In accordance with Proposition 22, it is optimal for the whole amount of work to be performed by the second agent – the one with the higher initial qualification (the agents' learning rates are identical). Fig. 37 shows the dynamics of the optimal amounts of work (the solid line corresponds to the second agent, the dashed one to the first).

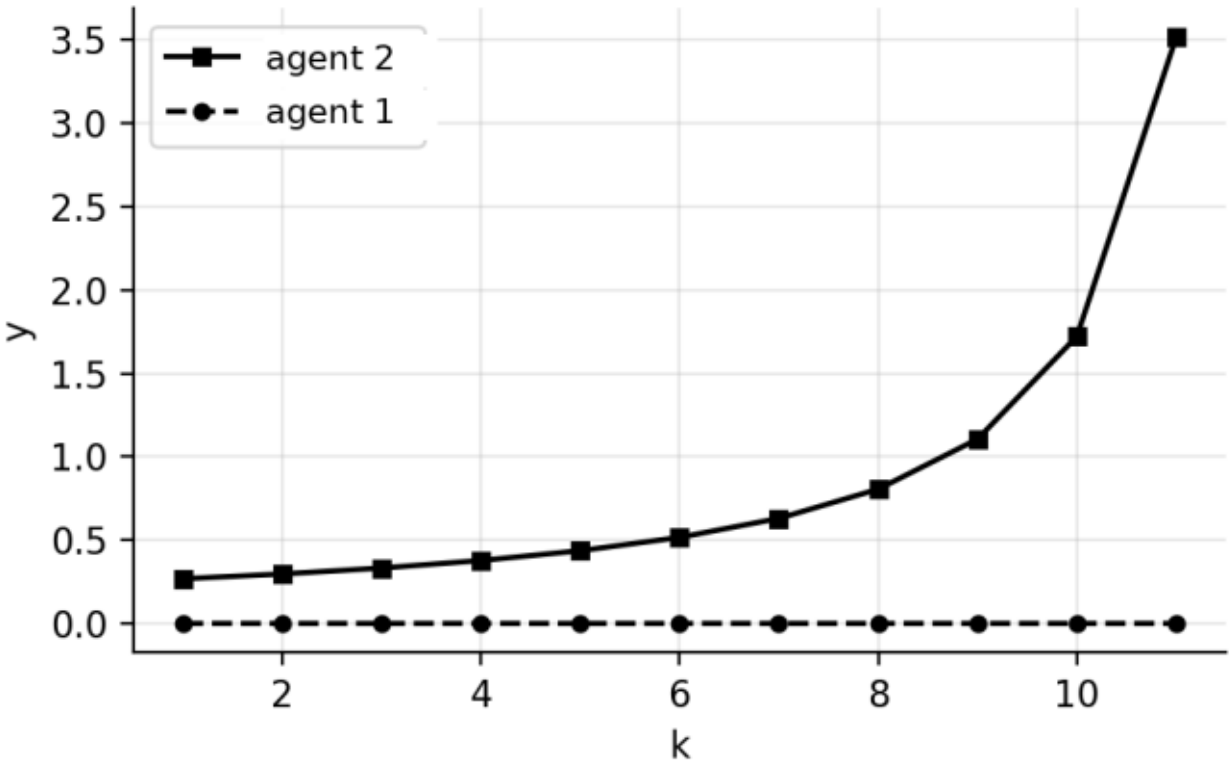

*Fig. 37. The dynamics of the optimal amounts of work in Example 13.3*

We found that the first agent performs no work and does not learn. The solution of the optimal training problem in the case when all agents have identical learning rates turned out to be “degenerate”: one agent works and learns while the others neither work nor learn.

<u>Example 13.4.</u> If, under the conditions of Example 13.3 (with the other parameters unchanged), the learning rate of the first agent (whose initial qualification is lower) is set to 3.0 – that is, made substantially greater than that of the second agent – then the optimal solution is for the whole amount of work to be performed by the first agent rather than the second.

Formally, the structure of the solution of problem (13.14) stems from the presence of a large number of variables under a single constraint. The most natural additional constraint appears to be a bound on the maximum amount of work each agent can perform in one iteration.

<u>Example 13.5.</u> If, under the conditions of Example 13.3, one adds a bound on the maximum amount of work (equal, say, to 0.5) that each agent can perform in one period of time, then in the optimal solution both agents are already loaded – the dynamics of their types is presented in Fig. 38, and the dynamics of the optimal amounts of work in Fig. 39.

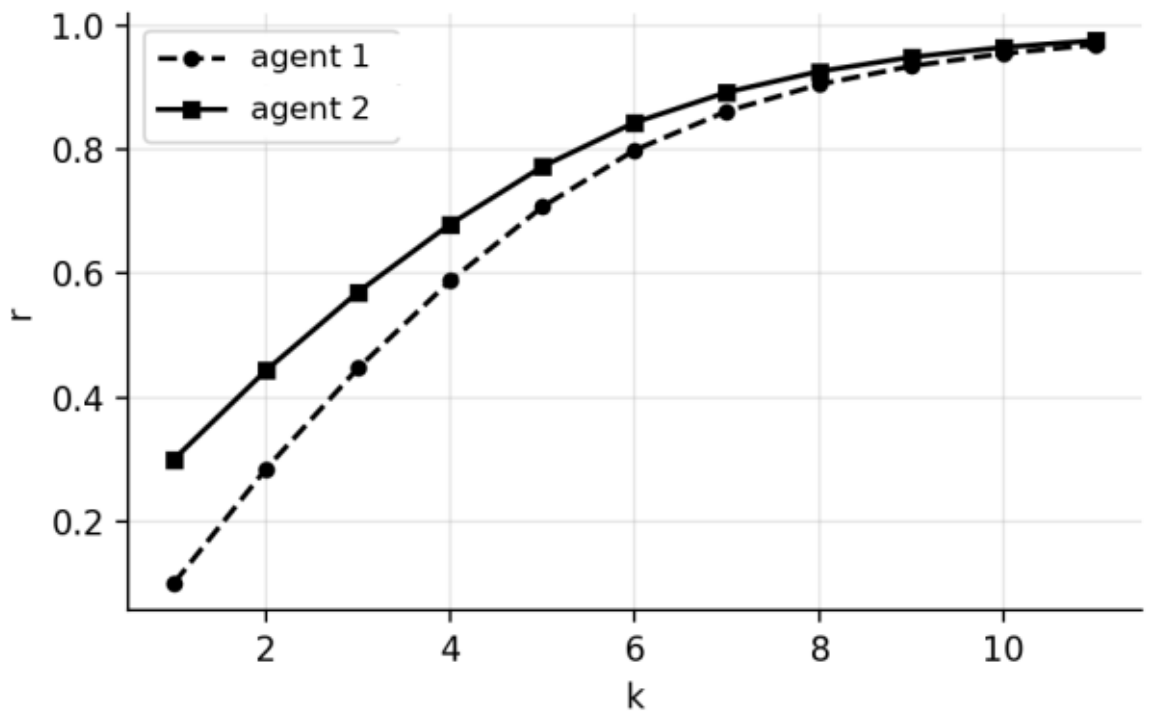

*Fig. 38. The dynamics of the agents' types in Example 13.5*

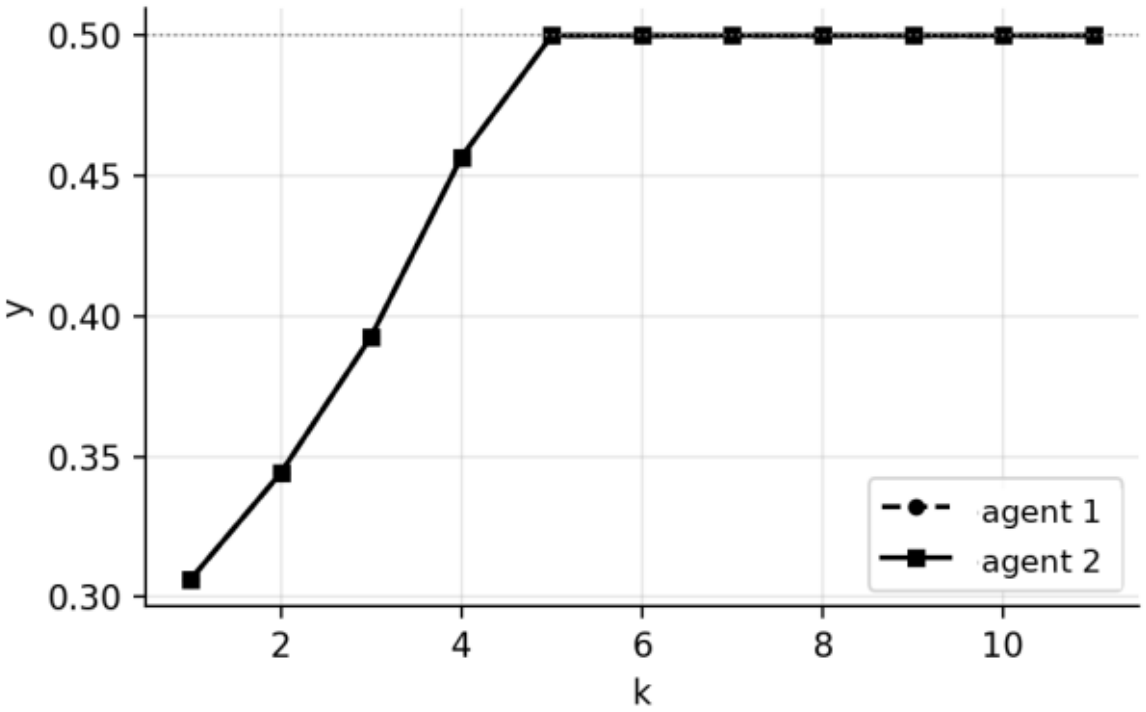

*Fig. 39. The dynamics of the optimal amounts of work in Example 13.5*

## 13.4. Training in a Collective (Experience Sharing)

So far it has been assumed that each agent learns only “from its own experience.” Nevertheless, in collectives an exchange of experience takes place, and agents, observing the activity of others, can also acquire experience. We shall describe the “experience” accumulated by an agent not only as the sum of its own actions but also add a weighted sum of the other agents' actions. As a result we obtain the following expressions for, respectively, the amounts of successfully performed work and the agents' types:

(13.15) $Z_k^i = \sum_{l=1}^{k} y_l^i \{1 - (1 - L_i^0) \exp(-\gamma_i \sum_{m=1}^{l-1} \sum_{i=1}^{n} a_{ij} y_m^j)\}$,

(13.16) $L_k^i = 1 - (1 - L_i^0) \exp(-\gamma_i \sum_{l=1}^{k-1} \sum_{i=1}^{n} a_{ij} y_l^j)$, $k = 2, 3, \ldots$, $i \in N$,

where the constants $\{a_{ij} \geq 0\}$ can be interpreted as the effectiveness of the transfer of experience from the $j$-th agent to the $i$-th, $i, j \in N$. Then the optimal training problem takes the form:

(13.17) $\sum_{i=1}^{n} \sum_{l=1}^{T} y_l^i \{1 - (1 - L_i^0) \exp(-\gamma_i \sum_{m=1}^{l-1} \sum_{i=1}^{n} a_{ij} y_m^j)\} \rightarrow$
$\rightarrow \max$ subject to $\sum_{i=1}^{n} \sum_{t=1}^{T} y_t^i = Y$.

<u>Example 13.6.</u> Consider problem (13.17) under the conditions of Example 13.3 (the agents' learning rates are identical, the second agent has the higher initial qualification) with an experience-transfer matrix in which the first agent learns from its own experience and from the experience of the second agent (even more effectively than from its own), while the second agent learns only from its own experience. The dynamics of the agents' types is presented in Fig. 40, and the dynamics of the optimal amounts of work in Fig. 41.

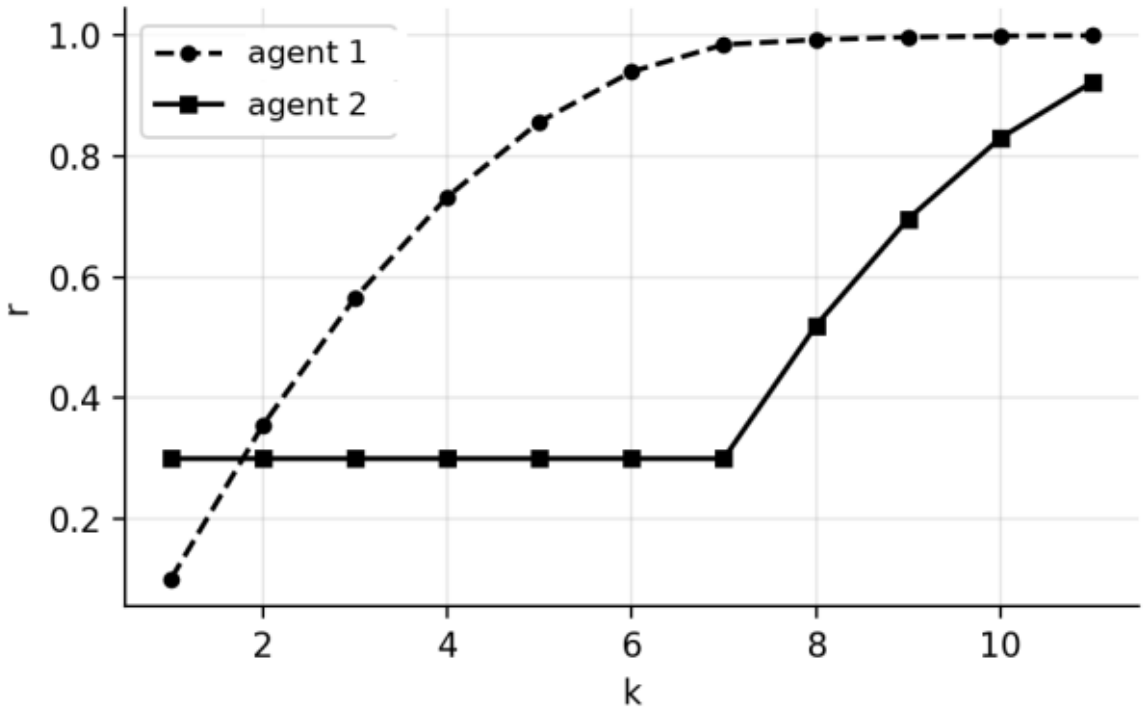

*Fig. 40. The dynamics of the agents' types in Example 13.6*

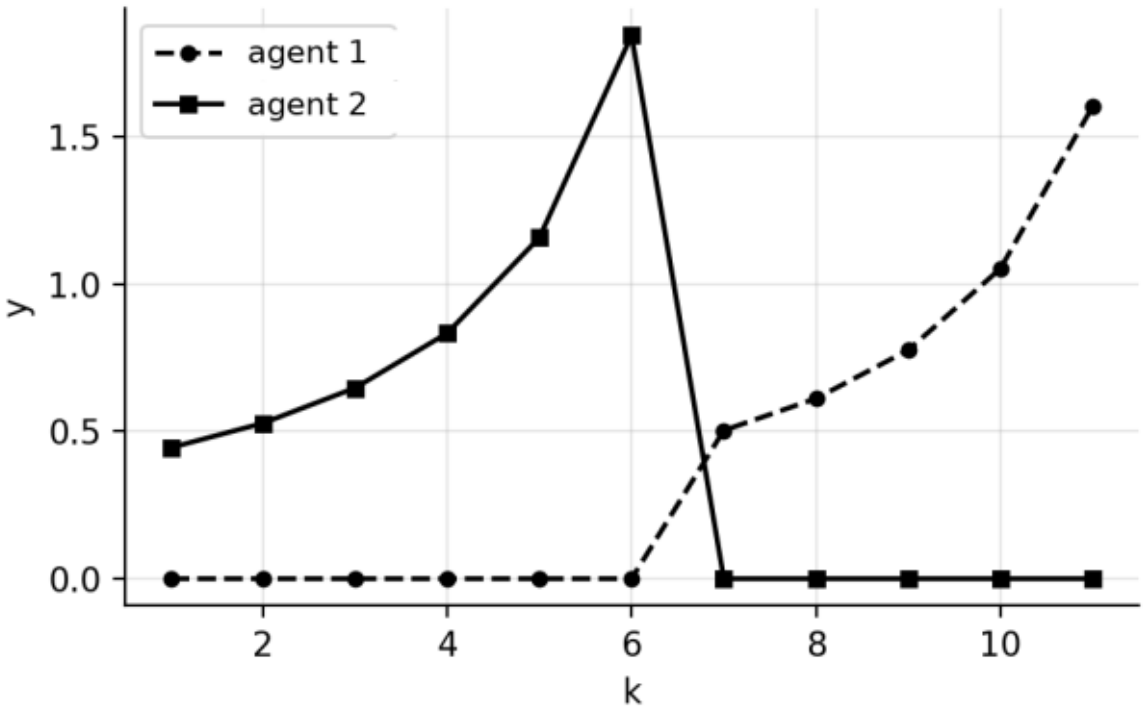

*Fig. 41. The dynamics of the optimal amounts of work in Example 13.6*

For the first few periods the first agent performs no work itself, “observing” the second agent's actions. Meanwhile the first agent's qualification grows much faster than the second's. Starting from some period, it turns out to be optimal for the whole amount of work to be performed by the first agent rather than the second. This example shows how a lack of initial qualification can be successfully compensated by effective learning from another's experience. Another interpretation is possible: the second agent can be regarded as a teacher, a mentor, who, having a higher initial qualification, trains the first agent; at some point the pupil “overtakes” the teacher and can work independently.

## 13.5. Logistic Learning Curves

So far it has been assumed that each agent's skill level is described by the exponential dependence (13.1) – that is, a rather routine activity was considered. Besides exponential curves, learning curves of other types occur, including logistic learning curves, which are approximated by the dependence (see Fig. 42):

(13.18) $L(t) = L^0 L^\infty / (L^0 + (L^\infty - L^0)\, e^{-\gamma t})$.

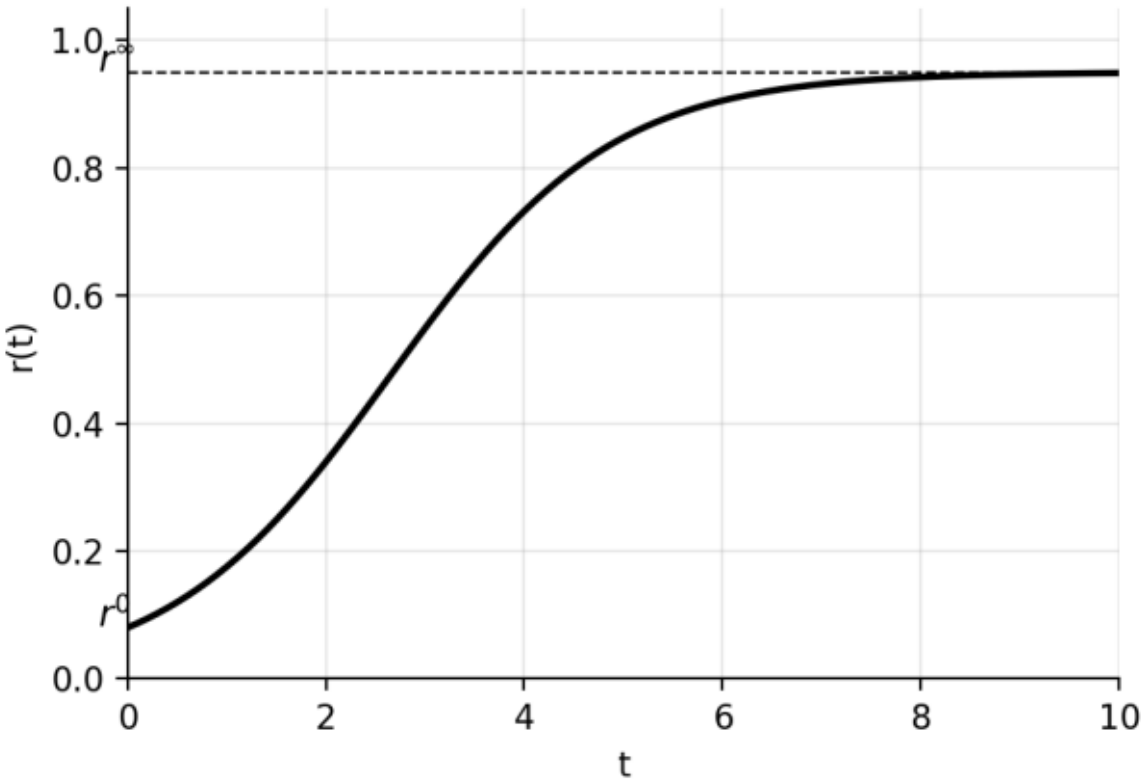

*Fig. 42. The logistic learning curve*

Here the rate of change of $L(t)$ is initially small (some time may be needed to understand the task, to identify and grasp the situation – that is, for the initial adaptation), then in the neighborhood of the inflection point the rate increases (the system learns intensively), after which it begins to decrease. In other words, two parallel processes take place – adaptation and learning: at first “all efforts” go into adaptation, and then into learning.

Example 13.7. Let us solve problem (13.10) for the case $T = 10$, $L^0 = 0.1$, $\gamma = 0.75$, $Y = 10$, provided the dynamics of the agent's type is described by the logistic curve (13.18). The dynamics of the agent's types is presented in Fig. 43, and the dynamics of the optimal amounts of work in Fig. 44.

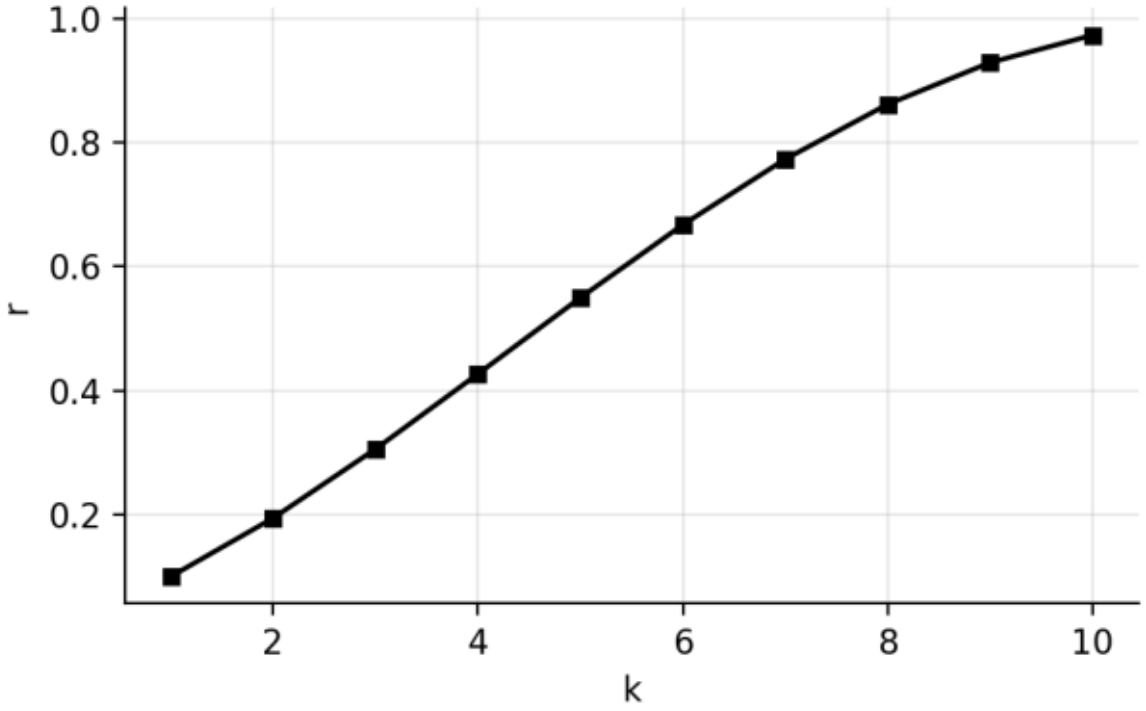

*Fig. 43. The dynamics of the agent's types in Example 13.7*

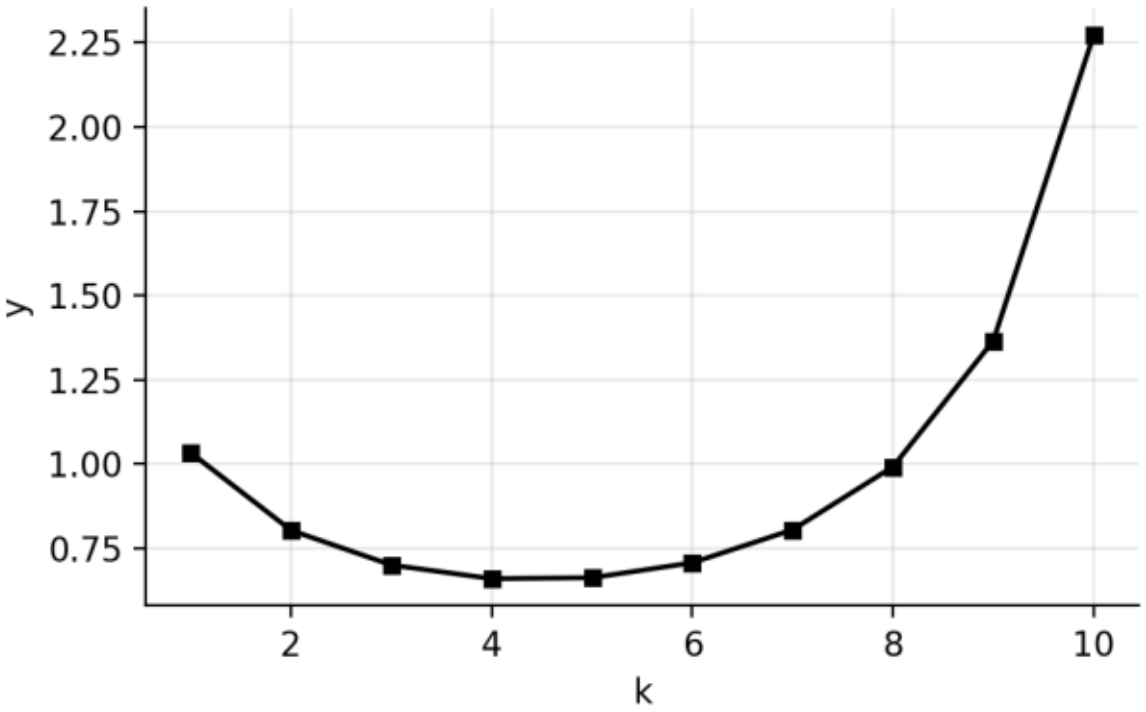

*Fig. 44. The dynamics of the optimal amounts of work in Example 13.7*

The optimal training strategy is no longer so trivial: at first the amount of work performed by the agent decreases, and then it begins to grow. At the inflection point (where the learning rate is maximal) the optimal amount of work is minimal. Qualitatively, in the optimal solution the agent either learns (adapts) or works toward the result, since the effectiveness of these two processes cannot be maximal simultaneously.

Note that the result of Proposition 21 does not hold for a collective whose members' learning is described by a logistic curve: the optimal training trajectory now depends on the agent's initial qualification.

We have considered models of learning in the course of work. Under the assumption that the amount of work already performed by an agent conventionally reflects the “experience” it has accumulated, the optimal training problem – the choice of the amounts of work performed by the agents in particular intervals of time – has been formulated and solved. The analysis carried out indicates that modeling allows the following conclusions:

– for a fixed total amount of work of a single agent, the outcome characteristics of learning do not depend on how the amounts of work are distributed over the periods of time;

– the solution of the problem of the optimal iterative learning of a single agent does not depend on its initial qualification;

– the higher the agent's learning rate, the larger the amount of work it should perform in the last periods;

– the optimal training strategy is to increase the agent's amount of work over time, and the higher the learning rate, the more “convex” the optimal training trajectory;

– if there are no bounds on the individual amounts of work, then in a collective the whole amount of work is performed by the “best” agent (in terms of the combination of initial qualification and learning rate);

– an agent's lack of initial qualification can be successfully compensated by effective learning both from its own and from others' experience.

## 13.6. Optimal Iterative Learning in Continuous Time

This section is based on the results obtained in [220]. It is shown that the three variants of the optimal iterative learning problem – maximizing the expected result for a fixed total number of attempts and a fixed time; minimizing the time to reach a given expected result; and minimizing the number of attempts needed to reach a given expected result – have either a degenerate solution (independent of the dynamics of the learning intensity) or a trivial one (the maximum admissible learning intensity).

**Problem statement.** A learning process in continuous time is considered. The following assumptions are introduced.

A.1. The learning intensity $u(t) > 0$ is a continuous, nonnegative function of time bounded from above: $0 \leq u(t) \leq u_{\max}(t)$.

A.2. Learning is described by a continuous learning curve $L(U(t))$ – a mapping of the total number of attempts, trials, repetitions made by time $t$ into the interval [0; 1].

A.3. The total number of attempts $U(T) > 0$ that the learning system can make in time $T > 0$ is fixed. Here

$$U(t) = \int_0^T u(\tau) \, d\tau, \; U(0) = 0.$$

Obviously, $u(t) = U'(t)$.

A.4. The expected number of successful attempts at time $t$ equals the product of the learning intensity and the current learning level: $u(t)\ L(U(t))$.

Then the expected number of successful attempts $Z(T)$ in time $T$ equals

(13.19) $Z(T) = \int_0^T U'(t)\ L(U(t))\ dt$.

The *optimal iterative learning problem* consists in maximizing the expected number of successful attempts by choosing the dynamics of the learning intensity:

(13.20) $\int_0^T U'(t)\ L(U(t))\ dt \ \to \max$.

**The main result.** Let us change the variable in the integral (13.19):

$$Z(T) = \int_0^T U'(t)\ L(U(t))\ dt \ = \int_{U(0)}^{U(T)} L(U)\ dU.$$

Denote by $W(\cdot\ )$ the antiderivative of the learning curve $L(\cdot\ )$. Then

(13.21) $Z(T) = W(U(T)) - W(0)$.

From (13.21) it is seen that the expected number of successful attempts is determined only by the shape of the learning curve and the total number of attempts U(T), independently of the dynamics of the learning intensity.

The substantive interpretation: in iterative learning (a fixed goal, constant external conditions), the learning level depends only on the total number of attempts made and not on their distribution over time. The effects of fatigue, forgetting, warming up, etc. [117] are not taken into account in this model.

Proposition 23. If Assumptions A.1–A.4 hold, then the value of the efficiency criterion in the optimal iterative learning problem (13.20) does not depend on the dynamics of the learning intensity.

Example 13.8 (the exponential learning curve). The most common example of an LC is the exponential curve:

$$L(U) = 1 - \exp[-\gamma\ U(t)],\ \gamma > 0,$$

where $\gamma$ is the learning rate. If the intensity $u$ is constant in time, one obtains the classical curve $1 - e^{-gt}$ with the reduced learning rate $g = \gamma\ u$.

For the exponential LC, expression (13.19) takes the form

(13.22) $Z(T) = \int_0^T U'(t)\ [1 - e^{-\gamma U(t)}]\ dt = U(T) - \int_0^T U'(t) e^{-\gamma U(t)}\ dt$.

Problem (13.20), with allowance for (13.22), reduces to minimizing the number of unsuccessful attempts:

(13.23) $\int_0^T U'(t)\ e^{-\gamma U(t)}\ dt \to \min$.

For the exponential LC one can make the substitution $v(t) = e^{-\gamma U(t)}$, $U(t) = -\ (1/\gamma) \ln v(t)$. Then (13.23) is transformed into $-(1\ /\ \gamma) \int_0^T v'(t)\ dt \to \min$, which is equivalent to

$$(1\ /\ \gamma)[1 - e^{-\gamma U(T)}] \to \min,$$

which likewise does not depend on the form of $u(\cdot)$.

**Two additional variants of the formulation.** By analogy, the following two variants of optimization problems are possible.

1) Minimizing the time $T$ to reach a given expected result $Z$. By (13.21) and the monotonicity of the learning curve, the solution is trivial: the learning time is minimal provided that at every moment of time the learning intensity is maximal: $u(t) \equiv u_{\max}(t)$.

2) Minimizing the number of attempts $U$ needed to reach a given expected result $Z$. By (13.21), this problem has a degenerate solution (independent of the dynamics of the learning intensity). Substantively: the learning system must inevitably make a certain number of errors – otherwise learning is impossible.

Thus all three variants of the optimal iterative learning problem in continuous time have either a degenerate solution (independent of the dynamics of the learning intensity) or a trivial one (the maximum admissible learning intensity). This conclusion contradicts the *spacing effect*, one of the most reproducible regularities in psychology over many decades: for a fixed total number of repetitions the result depends strongly – and nonmonotonically – on their schedule, with an optimal inter-repetition interval depending on the horizon over which the information must be retained in memory (see the surveys and models in [72, 288]). That is, to obtain nontrivial solutions, the model must incorporate the effects of fatigue and forgetting (see Chapter 15), and possibly also the limitations of the learning system's cognitive and other capabilities.

**Brief conclusions.** The central result of the chapter is a negative one: in iterative learning, the value of the efficiency criterion is determined exclusively by the total number of attempts made, whatever the distribution of the learning intensity over time (Proposition 23). Substantively, this is a direct consequence of the definition of iterative learning: with a fixed goal and constant external conditions, the learning level depends only on the accumulated experience. It follows that the notion of an “optimal training schedule” is devoid of content within the basic model, and all three variants of the problem have either a degenerate or a trivial solution.

Substantively, this result comes into direct conflict with one of the most robust facts of experimental psychology – the spacing effect, known since Ebbinghaus, with whom the book's preface begins. Distributed repetition, for an equal total number of attempts, yields systematically better retention than massed repetition. Proposition 23 rules out such an effect within the basic model. That is, we have obtained a precise criterion of what the basic model does not describe, and identified where one must go beyond it (nonstationarity of the mastering and forgetting probabilities, consolidation): nontrivial problems arise as soon as the basic assumptions are relaxed. On passing to discrete time and to several agents, the solution proves degenerate only in the absence of bounds on the individual amounts of work: in that case the whole amount is performed by the “best” agent – the one with the maximum combination of initial qualification and learning rate (Proposition 22). Introducing a bound on the maximum amount of work per period immediately makes the solution substantive. With the exchange of experience within a collective, the optimal solution is one in which the less qualified but fast-learning agent first “observes” the more qualified one and only then joins the work; a lack of initial qualification can thereby be compensated by effective learning from both one's own and others' experience. Finally, for a non-exponential (logistic) learning curve, the claim that the solution is independent of the initial qualification (Proposition 21) ceases to hold, and the optimal trajectory becomes nonmonotone: the amount of work is minimal in the neighborhood of the inflection point, where the learning rate is maximal.

The general methodological conclusion is that the substantive content of learning-control problems is determined mainly by the presence of additional constraints, and much less by the complexity of the criterion – on the individual amounts of work, on the structure of the agents' interaction, on the set of admissible standard solutions. The corresponding formulations are considered in Sections 10.5–10.7 and in Chapter 15, where the constraint is the learner's fatigue.

# CHAPTER 14. BOUNDS ON LEARNING CURVES

This chapter is based on the results obtained in [48]. Its purpose is to present simple limiting/asymptotic (in the model parameter values or in time) upper and lower bounds (mainly exponential) on learning curves (Section 14.1). Section 14.2 compares the one-level and two-level learning schemes. Section 14.3 considers a continuous-time learning model, which in Section 14.4 is generalized to the case of the joint learning of several subjects, for which bounds on the corresponding learning curves are obtained. Section 14.5 is devoted to the aggregated description of joint learning; Section 14.6, to network models of learning.

The logic of this chapter is auxiliary but necessary. The exact expressions for learning curves obtained within the general model are cumbersome and depend on the entire probability distribution of the states of the external environment, which hampers both their substantive interpretation and their practical application. The purpose of the chapter is therefore to obtain simple two-sided bounds – mainly exponential – valid for whole classes of distributions and admitting a transparent interpretation.

Section 14.1 gives bounds on learning curves in discrete time: first rough ones, then exact lower and upper bounds over the class of distributions with the probability of each state bounded from below, as well as bounds for non-unit mastering probabilities. Section 14.2 compares the one-level and two-level learning schemes and determines the conditions under which a hierarchical decomposition of the set of situations is expedient. Sections 14.3–14.5 carry the consideration over to continuous time: a model of the joint learning of several agents is constructed, two-sided bounds on the solutions of the corresponding system of differential equations are established, and, in the mean-field approximation, an equation for the dynamics of the aggregated learning level is derived. Section 14.6 considers a network model in which an agent's possibility of learning is determined by the learning levels of its predecessors in the technology network.

## 14.1. Exponential Bounds on Learning Curves

Consider the learning curve in discrete time

(14.1) $x_t(P) = 1 - \sum_{k=1}^{K} p_k (1 - p_k)^t$, $t = 0, 1, 2, \ldots$ .

For the learning curve (14.1) the following rather rough exponential bounds hold:

(14.2) $1 - e^{\gamma^- t} \leq x_t(P) \leq 1 - e^{\gamma^+ t}$,

where $\gamma^- = -\ln(1 - \min_k \{p_k\})$, $\gamma^+ = -\ln(1 - \max_k \{p_k\})$.

Let us introduce a parameter $\rho \in [0;\ 1/K$. Denote by

(14.3) $P_{\rho, K} = \{P = (p_1, \ldots, p_K) \mid \sum_{k=1}^{K} p_k = 1, p_k \geq \rho, k = \overline{1, K}\}$

the set of $K$-dimensional probability distributions each of whose values is at least the *threshold* $\rho$.

In accordance with Proposition 13, the maximum of expression (14.1) over all probability distributions $P \in P_{\rho, K}$ is attained on the uniform distribution. Substituting $p_k = 1 / K$, $k = \overline{1, K}$ into expression (14.1), we obtain

(14.4) $x_t^*(K) = 1 - \left(1 - \frac{1}{K}\right)^t = 1 - \exp(-\gamma\, t)$,

where $\gamma(K) = \ln(1 + 1 / (K - 1))$ is the *learning rate*.

Let us consider bounds on learning curves depending on the distributions $P \in P_{\rho, K}$ and on the values of the parameters $\rho$ and $K$. We begin with the lower bound.

<u>Proposition 24.</u> $\forall\ K \geq 2$, $\forall \rho \in (0;\ 1/K]\ \exists t^*(\rho) = \frac{2}{\rho} - 1$ such that $\forall \tau > t^*(\rho)$ the solution $p^{\min}$ of the problem

(14.5) $x_\tau(P) \to \min\limits_{P \in P_{\rho, K}}$

has the form:

(14.6) $p_1^{\min} = 1 - (K - 1)\,\rho$, $p_k^{\min} = \rho$, $k = \overline{2, K}$.

Lemma 1 was given above, according to which $\forall \rho \in (0;\ 1/K]\ \exists t^*(\rho)$ such that $\forall \tau > t^*(\rho)\ \sum_{k=1}^{K} p_k (1 - p_k)^\tau$ is a strictly convex function of each of the variables $\{p_k\}_{k=\overline{1,K}}$. A strictly convex function attains its maximum on a bounded convex set at one of the extreme points of that set. The point $p^{\min}$ is an extreme point of the convex polytope $P_{\rho, K}$. By the symmetry of the objective function (14.1), the minimum of the latter is attained, in particular, at this point (note that the values at all $K$ extreme points are identical). Proposition 24 is proved.

Using result (14.6) of Proposition 24, let us compute, for $\tau > t^*(\rho)$, the lower bound on the quantity (14.1):

(14.7) $x_\tau^{\min}(\rho, K) = 1 - (K - 1)^\tau \rho^\tau [1 - (K - 1)\rho] - (K - 1)\rho(1 - \rho)^\tau$.

Let us now find an upper bound on the learning curve (14.1). In accordance with Proposition 13, for $\tau > t^*(\rho)$ the maximum of $x_\tau(P)$ is attained under the uniform distribution of the probabilities of the situations' realization. Substituting $p_k = \frac{1}{K}$, $k = \overline{1, K}$ into (14.1), we compute the corresponding upper bound: $x_\tau^{\max}(\rho, K) = 1 - (1 - \frac{1}{K})^\tau$ (note that for $0 \leq \tau \ll t^*(\rho)$ we have $x_\tau^{\min}(\rho, K) \geq x_\tau^{\max}(\rho, K)$). Transforming, we obtain

(14.8) $x_\tau^{\max}(\rho, K) = 1 - \exp(-\gamma(K)\tau)$.

Since $\forall\, K \ge 2$ $\forall \rho \in (0;\ 1/K]$, $\forall\, P \in P_{\rho,\,K}$, $\forall \tau > t^*(\rho)$ $x_\tau^{\min}(\rho, K) \le x_\tau(P) \le x_\tau^{\max}(\rho, K)$ and $\lim\limits_{\tau \to +\infty} x_\tau^{\min}(\rho, K) = x_\tau^{\max}(\rho, K) = 1$, we have $\lim\limits_{\tau \to +\infty} x_\tau(P) = 1$ and $\lim\limits_{\tau \to +\infty} (x_\tau^{\max}(\rho, K) - x_\tau^{\min}(\rho, K)) = 0$. Thus we have substantiated the validity of the following proposition.

Proposition 25. $\forall K \ge 2$, $\forall \rho \in (0;\ 1/K]$, $\forall\, P \in P_{\rho,\,K}$, $\forall \tau > t^*(\rho)$ the following hold:

1) $x_\tau^{\min}(\rho, K) \le x_\tau(P) \le x_\tau^{\max}(\rho, K)$;

2) $x_\tau^{\min}(\rho, K)$ increases in $\rho \in (0;\ 1/K]$;

3) $x_\tau^{\min}(\rho, K)$ and $x_\tau^{\max}(\rho, K)$ decrease in $K$;

4) $x_\tau^{\min}(\rho, K) \le x_\tau^{\max}(\rho, K)$;

5) $x_\tau^{\min}\left(\frac{1}{K}, K\right) = x_\tau^{\max}\left(\frac{1}{K}, K\right)$;

6) $\lim\limits_{\tau \to +\infty} (x_\tau^{\max}(\rho, K) - x_\tau^{\min}(\rho, K)) = 0$.

Denote $\beta(\rho) = \ln\left(\frac{1}{1-\rho}\right)$. Consider expression (14.7). Since for $\rho \le \frac{1}{K}$ we have $(K - 1)\rho \le 1$, it follows that $x_\tau^{\min}(\rho, K) \ge (K - 1)\rho(1 - (1 - \rho)^\tau) = (K - 1)\rho(1 - e^{-\beta(\rho)\tau})$. Besides the exact bounds (14.7) and (14.8), we obtain the following approximate lower bound $x_\tau(P)$, convenient in practice, for $\tau > t^*(\rho)$: $\forall\, P \in P_{\rho,\,K}$

$$1 - (1 - \rho)^\tau \le x_\tau(P) \le 1 - (1 - \frac{1}{K})^\tau,$$

or

$$1 - e^{-\beta(\rho)\tau} \le x_\tau(P) \le 1 - e^{-\gamma(K)\tau}.$$

Fix an arbitrary distribution $P \in P_{\rho,\,K}$. Denote by $P^\alpha$ its “linear combination” with the uniform distribution: $p_k^\alpha = \frac{\alpha}{K} + (1 - \alpha)p_k$, $k = \overline{1, K}$, $\alpha \in [0; 1]$. In [48] the validity of the following proposition is proved.

Proposition 26. $\forall \rho \in (0;\ 1/K] \exists t^*(\rho)$ such that $\forall \tau > t^*(\rho)$ $\forall P \in P_{\rho,\,K}$ $x_\tau(P^\alpha) \ge x_\tau(P)$ and $x_\tau(P^\alpha)$ is nondecreasing in $\alpha \in [0; 1]$.

**Learning effectiveness and a large number of agents**. In this subsection we shall assume that when the $k$-th situation is presented, the successful mastering of the corresponding component of activity occurs with a constant probability $w_k \le 1$ (independent of time, of the attained learning level, etc.). The vector of these probabilities – which can loosely be called the *learning effectiveness* – we denote by $W = (w_1, \ldots, w_K)$. Note that in general the vector $W$ does not satisfy the normalization condition.

Then the learning curve takes the form

(14.9) $x_t(P, W) = \sum_{k=1}^{K} p_k(1 - (1 - w_k p_k)^t)$, $t = 0, 1, 2, \ldots$ .

Note that expression (14.1) is a special case of expression (14.9) corresponding to unit learning probabilities upon the presentation of any situation: $w_k = 1$, $k = \overline{1,K}$. As a special case of (14.9) one can cite the situation in which a single component of activity is mastered ($K = 1$, $p_1 = 1$); then from (14.9) it follows that

$$x_t(w_1) = 1 - (1 - w_1)^t = 1 - \exp(-\gamma_w t), \text{ where } \gamma_w = -\ln(1 - w_1).$$

In the special case of the uniform distribution, expression (14.9) takes the form:

(14.10) $x_t(P, W) = 1 - \frac{1}{K} \sum_{k=1}^{K} \left(1 - \frac{w_k}{K}\right)^t$.

Fix an arbitrary vector $W$. Denote by $W^{\alpha}$ its linear combination with the unit vector: $w_k^{\alpha} = \alpha + (1 - \alpha) w_k$, $k = \overline{1,K}$, $\alpha \in [0; 1]$. In [48] the validity of the following proposition is proved.

<u>Proposition 27.</u> $\forall \rho \in \left(0; \frac{1}{K}\right]$ $\exists t^*(\rho)$ such that $\forall \tau > t^*(\rho)$ $\forall$ $W$ $x_{\tau}(P, W^{\alpha}) \geq x_{\tau}(P, W)$ and $x_{\tau}(P, W^{\alpha})$ is nondecreasing in $\alpha \in [0; 1]$.

A substantive consequence of Proposition 27 is that, for normalized learning effectivenesses, the maximum learning level is attained when the probabilities of successfully mastering all the components of activity are equal.

## 14.2. A Two-Level Learning Scheme

Let us compare two learning schemes: a *one-level* scheme, in which $K$ components of activity are mastered, and a *two-level* scheme, in which the subject first masters (learns to distinguish) $m \leq K$ situations at the upper level, and then, at the lower level – in parallel for each of the $m$ upper-level components – masters its “detailing” into $K / m$ “subcomponents” (clearly, if the subcomponents corresponding to different upper-level components are mastered sequentially, the two-level scheme is less efficient). In both schemes the number of possible lower-level components is the same – $K$.

The two-level learning scheme is preferable to the one-level one if, first, the learning level in it (defined as the probability that at both levels the learner encounters situations already encountered before) is higher; that is, the following must hold

(14.11) $x_t^*(m) \; x_t^*(K/m) \geq x_t^*(K)$.

Substituting expression (14.4) into expression (14.11), it is easy to verify that the maximum of the left-hand side of (14.11) is attained at $m^*(K) =$ $\sqrt{K}$; that is, the symmetric decomposition is optimal. Moreover, inequality (14.11), which takes the form

$$1 - \left(1 - \frac{1}{\sqrt{K}}\right)^t \geq \sqrt{1 - \left(1 - \frac{1}{K}\right)^t},$$

holds.

Second, one must check that the sequential mastering of the upper- and lower-level components requires no more time than in the one-level learning scheme. It was shown above that the minimum time required to reach a given learning level $x \in [0; 1]$ with $K$ components of activity equals $t(x, K) = \frac{\ln(1-x)}{\ln(1-\frac{1}{K})}$. To reach the overall learning level $x$, the learning level $\sqrt{x}$ must be attained at each of the two levels. We obtain the following requirement on the relation of the times:

(14.12) $t(\sqrt{x}, K / m) + t(x\sqrt{x}, K / m) \leq t(x, K)$.

Substituting $m = m^*(K)$ into (14.12), we obtain

(14.13) $\frac{2 \ln(1-\sqrt{x})}{\ln(1-\frac{1}{\sqrt{K}})} \leq \frac{\ln(1-x)}{\ln(1-\frac{1}{K})}$.

Expanding the expressions in the numerator and denominator of this expression in Taylor series, we obtain from expression (14.13) the following requirement on the relation of the parameters: $x \geq 4 / K$. For $K < 4$ the decomposition is pointless. The simplest decomposition, at $K = 4$ (two situations at the upper level, each corresponding to two subsituations at the lower one), requires reaching a unit learning level at each of the levels, which is unrealistic within the probabilistic model under consideration. For larger values of $K$, however, the requirements on the learning levels to be attained can be quite reasonable: for example, at $K = 100$ the optimum is to partition the set of possible situations into 10 groups of 10 situations each, reaching a learning level of 0.2 at the upper and lower levels.

Substituting the condition $x \geq 4 / K$ into the left-hand side of expression (14.13), we obtain an estimate of the minimum duration of learning at which a hierarchical decomposition of the set of possible situations is expedient:

(14.14) $t_{\min}(K) = \frac{2\ln(1-\frac{2}{\sqrt{K}})}{\ln(1-\frac{1}{\sqrt{K}})}$.

Note that so far we have compared the one-level and two-level learning schemes. The conditions for the effectiveness of the latter can also be applied to itself (in passing to a three-level scheme), and so on. Therefore, obtaining estimates for the optimal number of levels of the symmetric (and, apparently, it is the optimal one) hierarchical decomposition of the set of possible situations appears promising, though technically rather simple.

## 14.3. A Continuous-Time Learning Model

Consider the general *model of learning* in *continuous time* – the differential equation for the learning level $x(t) \in [0;\ 1],\ t \geq 0$:

(14.15) $\dot{x}(t) = (1 - x)f(x)$

with initial value $x(0) \in [0; 1)$, where $f(\cdot)$: $[0; 1] \to (0; A]$ is a continuous function, with $0 < A < +\infty$ (if the value of $f$ is interpreted as a probability or as the value of the learning level in another learning process, one must require $A = 1$).

It was shown above that from the form of the right-hand side of equation (14.15) and the assumptions introduced it follows that:

a) the solution of equation (14.15) exists and is unique;

b) the learning curve $x(t)$ is strictly monotonically increasing and $\forall t \geq 0\ \ \dot{x}(t) \leq A$, i.e., its growth rate is bounded;

c) the learning curve is majorized by an exponential curve:

(14.16) $\forall t \geq 0\ \ x(t) \leq 1 - (1 - x(0)) \exp(-A\ t)$,

d) the learning curve $x(t)$ is *decelerating-asymptotic*, i.e.,

$$\lim_{t \to +\infty} x(t) = 1, \ \ \lim_{t \to +\infty} \dot{x}(t) = 0.$$

By varying the function $f(\cdot)$, one can obtain various learning curves. Special cases of the solution of equation (14.15) are the exponential, power-law, logistic, and other textbook classes of learning curves [40].

## 14.4. Joint Learning

Suppose there are $n \geq 1$ “learners” – *agents* – which may be either separate subjects or meta-components of the activity of a single subject. Denoting by $i$ the agent's number, by $x_i \in [0; 1]$ its learning level, by $x_i(0) \in [0; 1)$ the initial value of its learning level, and by $X = (x_1, x_2, \ldots, x_n)$ the vector of learning levels, we write for each agent the analogue of equation (14.15):

(14.17) $\dot{x}_i(t) = (1 - x_i)f_i(X),\ \ i = \overline{1, n}$.

Concerning the *functions of the agents' mutual influence* $f_i(\cdot)$: $[0; 1]^n \to (0; A_i]$, we assume that:

**A.1.** they are continuously differentiable in all variables, and $0 < A_i < +\infty$ (if the value of $f_i$ is interpreted as a probability or as the value of the learning level in another learning process, one must require $A_i = 1$);

**A.2.** $\forall X \in [0; 1]^n \; \forall i, j = \overline{1, n}$ the partial derivatives $\frac{\partial f_i(X)}{\partial x_j}$ are of constant sign.

It follows, first, that the agents' learning curves satisfy properties a)–d) above. Second, the latter assumption makes it possible to obtain “finer” bounds than expressions of type (14.16). Denote

$$\xi_{ij} = \max \left\{\text{Sign}\left(\frac{\partial f_i(X)}{\partial x_j}\right); \; x_j(0)\right\}, \; \zeta_{ij} = \max \left\{-\text{Sign}\left(\frac{\partial f_i(X)}{\partial x_j}\right); \; x_j(0)\right\},$$

$$\mu_i^- = (\zeta_{i1}, \ldots, \zeta_{in}), \; \mu_i^+ = (\xi_{i1}, \ldots, \xi_{in}), \; i, j = \overline{1, n}.$$

<u>Proposition 28.</u> Under Assumptions A.1–A.2, the following bounds hold for the learning curves $\{x_i(t)\}$ that are solutions of the system of differential equations (14.17):

$$\forall i = \overline{1, n} \;\; \forall t \geq 0 \;\; x_i^{\min}(t) \leq x_i(t) \leq x_i^{\max}(t),$$

where

(14.18) $x_i^{\min}(t) = 1 - (1 - x_i(0)) \exp(-f_i(\mu_i^-) \, t),$

(14.19) $x_i^{\max}(t) = 1 - (1 - x_i(0)) \exp(-f_i(\mu_i^+) \, t).$

The validity of Proposition 28 follows from the fact that, under Assumption A.2, the continuous functions $\{f_i(\cdot)\}$, monotone in the corresponding variables, attain their minima and maxima at the vertices of the cube $\prod_{i=1}^{n} [x_i(0); 1]$.

## 14.5. Aggregated Description

Consider the special case of the system of differential equations (14.17) in which $f_i(X) = \gamma_i \, G(X)$, $\gamma_i > 0$, $i = \overline{1, n}$, where $G: [0; 1]^n \rightarrow (0; 1]$ is a smooth *aggregation function*, strictly monotonically increasing in each variable, whose value $g(t) = G(X(t))$ can be interpreted as the learning level of the system as a whole – the *aggregated learning level*.

By virtue of system (14.17), the following equation for the dynamics of the aggregated learning level can be written:

(14.20) $\dot{g}(t) = \sum_{i=1}^{n} \frac{\partial G(X)}{\partial x_i} \; \dot{x}_i(t) = g(t) \sum_{i=1}^{n} \frac{\partial G(X)}{\partial x_i} \gamma_i (1 - x_i).$

Under the assumptions introduced, the right-hand side of expression (14.20) is strictly positive, so the aggregated learning level increases monotonically, tending asymptotically to one.

Substituting $f_i(X) = \gamma_i \, G(X)$ into (14.17), we obtain

(14.21) $\frac{\dot{x}_i(t)}{\gamma_i (1 - x_i)} = G(X), \;\; i = \overline{1, n}.$

With a large number of agents, one can to a first approximation (the so-called *mean-field* approximation) neglect the influence of an individual agent on the value of the aggregated learning level. Then from (14.21) we find that the following estimate holds:

(14.22) $x_i^{\sim}(t) = 1 - (1 - x_i(0)) \exp(-\gamma_i \int_0^t g(\tau)\, d\tau).$

Consider the case $G(X) = \frac{1}{n}\sum_{i=1}^{n} x_i$. Expression (14.20) takes the form:

(14.23) $\dot{g}(t) = g(t) \frac{1}{n} \sum_{i=1}^{n} \gamma_i (1 - x_i(0)) \exp(-\gamma_i \int_0^t g(\tau)\, d\tau).$

For large $n$, by the results of [228], the mean in the right-hand side of (14.23) can be estimated as $\gamma^{\sim}(1 - g(t))$, where $\gamma^{\sim} = \frac{1}{n}\sum_{i=1}^{n} \gamma_i$. We obtain the following equation for the dynamics of the aggregated learning level:

(14.24) $\dot{g}(t) = \gamma^{\sim} g(t)(1 - g(t)),$

with the initial condition $g(0) = \frac{1}{n} \sum_{i=1}^{n} x_i(0)$. The solution of Bernoulli differential equation (14.24) is the logistic curve

(14.25) $g(t) = \frac{1}{1 + \left(\frac{1}{g(0)} - 1\right) \exp(-\gamma^{\sim} t)}.$

Let us compute $\int_0^t g(\tau)\, d\tau = \frac{1}{\gamma^{\sim}} \ln[g(0)(\exp(\gamma^{\sim} t) + \frac{1}{g(0)} - 1)]$ and substitute it into expression (14.22):

(14.26) $x_i^{\sim}(t) = 1 - \frac{1 - x_i(0)}{[1 + g(0)(\exp(\gamma^{\sim} t) - 1)]^{\frac{\gamma_i}{\gamma^{\sim}}}} \backslash.$

Note that for $n = 1$, expressions (14.26) and (14.25) coincide. The quantity $\int_0^t g(\tau)\, d\tau$, which is asymptotically linear in $t$, can be interpreted as the "effective time" in the learning system.

Concluding this section, we note that "averaging over a group" should be used with caution in practice – it has been known in psychology for more than half a century (see the pioneering work [95]) that using averaged learning curves can severely distort the results.

## 14.6. A Network Model of Learning

Consider a finite set $N = \{1, 2, \ldots, n\}$ of *agents*, $n \geq 2$, and a *network* $G = (N, E)$ (a directed connected acyclic graph) whose vertices correspond to the agents and whose set of arcs $E \subseteq N \times N$ reflects the "technological" links among the agents, the agents' indices forming a proper numbering of the network's vertices. Let $N_i = \{j \in N | (j; i) \in E\}$ denote the set of *predecessors* of the $i$-th agent in the network $G$, $i \in N$.

Suppose the network has a single *output* (a vertex with no outgoing arcs) – the $n$-th vertex. Let $M_0 \subseteq N$ denote the set of *inputs* of the network (vertices with no incoming arcs), and $M_k$ the set of vertices whose incoming arcs come only from vertices belonging to the sets $\{M_j\}, j = \overline{0, k-1}$ (the number $k(i)$ is called the *rank* of vertex $i$ belonging to the set $M_k$), $k = \overline{1, m}$, $m \leq n - 1$, $M_m = \{n\}$. The collection of sets $\{M_k\}$, $k = \overline{0, m}$, is a partition of the set $N$. Let $M^k = \cup_{j=0}^{k-1} M_k$, $k = \overline{1, m}$, and set $M^0 = \varnothing$.

We assume that the directed links among the agents reflect their learning opportunities: the probability that an agent masters "its own" component of the activity depends on (equals the product of $\prod_{j \in N_i} x_j(t)$ and) the learning levels of its predecessors. Such a situation occurs either when agents interact while mastering the components of a complex technology, or when interrelated skills are worked through sequentially by a single subject.

We find that the network structures the right-hand sides of equations (14.17) as follows:

(14.27) $f_i(X) = \gamma_i \prod_{j \in N_i} x_j(t)$, $\gamma_i > 0$, $i = \overline{1, n}$.

Indeed, the system of equations

(14.28) $\dot{x}_i(t) = \gamma_i (1 - x_i) \prod_{j \in N_i} x_j(t), \; i = \overline{1, n}$,

with allowance for the network structure, admits sequential integration (over the sets $\{M_k\}$, $k = \overline{1, m}$). The network's inputs (the agents of the set $M_0$) will learn according to an exponential law (for simplicity we assume that the initial learning levels of all agents are zero):

(14.29) $x_i(t) = 1 - \exp(-\gamma_i \, t)$, $i \in M_0$.

Substituting (14.29) into (14.27), for the agents of the set $M_1$ we obtain:

(14.30) $\dot{x}_i(t) = \gamma_i (1 - x_i) \prod_{j \in \mathrm{M}_0} (1 - \exp(-\gamma_j \, t)), \; i \in M_1$.

Solving (14.30), we write:

(14.31) $x_i(t) = 1 - \exp\{-\gamma_i \int_0^t \prod_{j \in \mathrm{M}_0} (1 - \exp(-\gamma_j \, \tau)) d\tau, \; i \in M_1$.

And so on; in the general case, for the agents of the set $M_k$ we obtain:

$$x_i(t) = 1 - \exp\{-\gamma_i \int\limits_0^t \prod_{j \in \mathrm{M}_{k-1}} x_j(\tau) d\tau, \; i \in M_k, \; k = \overline{1, m}.$$

For example, if the network is a chain of two agents ordered according to their numbers, then from (14.31) we find that $M_0 = \{1\}$, $M_1 = \{2\}$ and $x_1(t) = 1 - \exp(-\gamma_1 t)$,

$$x_2(t) = 1 - \exp\{-\gamma_2 \int\limits_0^t \Big(1 - \exp(-\gamma_1 \tau)\Big) d\tau\} =$$

$$= 1 - \exp(-\gamma_2 t) \exp\left(\frac{\gamma_2}{\gamma_1} x_1(t)\right).$$

Thus, in this chapter, for the model of individual learning (14.1) in discrete time, rough bounds (14.2) on the learning curves have been obtained, along with the lower (14.7) and upper (14.8) bounds; their asymptotics in time and in the parameter values has been characterized.

For the model (14.15), (14.17) of joint learning in continuous time, the upper and lower bounds (14.19) and (14.18) have been obtained, as well as the lower asymptotic (in the number of agents) bound (14.26) on the aggregated learning level.

In [48], stochastic asymptotic (in time) estimates of the learning process are given, and confidence intervals for the values of the learning level are obtained.

**Brief conclusions.** For the model of individual learning in discrete time, two-sided exponential bounds on the learning curve have been obtained, valid for the whole class of probability distributions of the states of the external environment with the probability of each state bounded from below (Propositions 24 and 25), and their asymptotics has been characterized. It has been shown that “mixing” an arbitrary distribution with the uniform one monotonically improves the learning level (Proposition 26), and that, for normalized mastering effectivenesses, the maximum learning level is attained when the probabilities of successfully mastering all the components of activity are equal (Proposition 27). Both results agree with the asymptotic optimality of the uniform partition established in Chapter 10.

The comparison of the one-level and two-level learning schemes has shown that a hierarchical decomposition of the set of situations is expedient only when their number is sufficiently large and the learning sufficiently long, the symmetric decomposition being optimal. This result admits recursive application and thereby outlines an approach to substantiating the hierarchical organization of skills – one of the oldest qualitative ideas of the psychology of learning, going back to the observations of the “plateau” in telegraph operators.

For joint learning in continuous time, two-sided bounds on the solutions of the system of differential equations have been obtained (Proposition 28), and in the mean-field approximation it has been shown that the aggregated learning level of a large collective is described by a logistic curve. The logistic form arises here exclusively from the agents' mutual influence and owes nothing to the properties of an individual learner, which provides yet another independent explanation of the empirically observed S-shaped curves. Finally, for the network model it has been shown that the system of equations admits sequential integration over the “levels” of the network, the network's inputs learning exponentially and each subsequent level with a lag determined by the learning level of its predecessors.

# CHAPTER 15. MODELS OF FATIGUE AND REST IN LEARNING

The learning models considered above do not take into account such factors as fatigue and rest. To reflect these effects and substantiate the extension of the models, it is necessary to analyze the existing approaches to modeling learning in various contexts – from cognitive processes in education to motor skills in sport and production. This chapter, based on [117], is devoted to models of fatigue and rest in learning.

The logic of this chapter is the relaxation of one of the basic assumptions of all the preceding theory. Until now the mastering and forgetting probabilities were considered constant, which corresponds to the idealization of an unfatigable learner. Yet real learning proceeds against the background of accumulating fatigue and is interrupted by periods of rest, while breaks, in turn, are accompanied by forgetting. Taking these effects into account raises the adequacy of the models and, in addition, generates substantive control problems – about the moment and duration of a break.

The structure of the chapter is as follows. Section 15.1 contains a survey of modern approaches to modeling learning, fatigue, and rest in education, professional activity, production, sport, and rehabilitation. Section 15.2 builds a sequence of ten models obtained by incorporating into the basic model of experience mastering the effects of forgetting, of time-dependent mastering (“fatigue curve”) and forgetting probabilities, and of a rest break; for the models with rest, the problems of its optimal duration and starting moment are posed and solved. Sections 15.3–15.6 are devoted to the empirical side: a survey of the available experimental datasets, uniform principles of their processing, examples of approximating the data of four classical experiments, and a comparison of the models' quality.

## 15.1. Approaches to Modeling Fatigue and Rest: A Review

Learning plays an important role in virtually any human activity (*activity* being the active interaction of a human being with the surrounding reality, in the course of which the human acts as a *subject* purposefully influencing an *object* [205]): from education to industrial production, from sport to robotic surgery – understanding the regularities of learning makes it possible to optimize processes and reduce risks. Modern research demonstrates that modeling learning requires taking into account both individual characteristics and the specifics of the context, be it cognitive load in education or physical fatigue in sport and/or production.

In **education**, learning is closely linked to the management of cognitive resources. A study of the influence of cognitive fatigue on standardized test results revealed a clear dependence between the time of day and performance [275]. An analysis of two million tests of Danish schoolchildren showed that with every hour after the start of classes the results worsen by 0.9% of a standard deviation. This decline is explained by the accumulation of fatigue, which disrupts concentration and reduces the ability to solve complex tasks. However, introducing 20–30-minute breaks more than compensates for this effect: the results rise by 1.7%, especially for low-performing pupils. For children experiencing learning difficulties, the authors of [275] recommend short breaks of 5–10 minutes, which reduce cognitive overload and improve the assimilation of the material by 12%. These data emphasize that the educational process should be designed with biological rhythms in mind. Analogous regularities are observed in sport and production, where short pauses help maintain productivity [170].

The paper [309] considers the modeling of second-language learning and shows that progress in language skill proceeds as a series of abrupt transitions between stable states rather than as smooth growth. For example, an optimal ratio of new to familiar material, roughly 30% to 70%, triggers noticeable progress in mastering, whereas an imbalance leads to the mastering process “getting stuck” on a “plateau.” This phenomenon is well known to educators: students confronted with excessively difficult tasks often lose motivation, while routine exercises without elements of novelty also hinder development [259]. Such conclusions agree with corpus studies, where the distribution of errors in learners' speech conforms to power laws [91, 244].

In **professional activity**, especially in high-technology industries, learning is often coupled with the problem of fatigue. A study of the cognitive effects of fatigue in the employees of engineering companies [317] found that after eight hours of work the accuracy of information retrieval from memory falls by 6%, and the time of switching between tasks increases by 120 ms. Moreover, 22% of employees unconsciously shift to less efficient task-solving strategies, economizing cognitive resources. These data are especially relevant for fields where errors can have critical consequences – from air traffic control to medical diagnostics. [317] recommends introducing adaptive work schedules in which periods of intensive load alternate with rest phases, as well as using simulators for practicing skills under conditions imitating fatigue.

Of special interest is the mastering of complex medical technologies such as robotic surgery. A study of the learning curves of operating-room nurses [336] demonstrated that attaining mastery requires 8–11 procedures on average. However, individual differences are enormous: for some, three operations suffice; for others, up to 11 are needed. The most difficult stages proved to be planning the placement of spinal screws and controlling the robotic arm, where errors are often associated with cognitive overload. To shorten the training time, the authors of [336] propose simulation training on 3D models, which allows the main skills to be practiced without risk to patients. This approach reduces the level of stress and fatigue by 35%, which directly affects the speed of mastering the technology.

In the **production sphere**, the modeling of learning has become the basis for process optimization. Wright's classical power-law curve [334], describing the reduction of task-completion time as experience accumulates, remains the starting point to this day. However, many tasks combining cognitive and motor components require more sophisticated approaches.

The model presented in [137] divides the task-completion time into two components: cognitive (planning, decision making) and motor (physical actions). For example, in assembling a mechanical device the initial stages require active thinking, and their time shortens faster, whereas motor skills improve gradually. This model predicts performance at the early stages of training 23% more accurately than traditional approaches, which matters for costing and production planning.

The meta-analysis [109], covering 115 datasets, systematized the best practices for modeling learning in production. For tasks involving the reduction of time or costs, the S-shaped and three-parameter hyperbolic models proved the most effective. They allow for the “plateau” phase, when further improvement becomes minimal. In the context of productivity growth, the three-parameter exponential model leads, describing processes with a saturation effect well. Integrating these models into production management systems reduces inventory-planning errors by 18%, preventing both excess stocks and downtime.

In **sport and rehabilitation**, learning is inseparable from fatigue management. The study [53] showed that fatigue increases the risk of injury by 40% owing to reduced proprioception – the ability to sense the position of one's body in space. For example, in football 67% of injuries occur in the last 20 minutes of the match, when concentration falls and the muscles lose elasticity. To monitor athletes' condition, a combination of objective methods and subjective questionnaires is used. For example, heart rate variability analysis makes it possible to predict readiness for load: a 15% decrease in variability correlates with an increased risk of injury. These data are used to personalize training – reducing intensity at the first signs of overfatigue.

The problem of rehabilitation (including after injuries or strokes) deserves separate attention. In the model proposed in [93], fatigue is regarded as a balance between two components: an objective decline in performance and the subjective perception of effort. For example, stroke patients often feel muscle weakness even under minimal load. Traditional training aimed at increasing strength can worsen the condition if it does not allow for individual fatigue thresholds. The authors of [93] propose using sensory feedback (for example, real-time visualization of muscle activity), which helps patients learn to distribute their efforts, avoiding overexertion.

In some works on **robotic systems and industrial design**, the learning process is described by means of biomechanical analysis. For example, [170] presents differential equations describing the dynamics of muscle fatigue. Recovery after loading a muscle with 5 kg requires on average 2.4 minutes of rest – these data are used in designing conveyor workstations. Simulators integrating such models make it possible to test ergonomics even before production is launched. In the aviation industry this has reduced the number of cases of cumulative fatigue by 22% thanks to the optimization of tool inclination angles and working-surface heights.

Thus, modern studies of the learning process demonstrate that no universal learning models allowing for fatigue exist – each context requires its own specifics to be taken into account. In education the emphasis is currently shifting to the management of cognitive load and time intervals; in production, to the separation of cognitive and motor components; in sport, to the balance between fatigue and recovery. As the approaches reviewed show, fatigue and rest play an important role in the dynamics of experience formation. Consequently, the existing classical models of learning must be supplemented with an account of these processes.

## 15.2. Fatigue and Rest in Models of Experience Formation

Consider the following learning models. Suppose a learner (agent) acquires individual experience – masters some kind of activity through successive attempts (i.e., through IL), the experience in each period being characterized by two possible states: “formed” or “not formed.” In each period of time $t = 1, 2, \ldots$, if the experience is not formed, experience formation occurs with probability $0 \le w(t) < 1$, which in general depends on time. In parallel, the experience is forgotten with probability $0 \le u(t) < 1$, likewise time-dependent in general. The value $q(t)$ of the agent's individual experience criterion belongs to the unit interval. As $q(t)$ we take the probability that in period $t$ the agent's experience is formed and not forgotten. Both the (decreasing) time dependence of the experience-formation probability and the (increasing) time dependence of the forgetting probability can reflect the effects of fatigue, tiredness, etc., in the course of learning and/or productive activity.

Let us consider in succession (in order of increasing complexity) a series of learning models allowing for such processes as mastering, forgetting, fatigue, and rest. The presence of particular processes in the models is reflected in Table *4*.

**Model 1.** The basic (simplest) one is the learning model of [44], in which there is no forgetting and the experience-mastering probability $w$ does not depend on time. Within this model the dynamics of the learning level has the form:

$$q(t + 1) = q(t) + (1 - q(t))w, \quad t = 0, \quad 1, \quad 2, \ldots, \tag{15.1}$$

where the initial value $q(0)$ is assumed known.

In continuous time, to the difference equation (15.1) corresponds the differential equation

$$\dot{q} = (1 - q)w,$$

which has the solution

$$q(t) = 1 - (1 - q(0))e^{-wt}. \tag{15.2}$$

The learning curve (15.2) is nondecreasing and tends asymptotically to one. The graph of function (15.2) for $q(0) = 0$ is shown in Fig. 45.

*Table 4. The processes and parameters of the experience-formation models*

| Models | Mastering | Forgetting | Fatigue | Rest |
| --- | --- | --- | --- | --- |
| Model 1 | Time-independent | No | No | No |
| Model 2 | No | Time-independent | No | No |
| Model 3 | Time-independent | Time-independent | No | No |
| Model 4 | Time-dependent | No | Yes | No |
| Model 5 | Time-dependent | Time-independent | Yes | No |
| Model 6 | Time-independent | Time-dependent | Yes | No |
| Model 7 | Time-dependent | No | Yes | Yes |
| Model 8 | Time-dependent | Time-independent, taken into account only during rest | Yes | Yes |
| Model 9 | Time-dependent | Time-independent | Yes | Yes |
| Model 10 | Time-independent | Time-dependent | Yes | Yes |

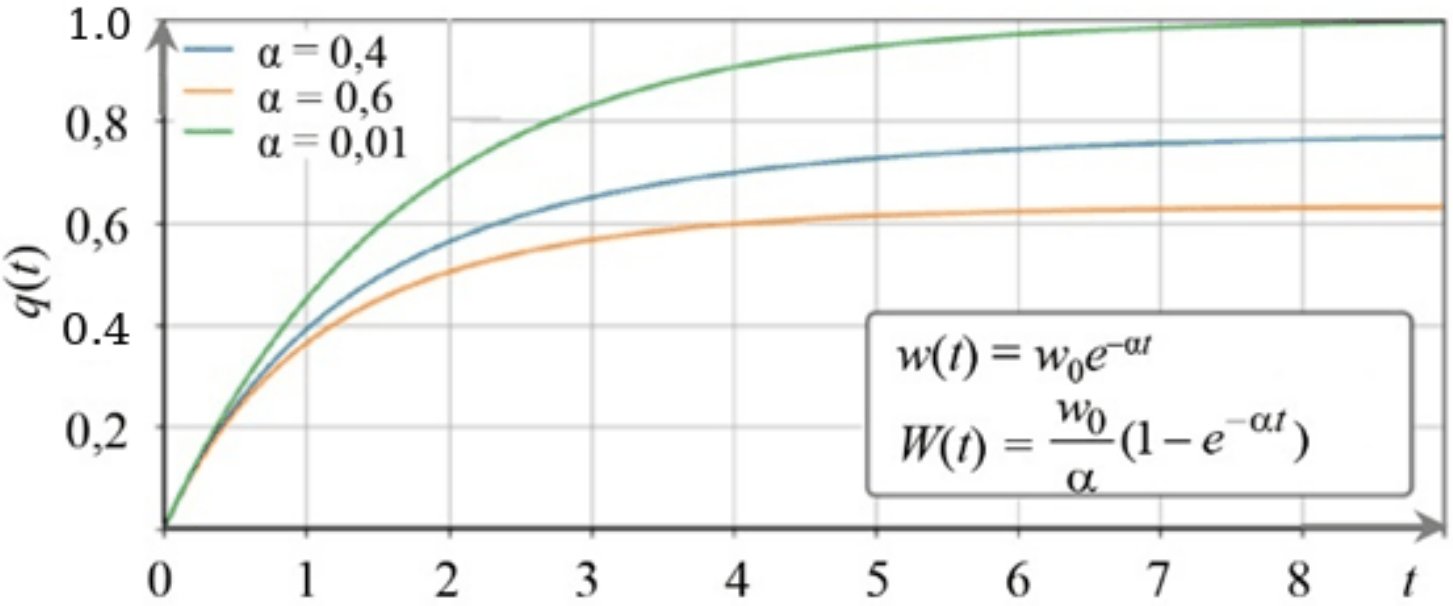

*Fig. 45. An example of the learning curve for Model 1*

**Model 2** (the forgetting model). Suppose no mastering of experience occurs, and only time-independent forgetting takes place.

We obtain:

$$q(t+1) = q(t) - u\, q(t),$$

$$\dot{q} = -\, q\, u,$$

$$q(t) = q(0)\, e^{-ut}. \tag{15.3}$$

The graph of function (15.3) for $q(0) = 1$ is given in Fig. 46.

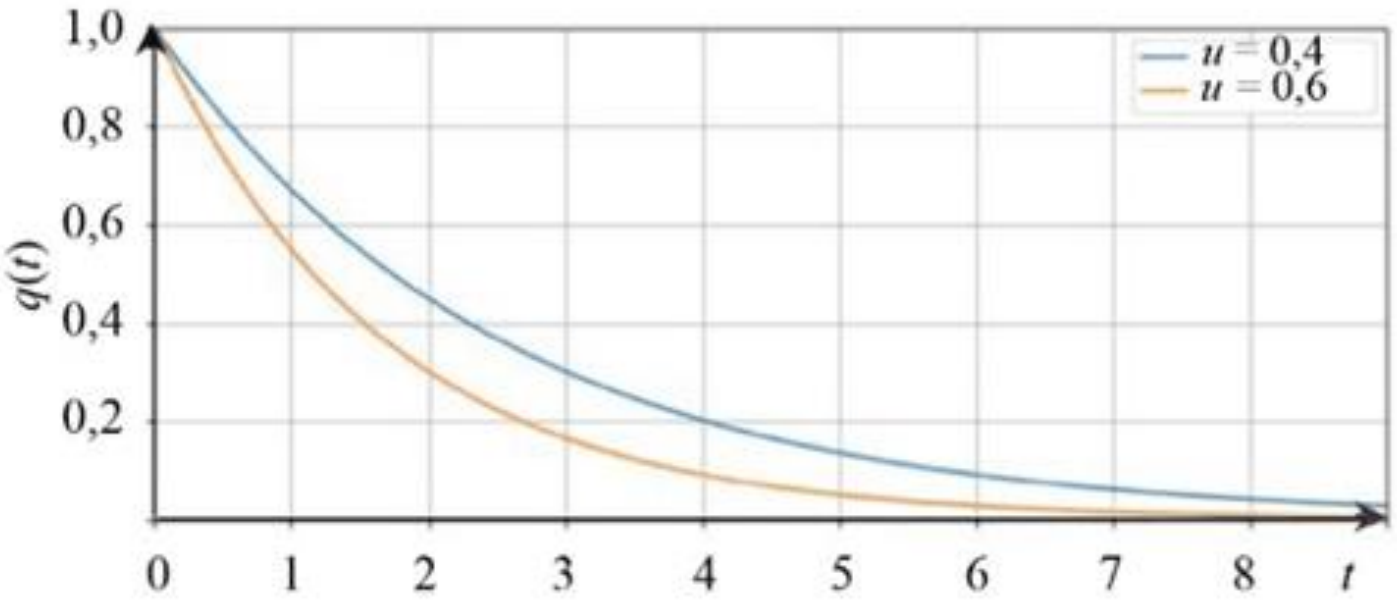

*Fig. 46. An example of the learning curve for Model 2*

**Model 3.** Suppose that under the conditions of Model 1 forgetting additionally takes place (or, within Model 2, learning takes place), independent of time. We obtain:

$$q(t+1) = q(t) + (1 - q(t))w - uq(t),$$

$$\dot{q} = (1 - q)w - qu, \tag{15.4}$$

$$q(t) = \frac{w}{w+u} - \left(\frac{w}{w+u} - q(0)\right) e^{-(w+u)t}. \tag{15.5}$$

The learning curve (15.5) for $q(0) < \frac{w}{w+u}$ is nondecreasing and tends asymptotically to $\frac{w}{w+u}$. The graph of function (15.5) for $q(0) = 0$ and $w = 0.6$ is given in Fig. 47.

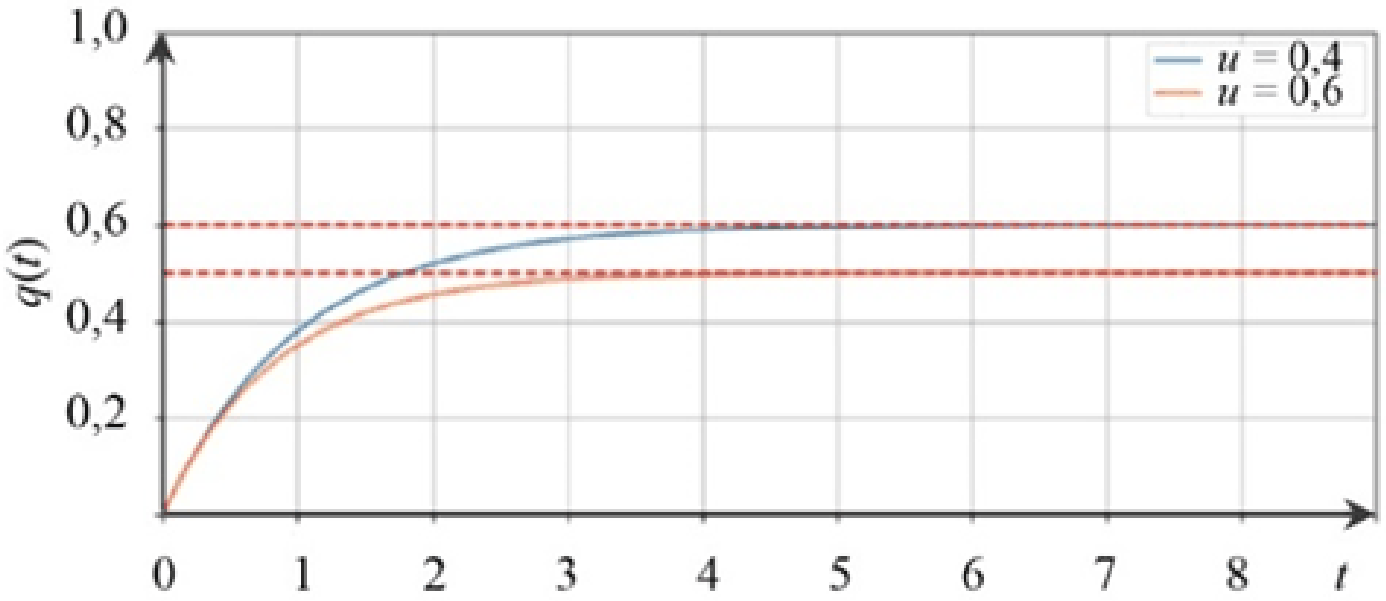

*Fig. 47. An example of the learning curve for Model 3*

**Model 4.** Suppose that under the conditions of Model 1 the experience-formation probability $w(t) > 0$ depends on time. Assume that $w(\cdot)$ is a continuous nonincreasing function (it can loosely be called the “*fatigue curve*”), which can substantively reflect the agent's *fatigue* and/or *tiredness* in the course of learning. We obtain:

$$q(t + 1) = q(t) + w(t)(1 - q(t)),$$

$$\dot{q} = (1 - q)w(t),$$

$$q(t) = 1 - (1 - q(0))e^{-W(t)}, \tag{15.6}$$

where $W(t) = \int_0^t w(\xi)\, d\xi$. Obviously, this function has the following properties.

<u>Lemma 2.</u> $W(\cdot)$ is a continuous, positive-valued, monotonically increasing, concave function of time, $W(0) = 0$.

The learning curve (15.6) is nondecreasing and tends asymptotically to one. In the special case $w(t) = w$, Model 4 passes into Model 1.

For the illustrations, here and below we shall use $w(t) = w_0 e^{-\alpha t}$ and $W(t) = \frac{w_0}{\alpha}(1 - e^{-\alpha t})$ as $w(t)$. The graph of function (15.6) for $q(0) = 0$ and $w_0 = 0.6$ is given in Fig. 48.

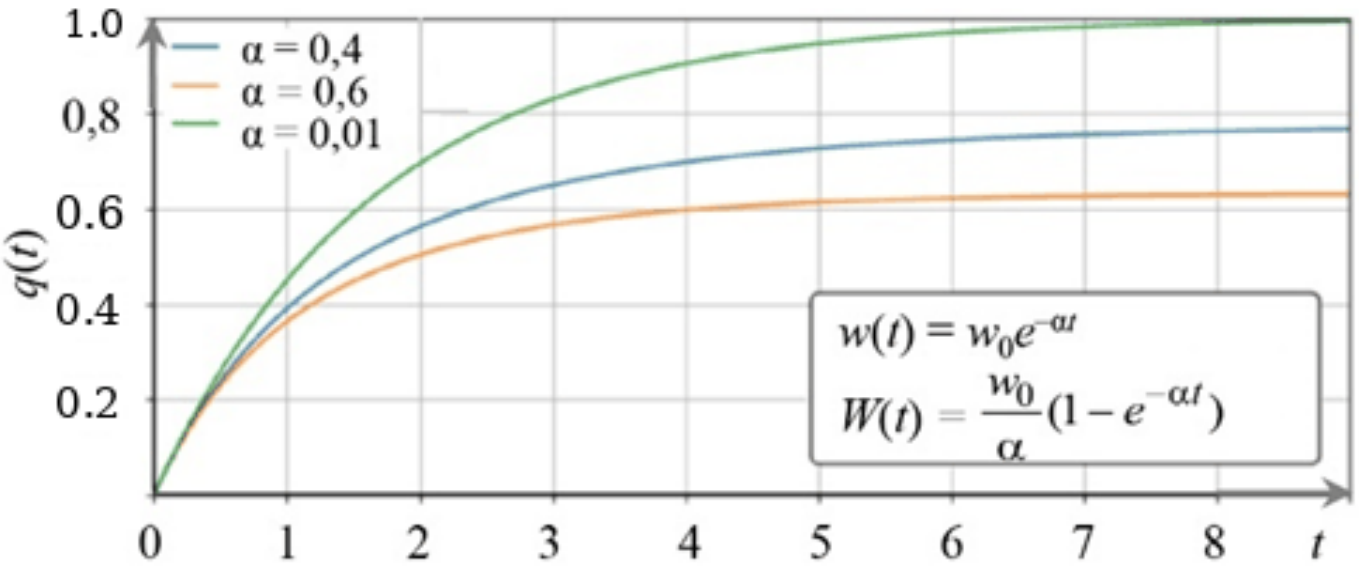

*Fig. 48. An example of the learning curve for Model 4*

**Model 5.** Suppose that under the conditions of Model 4 there is forgetting constant in time, $u(t) = u$. We obtain:

$$q(t+1) = q(t) + w(t)(1 - q(t)) - uq(t),$$

$$\dot{q} = (1 - q)w(t) - uq,$$

$$q(t) = e^{-(W(t)+ut)} \cdot \int_0^t w(\xi) \cdot e^{(W(\xi)+u\xi)} d\xi. \tag{15.7}$$

The graph of function (15.7) for $w_0 = 0.6$ and $u = 0.1$ is given in Fig. 49. It can be seen that the learning curve in Model 5 has a point of maximum.

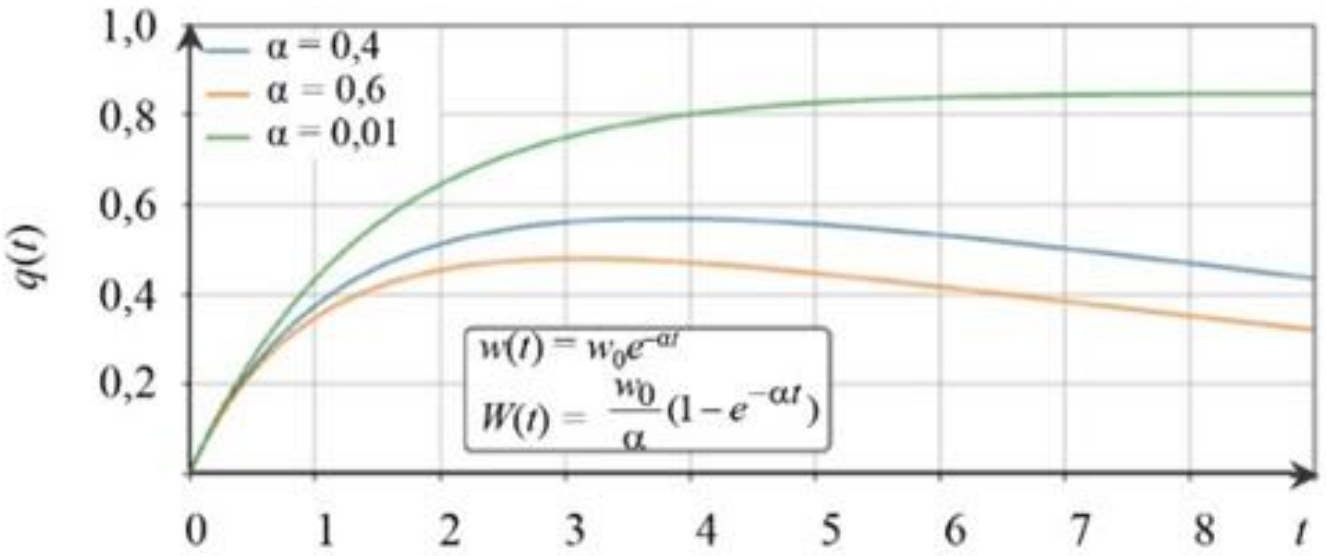

*Fig. 49. An example of the learning curve for Model 5*

**Model 6.** Suppose that under the conditions of Model 3 the forgetting probability depends on time: $u(\cdot)$ is a continuous nondecreasing function. Then the solution of equation (15.4) is the learning curve

$$q(t) = e^{-U(t)}\left[q(0) + w \int_0^t e^{U(\xi)} d\xi\right], \tag{15.8}$$

where $U(t) = \int_0^t (w + u(\xi))\, d\xi$. For $U(t) = u$, expression (15.8) passes into expression (15.5). The graph of function (15.8) for $w = 0.6$, $q(0) = 0$, $u(t) = 1 - e^{-\alpha t}$ and $U(t) = (w + 1)t - \frac{1}{\alpha}(1 - e^{-\alpha t})$ is given in Fig. 50.

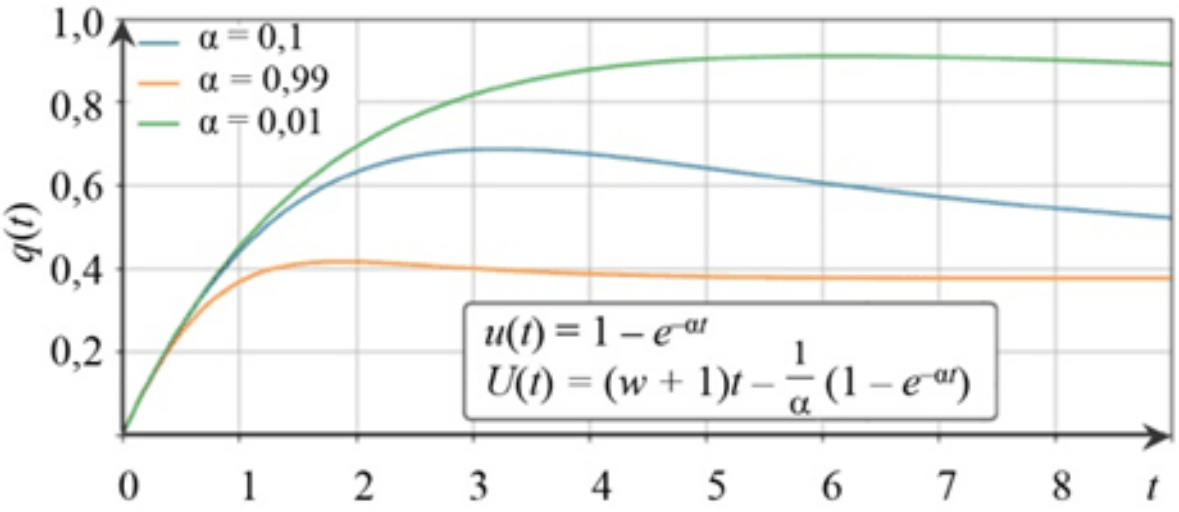

*Fig. 50. An example of the learning curve for Model 6*

Lemma 3. $U(\cdot)$ is a continuous, positive-valued, monotonically increasing, convex function, $U(0) = 0$.

The graph of function (15.8) for $w_0 = 0.6$ and $u_0 = 0.1$ is given in Fig. 50.

Curve (15.8) may have a point of maximum at a value $t^*$ satisfying the condition

$$(w + u(t^*)) \int\limits_0^{t^*} e^{u(\xi)} d\xi = e^{u(t^*)}.$$

The substantive interpretation of $t^*$ is the maximum expedient duration of learning.

**Model 7.** Suppose that under the conditions of Model 4 the agent rests in the time interval $[\tau; \tau + \Delta]$, where $\tau > 0$ is the moment the rest begins and $\Delta \geq 0$ is its duration. Since there is no forgetting in this case, we assume $q(\tau + \Delta) = q(\tau)$, and the result of the rest, in terms of the growth of the experience-formation probability, is here and below reflected by the assumption that a rest of duration $\Delta \geq \Delta_0$ suffices for the agent's complete recovery (the minimum necessary rest duration $\Delta_0 > 0$ being known), i.e.,

$$w(t) = w(t - \tau - \Delta), \quad t \geq \tau + \Delta.$$

Then

$$q(t) = \begin{cases} 1 - [1 - q(0)]\, e^{-W(t)}, \ t \in [0; \ \tau]; \\ 1 - [1 - q(0)] e^{-W(\tau)}, \ t \in [\tau; \ \tau + \Delta]; \\ 1 - \left[ \left( 1 - q(0) \right) e^{-W(\tau)} \right] e^{-W(t - \tau - \Delta)}, \ t \geq \tau + \Delta. \end{cases} \tag{15.9}$$

Below, for simplicity, we take the initial learning level to be zero: $q(0) = 0$. The graph of function (15.9) for $w_0 = 0.6$ and $\alpha = 0.6$ is given in Fig. 51.

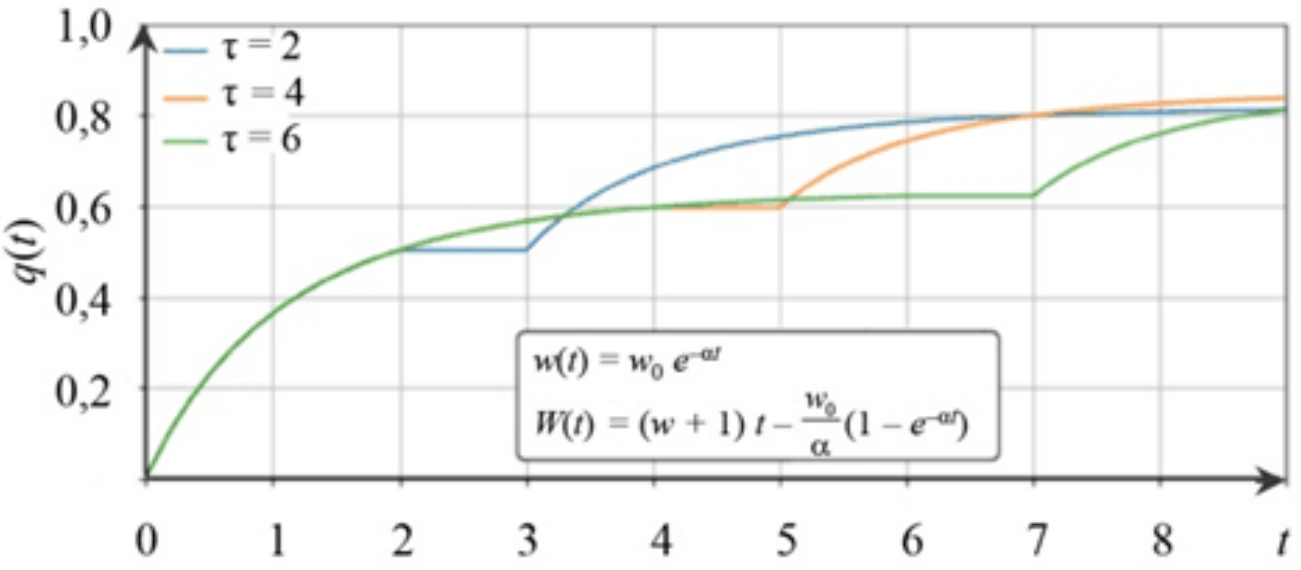

*Fig. 51. An example of the learning curve for Model 7*

By choosing the time and duration of rest, two problems can be posed and solved.

The first problem is the maximization of the terminal (at time $T > 0$, called the planning horizon) value of the learning level:

$$1 - e^{-W(\tau) - W(T - \tau - \Delta)} \rightarrow \max_{\tau \in (0; T - \Delta_0), \, \Delta \in [\Delta_0; T - \tau])}. \tag{15.10}$$

The second problem is the maximization of the integral value of the learning level:

$$\int_0^{\tau} [1 - e^{-W(\varsigma)}] \, d\varsigma \ + \ \int_{\tau + \Delta}^{T} [1 - e^{-W(\tau)} e^{-W(\xi - \tau - \Delta)}] \, d\xi \rightarrow \max_{\tau \in (0; T - \Delta_0), \, \Delta \in [\Delta_0; T - \tau]}. \tag{15.11}$$

The substantive interpretation of the integral criterion is the volume of actions correctly performed by the agent, if learning occurs in the course of productive activity [40].

Problem (15.10) can be written as:

$$W(\tau) \ + \ W(T - \tau - \Delta) \rightarrow \max_{\tau \in (0; T - \Delta_0), \, \Delta \in [\Delta_0; T - \tau]}. \tag{15.12}$$

Problem (15.11) can be written as:

$$\int_0^{\tau} e^{-W(\varsigma)} d\varsigma + e^{-W(\tau)} \int_0^{T-\tau-\Delta} e^{-W(\xi)} d\xi \to \min_{\tau \in (0;T-\Delta_0),\, \Delta \in [\Delta_0;T-\tau]}. \tag{15.13}$$

By virtue of Lemma 2 and the structure of criteria (15.12) and (15.13), the following holds.

<u>Proposition 29.</u> In Model 7 the optimal rest duration $\Delta^*$ (both in the problem of maximizing the terminal learning level and in the problem of maximizing the integral learning level) equals the minimum necessary one, i.e., $\Delta^* = \Delta_0$.

This conclusion is a direct consequence of the fact that rest is modeled exclusively as forgetting: if during a pause the learning level can only fall, the optimal pause is, of course, minimal.

With allowance for the result of Proposition 29, problems (15.12) and (15.13) reduce, respectively, to the following problems of choosing the optimal moment to begin the rest:

$$W(\tau) + W(T - \tau - \Delta_0) \to \max_{\tau \in (0;T-\Delta_0)}. \tag{15.14}$$

$$\int_0^{\tau} e^{-W(\varsigma)} d\varsigma + e^{-W(\tau)} \int_0^{T-\tau-\Delta_0} e^{-W(\xi)} d\xi \to \min_{\tau \in (0;T-\Delta_0)}. \tag{15.15}$$

The first-order condition for the solution $\tau^*$ of problem (15.14) has the form $w(\tau^*) = w(T - \tau^* - \Delta_0)$, whence, by the continuity and monotonicity of the function $w(\cdot)$, we obtain:

$$\tau^* = \frac{T-\Delta_0}{2}. \tag{15.16}$$

The negativity of the second derivative of (15.14) at this point is easily verified.

Thus, according to Model 7, from the standpoint of maximizing the terminal value of the learning level, the break is best taken approximately in the middle of the experience-formation period.

<u>Proposition 30.</u> In Model 7 the optimal (from the standpoint of maximizing the terminal learning level) moment to begin the rest is given by expression (15.16) and does not depend on the fatigue curve.

Expression (15.16) gives the optimal moment to begin the rest for the case when a rest of duration $\Delta_0$ must necessarily be taken. To answer the question of whether a rest break is needed at all, one should compare the value of criterion (15.10) at the point $\tau^*$ with the maximum value of the learning level $1 - e^{-W(T)}$ attainable without rest. The answer to this question, of course, depends both on the properties of the function $w(\cdot)$ and on the values of $T$ and $\Delta_0$, and is given by the following proposition.

Proposition 31. A rest break is expedient from the standpoint of maximizing the terminal learning level if the following holds

$$W\left(\frac{T-\Delta_0}{2}\right) \geq \frac{W(T)}{2}. \tag{15.17}$$

Condition (15.17) can be written as:

$$\int_0^{\frac{T-\Delta_0}{2}} w(\varsigma)d\varsigma \geq \int_{\frac{T-\Delta_0}{2}}^{T} w(\varsigma)d\varsigma. \tag{15.18}$$

Since the integrand is decreasing, for sufficiently small $\Delta_0$ and/or sufficiently large $T$ condition (15.18) holds. At the same time, for fixed $\Delta_0$ one can find the value of $T$ that turns expression (15.18) into an equality – the minimum planning horizon at which a rest of the given duration is still expedient. Conversely, for fixed $T$ one can find the value of $\Delta_0$ that turns expression (15.18) into an equality – the maximum rest duration still expedient for the given planning horizon.

Let us pass to problem (15.15). The first-order condition for its solution $\tau^{**}$ has the form:

$$\int\limits_0^{T-\tau^{**}-\Delta_0} e^{-W(\xi)}d\xi = \frac{1 - e^{-W(T-\tau^{**}-\Delta_0)}}{w(\tau^{**})}.$$

The negativity of the second derivative of (15.15) at this point is easily verified.

**Model 8.** Suppose that under the conditions of Model 7, during the rest (and only during it) forgetting takes place with a constant, time-independent probability $u$. Then, in accordance with expression (15.3) of Model 2, by the end of the rest the learning level will have fallen to $q(t + \Delta_0) = q(\tau)e^{-u\Delta_0}$.

Then

$$q(t) = \begin{cases} 1 - e^{-W(t)}, \quad t \in [0;\ \tau]; \\ [1 - e^{-W(\tau)}]\, e^{-u(t-\tau)}, \quad t \in [\tau;\ \tau + \Delta_0]; \\ 1 - (1 - [1 - e^{-W(\tau)}]\, e^{-u\Delta_0})\, e^{-W(t-\tau-\Delta_0)}, \ t \geq \tau + \Delta_0. \end{cases} \tag{15.19}$$

For Model 8 let us consider the problem of maximizing the terminal value of the learning level. The integral criterion is studied analogously to what was done in Model 7.

$$1 - (1 - [1 - e^{-W(\tau)}]\, e^{-u\Delta_0})\, e^{-W(t-\tau-\Delta_0)} \to \max_{\tau \in (0;T-\Delta_0)},$$

i.e.,

$$(1 - [1 - e^{-W(\tau)}]\, e^{-u\,\Delta_0})\, e^{-W(T-\tau-\Delta_0)} \to \min_{\tau \in (0;T-\Delta_0)} \quad (15.20)$$

The first-order condition for problem (15.20) has the form:

$$e^{u\,\Delta_0} - 1 = \left[\frac{w(\tau^*)}{w(T - \tau^* - \Delta_0)} - 1\right] e^{-W(\tau^*)}.$$

The graph of function (15.19) for $w_0 = 0.6$, $u_0 = 0.6$ and $\alpha = 0.6$ is given in Fig. 52.

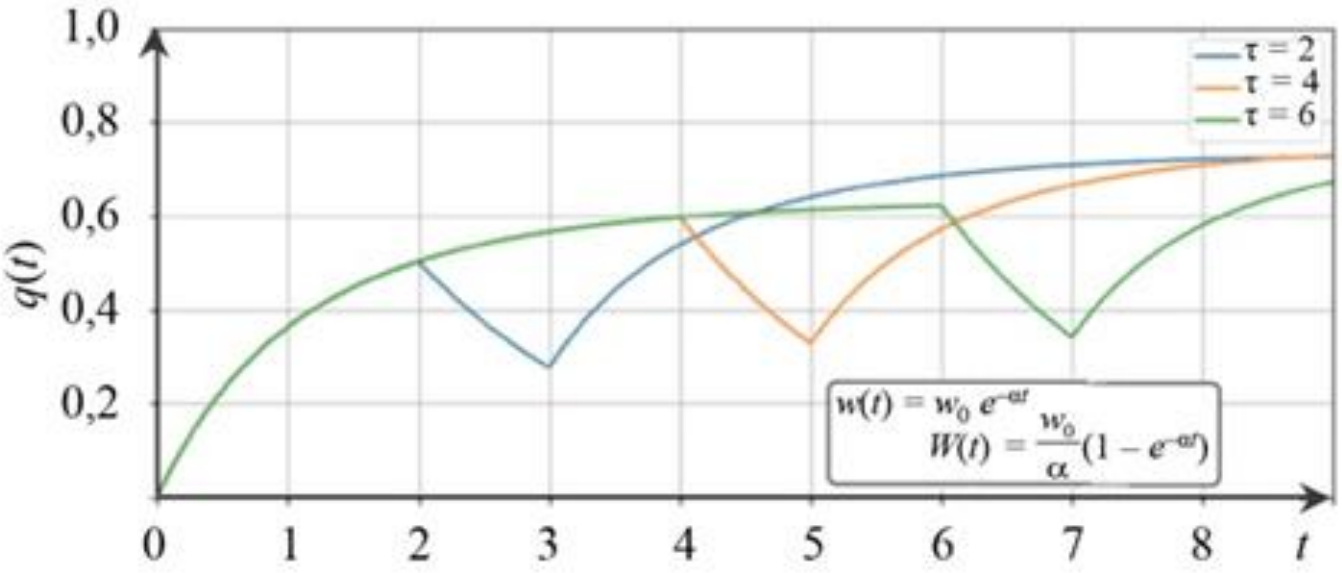

*Fig. 52. An example of the learning curve for Model 8*

**Model 9.** Suppose that under the conditions of Model 8 the time-constant forgetting takes place not only during the rest but also during learning. The segment $q(t)$ before the rest is then analogous to formula (15.7) of Model 5. The corresponding learning curve may no longer be monotone and may, for example, have a point of maximum.

**Model 10.** Suppose that under the conditions of Model 9 the mastering does not depend on time while the forgetting does. The segment $q(t)$ before the rest then corresponds to formula (15.8) of Model 6. The analogue of expression (15.19) for this model then looks as follows:

$$
q(t) == \begin{cases}
e^{-U(t)}[w \int\limits_0^t e^{U(\xi)} d\xi + q(0)], \; t \in [0; \tau]; \\
e^{U(t-\tau)}[e^{-U(\tau)}[w \int\limits_0^\tau e^{U(\xi)} d\xi + q(0)]], \; t \in [\tau; \tau + \Delta_0]; \\
e^{-U(t-\tau-\Delta_0)}[w \int\limits_0^{t-\tau-\Delta_0} e^{U(\xi)} d\xi + \\
+ e^{U(t-\tau)} \left[ e^{-U(\tau)}[w \int\limits_0^\tau e^{U(\xi)} d\xi + q(0)]] \right], \; t \geq \tau + \Delta_0,
\end{cases}
$$

where in the general case $\widehat{U}(t) \neq U(t)$.

Further analytical study of this and more complex models does not appear expedient, since the results obtained are cumbersome and do not permit analytical conclusions about the regularities of experience formation. In subsequent computations numerical methods can be applied. For this, however, specific time dependences of the mastering and forgetting probabilities must be used. Here the numerous empirical studies of the effects of fatigue/rest/forgetting/recovery in production activity can help – see the surveys in [134, 136, 198].

This section has described the extension of the experience-formation models to account for the factors of fatigue and rest. An important result is the identification of the optimal time intervals for breaks: for the problems described by Model 7, from the standpoint of maximizing the terminal value of the learning level, the optimal moment to begin the rest does not depend on the time-varying mastering probability and lies approximately in the middle of the experience-formation period. Furthermore, in more complex models, knowing the mastering and/or forgetting functions, one can identify the maximum expedient learning time and the optimal moment to begin the rest.

Thus, supplementing the experience-formation models with an account of the processes of fatigue and rest raises their practical applicability, making it possible to predict declines in effectiveness and to optimize resources by computing rest intervals.

Below we give a survey of datasets with the dynamics of experience formation, as well as examples of applying the above models to describe the results of various well-known experimental studies.

## 15.3. A Review of Experimental Data

Modeling the learning process requires data that reflect the dynamics of mastering (experience, skill), take into account the influence of fatigue, the role of rest, and the learners' individual characteristics. In [117], 11 datasets were examined, covering various spheres: from educational platforms to sports training. These data make it possible to single out the main processes (mastering, forgetting, fatigue, rest) and parameters (time, history, tiredness) needed for building learning models.

Each dataset is unique in its structure and context, but all are united by a common purpose – collecting information on how people learn, tire, rest, and forget, and making this information available for study to a wide circle of researchers. Some of the datasets, such as the Duolingo Spaced Repetition Data [264] and ASSISTments [276], focus on cognitive aspects, while others – for example, Motor Learning Experiments [77] and Injury Prediction In Competitive Runners [169] – study motor skills and physical fatigue.

The table given in the appendix to the paper [117] systematizes the information on the processes and parameters represented in each dataset and identifies common regularities that may be useful for developing learning models. The analysis of these 11 datasets made it possible to single out the principal processes and parameters that must be taken into account in modeling learning.

These processes include:

1. *Mastering* is the central process, present in all the datasets. It manifests itself in the improvement of results over time: in the reduction of errors (ASSISTments, Junyi Academy Online Learning Activity [73]), the increase of accuracy (Motor Learning Experiments), or the shortening of task-completion times [34].

2. *Forgetting* is observed in most of the datasets, especially the educational (Duolingo Spaced Repetition Data, ASSISTments) and motor ones (Motor Learning Experiments). It is expressed in a decline of accuracy or an increase of errors after periods of inactivity.

3. *Fatigue* is an important factor affecting performance in long sessions. It manifests itself through the growth of errors (ASSISTments), the increase of problem-solving time (Codeforces Users Submissions [79]), or subjective fatigue ratings (Injury Prediction In Competitive Runners).

4. *Rest plays an important role in the recovery of skills.* In the datasets it is represented as periods of inactivity (Duolingo Spaced Repetition Data, Junyi Academy Online Learning Activity) or days without training (Injury Prediction In Competitive Runners).

5. *The choice of the skill to be mastered* is less explicitly represented but can be traced in the datasets where tasks differ in difficulty (Codeforces) or require adaptation to changing conditions (Gradual Two Rate [77]).

The parameters and factors that can be taken into account in computing the current learning level:

6. *Time* is a universal parameter present in all the datasets. It makes it possible to track the dynamics of learning, forgetting, and fatigue.

7. *History* – the record of actions (correct and incorrect answers, movement trajectories) – helps to understand how past experience affects current results.

8. *The number of skills being mastered*.

9. *Tiredness* is measured through objective metrics (errors, completion time) or subjective assessments (participant surveys).

These conclusions bring us closer to the next step in the development of learning models – using data from different sources to create unified approaches to modeling learning processes in various spheres of human activity.

## 15.4. Principles of Experimental Data Processing

Various characteristics are used as the learning-level criterion to describe the training of real agents and systems. Following [204], they are divided into the following categories:

– temporal (the time to perform an action, an operation, a task; the reaction time; the error-correction time);

– speed-based (quantities inverse to time, such as the speed of reaction or of movements, or labor productivity – e.g., the number or share (of a given number) of correctly performed actions, the output produced per unit time);

– accuracy-based (the magnitude of the error in physical units, the number of errors or their probability);

– informational (the volume of information processed in a given time; the span of perception or of the material memorized).

Below we present the results of an analysis of experimental data using accuracy and temporal characteristics as the learning-level criterion. It is shown in [204] that, regardless of the choice of characteristic – temporal, speed, accuracy, or informational – the learning curve will have a decelerating-asymptotic character. For a speed characteristic, this shape of the curve is achieved by a transformation in which the inverse dependence on time is replaced by a direct one.

Another classification is also possible, based on the units of measurement of the learning level:

1. absolute:
   – counts (the number of correctly or incorrectly performed actions),
   – time (s),
   – speed (1/s),
   – angle (rad),
   – length (m),
   – mass (kg),
   – volume of information (bits), etc.;

2. relative:
   – the share of correctly or incorrectly performed actions,
   – the probability of a correct answer,
   – normalized values of the absolute units.

Note that the overwhelming majority of mathematical models of learning operate with relative (as a rule, *probabilistic* [44]) characteristics of the learning level (see the surveys in [40, 218]). The transition to them from absolute values can be carried out by normalizing to the range of variation of the learning-level values, ensuring the required character – increasing or decreasing – of the learning curve:

$$\hat{q}(t) = \frac{q(t)-q_{\min}}{q_{\max}-q_{\min}} \text{ or } \hat{q}(t) = \frac{q_{\max}-q(t)}{q_{\max}-q_{\min}}, \tag{15.21}$$

where $\hat{q}(t)$ is the normalized estimate of the learning level.

Transformation (15.21) is linear and therefore preserves the qualitative properties of learning curves[11] (unlike threshold transformations – see the monograph [204]). Also, if the original learning curve is “noised” by some additive random variable:

$$q_{\theta}(t) = q(t) + \theta_t, \tag{15.22}$$

where $q_{\theta}(t)$ is the “noised” learning level and $\{\theta_t\}$ are independent, identically distributed realizations of a random variable with zero expectation, then transformation (15.21) does not change the expectation of the noise, and the linear (normalizing) transformation preserves the properties both of the learning curve and of the additive “noise.”

[11] *The transformation based on the observed extrema estimates the asymptote from the same data to which the curve is then fitted, and the coefficient of determination is then computed on the same data. This underestimates the residual variance and systematically inflates $R^2$, especially on small samples. It would be more correct to include the asymptote among the estimated model parameters.*

The models of experience mastering considered above and in [40, 44] are “*binary*”: the learner's states with respect to a given uncertainty factor (a component of the technology of activity) take two possible values – “1” (mastered) or “0” (not mastered, forgotten). Therefore, expectations (of the number of mastered technology components, of the values of the uncertainty factor, etc.) are used in them as the learning level (the criterion of experience formation), which leads to “*continuous*” learning curves capable of describing virtually any substantively interpretable situations and/or experimental data.

The exponential learning curve “0” has many useful properties. For simplicity let $q_{\max} = 1$, $q_{\min} = 0$, i.e.,

$$q(t) = 1 - e^{-\gamma t}.$$

The algorithm for fitting an IL model to the available experimental results is as follows:

1. Check that the learning taking place in the experiment is iterative – the learning system, the goal of learning, and its conditions are unchanged.

2. Analyze the experimental data; establish what serves as the learning-level criterion; find its place in the system of classifications of experience models given above.

3. Carry out, if necessary, a normalization of type (15.21).

4. Analyze, from the substantive standpoint, which of the IL models considered above corresponds best to the experiment.

5. Analyze which of the IL models best approximates the experimental data (by least squares or another method, including with allowance for representation (15.22) with zero-mean additive noise obeying a normal or another symmetric distribution).

6. Analyze the substantive interpretations of the identified parameters; in the case of several learners and/or series of experiments, compare them.

7. Compare the results of the fitted model against the corresponding "optimal" learning conditions – for example, against the break onset time that is optimal in the sense of maximizing the final learning level. Formulate recommendations for optimizing the learning process.

Let us illustrate the application of this algorithm.

## 15.5. Examples of Experimental Data Processing

Various statistical tests are used to check whether the deviations of a model from the experimental data follow the normal distribution law. In this work, the Shapiro–Wilk and Epps–Pulley tests [114] were chosen, along with the Kolmogorov–Smirnov test [179].

The scipy.stats library for Python was used to compute the statistic values of the Shapiro–Wilk and Kolmogorov–Smirnov tests. The implementation employs an extended version of the Shapiro–Wilk test capable of handling samples of up to 5000 elements. For the Epps–Pulley test statistic, a software implementation based on the test proposed in [94] was used. The tabulated values for the Shapiro–Wilk test were taken from [268] and [255], those for the Kolmogorov–Smirnov test from [54], and those for the Epps–Pulley test from [114]. The model parameters were estimated numerically with the curve_fit method from the scipy.optimize library, which by default uses the Levenberg–Marquardt algorithm for minimization.

**Experiment: tossing balls into a box.** Consider the data of the experiment described in [234]. The task was to toss balls into a box. The ultimate goal of the experiment was to study the capacity for trial-and-error learning when training extends over a considerable period of time.

On each training day, 200 attempts were made to toss a ball into the box. Only the balls that landed in the box were counted. Daily training sessions took place at nine o'clock in the morning, with Sunday as a rest day. The experiment lasted 100 days. The results are shown in Fig. 53.

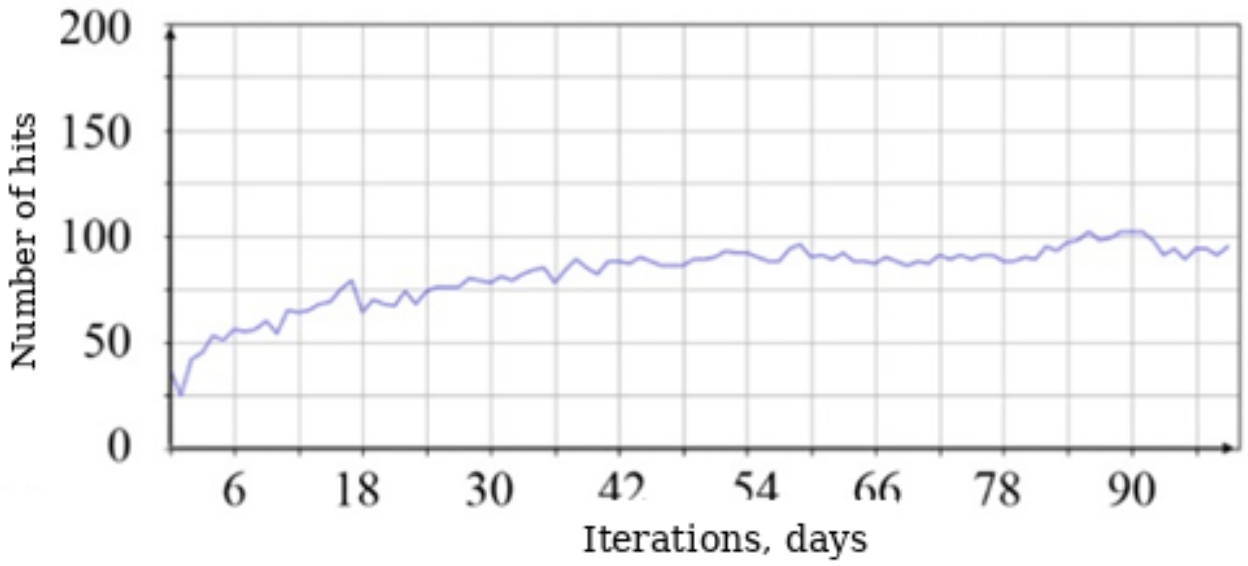

*Fig. 53. Data of the experiment from [234]*

Over the first 20–30 iterations, a pronounced improvement in performance is observed, indicating rapid skill formation. The curve then stabilizes, pointing to saturation of the learning process. This pattern is typical of individual experience formation.

The value $q(t)$ of the individual experience criterion (the so-called learning level) of an agent (learner), in the case of a single skill under consideration, is taken to be the probability that in period $t$ the agent's experience will have been formed and not forgotten. As the learning-level criterion $q(t)$, let us take the average frequency of successful tosses into the box on day $t$, which corresponds to applying transformation (15.21). According to the classification given above, this is a relative accuracy characteristic (a quantity "inverse" to the error probability, i.e., to the probability of missing the box with a toss). Let us construct the learning curve from the experimental data (Fig. 54).

This curve has an asymptote that it approaches and from which it deviates only slightly over time.

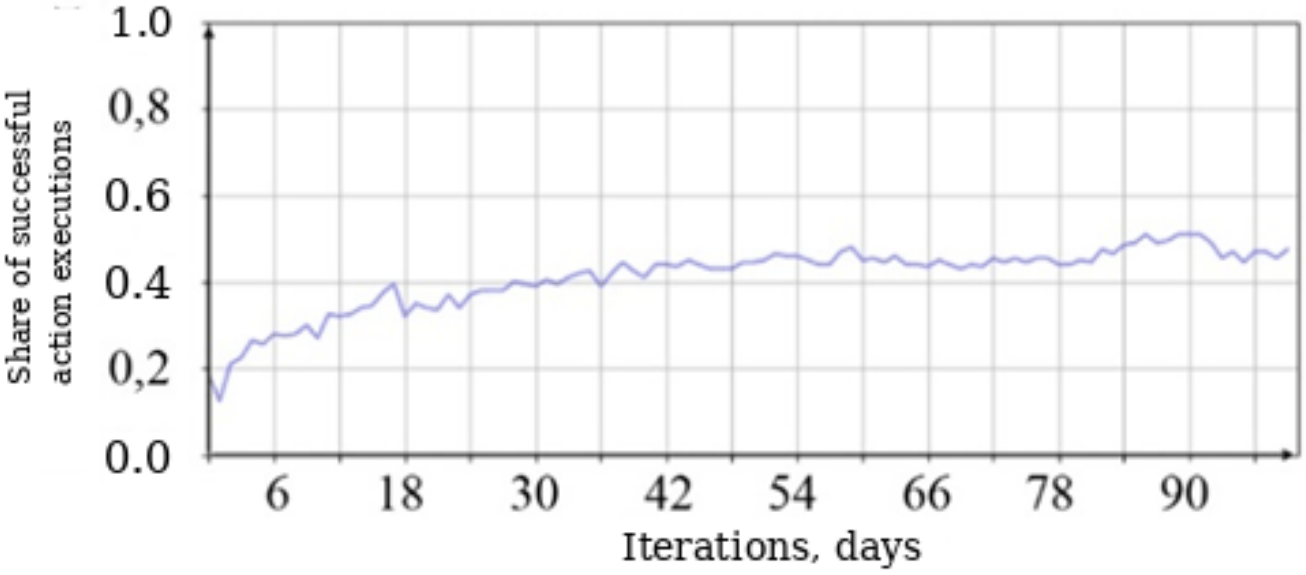

*Fig. 54. The empirical learning curve for the data of the experiment from [234]*

Model 3 [117] involves time-independent mastering and forgetting:

$$q(t + 1) = q(t) + (1 - q(t))w - q(t)(1 - u), \tag{15.23}$$

$$q(t) = \frac{w}{w+u} - \left(\frac{w}{w+u} - q(0)\right) e^{-(w+u)t}, \tag{15.24}$$

where $w$ is the probability of mastering the skill at iteration $t$; $u$ is the probability of forgetting the mastered skill at iteration $t$; and $q(0)$ is the initial skill mastery level.

For $q(0) < \frac{w}{w+u}$, the curve (15.24) is nondecreasing and asymptotically tends to $\frac{w}{w+u}$. Let us approximate the data shown in Fig. 54 by curve (15.24), choosing the values of $w$, $u$, and $q(0)$ so as to minimize the sum of squared deviations. Numerical estimation yields the following model parameters: $q(0) \approx 0.187$, $w \approx 0.022$, $u \approx 0.025$. The theoretical asymptote is $y = 0.468$. Substituting the computed parameters into the model gives the learning-level plot shown in Fig. 55.

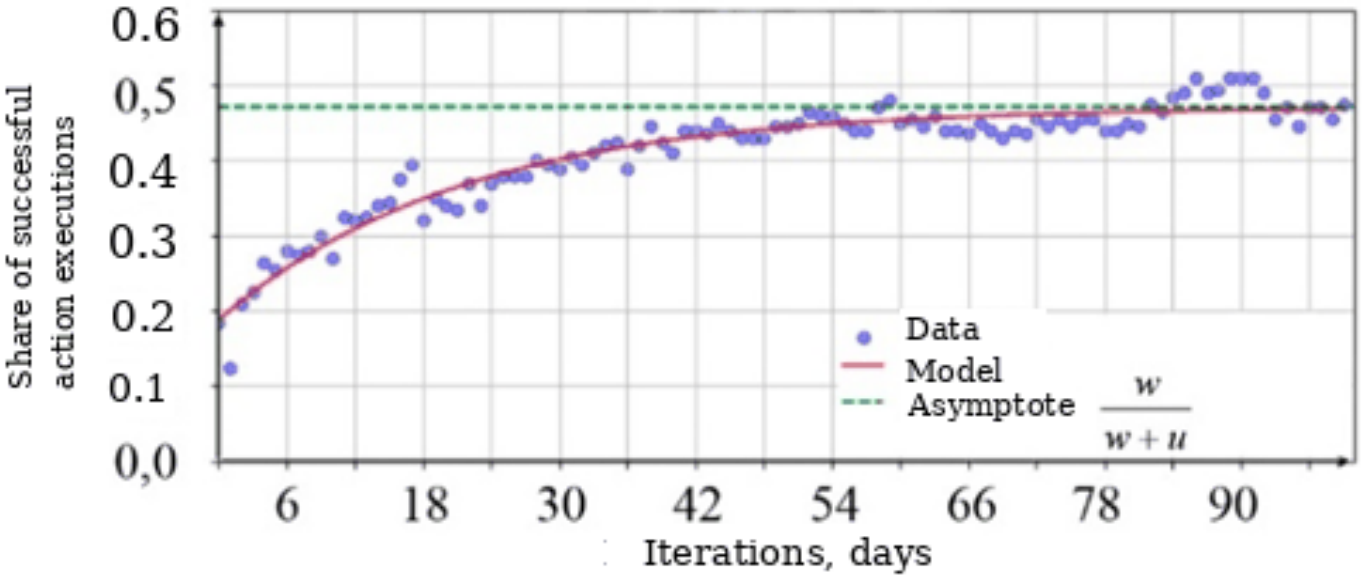

*Fig. 55. Approximation of the data of the experiment from [234] by model (15.24)*

The learning curve in Fig. 55 is of the decelerating-asymptotic type and tends to the asymptote $y = 0.468$. When the asymptote is known, the attainable skill mastery level can be predicted in advance, and the training duration can be optimized by stopping the process once this level is approached closely enough.

Suppose that model (15.24) fits the experimental data but is subject to an additive random error caused by "noise" in the data or by the influence of various independent random factors on the course of the experiment:

$$q_{\theta}(t) = q(t) + \theta_t,$$

where the realizations of $\{\theta_t\}$ are independent and identically normally distributed with zero mean.

The histogram of deviations of the predictions of model (15.24) from the experimental data $q_{\theta}(t)$ is presented in Fig. 56.

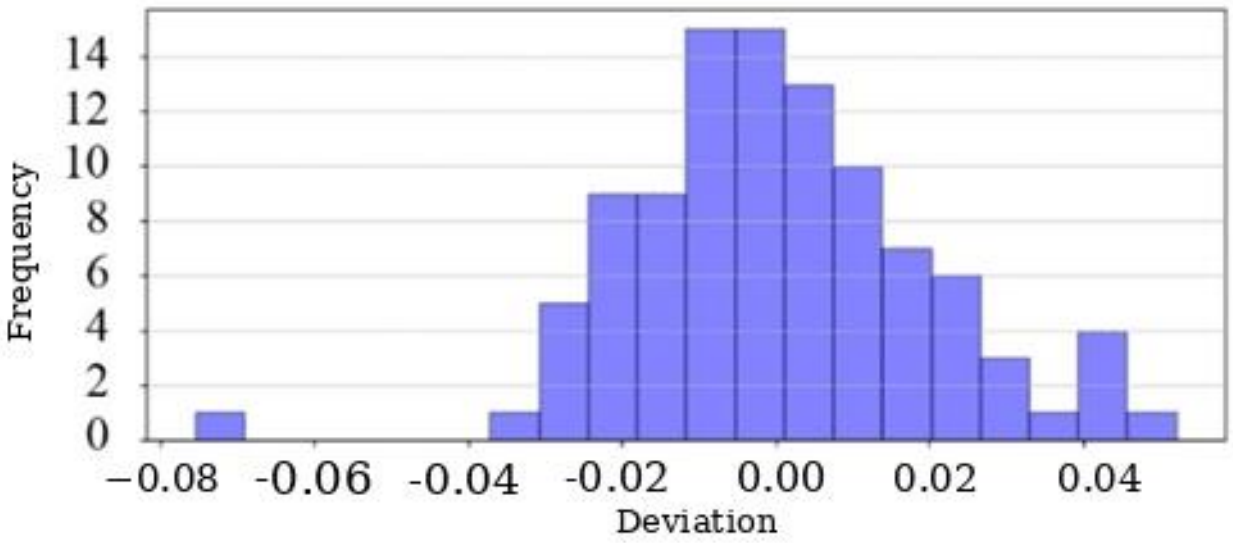

*Fig. 56. Histogram of the deviations of model (15.24) from the data of the experiment from [234]*

Fig. 56 shows that most of the deviations $q_\theta(t)$ lie near zero, and the distribution law visually resembles a Gaussian one. Let us hypothesize that the deviations are normally distributed:

$$\theta \sim N(\mu, \ \sigma^2). \tag{15.25}$$

Let us test this hypothesis with the Shapiro–Wilk test. The test statistic equals 0.972 with a $p$-value of 0.029 (at the 0.05 significance level), so the distribution is not normal. At the same time, the Epps–Pulley and Kolmogorov–Smirnov statistics equal 0.298 and 0.059, respectively; compared against the critical values, they give no grounds to reject the normality hypothesis at the same significance level.

Let us carry out the same procedure for Model 4 [117]:

$$q(t+1) = q(t) + w(t)(1 - q(t)), \tag{15.26}$$

$$q(t) = 1 - (1 - q(0))e^{-W(t)}, \tag{15.27}$$

for the mastering probability, we will use the estimate

$$w(t) = w_0 e^{-\alpha t}, \tag{15.28}$$

$$W(t) = \frac{w_0}{\alpha}(1 - e^{-\alpha t}). \tag{15.29}$$

Let us approximate the curve shown in Fig. 54 by choosing the values of parameters $q(0)$, $w_0$, and $\alpha$ for model (15.27)–(15.29): $q(0) \approx 0.1828$, $w_0 \approx 0.0179$, $\alpha \approx 0.0407$. The learning-level plot is shown in Fig. 57.

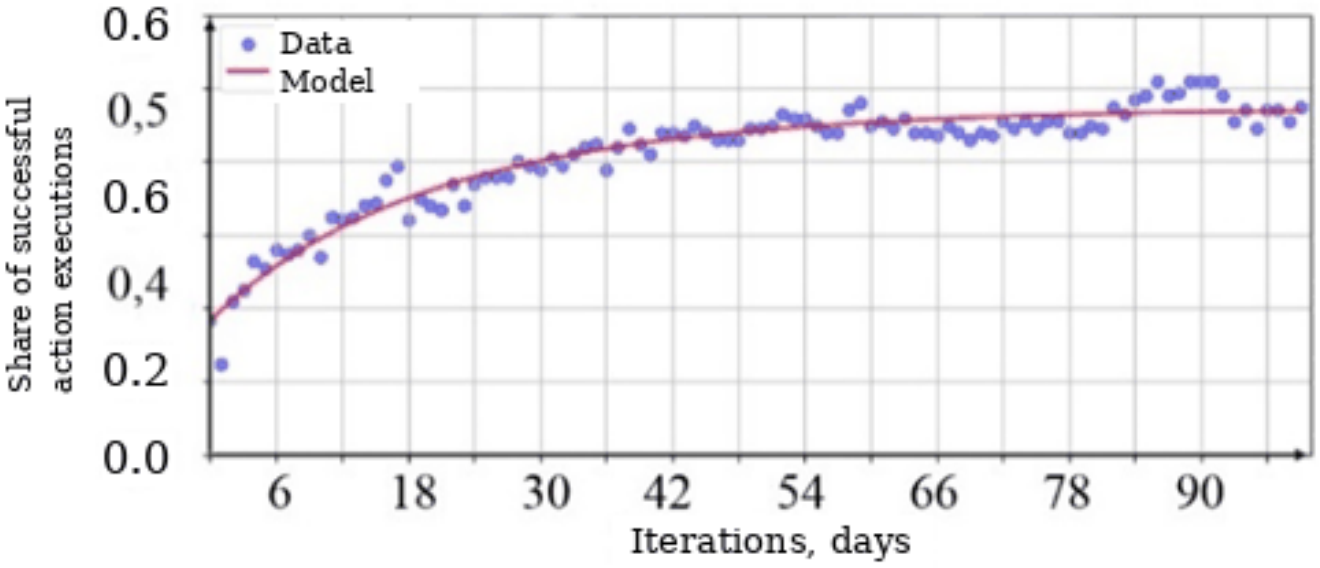

*Fig. 57. Approximation of the data of the experiment from [234] by model (15.27)–(15.29)*

The experimental data show rapid improvement in performance up to roughly day 30, after which the growth slows down and reaches a plateau at a learning level of about 0.5. Model (15.27)–(15.29) describes this dependence accurately.

The evolution of the experience formation probability $w(t)$ is presented in Fig. 58.

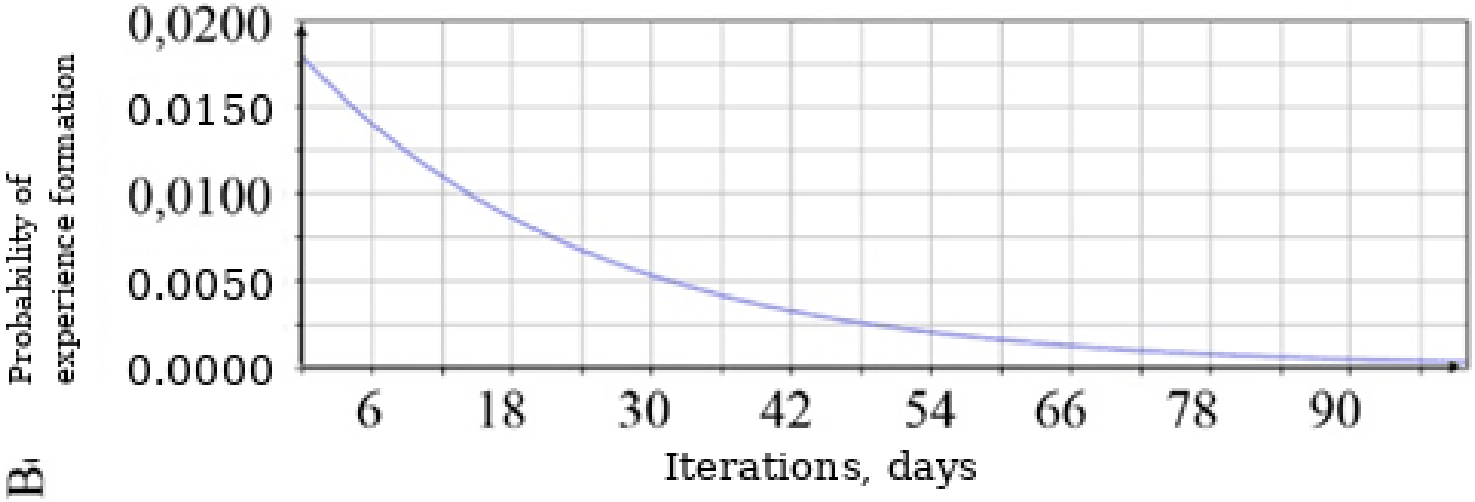

*Fig. 58. Time evolution of the experience formation probability in model (15.27)–(15.29) for the data of the experiment from [234]*

At the start of training, $w(0) \approx 0.018$, but already by day 20 the experience formation probability drops below 0.01, by day 50 below 0.005, and by the end of the experiment it approaches zero. This exponential decay helps describe the slowdown in the growth of the learning level over time.

To assess the approximation quality of model (15.24), let us analyze the distribution of the deviations between its predictions and the actual learning-level values. It was shown in [117] that model (15.27)–(15.29) fits the data of the experiment from [234], with the deviations obeying the normal distribution law with zero mean.

The experiment on acquiring a motor skill – ball tossing – reflects an iterative process of experience formation. The empirical curve shows smooth growth followed by leveling off at an asymptote, which is typical of decelerating-asymptotic LCs. Approximating the experimental data demonstrated that the models from the first part of the paper [117] reproduce both the initial stage of active mastering and the saturation stage. The deviations from the empirical data are normally distributed with a near-zero mean. The dynamics of the learning level confirm the need to manage the duration of the training process: at the stage where performance growth slows down, it may be worthwhile to change the training strategy or to stop training altogether (terminating it once the LC comes close to its horizontal asymptote).

**Experiment: mental multiplication of numbers.** Next, consider the data of the experiment from [34]: every day, the subject solved a set (module) of 63 problems, each requiring the mental multiplication of two two-digit numbers. The time to complete the module was recorded in minutes. Fig. 59 plots the completion time against the number of solved sets (days).

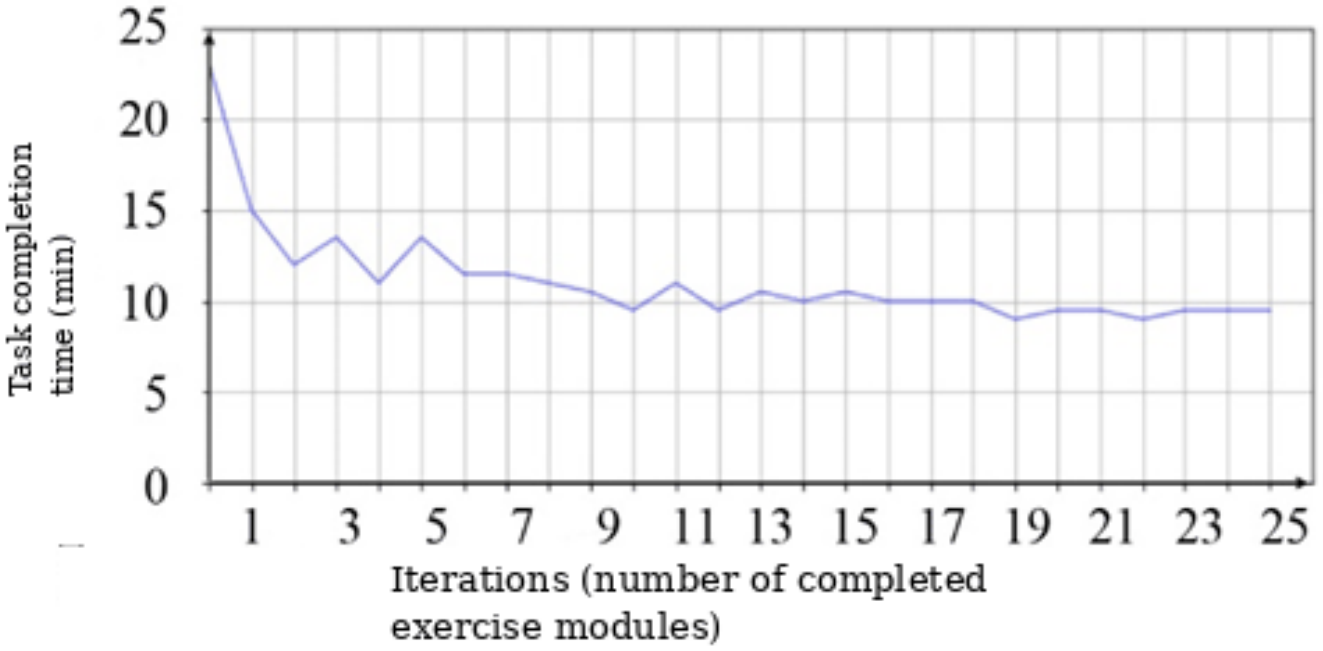

*Fig. 59. Data of the experiment from [34]*

At the beginning of the experiment, the time fluctuates between 15 and 20 minutes, then gradually decreases and, after the 15th iteration, stabilizes at around 9–10 minutes. A plateau is clearly visible: further training brings no noticeable speedup. This indicates that a nearly maximal level of skill formation is reached by the 15th–17th iteration, after which continued training under the same conditions becomes ineffective.

To describe the experience formation processes underlying the experimental data with the models from the first part of the paper [117], the data must be transformed so as to have an increasing decelerating-asymptotic shape, with the "learning level" values lying in the interval [0; 1]. Let us convert the absolute time values of the learning-level criterion into relative ones – quantities characterizing the closeness to the minimum possible task completion time (see also the more general transformation (15.21)):

$$\hat{q}(t) = \frac{\tau_{\max} - \tau(t)}{\tau_{\max} - \tau_{\min}}, \tag{15.30}$$

where $\tau_{\min}$ is the minimum task completion time; $\tau_{\max}$ is the maximum task completion time; and $\tau(t)$ is the task completion time at iteration $t$.

Let us take 5 minutes as the minimum task completion time $\tau_{\min}$ and 25 minutes as the maximum time $\tau_{\max}$. The learning curve constructed from the resulting data is shown in Fig. 60.

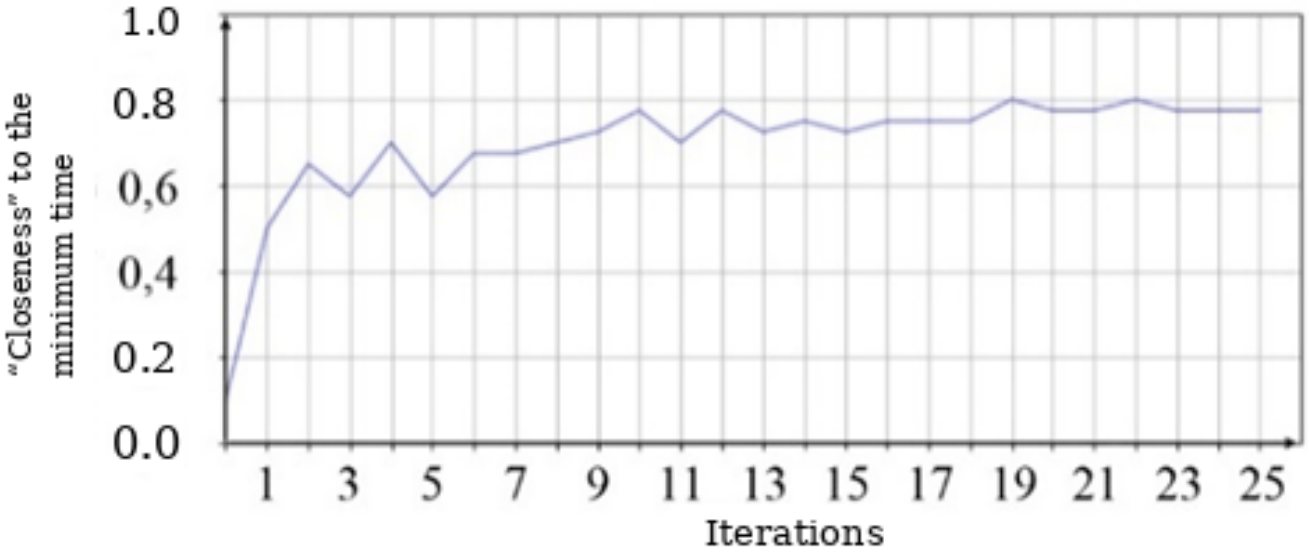

*Fig. 60. The empirical learning curve for the data of the experiment from [34]*

Already by the 3rd–4th iteration the indicator exceeds 0.6, and from the 10th iteration onward it stabilizes in the range 0.75–0.8. This points to rapid initial skill mastering followed by a steady performance level after the 10th repetition.

Let us approximate the data with models (15.24) and (15.27)–(15.29). Choosing the values of parameters $q(0)$, $w$, and $u$ for model (15.24) gives $q_0 = 0.136$, $w = 0.490$, $u = 0.170$. The approximation results are shown in Fig. 61.

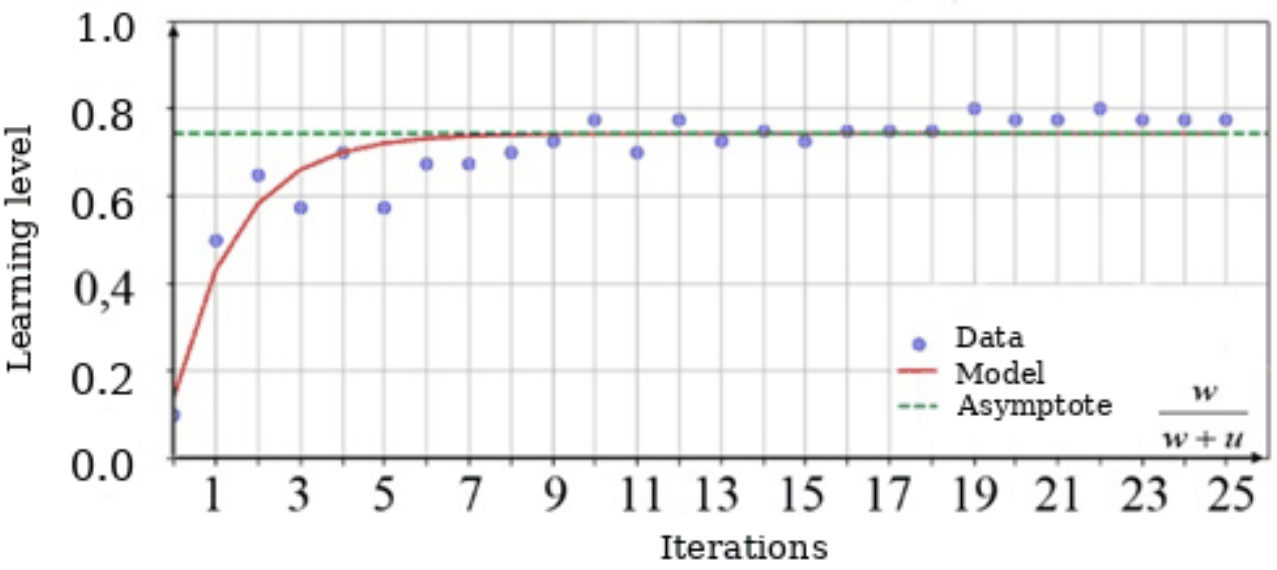

*Fig. 61. Approximation of the data of the experiment from [34] by model (15.24)*

Model (15.24) captures the sharp growth of the learning level up to the 6th–7th iteration and the approach to an asymptote at 0.75. Subsequent iterations bring no substantial growth, with the actual values fluctuating around the model curve. This confirms that model (15.24) can represent rapid initial learning followed by saturation.

The histogram of the deviations of model (15.24) is presented in Fig. 62.

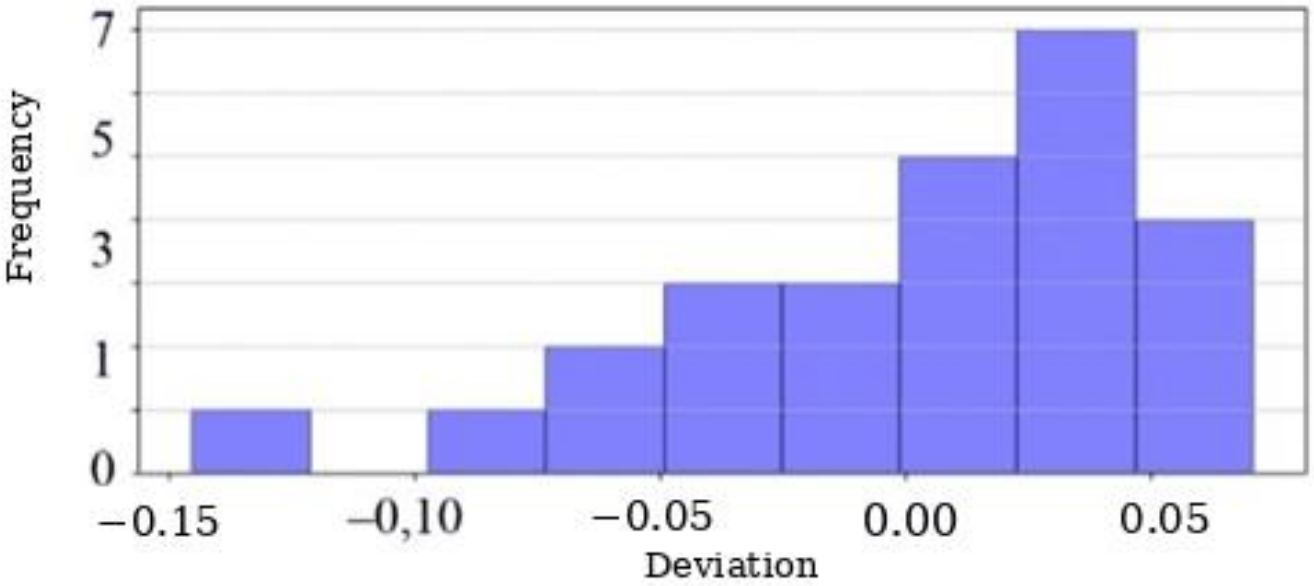

*Fig. 62. Histogram of the deviations of model (15.24) from the data of the experiment from [34]*

The distribution is asymmetric: most of the positive deviations are concentrated on the right (from 0.02 to 0.06), whereas the negative deviations are more scattered. This may indicate a slight systematic underestimation of the learning level at later iterations, i.e., the model "understates" the values compared to the actual plateau. When the value of $\tau_{\min}$ is changed, the same patterns persist: the model's predictions stay below the actual values, and the shape of the deviation distribution (see Fig. 62) remains unchanged.

The Shapiro–Wilk statistic equals 0.929 with a $p$-value of 0.075. The normality hypothesis is not rejected at the 0.05 significance level (hereinafter, this significance level will be used by default). The Epps–Pulley and Kolmogorov–Smirnov tests likewise give no grounds to reject the hypothesis. The distribution parameters are $\mu \approx 0$, $\sigma \approx 0.05$.

**Experiment: visuomotor adaptation.** Consider the data of the experiment from [77]. The experiment consisted of four parts, each comprising three blocks of 20 trials. In each block, participants performed hand movements toward a target displayed on a monitor screen. The essential element of the experiment was the manipulation of the visual feedback about the hand movement and the target position. In the first variant of the experiment, in the baseline block, the visual feedback was rotated 10º clockwise relative to the actual hand movement. In the interference block, the feedback was rotated a further 20º counterclockwise relative to the baseline condition, while the target position on the screen remained unchanged. The third block repeated the baseline condition. The error magnitude was recorded. Fig. 63 plots the error magnitude (averaged over participants) against the number of exercises.

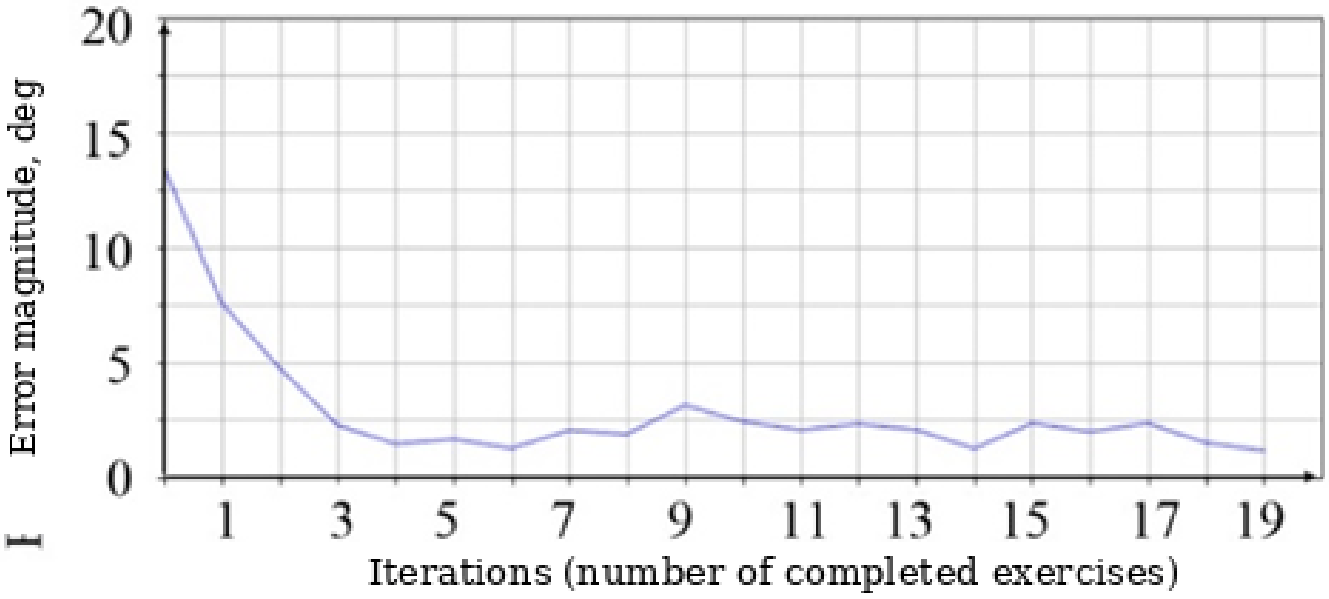

*Fig. 63. Data of the experiment from [77]*

By the fifth iteration the error drops from about 15º to 2º and then stabilizes. Subsequent fluctuations lie in the range from 1.5º to 3º and show no clear trend. This indicates rapid mastering of the required motor action pattern at the start of the experiment and the attainment of a stable adaptation level with minimal error.

Let us perform a transformation analogous to formulas (15.21) and (15.30), taking 0º as the minimum error and 20º as the maximum. The learning curve constructed from the resulting data is shown in Fig. 64.

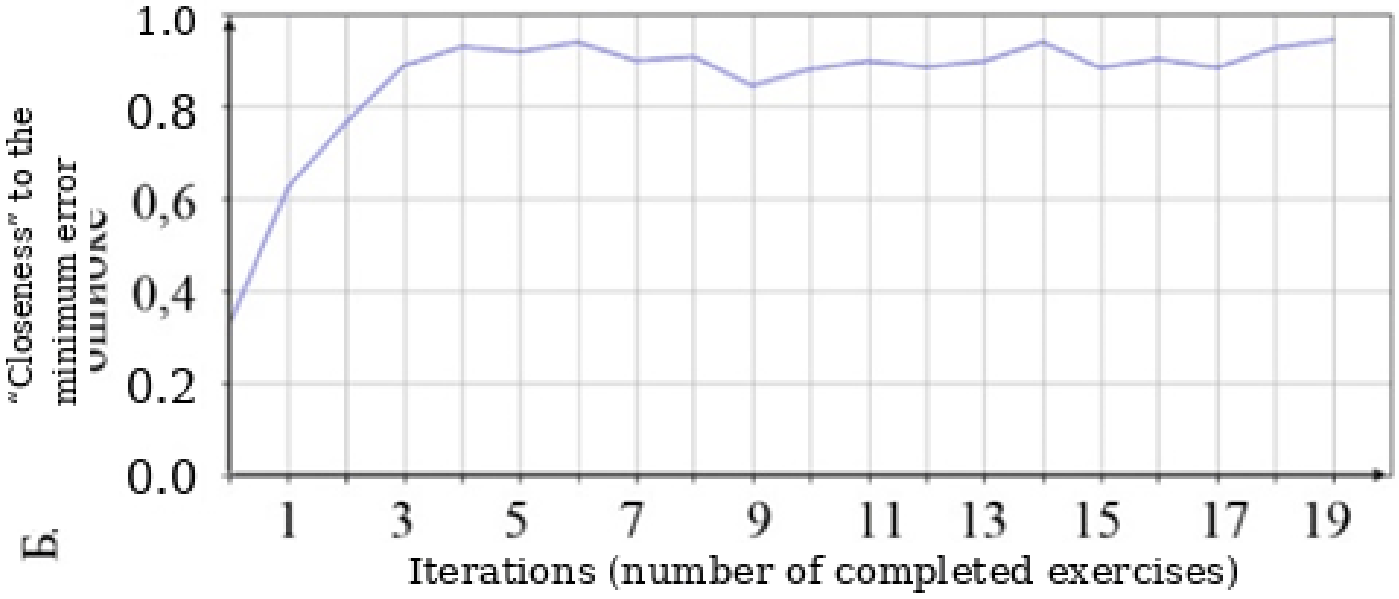

*Fig. 64. The empirical learning curve for the data of the experiment from [77]*

Over the first three iterations the curve climbs from 0.4 to 0.85, then rises above 0.9 and stays there, with minor fluctuations, until the end of the experiment. The empirical curve shows a smooth transition to the asymptote without significant dips, which allows it to be described by standard saturation models.

Let us approximate the data with models (15.24) and (15.27)–(15.29). The result for model (15.24) is presented in Fig. 65.

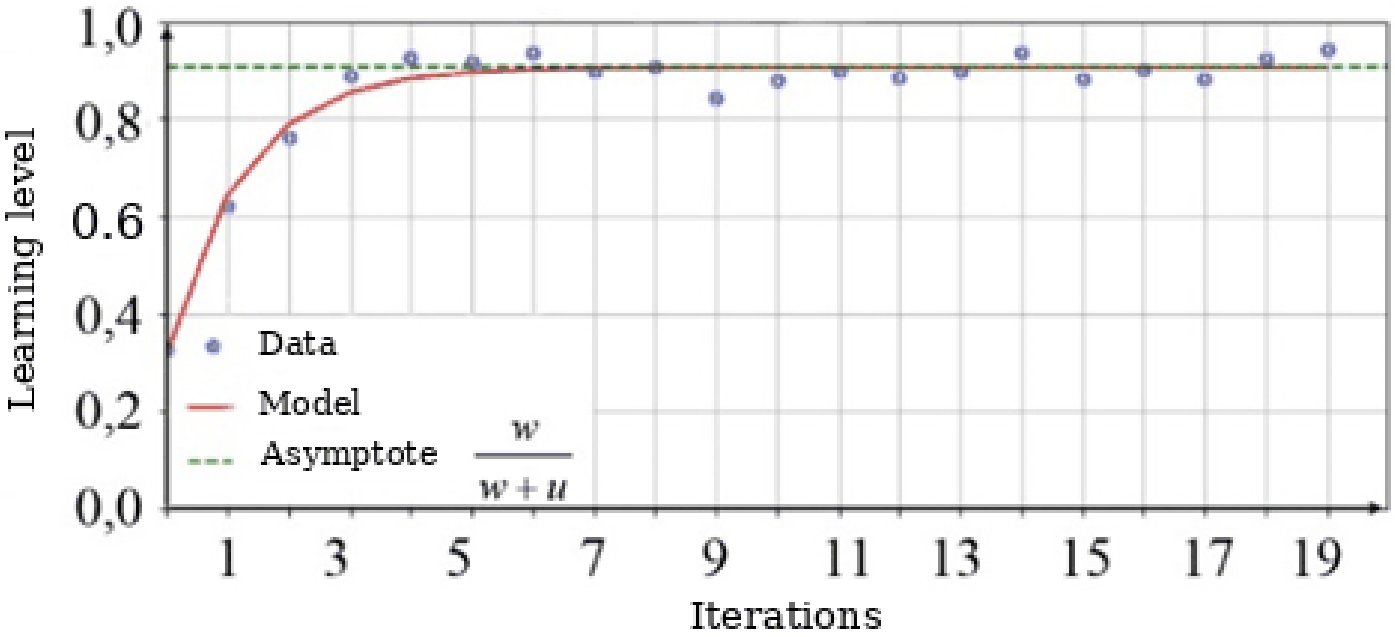

*Fig. 65. Approximation of the data of the experiment from [77] by model (15.24):*

The learning curve for model (15.27)–(15.29) with parameter values $q_0 = 0.319$, $w = 0.729$, and $u = 0.075$ reproduces the sharp growth over the first 3–5 iterations and then stabilizes at about 0.9, which corresponds to the model's asymptote. The empirical data lie close to the model curve over the entire interval, but deviations appear in its central part (iterations 6–12), where the model overestimates. Thus, despite the overall agreement, model (15.24) may not fully capture the features of the learning trajectory at the middle and late stages.

The visuomotor adaptation experiment demonstrates rapid mastering of motor patterns under altered visual feedback and subsequent retention of the achieved level. The empirical curve is characterized by sharp growth of the learning level and a smooth approach to saturation. The deviation distributions of the models under consideration are close to normal with near-zero means, which confirms the applicability of exponential laws to this type of motor task.

**Breaks in the ball-tossing experiment.** The setup of the experiment from [58] included several periods, the first of which was considered above. The periods of active experimentation alternated with breaks: 22 months between the first and second stages, and 6 months between the second and third. Applying transformation (15.21), we describe the data by models (15.23), (15.24), and (15.26)–(15.31) during the learning periods. To describe the forgetting process during the rest periods, we use Model 2 [117]:

$$q(t) = q(0)e^{-ut}, \tag{15.31}$$

where $q(0)$ is taken to be the learning level reached by the end of the period of active experimentation.

In the latter case, the forgetting probability is computed from the known learning-level values at the start and at the end of the break. Fig. 66 shows the three periods of the experiment separated by long breaks. Each period is approximated separately by model (15.24), while the forgetting interval between them is described by the exponential decay of the learning level according to model (15.31). It can be seen that after each rest period (between days 100 and 657 and between days 675 and 881) the mastery level drops, after which growth resumes.

To trace the dynamics of the learning level, Fig. 66 marks the starting points ($A_1$, $A_2$, $A_3$) and endpoints ($B_1$, $B_2$, $B_3$) of each of the three periods of active mastering. The drop from $B_1$ to $A_2$, and then from $B_2$ to $A_3$, shows the effect of forgetting after long breaks. The decline between $B_2$ and $A_3$ is less pronounced, consistent with the shorter duration of the second break compared to the first (6 months versus 22). The value of $A_2$ is no lower than $A_1$, and $A_3$ is no lower than $A_2$; that is, no complete forgetting occurs during a break. Moreover, $B_2$ and $B_3$ turn out to be higher than $B_1$, which may point to the gradual accumulation of a robust skill or to the formation of a more effective strategy upon repeated mastering.

In the general case, when there are several periods of active learning or productive activity alternating with breaks, the relationships among points of the type $A_1$–$A_2$–… and/or $B_1$–$B_2$–… may indicate the formation of a robust skill, complete forgetting, the effectiveness of subsequent repetitions, and so on.

Consider an approximation variant in which the data of each period are processed independently, without regard to the intervals between them, since no data for estimating gradual forgetting are provided in [58]. Fig. 66 shows the approximation of each segment by model (15.24), with the parameters fitted separately for each stage of active skill mastering.

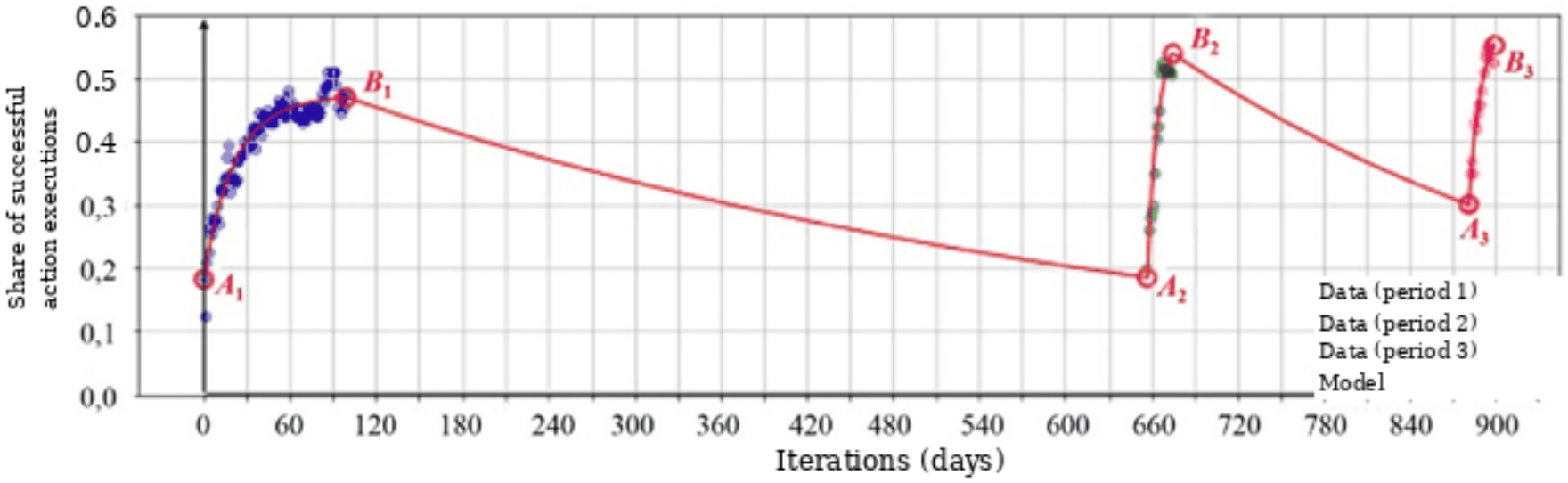

*Fig. 66. Approximation of the data of the experiment from [58] with breaks by models (15.24) and (15.31)*

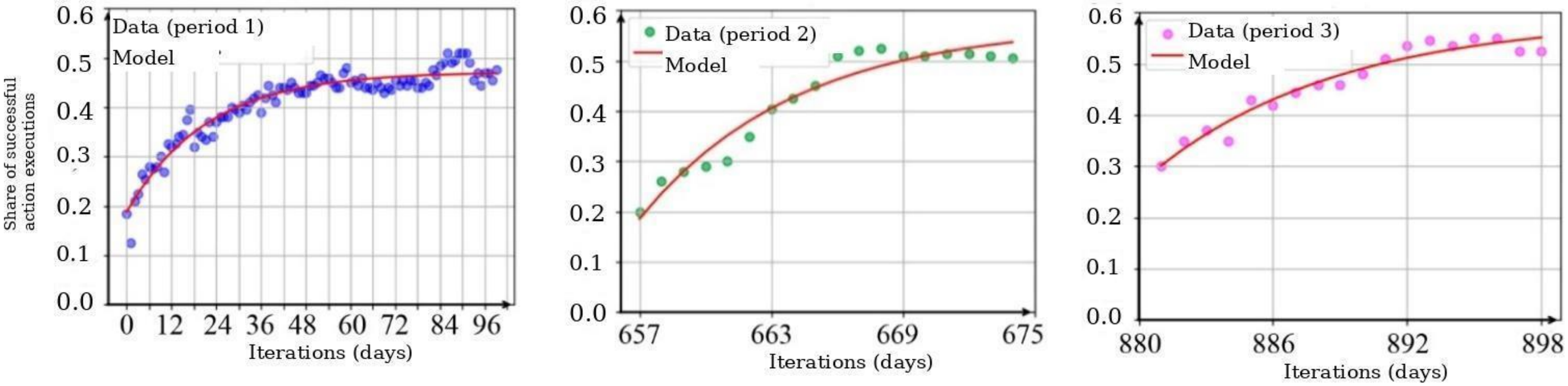

*Fig. 67. Approximation of the data from [58] without breaks by model (15.24)*

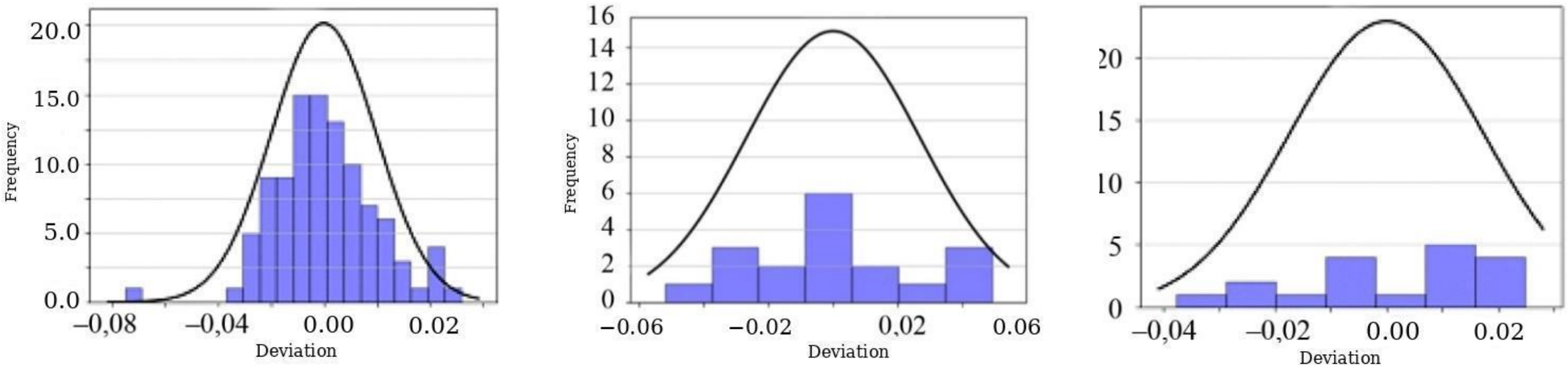

*Fig. 68. Deviations of model (15.24) from the data of the experiment from [58] without breaks*

Fig. 67 shows that the shape of the learning curve differs across the periods: the first exhibits smooth saturation, the second rapid growth followed by an abrupt transition to a plateau, and in the third the curve is nearly linear. This may point to different regularities governing the initial and the repeated acquisition (consolidation) of skills.

The curve parameter estimates are $q_0 = 0.188$, $w = 0.022$, $u = 0.025$ for the first segment; $q_0 = 0.186$, $w = 0.079$, $u = 0.059$ for the second; and $q_0 = 0.301$, $w = 0.070$, $u = 0.049$ for the third. The value of the parameter $u$ during the breaks is estimated at 0.00166 and 0.00281, respectively.

The histograms of the deviations of model (15.24) from the experimental data in the different periods are presented in Fig. 68.

In the first period, the distribution is close to normal and centered near zero, indicating a good approximation. In the second and third periods the samples are small, but the deviations likewise show no systematic bias. Under the Shapiro–Wilk, Epps–Pulley, and Kolmogorov–Smirnov tests, the hypothesis that the deviations of model (15.24) from the data are normally distributed is not rejected.

To improve the approximation accuracy, we apply model (15.27)–(15.29), in which the skill mastering probability decreases over time, thereby accounting for the fatigue effect.

Accounting for fatigue makes it possible to model, more flexibly, not only skill growth within a training period but also the decline in the mastering rate over time. Unlike the constant-parameter model, where skill growth fades as the asymptote is approached, the model with a decreasing mastering probability describes the slowdown as the result of the depletion of the mastering resource. This matters most for tasks with prolonged training, where the rate of skill gain may fall because of fatigue before any limit has been reached. The transition to a plateau is then modeled as continued growth at a decaying rate rather than as a "stop" at a predetermined level, which makes the approximation more realistic over the long run.

Note that with a long break between experimental stages, "new" model parameters have to be fitted. The forgetting parameter during rest is not comparable with its counterpart during training, in part because of the substantial difference in the lengths of the stages.

The experiment on acquiring the ball-tossing skill with long-term breaks reveals differences between the initial and the repeated mastering of a skill. Stage-by-stage approximation of the empirical data showed that the models from the first part of the paper [117] describe the dynamics of the learning level, with deviations from the empirical data normally distributed with near-zero means. Experimental setups with breaks involve several controllable factors. One can manage the durations of the training periods and breaks so as to minimize skill loss due to forgetting while still providing an opportunity to "restart" training, which may relieve systematic fatigue and give rise to new strategies for the learner to reach the goal.

## 15.6. Comparing the Models Using the Obtained Results

A comparison of the approximation quality of Models 1, 3, 4, and 5 (see Section 15.2 and the first part of the paper [117]) with constant and decreasing mastering probabilities (i.e., without and with fatigue, respectively) is presented in Table *5*. For each approximation, the model parameters were fitted by least squares. The coefficient of determination $R^2$ was then computed to check how accurately each model fits the experimental data (no penalty terms accounting for the different numbers of variables in the "nested" models were introduced). The limits on the informativeness of such a comparison, imposed by the accuracy of the source data, are established in Section 18.2 (Observations 3 and 4).

The comparison results show that accounting for fatigue or forgetting in most cases yields a better fit of the model to the data than the variants without these processes.

*Table 5. Comparison of model quality*

| **Experiment** | **Model** | | | |
| --- | --- | --- | --- | --- |
| | Model 1 $w = \text{const}$ | Model 3 $w = \text{const}, u = \text{const}$ | Model 4 $w = w(t) = w_0 e^{-\alpha t}$ | Model 5 $w(t) = w_0 e^{-\alpha t}, u = \text{const}$ |
| Ball tossing (stage 1) | 0.761 | 0.930 | 0.932 | 0.935 |
| Mental multiplication | 0.567 | 0.872 | 0.891 | 0.943 |
| Visuomotor adaptation | 0.659 | 0.961 | 0.949 | 0.961 |

At the same time, the difference in the values of the coefficient of determination $R^2$ between the models is often small, as is evident from the comparison of Models 4 and 5. The most noticeable improvement is observed in describing the cognitive skill (mental multiplication), which may be related to a more pronounced decline in the mastering rate.

The exception is the visuomotor adaptation experiment, where the constant-parameter model showed a marginally higher coefficient of determination. This may be due to the specifics of the task itself: unlike in the other experiments, the subject here was given an explicit final goal – to hit the right point – and its pursuit was accompanied by constant feedback. This type of experiment reduces the cognitive load, since it involves neither continual strategy revision nor striving toward an abstract maximum. As a result, fatigue either does not arise or affects the dynamics of skill formation only weakly. In the other tasks, by contrast, participants acted without an unambiguous endpoint, which increases uncertainty, complicates focus, and may promote the accumulation of fatigue.

The models with three or more parameters (Models 3–5) are substantially more accurate than the two-parameter one (Model 1). Moreover, in two out of three cases the model with a decreasing mastering probability (Model 4) fits the data better than the constant-parameter model (Model 3). The advantage of Model 5 over Model 4 is minimal, indicating that accounting for fatigue makes the main contribution to improved accuracy, whereas additionally accounting for forgetting during training has no noticeable effect on the $R^2$ value for the experiments presented.

Based on these conclusions, one may suggest that accounting for fatigue is worthwhile when modeling tasks with prolonged load or a pronounced decline in the mastering rate, whereas for short and intensive experiments, constant-parameter models may suffice.

**Brief conclusions.** The review of experimental datasets on the formation of motor and cognitive skills shows that the processes of mastering, forgetting, fatigue, and rest can manifest themselves in different forms depending on the type of experiment. Mastering is present in all the datasets, which confirms the applicability of general iterative learning models. Forgetting and fatigue manifest themselves in different ways – through growing errors, longer completion times, or reduced accuracy after pauses (rest). Parameters such as time, action history, the number of components, and fatigue estimates make it possible to tailor the model meaningfully to a specific experiment and to use it for comparison, prediction, and learning management.

The unified principles of experimental data processing considered here show that various learning-level criteria (time, speed, accuracy, information) can be reduced to an accuracy criterion, under which the learning curve is of the decelerating-asymptotic type. Furthermore, absolute units of measurement of the learning level can be converted into relative (probabilistic) ones, which allows common mathematical models to be used to describe the experience formation process across a wider range of experiments.

The demonstrated examples of processing experimental results show that the learning models fit the available data: the statistical tests give no grounds to reject the hypothesis that the deviations are independent and identically distributed realizations of a random variable obeying the normal law with zero mean.

According to the data of the ball-tossing experiment with rest from [58, 234], after a long break the initial learning level drops, but after a few days of training a result higher than in the first period is achieved. This indicates a positive effect of the break on the final learning level; however, the available observations do not make it possible to determine its optimal duration so as to corroborate the conclusions of the first part of the paper [117].

In the examples considered, the models allow recommendations on organizing the learning process to be formulated. Thus, when the experience formation processes in the mental multiplication and visuomotor adaptation experiments from [34] and [77] are described by model (15.24), the learning curve is seen to nearly reach its asymptote well before the last iteration. This suggests that, under this experimental setup, once the attainment of the maximum learning level has been confirmed, it is advisable to terminate such a process or to change the training strategy.

Accounting for fatigue makes it possible to describe the decline in the skill mastering rate during training: the model shows a gradual transition from rapid progress to a slowdown without cutting off growth at a fixed level. This approach to modeling learning can be especially important for prolonged skill acquisition. For two of the three experiments considered, the coefficient of determination of the model with a decreasing mastering probability was higher. A noticeable improvement was observed in describing the cognitive skill (mental multiplication from [34]), where the mastering rate declined most strongly. In the visuomotor adaptation experiment (see [77]), however, the best value of the coefficient of determination $R^2$ was shown by model (15.24).

Concluding this chapter, we note that in the models considered, fatigue is specified exogenously – as a function of "absolute" time rather than of accumulated load. A possible way out is to introduce a resource/load variable with accumulation and recovery dynamics, drawing on modern empirical results from physiology, neuropsychology, and other fields – see [102, 194, 329].

We also emphasize that rest is modeled solely as forgetting. Meanwhile, as noted above, in the ball-tossing experiment, for example, the final level after a long break turned out to be "higher" than on the first attempt. Models 7–10 cannot generate such behavior in principle – they monotonically decrease the learning level during a pause, whereas it may in fact grow (see the models in [252, 323], as well as *classical reminiscence* in psychology – a memory phenomenon in which the delayed recall of previously learned material proves fuller and more accurate than recall immediately after training [32]).

Another promising direction is the consideration of structures with several characteristic times of different scales, which may also explain the "complex" LCs of Section 10.3, including those with plateaus and the like (see the models in [201, 266, 277]).

Thus, incorporating fatigue and rest into experience formation models requires no new models: it suffices to let the mastering and forgetting probabilities depend on time. A fatigue curve – a nonincreasing function of the mastering probability – generates a learning curve that decelerates faster than an exponential one but remains monotone; combining fatigue with forgetting generates a curve with a maximum point, that is, a nonmonotone learning curve, the first one in this book.

The optimal rest problems have meaningful solutions. The optimal break duration equals the minimum necessary one (Proposition 29); the optimal moment for it to begin lies approximately in the middle of the experience formation period and does not depend on the specific form of the fatigue curve (Proposition 30); an explicit condition under which a break is worthwhile at all has also been obtained (Proposition 31). These results admit direct practical interpretation in organizing educational and training sessions.

The empirical part of the chapter showed that models with three or more parameters, accounting for forgetting or fatigue, are substantially more accurate than the two-parameter baseline model, and their advantage grows with the duration of the load; for short and intensive experiments, constant-parameter models suffice. At the same time, the limits of the proposed approach were also outlined: fatigue depends on "absolute" time rather than on accumulated load, and rest reduces to forgetting, so the models considered cannot reproduce the growth of the learning level after a long break that is observed in experiments. Removing these limitations constitutes a promising direction for further research.

# CHAPTER 16. LEARNING AND SELF-REFLECTION

This chapter is based on the results obtained in [219].

The logic of this chapter consists in extending learning models to the processes of *self-reflection* – the subject's analysis of their own activity, its conditions, goals, and results. Self-reflection has traditionally been studied by qualitative methods in philosophy, psychology, and pedagogy, and in recent years it has also attracted interest in the field of artificial intelligence – with regard to the ability of large language models to correct their own answers. Formal models linking self-reflection to quantitative characteristics of learning, however, have not been proposed until now.

In the procedural structure of activity, self-reflection corresponds to three nested analysis loops: of the correspondence of the result to the action, of the result to the goal, and of the degree to which the need is satisfied. This chapter confines itself to the first of them – the simplest one, corresponding to fixed needs and goals. Within this framework, the following are constructed: a model of the "training – productive activity – reflection" cycle; two-stage and multistage models of allocating limited time between training and productive activity; and, finally, a hierarchical model in which the hierarchy level can be interpreted as the "rank of self-reflection."

Self-reflection is a subject of research in philosophy, psychology [11, 108, 302], and pedagogy [101, 180, 207], and in recent years also in artificial intelligence (mainly with regard to large language models, to which some researchers attribute "self-reflection" [246, 273], while others believe they are not yet capable of it [128]).

In *methodology* (the science of organizing activity), self-reflection is an element of self-regulation; within the procedural structure of activity [206, 212] shown in Fig. 69, self-reflection corresponds to the analysis of:

I) the correspondence of the expected and/or achieved *results* to the *action*, possibly leading the subject to adjust the *technology* of their activity and/or their notions of the *external environment*, i.e., of the conditions of activity (the latter being the simplest kind of *adaptation* – see the surveys in [177, 215, 315]);

II) the correspondence of the obtained result to the *goal*, possibly leading the subject to adjust the goal, tasks, and technology of their activity;

III) the degree to which the obtained result satisfies the need, possibly leading the subject to adjust their needs, as well as the goal, tasks, and technology of the activity.

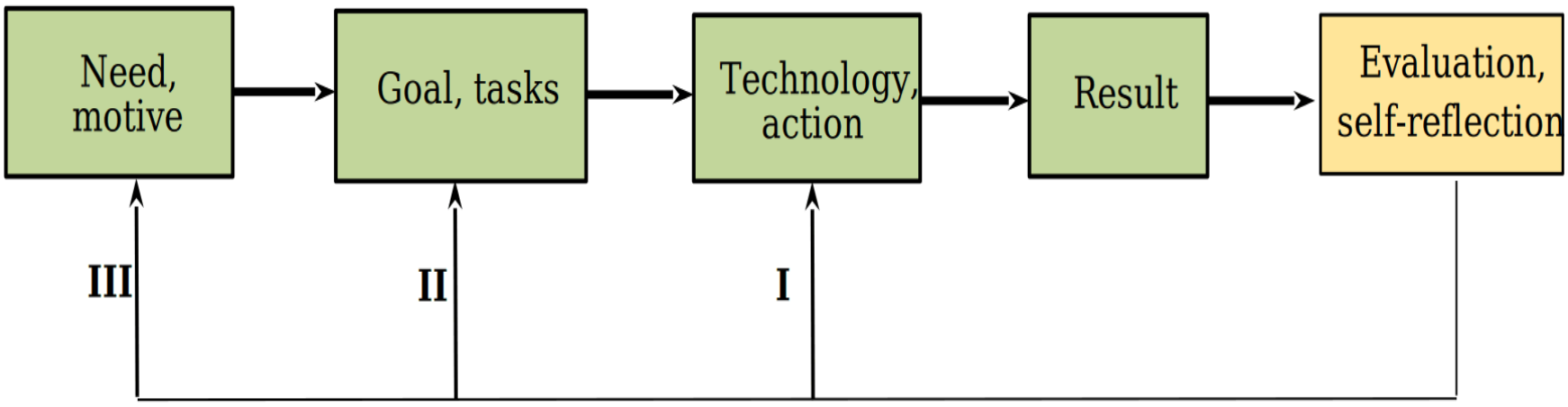

*Fig. 69. Procedural components of activity and self-reflection*

In pedagogy, self-reflection is regarded as an essential element of the reflective phase of any pedagogical project [207], during which the researcher or practicing teacher "looks back" and, "seeing themselves from the outside," makes sense of the process and results of their activity.

In Western psychology, the more common term is "*metacognition*" (the subject's knowledge of their own cognitive mechanisms), introduced in [101] (see the surveys in [108, 162]), which is a particular aspect of self-reflection. Moreover, distinguishing several levels (the reflection of the world in consciousness, memory, decision-making mechanisms) is a well-established tradition in psychology – see the surveys in [140, 186, 197, 280].

Formal (mathematical) models of self-reflection were considered in [155] in terms of logical models, and in [210] in terms of the stability of informational control (as a property of the reflexive information structure[12] that ensures the coincidence of the actions of the subject's opponents and the states of the external environment expected and observed by the subject).

Let us consider a number of models of self-reflection described in terms of *learning* processes (the mastering of experience [2, 3]) with fixed needs and goals of activity – see loop "I" in Fig. 69.

**A model of the "training – productive activity – reflection" cycle.** Suppose that an agent, carrying out some *activity* [3], achieves its target result with probability $p_1$. In case of failure, the agent analyzes the activity, perhaps optimizes it or uses a different technology, and as a result of such "self-reflection" achieves the goal with probability $p_2 \geq p_1$. If the goal is again not achieved, the cycle repeats with probability $p_3 \geq p_2$. And so on.

The probability $p^k$ of achieving the goal within $k$ steps equals

(16.1) $p^k = p^{k-1} + p_k(1 - p^{k-1}), \; k = 2, 3, \ldots, .$

[12] *Note that in modeling informational reflexion one usually introduces the <u>axiom of self-awareness</u> (the subject is correctly informed about their own beliefs and assumes the same of other subjects), which makes the subject's self-reflection about their own beliefs partly meaningless.*

It is easy to see that (16.1) is a nondecreasing sequence asymptotically tending to unity.

Consider a two-stage model of self-reflection and training in which the time $T$ by which the activity must be completed is fixed. The agent can dispose of this time as follows:

– time $t_1$ may be spent on *training*/*learning* – acquiring/mastering *experience* (designing the activity, developing and/or mastering technologies, etc.);

– a cycle of productive activity takes time $\tau$;

– then, if the productive result is not achieved, time $t_2$ may be spent on comprehension and on acquiring/mastering experience (the self-reflection stage proper, always carried out after obtaining some result of the activity, whether the target one or a different one);

– the second cycle of productive activity likewise takes time $\tau$.

Thus, by virtue of the condition $t_1 + t_2 + 2\tau = T$, the agent is left with a choice of the value of only one variable, $t_1 \in [0; T - 2\tau]$.

As above, we assume that the *experience curve* (the time dependence of the probability of mastering experience, achieving the target result, etc.) has the form of an *exponential learning curve*:

(16.2) $p_{1,2}(t) = 1 - \exp(-\gamma\, t)$,

where the constant $\gamma > 0$ is the learning rate.

Let us consider two cases:

1. No experience is mastered in the course of productive activity. Then, according to expression (16.1), the probability $p^2(t_1) = 1 - \exp(-\gamma\,[t_1 + T - 2\,\tau])$ is a monotonically increasing function of $t_1$, i.e., the optimal value is

(16.3) $t_1^* = T - 2\,\tau$.

Moreover, in this case, under the condition $T > 3\tau$, it is more advantageous for the agent to forgo the second "attempt" at the activity, first spending all the time $T - \tau$ on training and then carrying out a single cycle of productive activity.

2. Experience is mastered in the course of productive activity. Then, according to expression (16.2), the probability $p^2(t_1) = 1 - \exp(-\gamma[t_1 + T - \tau])$ is likewise a monotonically increasing function of $t_1$, i.e., its optimal value is again (16.3).

As in the first case, under the condition $T > 2\tau$ it is more advantageous for the agent to forgo the second "attempt" at the activity, first spending all the time $T - \tau$ on training and then carrying out a single cycle of productive activity.

Thus, we have proved the following proposition:

<u>Proposition 32.</u> Under the exponential experience curve (16.2), in the two-stage model of self-reflection and training the agent's optimal strategy is (16.3) – maximizing the initial training period.

Proposition 32 can be generalized.

<u>Proposition 33.</u> Under a nondecreasing experience curve depending on the total time spent on training, in the two-stage model of self-reflection and training the agent's optimal strategy is (16.3) – maximizing the initial training period.

Proof of Proposition 33. Let $p(t)$ be some nondecreasing experience curve depending on the total time $t$ spent on training (in the case where training proceeds with interruptions). By an arbitrary initial moment $t_0$, the experience value equals $p(t_0)$. The agent must choose $t_1 \in [0; T - t_0 - 2\tau]$. If no experience is mastered in the course of the activity, then by virtue of the condition $t_0 + t_1 + t_2 + 2\tau = T$, we have $t_2 = T - t_0 - t_1 - 2\tau$. If experience is mastered in the course of the activity, then $t_2 = T - t_0 - t_1 - \tau$. Below we use the expression $t_2 = T - t_0 - t_1 - m\tau$, where $m = 1$ or $m = 2$, respectively. According to expression (16.1), the agent solves the problem:

$$p(t_0 + t_1) + p(t_0 + t_1 + t_2)\,(1 - p(t_0 + t_1)) \rightarrow \max_{t_1 \in [0; T - t_0 - 2\tau]}.$$

Substituting $t_2$, we obtain

$$p(T - m\tau) + (1 - p(T - m\tau))\,p(t_0 + t_1) \rightarrow \max_{t_1 \in [0; T - t_0 - 2\tau]}.$$

By the monotonicity of the experience curve, regardless of whether $m = 1$ or $m = 2$, this problem is solved at the maximum possible value of time $t_1$, i.e., $t_1^* = T - t_0 - 2\tau$. This proves Proposition 33.

Applying the result of Proposition 33 successively by backward induction in the multistage model, we obtain the following corollary.

<u>Corollary.</u> Under a nondecreasing experience curve depending on the total time spent on training, in the multistage model of self-reflection and training the agent's optimal strategy is to maximize the initial training period.

The substantive interpretation of the corollary: one should first spend the maximum possible time acquiring and mastering experience, and only then move on to productive activity.

As applied to self-reflection, this conclusion means that *if the conditions for acquiring and mastering experience do not change* (*the experience curve is* "*one and the same*"), *i.e., the agent gains no qualitatively new information in the course of the activity* (*including about the set and probabilities of the possible values of the uncertainty factors*), *then self-reflection is pointless*.

Let us give an illustrative example in which self-reflection does make sense.

<u>Example 16.1.</u> Suppose that after the first period of productive activity the agent's learning rate increases: $\gamma_2 > \gamma_1$. Then, in the second case (when experience is mastered in the course of the activity),

$$p_2(t_1) = 1 - \exp(-\gamma_1(t_1 + \tau)) \exp(-\gamma_2(t - t_1 - \tau)), \; t \; (t_1 + \tau, T - \tau].$$

From expression (16.1) we obtain:

$$p^2(t_1) = 1 - B \exp[(\gamma_2 - 2\gamma_1)t_1],$$

where $B = \exp[(\gamma_2 - \gamma_1)\tau - \gamma_2 T] > 0$.

The solution of the problem

$$p^2(t_1) \to \max_{t_1 \in [0; T - 2\tau]}$$

has a simple form:

$$(16.4) \; t_1^* = \begin{cases} 0, \text{if } \gamma_2 \geq 2\gamma_1, \\ T - 2\tau, \text{ if } \gamma_2 < 2\gamma_1. \end{cases}$$

The substantive interpretation of strategy (16.4) is as follows: if self-reflection increases the learning rate by a factor of two or more, initial training is pointless; otherwise, all the available time should be spent on initial training.

Hierarchical model. Above we considered the *self-learning model* in continuous time – a differential equation for the learning level $z(t) \in [0; 1]$, $t \geq 0$:

$$(16.5) \; \dot{x}(t) = \gamma(1 - x)p(x)$$

with the initial condition $x(0) = \lambda \in [0; 1)$, where $\gamma > 0$ and $p(\cdot): [0; 1] \to (0; A]$ is a continuous function with $0 < A < +\infty$. If the factor $p(x)$ on the right-hand side of expression (16.5) is interpreted as the intensity of the process of checking the states of the external environment (the "learning to learn" effect) and/or as the probability of successfully mastering experience (a component of the technology, of the successful execution of actions, etc.), then $A = 1$. It was shown above and in [40] that various self-learning curves can be obtained by varying $p(z)$. Particular cases include many textbook classes of learning curves, for example, the *logistic learning curve*

$$(16.6) \; x(t) = \frac{1}{1 + \left(\frac{1}{\lambda} - 1\right) \exp(-\gamma \, t)},$$

which corresponds to $p(x) = x$, $\lambda > 0$, i.e., expression (16.5) for it takes the form $\dot{x}(t) = \gamma \, x \, (1 - x)$.

In other words, the logistic self-learning model arises when the learning process depends on a "metaprocess" that determines learning effectiveness and depends on the achieved learning level (linearly, as reflected by the assumption $p(x) = x$).

An alternative is a *hierarchical model* with $m$ hierarchy levels (conventionally, a level can be regarded as the "rank of self-reflection"), in which

(16.7) $\dot{x}_i(t) = \gamma_i \left(1 - x_i(t)\right) x_{i+1}(t), \; i = \overline{1, m-1;}$

$$\dot{x}_m(t) = \gamma_m (1 - x_m(t)),$$

i.e., the learning process at the top level is described by an exponential curve, while at every other level it depends on the learning level of the next higher level of the hierarchy.

As an example, let $m = 2$. Then, with zero initial learning levels, we have $x_2(t) = 1 - e^{-\gamma_2 t}$,

(16.8) $\dot{x}_1(t) = \gamma_1 (1 - x_1(t)) \; (1 - e^{-\gamma_2 t})$.

The solution of equation (16.8) has the form

(16.9) $x_1(t) = 1 - e^{-\gamma_1 t} \; e^{\frac{\gamma_1}{\gamma_2}(1 - e^{-\gamma_2 t})}$.

If the factor $1 - e^{-\gamma_2 t}$ were absent from the right-hand side of expression (16.8), then (16.9) would have the form $x_1(t) = 1 - e^{-\gamma_1 t}$, i.e., the lower-level process would likewise be described by the classical exponential learning curve. The hierarchical interaction causes the lower-level learning curve (16.9) to have an inflection point.

Thus, self-reflection and learning in the course of activity (or based on its results) are closely related. As the model of the "training – productive activity – reflection" cycle considered above shows, self-reflection makes sense if, in the course of the activity, the agent acquires qualitatively new experience that requires comprehension and may lead to a change in (and improved effectiveness of) the technologies of the activity.

Within loop "I" in Fig. 69, a promising direction is the development of self-reflection models in terms of narrowing the set of possible worlds (characterizing the state of the external environment – the conditions of activity) within generalized multiple awareness structures [100].

A more ambitious prospect is the consideration of self-reflection within loops "II" and "III" in Fig. 69, which will require developing formal models that link all the elements of the chain "need – goal – action – result" end to end. This task appears nontrivial, since to date there are not even operational quantitative models of goal setting, let alone models linking it to needs, motivation, and so on.

**Brief conclusions.** The main result of the chapter is the following: if the experience curve does not change – that is, if the subject gains no qualitatively new information in the course of the activity – then the optimal strategy is to maximize the initial training period (Propositions 32 and 33 and their corollary for the multistage case). In other words, under unchanging conditions of experience mastering, alternating training with productive activity is pointless: one should first spend the maximum possible time on training and then move on to the activity. This result agrees with the conclusion of Chapter 13 that in iterative learning only the total volume of experience matters, irrespective of its distribution over time.

This yields an operational criterion for the meaningfulness of self-reflection: it is justified to the extent that it changes the experience curve itself – increases the rate of subsequent learning or narrows the set of alternatives the subject considers. In the example considered, an explicit threshold was obtained: initial training loses its point if self-reflection increases the learning rate at least twofold. Self-reflection is thereby described in the same terms as the "learning to learn" of Chapter 10, and the hierarchical model with several levels gives formal substance to the notion of reflection ranks.

The prospects are associated above all with going beyond the first loop. Developing self-reflection models in terms of narrowing the set of possible states of the external environment requires the machinery of awareness structures, while addressing the second and third loops will require formal models linking the entire chain "need – goal – action – result" end to end, and such models are still lacking even for goal setting taken alone.

# CHAPTER 17. LEARNING CURVES IN MACHINE LEARNING

Chapters 3–6 described the models of iterative learning of cybernetic systems in the form they had taken by the end of the 1980s: adaptive control, finite and stochastic automata, perceptrons, multilayer networks with the backpropagation algorithm [304, 305], and reinforcement learning [325]. Over the past three decades, machine learning has grown into a discipline in which the learning curve has become the principal planning tool of theorists and model developers: it is the basis for decisions about model size, training set size, and compute budget. This chapter, based mainly on [214], shows that the machinery developed in Chapters 8–16 describes these curves virtually without modification, and that both mechanisms behind power-law learning curves described in Chapter 12 have been independently rediscovered in deep learning theory.

Section 17.1 distinguishes three different aspects ("*sections*") that machine learning lumps under the single term "learning curve": the dependence of the error on the training set size, on the number of iterations of the learning algorithm (optimizer), and on the compute budget. Sections 17.2 and 17.3 examine the first two sections and establish under what conditions the curve turns out to be a power law and under what conditions an exponential. Section 17.4 is devoted to scaling laws for ANNs and to the problem of optimally allocating the compute budget; Section 17.5 to reinforcement learning; and Section 17.6 to nonmonotone learning curves, which systematically violate W.R. Ashby's principle of "not letting go of what has been achieved." The chapter concludes with an explicit mapping between the concepts of the general model of activity and modern machine learning terminology.

## 17.1. The General Model of Machine Learning and the Three Arguments of the Learning Curve

This section opens with the general statement of the machine learning problem. It is presented in a form directly comparable with the general model of activity of Chapters 7–9 and establishes the unified notation used throughout the rest of the chapter. Readers familiar with machine learning should note the changes in notation: they are collected in Table 6 and stem from the fact that a number of symbols conventional in that field are already reserved for other concepts in this book.

*Machine learning* from precedents refers to a body of methods for constructing algorithms that are tuned ("trained") on a collection of examples instead of being designed in advance for each specific situation[13]. The general model of machine learning is specified by the following objects.

– The *set of situations* $\Omega$. An element $\omega \in \Omega$ is a *situation* (in machine learning, an *object* or *input*) presented to the learning system and described, as a rule, by a set of *features*[14]. In the terms of this book, $\Omega$ is the set of values of the uncertainty factor (UF).

– The *set of results* $Z$. An element $z \in Z$ (in machine learning, a *label* or *correct answer*) is what the system should have produced in situation $\omega$.

– The *set of actions* $Y$. An element $y \in Y$ is the system's answer (action); in most problems $Y = Z$.

– The *distribution* $P$ on $\Omega \times Z$. It is unknown and accessible only through a set of examples; this is the uncertainty that learning overcomes.

– The *set of admissible technologies* $\Phi$. An element $f \in \Phi$, $f: \Omega \to Y$ (in machine learning, an *algorithm*, *hypothesis*, or *model*) is a rule assigning an action to each situation. As a rule, $\Phi$ is parameterized: $f = f(\cdot, \theta)$, where $\theta$ is the *parameter vector* and $M$ is the number of these parameters, called the *model size*[15].

– The *loss function* $\ell(y, z) \geq 0$ – the amount of damage incurred by answering $y$ when the required result was $z$. Typical examples: $\ell(y, z) = (y - z)^2$ in prediction problems and $\ell(y, z) = 1\{y \neq z\}$ in recognition problems.

The average losses of technology $f$ are called the *risk*:

(17.1) $Q(f) = E[\ell(f(\omega), z)], \quad Q^* = \inf_f Q(f), \quad Q_\Phi = \inf_{f \in \Phi} Q(f),$

---

[13] *The term machine learning has become established in the English-language literature; in the Russian tradition it corresponds to the terms "machine teaching," "pattern recognition," or, rarely, its "analogue" – "adaptive systems." Note that the distinction between learning (the process) and teaching/training (the management of this process) adopted in this book is not drawn in machine learning: both processes are denoted by the single word learning.*

[14] *A feature is a measurable characteristic of a situation, expressed as a rule by a number: the brightness of an image pixel, a sensor reading, the presence of a given word in a text. An ordered set of features (a vector) is identified with the situation itself, and the set $\Omega$ with a subset of a finite-dimensional vector space.*

[15] *A currently widespread class of technologies is artificial neural networks: superpositions of linear transformations and nonlinear functions. The number of hidden layers of such a superposition is called its depth (hence deep learning), the way they are connected its architecture, and the collection of coefficients of the linear transformations its weights, i.e., the parameter vector $\theta$. Modern values of $M$ range from $10^6$ to $10^{12}$.*

where $Q^*$ is the smallest risk attainable at all (in probability theory it is called the *Bayes risk*), and $Q_\Phi$ is the smallest risk attainable within the given class of technologies $\Phi$.

A *training set* is a collection $S = \{(\omega_1, z_1), \ldots, (\omega_D, z_D)\}$ of $D$ independent realizations of the distribution $P$; the number $D$ is called the *sample size*. A *structural learning algorithm* □ is a rule assigning a technology to a sample: $f_D$ = □($S$).

Since the distribution $P$ is unknown, the risk (17.1) cannot be computed directly. Instead, one considers the average losses over the sample itself (the *empirical risk*), and the technology is chosen so as to minimize it:

$$(17.2)\quad Q_S(f) = \frac{1}{D}\sum_{i=1}^{D} \ell(f(\omega_i), z_i), \quad f_D \in \operatorname{Arg\,min}_{f \in \Phi} Q_S(f).$$

Condition (17.2) is called the *empirical risk minimization principle*. It constitutes the formal content of the word "learning": the system chooses the technology (first a model class, then the parameters of a specific model) that is best on the situations presented, in the expectation that this same technology will also prove good in situations not yet presented[16].

**The learning problem.** Given: a class of admissible technologies $\Phi$, a loss function $\ell$, and a sample $S$ of size $D$ generated by an unknown distribution $P$. It is required to construct a technology $f_D \in \Phi$ minimizing the risk (17.1). This problem cannot be solved exactly, and the measure of what remains unattained is the *excess risk*, which admits the decomposition

$$(17.3)\quad Q(f_D) - Q^* = (Q_\Phi - Q^*) + (Q(f_D) - Q_\Phi),$$

in which the first term – the *approximation error* – reflects the poverty of the class of available technologies and does not depend on the sample size, while the second (the *estimation error*) reflects the incompleteness of experience and decreases as $D$ grows. The second term is the subject of learning curve theory. In the terms of Chapter 1, the approximation error is the learning limit $x_\infty$ of expression (1.1), and the estimation error is the decreasing part of the mismatch.

The general scheme of machine learning is depicted in Fig. 70. The external environment generates "situation – required result" pairs; a finite set of such pairs forms the training set; the learning algorithm tunes the technology's parameters on it; the technology, receiving a situation, produces an action; the loss function compares the action with the required result, and the outcome of the comparison is used for further parameter tuning.

[16] *The discrepancy between the empirical risk and the risk is called overfitting: the technology memorizes the presented examples instead of uncovering the regularity. To detect it, the sample is split into a training part and a validation (test, held-out) part; the risk is estimated on the held-out part, which did not participate in parameter tuning. The ability of a technology to keep losses small on unseen examples is called its generalization ability.*

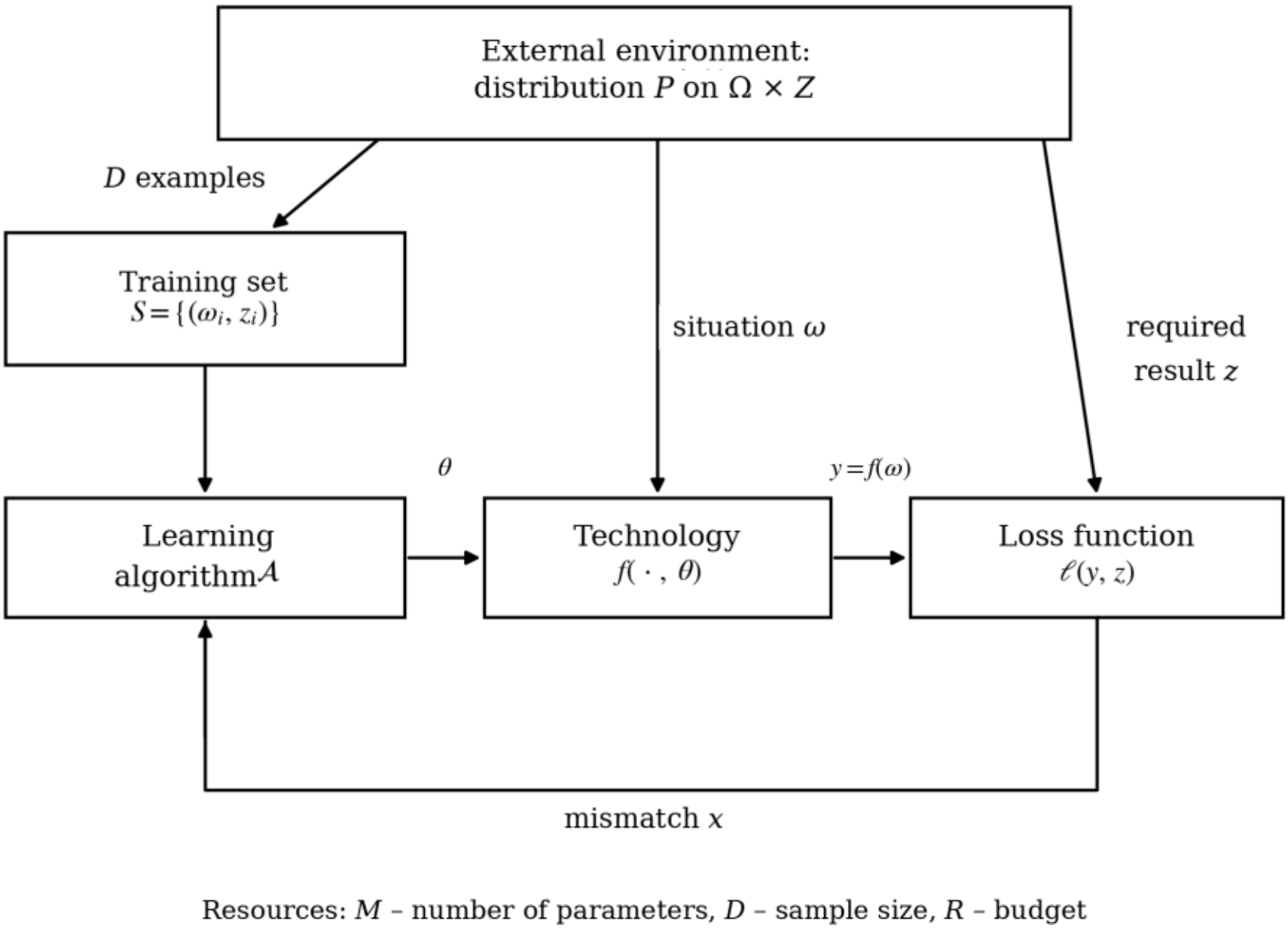

*Fig. 70. The general scheme of machine learning*

The three main particular cases of the general model differ in what is available to the learning system. In *supervised learning*, the sample contains pairs $(\omega, z)$; that is, the required result is presented explicitly. In *unsupervised learning*, the required results are absent, and the structure of the distribution $P$ itself is recovered. In *reinforcement learning*, instead of the required result the system receives only a scalar evaluation of its action – the *reinforcement* (see Section 17.5) – and this evaluation may arrive with a delay. The first case corresponds directly to the experience formation models of Chapters 8 and 9, the third to the models of Chapter 3.

**Three parameters.** We take it that the attainable quality of learning is determined mainly by three parameters ("resources"): the *model size* $M$ (the number of its parameters), the *sample size* $D$, and the *compute budget* $R$ – the number of elementary operations spent on training. The relationship among these three resources is the subject of Section 17.4, and the three "sections" of the learning curve distinguished below correspond to these three resources.

The notation used in this chapter is summarized in Table 6. Throughout, we adhere to the notation system of this book; the third column gives the notation conventional in the machine learning literature.

*Table 6. Notation of Chapter* 17

| Notation | Meaning | In machine learning |
| --- | --- | --- |
| $\omega \in \Omega$ | situation (input, object); UF value | $x \in X$ |
| $z \in Z$ | required result (label, correct answer) | $y$ |
| $y = f(\omega)$ | action (answer) of the learning system | $\hat{y}$ |
| $f \in \Phi$ | technology of activity (hypothesis, model) | $f \in F$, $h \in H$ |
| $\theta$ | parameter vector of the technology | $\theta$, $w$ |
| $M$ | model size – number of parameters | $N$ |
| $D$ | training set size – number of examples | $n$, $N$, $D$ |
| $S$ | training set | $S$, $D$ |
| $R$ | compute budget | $C$ |
| $\ell(y, z)$ | loss function on a single example | $\ell$ |
| $Q(f)$ | risk – average losses | $R(f)$, $L$ |
| $Q_S(f)$ | empirical risk – losses on the sample | $\hat{R}(f)$ |
| $Q^*$, $Q_\Phi$ | Bayes risk; minimum risk over the class $\Phi$ | $R^*$ |
| $x(D)$, $x_t$ | mismatch (excess risk) | $\varepsilon(n)$ |
| $x_\infty$ | learning limit – irreducible losses | $E$ |
| $L$ | learning level, $L = 1 - x / x(0)$ | 1 – error |
| $t$ | iteration number of the algorithm | $t$; epoch |
| $\eta$, $\eta_t$ | step size and its schedule | $\eta$ |
| $\mu$, $\Lambda$ | strong convexity and smoothness parameters | $\mu$, $L$ |
| $G$, $\{\lambda_i\}$ | matrix of second derivatives and its spectrum | $H$, $\{\lambda_i\}$ |
| $\sigma^2$ | variance of the gradient estimation noise | $\sigma^2$ |
| $\alpha$ | exponent of the power-law learning curve | $\alpha$ |
| $\beta$ | exponent of the situation occurrence distribution | $\alpha$ |
| $\zeta$ | normalization constant of the Zipf distribution | – |

| Notation | Meaning | In machine learning |
| --- | --- | --- |
| $K$ | number of distinguishable UF values (partition cells) | $K$ |
| $p_k$, $v_k$ | deployment and training distributions | $p$, $q$ |
| $V_t$, $r_t$ | value estimate and reinforcement | $V$, $r$ |
| $\chi$ | contraction coefficient of the Bellman operator | $\gamma$ |
| $l$ | Lipschitz constant | $L$ |

One discrepancy deserves special mention. The quantity denoted in machine learning by the letter $L$ (loss) is the *losses*, i.e., the error; in this book, however, the letter $L$ denotes the *learning level*, i.e., the quantity "complementary" to the error. To avoid confusion, losses are everywhere denoted below by the letter $Q$ – as is the "error curve" (10.45) – while the letter $L$ is reserved for the learning level; the relationship between them is given by the equality

$$L(D) = 1 - x(D) / x(0).$$

In Chapters 1–16, the learning curve (LC) is a function of a single argument – time or the number of repetitions. In machine learning, the term "learning curve" [233] covers three different sections of a single phenomenon, which must be strictly distinguished [191, 320].

Let $S_D$ be a training set of size $D$ generated by the distribution $P$; $Q(f) = E_P[\ell(f(\omega), z)]$ the risk; $Q^* = \inf Q(f)$ the smallest attainable risk; and $f_D$ the model trained on sample $S_D$. The *sample-wise learning curve* is the function

(17.4) $x(D) = E[Q(f_D)] - Q^*.$

The quantity $x(D)$ is the *excess risk*; in the notation of Chapter 1 it is the mismatch, and the normalized learning level equals $L(D) = 1 - x(D)/x(0)$. Empirically (see the survey in [320]), in the overwhelming majority of problems

(17.5) $x(D) \approx x_\infty + A\, D^{-\alpha}, \ \alpha > 0,$

that is, the learning curve is a power law rather than an exponential – the situation that Chapter 12 associated with the complex nature of the activity being mastered.

The second section is the *optimization curve* $x(t)$, where $t$ is the iteration number of the algorithm for a fixed sample. The third is the *scaling law*

(17.6) $Q = Q(M, D, R),$

where $M$ is the number of model parameters, $D$ the volume of training data, and $R$ the compute budget. The first section answers the question "how much experience is needed," the second "how many repetitions are needed," and the third "how much resource is needed." In the terminology of Chapter 1, the first two are performance characteristics of learning, while the third is a management problem of the kind considered in Chapters 10 and 13.

## 17.2. Learning Curves in the Sample Size

**Problem statement.** Given: a class of admissible technologies $\Phi$, a loss function $\ell$, an unknown distribution $P$, and a learning algorithm $\mathrm{A}$. It is required to find the form of the dependence of the excess risk $x(D)$ on the training set size $D$, to specify the conditions under which this dependence is a power law and those under which it is exponential, and to express the exponent $\alpha$ through the characteristics of the class $\Phi$ and the distribution $P$. In practical terms, the problem is how many examples must be collected to reach a given accuracy, and by what factor the sample should be enlarged to halve the error.

The classical theory [310, 311] provides bounds uniform over the hypothesis class. If the class has *Vapnik–Chervonenkis dimension* $d_{VC}$, then with probability at least $1 - \delta$

$$(17.7)\quad x(D) \leq c \sqrt{\frac{d_{VC} + \ln(1/\delta)}{D}},$$

that is, the exponent of the *power-law curve* is $\alpha = 1/2$. In the realizable case, when the class contains a hypothesis with zero error, the rate doubles:

$$(17.8)\quad x(D) \leq c \, \frac{d_{VC} \ln D}{D}, \quad \alpha = 1.$$

Intermediate values of $\alpha \in [1/2; 1]$ are obtained under A.B. Tsybakov's small-noise condition with parameter $\kappa \geq 1$ [303] [17]:

$$(17.9)\quad x(D) \asymp D^{-\kappa/(2\kappa-1)}.$$

In the nonparametric setting, when the sought dependence belongs to the smoothness class $s$ in a space of dimension $d$, the minimax rate equals

$$(17.10)\quad x(D) \asymp D^{-2s/(2s+d)},$$

whence $\alpha = 2s/(2s + d) \to 0$ as $d \to \infty$ – an effect called the "*curse of dimensionality*." This effect partly explains why learning curves change slowly in high-dimensional problems: the exponent is small, and doubling the sample yields only a modest gain. Deep artificial neural networks (ANNs) sidestep the curse of dimensionality thanks to the compositional structure of the functions being approximated [337] – a remark that directly corresponds to the thesis of Chapter 12 on complex activity as a composition of operations.

---

[17] *Standard asymptotic notation is used here and below:* $g = O(h)$ *means that the ratio* $g / h$ *is bounded from above;* $g \asymp h$ *that it is bounded from above and below by positive constants;* $g \simeq h$ *denotes asymptotic equality;* $\Theta(h)$ *the exact order of growth. A tilde over the symbol (*$\tilde{O}$*) means that logarithmic factors are also omitted.*

*Exponential LCs* do occur in machine learning as well, but only under strong additional assumptions – for example, that the classes are separable with a nonzero margin, or that training examples are chosen actively (not at random), so that each trial is guaranteed to shrink the region of uncertainty by a fixed factor, $x(D) \leq c\, e^{-\gamma D}$. We again see the duality described in Chapter 12: **the exponential corresponds to eliminating a fixed share of uncertainty per trial** (cf. the models of Chapter 5)**, while the power law corresponds to exhausting the "heavy tail" of rare situations**. In the statistical mechanics of learning [7, 265], four qualitatively different types of LC have been obtained for the perceptron, including curves with a first-order *phase transition* – a formal analogue of the "plateau" of Fig. 5 in Chapter 1.

Proposition 34. Let the values of the uncertainty factor (UF) $k = 1, 2, \ldots$ be presented independently with probabilities $p_k$, and let the corresponding experience component be considered mastered if the situation has occurred at least once in $D$ presentations (Model E1 of Chapter 9, [44]). Then the share of unmastered experience equals

(17.11) $x(D) = \sum_{k \geq 1} p_k\, (1 - p_k)^D \approx \sum_{k \geq 1} p_k\, e^{-p_k D}$,

and the following holds:

– under the uniform distribution $p_k = 1/K$, the learning curve is exponential, $x(D) = e^{-D/K}$;

– under a power-law (Zipfian) distribution $p_k = \zeta\, k^{-(1+\beta)}, \beta > 0,$, the learning curve is a power law,

(17.12) $x(D) \simeq \frac{\zeta^{1/(1+\beta)}}{1+\beta}\, \Gamma\left(\frac{\beta}{1+\beta}\right) D^{-\beta/(1+\beta)}$,

that is, the exponent equals $\alpha = \beta/(1 + \beta)$.

Proof of Proposition 34. Replacing the sum in (17.11) by an integral and setting $a = 1 + \beta$, we have

$$x(D) \approx \int_1^{\infty} \zeta\, y^{-a}\, e^{-\zeta D y^{-a}}\, dy.$$

The substitution $u = \zeta D\, y^{-a}$, under which $y = (\zeta D / u)^{1/a}$ and $dy = -(1/a)\, (\zeta D)^{1/a}\, u^{-1/a-1}\, du$, gives

$$x(D) \approx \frac{(\zeta D)^{1/a}}{a D} \int_0^{\infty} u^{-1/a} \, e^{-u} \, du = \frac{\zeta^{1/a}}{a} \, \Gamma(1 - 1/a) \, D^{1/a - 1}.$$

Since $1 - 1/a = \beta/(1 + \beta)$, we obtain (17.12). •

Proposition 34 coincides with Proposition 19 of Chapter 12: the exponent of the power-law LC is expressed through the exponent of the situation occurrence distribution by one and the same formula $\alpha = \beta/(1 + \beta)$. The same result has been obtained independently in ANN theory for *scaling laws* under the names "theory of learning curves" [131] and the "quantization model of scaling" [187], where the role of UF values is played by discrete "*quanta*" of skill, mastered in decreasing order of their frequency of occurrence in the training corpus[18]. An illustration of Proposition 34 by a computational experiment on an artificial neural network is given in Section 18.4 (Observation 8).

## 17.3. Learning Curves in the Number of Iterations

**Problem statement** (simplified). Given: a fixed training set $S$ of size $D$ and a loss function $Q(\theta)$ regarded as a function of the parameter vector; an iterative algorithm for its minimization (gradient descent[19]) with step $\eta_t$. It is required to find the form of the dependence of the mismatch $x_t = Q(\theta_t) - Q^*$ on the iteration number $t$, to determine which properties of the function being minimized (strong convexity, smoothness, the spectrum of the matrix of second derivatives, gradient estimation noise) shape the curve, and to pose the problem of choosing the schedule $\{\eta_t\}$. We stress the difference from the previous section: here the sample size does not change, and what decreases is the incompleteness of the computation of the loss function's minimum rather than ignorance of the environment.

[18] *Note a terminological discrepancy: what this book calls a value of the uncertainty factor is called a "quantum" or a "feature" in works on scaling laws; the mathematical content of the concepts coincides.*

[19] *Gradient descent is an iterative minimization method that at each step shifts the parameter vector in the direction opposite to the gradient of the function being minimized; the size of the shift is proportional to the parameter $\eta$, called the step size (in the machine-learning literature, the learning rate; in this book the term "learning rate" is reserved for the rate of learning $\gamma$). Stochastic gradient descent computes the gradient over a random part of the sample rather than over the whole of it, which injects noise with variance $\sigma^2$ into the process; one full pass of the algorithm over the whole sample is called an epoch.*

Suppose training consists in minimizing a loss function $Q(\theta)$ by a gradient method with step $\eta$. If $Q$ is $\mu$-strongly convex and $\Lambda$-smooth, then [199]

(17.13) $x_t \leq (1 - \eta\,\mu)^t\, x_0 \approx x_0\, e^{-\eta\,\mu\,t}$,

where $x_t = Q(\theta_t) - Q^*$. This coincides with expression (1.1) with learning rate $\gamma = \eta\,\mu$: **a constant per-iteration "contraction" coefficient generates an exponential learning curve** – the mechanism described in Chapter 4 by the first-order lag element model. Relaxing the assumptions turns the exponential into a power law: $x_t = O(1/t)$ for convex smooth functions, $O(1/\sqrt{t})$ for nonsmooth ones, and $O(1/t^2)$ for the accelerated method [56, 199].

A finer description is provided by spectral analysis. In the quadratic approximation with the matrix of second derivatives $G$ having eigenvalues $\lambda_i$, the error decomposes into independent modes:

(17.14) $x_t = \sum_i c_i\, (1 - \eta\,\lambda_i)^{2t} \approx \sum_i c_i\, e^{-2\eta\,\lambda_i\,t}$.

Expression (17.14) is a mixture of exponential learning curves in which the eigenvalues play the role of the individual learning rates. This yields a spectral analogue of Proposition 18 of Chapter 12.

Proposition 35. Let the distribution of the "energy" of the initial error over the mismatch spectrum be given by the density of a gamma distribution with shape parameter $\alpha$ and scale $b$. Then curve (17.14) is the power-law curve

(17.15) $x_t = x_0\, (1 + 2\,\eta\,b\,t)^{-\alpha}$.

The proof of Proposition 35 follows directly from the form of the moment generating function of the gamma distribution, $E\left[e^{-\lambda\,u}\right] = (1 + b\,u)^{-\alpha}$, with $u = 2\,\eta\,t$. •

If instead the spectrum is a power law, $\lambda_i \asymp \Lambda\, i^{-(1+\beta)}$, and the mode contributions are proportional to the eigenvalues, then the computation in the proof of Proposition 34 applies verbatim with $D$ replaced by $2\,\eta\,t$, and we obtain $x_t \approx t^{-\beta/(1+\beta)}$. Thus **three different "causes" – heterogeneity of the learners, heterogeneity of situation occurrence, and heterogeneity of the spectrum – produce one and the same shape of learning curve with one and the same exponent**. This indistinguishability of mechanisms from the observed curve was the subject of the caution in the introduction to this book when discussing the inverse method of model construction; see also [118, 192].

For example, for optimization by stochastic gradient descent with a constant step and noise variance $\sigma^2$, we have [56]

(17.16) $E[x_t] = (1 - \eta\,\mu)^t\, x_0 + \frac{\eta\,\sigma^2}{2\,\mu}\,(1 - (1 - \eta\,\mu)^t)$,

that is, the learning curve has form (1.1) with a nonzero asymptote $x_\infty = \eta\,\sigma^2 / (2\,\mu)$, called the "*noise floor*" in machine learning. In this case, the asymptote is proportional to the step size: in the terms of Chapter 1, this means that here the "physiological limit of learning" is a controllable parameter.

The classical convergence conditions of *stochastic approximation* for linear problems [251, 304]

(17.17) $\sum_t \eta_t = \infty, \quad \sum_t \eta_t^2 < \infty$

lead to the following proposition.

<u>Proposition 36.</u> With a constant step $\eta_t \equiv \eta$, the learning curve is exponential and has a nonzero asymptote $\eta\,\sigma^2/(2\mu)$; with $\eta_t = a/t$ where $a > 1/(2\mu)$, the learning curve is hyperbolic, $E[x_t] = O(1/t)$, and the asymptote is zero.

One remark bears on Chapter 15. A decreasing step sequence $\eta_t$ is formally identical to the "fatigue curve" $w(t)$ of Model 4 of Chapter 15: in both cases, the mastering intensity decreases over time. The substantive difference is opposite in sign. In Chapter 15, the decline of $w(t)$ is an undesirable fatigue effect that should be compensated by rest; in stochastic approximation, the decline of $\eta_t$ is a deliberately chosen control without which convergence to zero error is impossible. This yields a substantive formulation: **the problem of choosing the optimal schedule of learning intensity** (in machine learning, the learning rate schedule) is the problem of Chapter 13, once the assumption that the learning level depends only on the accumulated volume of work is abandoned.

## 17.4. Scaling Laws

**Problem statement.** Suppose that the three resources – the model size $M$, the sample size $D$, and the compute budget $R$ – are linked by the "semi-empirical" relation $R \approx 6\,M\,D$ (the six arises from an estimate of the number of computational operations performed by one model element per combination of inputs), and that the form of the dependence of the losses $Q(M, D)$ on the first two has been established empirically. It is required to allocate a given budget $R$ between $M$ and $D$ so as to minimize the losses, and to find the dependence of the attainable loss value on the budget. This is a problem of allocating a resource among the components of a complex activity in the sense of Chapter 10.

The empirical observation[20] [125, 141] is that for a wide class of ANN architectures, the error on a held-out set is described by power-law dependences in each of the three "resources" (model size, sample size, and compute), with the exponents stable over several orders of magnitude of the argument. The parameterization used is [126]:

(17.18) $Q(M, D) = x_\infty + \frac{A}{M^\alpha} + \frac{B}{D^\beta},$

where $x_\infty$ is the irreducible component, corresponding to the quantity $x_\infty$ in expression (1.1). This gives rise to an optimal resource allocation problem fully analogous to the problems of Chapter 13.

<u>Proposition 37.</u> Let the loss function be given by expression (17.18), and let the budget $R = 6\,M\,D$ be fixed. Then the optimal values are

(17.19) $M^* = \left(\frac{\alpha\,A}{\beta\,B}\right)^{1/(\alpha+\beta)} (R/6)^{\beta/(\alpha+\beta)},$

$$D^* = \left(\frac{\beta\,B}{\alpha\,A}\right)^{1/(\alpha+\beta)} (R/6)^{\alpha/(\alpha+\beta)},$$

and the attainable value of the loss function is

(17.20) $Q^*(R) = x_\infty + \Theta\left(R^{-\alpha\,\beta/(\alpha+\beta)}\right).$

Proof of Proposition 37. Denote $c = R/6$ and minimize $A\,M^{-\alpha} + B\,D^{-\beta}$ subject to the constraint $M\,D = c$. The first-order conditions of the Lagrange multiplier method give $\alpha\,A\,M^{-\alpha} = \beta\,B\,D^{-\beta}$; that is, at the optimum the two terms stand in a constant ratio. Substituting $D = c/M$, we obtain $M^{\alpha+\beta} = (\alpha\,A)/(\beta\,B)\,c^\beta$, whence (17.19) follows; substitution into (17.18) gives (17.20). •

The empirical estimates of [126] give $\alpha \approx \beta \approx 0.34$, i.e., $M^* \propto R^{1/2}$ and $D^* \propto R^{1/2}$. Proposition 37 fits into the framework of Chapter 10 [40].

Thus, four complementary mechanisms behind dependences of type (17.18) are known.

1. *Frequency-based*: a power-law distribution of the occurrence of "task units" [131, 187]. This is Proposition 34 of this chapter and Proposition 19 of Chapter 12.

2. *Spectral*: a power-law spectrum of the kernel generated by the network and a power-law expansion of the target function in its eigenfunctions [29, 55, 70]. This is Proposition 35 of this chapter and Proposition 18 of Chapter 12.

3. *Geometric*: the exponent is determined by the intrinsic dimension $d$ of the data manifold (e.g., $\alpha \approx 4/d$ [269]). This is expression (17.10) written in terms of the effective rather than the nominal dimension.

[20] *Part of the professional community doubts these results, suspecting bias and the artificial selection of examples to support the conclusions.*

4. *Compositional*: a hierarchical generative grammar with a power-law distribution of productions [69], which can be regarded as a formalization of the thesis of Chapter 12 on action as a composition of operations.

Thus, both lines of explanation of power-law learning curves, developed independently in Chapter 12 on the material of debugging, assembly, and repair activities, have analogues in deep learning theory, with coinciding formulas for the exponent. This can be considered a strong argument for the generality of the regularities established in Chapter 12. On the other hand, although the regularities are shared, the mechanisms of their realization, their interpretation, and the ways of managing them in machine learning differ substantially from human activity.

## 17.5. Learning Curves in Reinforcement Learning

**Problem statement.** Given: an agent interacting with an environment; at each step $t$ it observes the environment's state, chooses an action, and receives a scalar reinforcement $r_t$ and a new state (see also the stochastic automata models in Chapters 4 and 5); the required result is not presented explicitly. The quantity $V_t$ is the current value estimate (of the expected total reinforcement). It is required to find the shape of the learning curve in the number of iterations of value-estimate updates and in the number of actual trials, i.e., interactions with the environment, and to compare it with the curves of the models of Chapter 3.

Model 3.2 ("the rat in the maze," R. Bush and F. Mosteller) and C. Hull's Postulate IV, considered in Chapter 3, are the direct predecessors of the Rescorla–Wagner rule [247], which in turn is a special case of the temporal difference method [285]:

(17.21) $V_{t+1} = V_t + \eta (r_t - V_t).$

With constant $\eta$ and stationary reinforcement, the expected mismatch satisfies the relation

(17.22) $E[V_\infty - V_t] = (1 - \eta)^t (V_\infty - V_0),$

that is, the learning curve is exponential with rate $\gamma = -\ln(1 - \eta) \approx \eta$. This coincides with expression (3.2) of Chapter 3.

In the classical setting, reinforcement learning reduces to finding a fixed point of the Bellman operator, which is a contraction with coefficient $\chi \in (0; 1)$:

(17.23) $\|V_t - V^*\| \leq \chi^t \|V_0 - V^*\|.$

Once again we obtain an exponential learning curve generated by the constancy of the contraction coefficient – the mechanism described in Chapter 4 via the models of radioactive decay and the first-order lag element.

Meanwhile, the sample complexity, i.e., the number of actual interactions with the environment required to reach an $\varepsilon$-optimal policy, is of order[21] $\tilde{O}(|\Omega|\,|Y|\,\varepsilon^{-2}\,(1 - \chi)^{-3})$ [28]; that is, the learning curve in the number of "trials" is a power law with exponent $\alpha = ½$ (for nonstationary and/or nonlinear reinforcement learning mechanisms this condition may fail; further study is needed here). The combination of an exponential curve in computation iterations and a power-law curve in the number of trials is a characteristic signature of the two-level learning scheme considered in Section 14.2.

## 17.6. Nonmonotone Learning Curves

**Problem statement.** The learning curves observed in machine learning systematically violate Principle 16 of the Introduction ("do not let go of what has been achieved")[22]. Let us ask under what minimal assumptions the general experience formation model of Chapter 8 can generate nonmonotone curves, and formulate the practical problem that arises from this – extrapolating the learning curve from its initial segment and deciding when to stop training (in machine learning this is almost never done).

Almost all the learning curves considered in Chapters 1–16 are "smooth" and monotone (except for the models accounting for rest – see Chapter 15). In machine learning, such curves are called *well behaved*. But the full variety of real situations is far from exhausted by well-behaved LCs.

At least four classes of "nonmonotonicity" phenomena have been noted in the literature.

– *Double descent* [38, 195]: the error is nonmonotone in the number of parameters and in the number of epochs, reaching a local maximum at the interpolation threshold $M \approx D$. Nonmonotonicity is also possible in the sample size [165].

– *Delayed generalization* ("grokking") [239]: a long plateau followed by an abrupt transition to nearly zero error. Formally, this is a curve with an intermediate plateau (Fig. 5 of Chapter 1), but in practice the length of the plateau can exceed the duration of the first phase by two to three orders of magnitude.

– *Emergent effects* [328] – the abrupt appearance of new abilities once a scale threshold is exceeded. It was shown in [263] that the jump is largely an artifact of a threshold (dichotomous) metric: switching to a continuous metric makes the curve smooth again (cf. the remark in Chapter 1 that with dichotomous scales the appearance of step and logistic curves is "somewhat unnatural and can be eliminated by choosing an appropriate scale and units of measurement").

[21] *The symbol $\tilde{O}$ denotes the order of magnitude up to logarithmic factors.*

[22] *The interpolation threshold is the regime in which the number of tunable parameters is sufficient to reproduce all training examples exactly, i.e., the empirical risk vanishes.*

– *Piecewise power laws* [68] – a change of exponent upon crossing a characteristic scale; a direct analogue of the piecewise power-law individual learning curves noted in Chapter 12.

Nonmonotonicity has a direct consequence for the general experience formation model. The following obvious proposition holds.

Proposition 38. If in the general experience formation model (Chapter 8) the mastering probability is $w(t) \geq 0$ and the forgetting probability is $u \equiv 0$, then the learning curve is nondecreasing under any law of variation of $w(\cdot)$.

Proof of Proposition 38. From difference equation (15.1) it follows that $q(t+1) - q(t) = w(t)\,(1 - q(t)) \geq 0$ whenever $q(t) \leq 1$. •

Consequently, within the class of models under consideration, **any empirically observed nonmonotone learning curve requires introducing either nonzero forgetting** $u > 0$ **or nonstationarity of the UF distribution**. In other models, other "explanations" can probably be found.

The former corresponds to Models 2, 3, and 9 of Chapter 15; the latter **takes the phenomenon outside the scope of iterative learning** in the sense of the definition of Chapter 1, since the constancy of external conditions is violated. Thus, the nonmonotone curves of machine learning are consistent with the book's construction and indicate which of its branches should be applied.

Of practical importance is the problem of *extrapolating* the learning curve: predicting the asymptote from the initial segment and deciding when to stop training. Standard theoretical approaches use mixtures of parametric curve families [86], Bayesian neural networks [147], and Gaussian processes with a special kernel reflecting exponential decay [286] (see also the surveys [191, 320]). This is the problem of identifying an iterative learning model from an incomplete realization, posed in Section 15.4.

## 17.7. Partitioning the Situation Space

**Problem statement.** Given: a continuous or very large set of situations $\Omega$ and the number $K$ of situation classes the system distinguishes, i.e., partition cells[23]. It is required to choose a partition of the set $\Omega$ into $K$ subsets, i.e., a set of probabilities $\{p_k\}$, that maximizes the expected learning level by a given time $t$, and to study the dependence of the error on the number of cells $K$. Substantively, this is the problem of how finely the system should distinguish situations.

The model of Section 10.7 and the model of Proposition 34 of this chapter coincide. Indeed, if the agent distinguishes $K$ UF values realized with probabilities $p_k$, and an experience component is considered mastered upon the very first realization of the corresponding value, then the learning level equals

(17.24) $L_t = 1 - \sum_{k=1}^{K} p_k (1 - p_k)^t$,

which coincides with expression (10.44) and with expression (17.11). The machinery of Section 10.7 thus carries over to machine learning unchanged, and the question of how to partition the situation space receives a normative answer.

Proposition 16 states: there exists a moment in time from which the unique solution of the problem of maximizing the expected learning level (10.56) is the *uniform partition*, i.e., $p_k = 1/K$ for all $k$. In machine learning terms, this is a statement about the choice of discretization of the input space, and it admits at least four readings.

1. *Quantization and tokenization*. Partitioning the feature space into $K$ cells amounts to constructing a vocabulary or codebook [116]. Proposition 16 says that the cells should be made equiprobable rather than equal in volume, i.e., quantile-based quantization is optimal (algorithms that grow the vocabulary by merging frequent pairs thereby equalize the frequencies of the elements).

2. *Codebook collapse and expert balancing*. A well-known problem in training discrete autoencoders [223] is that only a small fraction of the code vectors is used, i.e., the distribution $\{p_k\}$ degenerates. The remedies (eliminating unused codes and entropy regularization) are frequency-equalization techniques. The same logic underlies the penalty for uneven expert load [99, 270]. Proposition 16 gives these techniques a normative justification: uniformity here is an optimum in its own right.

[23] *Quantization is the replacement of the value of a continuous quantity by the nearest element of a finite set called a codebook. For texts, the same role is conventionally played by tokenization – splitting the text into elements of a finite vocabulary.*

3. *Consistency of the entropy and "learning" criteria*. The uniform distribution maximizes entropy (Proposition 8) and, by Proposition 16, simultaneously maximizes the expected learning level. Two generally different criteria share a common optimum here, which indirectly justifies the widespread use of entropy as a surrogate for representation quality.

4. *The optimal number of cells and double descent*. In the case of a uniform partition, criterion (10.47) takes the form

$$(17.25)\ Q_0(K, t) = \frac{l}{K} \left(1 - \frac{1}{K}\right)^t,$$

and, according to Proposition 15, the unique worst (error-maximizing) number of cells equals $K^*(t) = t + 1$. In other words, the error is nonmonotone in the model's "complexity" and reaches its maximum when the number of distinguished situations roughly equals the number of trials performed. This is a structural analogue of *double descent* [38, 195], where the error peak falls at the interpolation threshold, i.e., where the number of parameters equals the sample size. The analogy should be understood precisely: the mechanisms differ. In double descent theory the peak is generated by the growing variance of the interpolating estimator, whereas in model (17.25) it is generated by the fact that at $K \approx t$ a significant share of the cells has not yet been encountered even once, while the cells themselves are already fine enough for each one's contribution to be noticeable. What is shared is the shape of the dependence: the theory predicts nonmonotonicity of the error in the number of distinguished situations, with a maximum at the point where model complexity becomes comparable to the volume of experience. The value of Proposition 15 is that it captures this effect in closed form and with the exact location of the maximum, which double descent theory does not yet provide.

## 17.8. Standard Solutions

**Problem statement.** Given: a partition of the set of situations into $K$ cells; each cell stores one standard solution, found upon the first visit to the cell and applied on all subsequent ones; the solution effectiveness function is uniformly $l$-Lipschitz, where $l > 0$ is the *Lipschitz constant* bounding the rate of change of effectiveness as the solution changes. It is required to estimate the expected error of the decisions made and to establish which machine learning constructs correspond to the construct of standard solutions[24].

The construction of Section 10.7 is as follows: the set of states of nature is partitioned into $K$ subsets; each subset corresponds to one *standard solution*; upon the first realization of a state from a given subset the solution is found and memorized, and upon subsequent ones the ready-made solution is applied. If the effectiveness function is uniformly $l$-Lipschitz, the expected error is estimated by expression (10.46):

(17.26) $Q(\{p_k\}, t) = l \sum_{k=1}^{K} p_k^2 (1 - p_k)^t.$

The first factor $p_k$ corresponds to the probability of landing in the $k$-th cell, the second to the cell's characteristic size, and $(1 - p_k)^t$ to the probability that the cell has not yet been encountered. The first two factors give the classical error bound for the piecewise-constant approximation of a Lipschitz function, while the third reflects the incompleteness of experience. Thus, **the "standard solution" has analogues in machine learning: a prototype, a codeword, an expert, a tree leaf**, and (17.26) is the usual error bound of such a model, augmented by a mastery factor.

The correspondence is established along the following lines.

– *Prototype classifiers*: the $K$-means method, learning vector quantization [149], and prototypical networks in few-shot learning [278]. A class prototype is the standard solution for its cell.

– *Codebooks*: discrete autoencoders [223], as well as quantization of network weights and activations. The codebook size is the parameter $K$ of problem (10.46).

– *Mixtures of experts* [99, 270]: the router partitions the input space, and each expert implements the standard solution for its region. The problem of choosing the number of experts is the problem of choosing $K$, and the penalty for uneven load corresponds to Proposition 16.

– *Piecewise-constant models*: decision trees and forests, where a leaf is a cell and the value in the leaf is the standard solution. Bound (17.26) with $t \to \infty$ turns into the standard bound $l/K$ for a uniform partition.

[24] *An autoencoder is an "encoder–decoder" pair tuned to reconstruct a situation from its compressed description; in a discrete autoencoder, the compressed description is the index of a codebook element. A mixture of experts is a technology composed of several submodels ("experts") and a router that chooses, for each situation, which expert to pass it to. A decision tree is a technology that successively partitions the set of situations by tests; its leaves store the answers.*

– *Caching and pattern lookup*: the rule "if the state has recurred, apply the previously found solution" is a cache, and $L_t$ is its hit rate. Language models with external memory [143] implement the same scheme (of course, LLMs also use a subtler approach, namely semantic matching, which is not an analogue of "the state has recurred"), and the empirical hit-rate curves have form (17.24).

The generalizations of Section 10.7 carry over just as directly. Corollary 1, which accounts for the costs $C_k$ of finding a solution upon the first realization of a situation, corresponds to the unequal training costs of different experts; Theorem 2 on optimal standard solutions, which accounts for both costs and gains $H_k$, corresponds to the problem of choosing a mixture-of-experts configuration under a limited budget. In both cases the answer is preserved: with sufficiently long training, the uniform partition is optimal.

One limitation, however, must be stipulated in any such "transfer." Classical quantization theory [116] optimizes the mean squared reconstruction error and, at high resolution, yields nonuniform cells whose density is proportional to the cube root of the distribution density. Criterion (17.26) is different: it weights the error by the probability that the situation has not yet been encountered; that is, it optimizes *experience coverage* rather than reconstruction accuracy. Moreover, classical quantization deals with linear problems, whereas almost all machine learning problems are nonlinear, so the conclusions and mechanisms of the classical theory and of [243] work in practice only in a very narrow domain. At the same time, the uniformity in probability that results from Propositions 13 and 16 does not contradict the nonuniformity of classical quantizers: these are answers to different questions. The practical consequence: vocabularies and codebooks intended for mastering new situations should be balanced by frequencies, and those intended for accurate reconstruction by model errors.

## 17.9. The Problem of Choosing the Training Distribution

**Problem statement.** Given: the number $K$ of UF values; the *deployment* distribution $\{p_k\}$ with which the trained system will encounter situations in operation (specified externally and not subject to change); the training budget – the number $D$ of examples presented. It is required to choose the *training* distribution $\{v_k\}$ with which examples are presented during training so as to maximize the expected learning level measured under deployment conditions[25]. Unlike the problem of Section 17.7, here training and deployment take place under different conditions, and the controlled variable is the composition of the training set rather than the partition of the situation set.

Propositions 13 and 16 answer the question of how to partition the situation space when training proceeds under the same conditions in which the system will then operate. In practice this assumption may be violated: the training set is put together by the developer, while the deployment conditions are specified externally. Let us formulate the corresponding problem.

Within Model E1, an experience component is mastered upon the very first realization of the corresponding UF value, so after $D$ presentations it has been mastered with probability $1 - (1 - v_k)^D$. The expected learning level measured under deployment conditions equals

(17.27) $L(D \mid v) = \sum_{k=1}^{K} p_k \, [1 - (1 - v_k)^D] =$

$$= 1 - \sum_{k=1}^{K} p_k \, (1 - v_k)^D.$$

The problem consists in maximizing (17.27) over $v$ on the simplex $\sum_k v_k = 1, v_k \geq 0$. Substantively, this is the problem of which distribution a system should be trained on when it is to operate under conditions described by a different distribution.

<u>Proposition 39.</u> The problem of maximizing (17.27) has a unique solution. If it is interior, it is determined by the condition

(17.28) $p_k \, (1 - v_k)^{D-1} = \text{Const}, k = 1, \ldots, K,$

and has the form

(17.29) $v_k^* = 1 - \frac{(K-1) \, p_k^{-\alpha}}{\sum_{j=1}^{K} p_j^{-\alpha}}, \quad \alpha = \frac{1}{D-1},$

with the attained value of the criterion equal to

(17.30) $L^*(D) = 1 - \frac{(K-1)^D}{J^{D-1}}, \quad J = \sum_{j=1}^{K} p_j^{-\alpha}.$

Proof of Proposition 39. The function $(1 - v_k)^D$ is convex in $v_k$ for $D \geq 1$, so the function $\sum_k p_k \, (1 - v_k)^D$ being minimized is convex and the feasible set is a simplex; existence and uniqueness of the solution follow, and the Karush–Kuhn–Tucker conditions are sufficient. Setting the derivatives of the Lagrangian to zero yields (17.28). From this we obtain $1 -$

[25] *A <u>language model</u> is a technology that estimates the probability of the next element of a text given the preceding ones. The training corpus of such a model is assembled from sources of different natures (books, program code, reference works) and semantics, and the shares of these sources in the corpus are the object of choice in the problem under consideration.*

$v_k = (c/p_k)^{\alpha}$; substitution into the normalization condition gives $c^{\alpha} = (K - 1)/J$ and expression (17.29). Substituting (17.29) into (17.27) and using the fact that $D\alpha - 1 = \alpha$, we obtain (17.30). •

<u>Proposition 40.</u> The optimal training distribution (17.29) has the following properties.

1. *Monotonicity*: $v_k^*$ is strictly increasing in $p_k$; that is, the order of frequencies is preserved – situations more frequent in deployment are allotted a larger share of training (though there is a risk of obtaining a degenerate model with an uncontrolled type II error).

2. *Limiting behavior*: as $D \to \infty$, we have $\alpha \to 0$ and $v_k^* \to 1/K$ for all $k$; that is, the optimal training distribution tends to the uniform one regardless of the deployment distribution. Propositions 13 and 16 thus agree with Proposition 39 under an unlimited training budget.

3. *Small budget*: for small $D$, the optimal distribution is concentrated on frequent situations more strongly than the deployment one. There is a budget value at which the training and deployment distributions are closest; below that value the advantage goes to concentration, above it to equalization.

4. *Cutting off rare situations*: if for some $k$ the right-hand side of (17.29) is negative, the solution is a boundary one, $v_k^* = 0$, and the corresponding situation is excluded from training entirely. The optimal support is found as follows: the values $p_k$ are sorted in decreasing order, and one takes the largest $m$ for which all $v_k^*$, computed from (17.29) with $K$ replaced by $m$ and the summation over the first $m$ values, are strictly positive.

Substantively, the last property means the following: **under a limited training budget, rare situations should be neglected entirely; allotting them a small share of the examples is worse. This theoretical conclusion contradicts the widespread practice of "giving at least a few examples of every class," and the explanation is that, for linear algorithms,** an example spent on a situation with negligible deployment probability is taken away from a situation that will almost surely be encountered.

<u>Example 17.1.</u> Let $K = 4$ and $p = (0.50;\ 0.30;\ 0.15;\ 0.05)$. The optimal training distributions are given in Table 7; zeros mean the situation is excluded from training.

*Table 7. The optimal training distribution for* $p = (0.50; 0.30; 0.15; 0.05)$

| $D$ | $v_1^*$ | $v_2^*$ | $v_3^*$ | $v_4^*$ | $L^*(D)$ |
| --- | --- | --- | --- | --- | --- |
| 2 | 0.625 | 0.375 | 0 | 0 | 0.613 |
| 5 | 0.427 | 0.348 | 0.225 | 0 | 0.842 |
| 10 | 0.332 | 0.293 | 0.237 | 0.138 | 0.960 |
| 20 | 0.289 | 0.270 | 0.243 | 0.198 | 0.998 |
| 100 | 0.258 | 0.254 | 0.249 | 0.240 | 1.000 |

For $D = 2$, training is concentrated on the two most frequent situations; for $D = 20$, the distribution is already "close to uniform." It is instructive to compare three strategies. For $D = 2$, proportional training ($v = p$) gives $L = 0.575$, uniform training $L = 0.438$, and optimal training $L = 0.613$. For $D = 20$, proportional training gives $L = 0.976$, uniform $L = 0.997$, and optimal $L = 0.998$. **The order of preference between the two simple strategies reverses as the training budget grows**: with short training it is better to copy the deployment distribution, and with long training to "flatten" it. •

The result obtained relates directly to several strands of machine learning.

– *Distribution shift and reweighting*. The classical approach to covariate shift [272] prescribes weighting with weights $p_k/v_k$. Proposition 39 answers the prior question: what $v$ itself should be.

– *Class balancing under long tails*. For example, it was established empirically in [82] that the optimal reweighting lies between no balancing and full balancing, shifting toward the latter as the data volume grows (though other approaches exist as well). Formula (17.29) gives this a quantitative explanation; moreover, the "effective number of examples" $(1 - \xi^D)/(1 - \xi)$ used in that work coincides structurally with the factor $1 - (1 - v_k)^D$ in (17.27).

– *Machine learning with a teacher-designer*. Problem (17.27) is the simplest inverse of the usual problem, in which a model is fitted to the data; here the data are fitted to the goal [342]. Unlike in the general setting, here the solution is written out explicitly.

Finally, we note natural generalizations that preserve the proof technique of Proposition 39: unequal costs of presenting examples of different types, when the constraint takes the form $\sum_k c_k v_k \leq C$; the need for $\nu$-fold repetition for mastering, when the factor $(1 - v_k)^D$ is replaced by the tail of the binomial distribution; and nonzero forgetting $u > 0$ (see Chapter 15), under which rare situations require regular repetition and cutoff ceases to be optimal.

## 17.10. Mapping to the General Model of Activity

The correspondence between the concepts of the general model of activity (Chapters 7–9) and those of machine learning is given in Table 8.

*Table* 8. *Correspondence between the concepts of the general model of activity and machine learning*

| General model of activity | Machine learning |
| --- | --- |
| Active element (agent) | Trainable model, network, policy |
| Uncertainty factor value | Training example, environment state |
| Technology of activity | Hypothesis, parameter vector |
| Experience component mastered | Example processed correctly |
| Mastering probability $w(t)$ | Step size, step size schedule |
| Forgetting probability $u(t)$ | Catastrophic forgetting[26], interference |
| Learning level $L(t)$ | One minus the normalized error |
| Agent's farsightedness | Planning horizon, training budget |
| Integration of components (Ch. 10) | Compositional structure of the task |
| Optimal allocation of work (Ch. 13) | Optimal budget allocation |

The row corresponding to forgetting deserves special attention: catastrophic forgetting [181] – the loss of mastered abilities when training on a new task – is described by Models 2 and 3 of Chapter 15 with nonzero probability $u$, and the remedies applied against it [144] amount to reducing $u$ for the experience components deemed essential. The problems of constructing training curricula [49, 342] are the problems of Chapter 13 once the assumption that the learning level is independent of the schedule is abandoned.

**Brief conclusions.**

[26] *Catastrophic forgetting is the loss of previously mastered abilities when training on a new task: tuning the parameters to the new examples destroys the configuration that provided correct answers on the old ones.*

1. The learning curve in machine learning has three "arguments" – the sample size, the number of iterations, and the compute budget; conflating these sections is a source of terminological confusion.

2. Exponential LCs arise where a fixed share of uncertainty is eliminated per "step" (contraction operators, strongly convex problems, stationary reinforcement); power-law LCs arise where the heavy tail of rare situations is "worked through" or heterogeneous rates are averaged.

3. The exponent of the power-law learning curve is expressed through the exponent of the situation occurrence distribution by the formula $\alpha = \beta/(1 + \beta)$ (Proposition 34), which coincides with Proposition 19 of Chapter 12 and was obtained independently in scaling models for ANNs.

4. A mixture of exponential curves over a gamma-distributed spectrum yields a power-law curve (Proposition 35) – the spectral form of Proposition 18. The indistinguishability of the three mechanisms from the observed curve confirms the Introduction's caution about the inverse method.

5. The step size schedule is formally identical to the fatigue curve of Chapter 15, although the fatigue curve is an uncontrollable disturbance whereas the schedule is a control instrument. The corresponding optimization problem is a substantive generalization of the problem of Chapter 13.

6. Nonmonotone curves (double descent, delayed generalization) are compatible with the general model and point to the need to account for forgetting or for nonstationarity of external conditions (Proposition 38).

7. Proposition 16 on the optimality of the uniform partition has analogies in machine learning: quantile-based quantization, balancing of codebook and expert loads, entropy regularization. Proposition 15, which gives the worst number of distinguished situations $K^*(t) = t + 1$, describes in closed form an effect structurally analogous to double descent: the error is maximal where model complexity becomes comparable to the volume of experience.

8. The standard solutions of Section 10.7 have analogies in machine learning: prototypes, codewords, experts, decision tree leaves, and cache entries, and bound (10.46) is the error bound of a piecewise-constant model augmented by a mastery factor. At the same time, the experience coverage criterion and the reconstruction accuracy criterion lead to different optimal partitions.

9. If the situation distribution in deployment mode is given while the training distribution is chosen, then the optimal training distribution (Propositions 39 and 40) is, under a small training budget, concentrated on frequent situations more strongly than the deployment one, and tends to the uniform one as the budget grows; under a limited budget, rare situations can almost be neglected. Propositions 13 and 16 thereby turn out to be the limiting case of this problem under an unlimited (more precisely, sufficiently large) training budget.

The chapter's main outcome is that both lines of explanation of power-law learning curves, described in Chapter 12 on the examples of debugging, assembly, and repair activities, have analogues in deep learning theory, with coinciding formulas: the frequency mechanism corresponds to Proposition 19, and the spectral one to Proposition 18. The exponential curves of machine learning are generated by the constancy of the contraction coefficient, i.e., the mechanism uncovered in Chapters 3 and 4 via the models of radioactive decay and the first-order lag element. The coincidence of results obtained half a century apart, in different subject areas, on incomparable material, and by different means should be regarded as independent confirmation of the generality of the regularities of iterative learning.

There is also a methodological lesson. Three different mechanisms (heterogeneity of the learners, a power-law spectrum of the task, and a heavy tail of the situation occurrence distribution) generate power-law curves indistinguishable in shape. Consequently, the observed learning curve does not allow one to judge the internal organization of the learning system, and attempts to draw conclusions from it about the system's nature and internal mechanisms are methodologically unsound. This is a direct manifestation of the limitations of the inverse method of model construction discussed in the Introduction.

Finally, machine learning offers learning theory what it has lacked for the past century: the possibility of a controlled experiment with a learning system of known internal organization, in which the structure of the environment, the sample size, and the forgetting mechanism can be varied at will. The problems of constructing training curricula, combating catastrophic forgetting, extrapolating the learning curve, and optimally choosing the learning-rate step are, respectively, the problems of Chapters 10, 15, 11, and 13 posed on new material; their joint study appears to be a promising direction for developing the theory set out in this book.

# CHAPTER 18. COMPUTATIONAL EXPERIMENT

All the results of Chapters 7–17 were obtained analytically: the properties of learning curves (LCs) were derived from the assumptions adopted. Such derivation answers the question "what follows from the assumptions" but leaves unanswered two other questions essential for learning theory. First: are the established differences detectable in data of limited volume and limited accuracy – that is, do they have experimental meaning? Second: to what extent do the obtained regularities survive departures from the idealizations under which they were derived? Neither question can be answered analytically, so a computational experiment is needed.

This chapter presents the results of three such experiments. Section 18.2 measures at what data volume and accuracy the mechanisms generating power-law LCs (Propositions 18, 19, and 36) can be distinguished from one another. Section 18.3 translates the book's central substantive thesis (that the shape of the LC is a characteristic of the environment rather than of the learner) into a variance decomposition and evaluates the contributions of both groups of factors numerically. Section 18.4 exploits the opportunity noted in the Introduction and in Chapter 17: an artificial neural network (ANN) is a learning system of known internal organization that admits a fully controlled experiment, impossible with humans and animals; Proposition 34 (which is also Proposition 19) is tested on it.

*Status of the results*. The results of a computational experiment have a different epistemic status from the propositions of the preceding chapters: they are obtained numerically and hold within the explored region of parameter values, rather than being derived from assumptions. They are therefore numbered separately and called *observations*. The book-wide numbering of propositions is not continued in Chapter 18.

## 18.1. Methodology of the Computational Experiment

The object of all three experiments is the general experience formation model of Chapter 8 in the particular case corresponding to classification bases 1–6 of that chapter: at each moment in time, all active elements (AEs) observe one and the same realization of the uncertainty factor (UF); the probability distribution of its values is stationary; the mastering and forgetting probabilities depend neither on time nor on history.

We adopt the following notation. $K$ is the number of possible UF values; $k = 1, \ldots, K$ are their indices; $p_k$ is the probability of the realization of the $k$- th UF value (the deployment distribution); $n$ is the number of AEs exchanging experience; $w$ is the probability of mastering the experience upon encountering a UF value; $u$ is the forgetting probability per period; $t$ is the period (attempt) number; $q_k(t)$ is the probability that the $k$-th UF value has been mastered by time $t$; $L(t)$ is the learning level (8.7); $x(t)$ is the mismatch, i.e., the deviation of the learning level from its limit.

Let us introduce auxiliary quantities: $a_k$ – the probability that the $k$-th UF value is encountered in a period by at least one of the $n$ AEs (full experience exchange takes place); $r_k$ – the total intensity of the change in the mastery state of the $k$-th value; $q_k^*$ – the limiting probability of its mastery:

(18.1) $a_k = 1 - (1 - p_k)^n, \; r_k = a_k w + u, \; q_k^* = \frac{a_k w}{r_k}.$

Then the solution of system (8.5) can be written in closed form, and the mismatch equals

(18.2) $x(t) = L(\infty) - L(t) = \sum_k p_k q_k^* (1 - r_k)^t.$

The availability of closed form (18.2) obviates step-by-step simulation (agreement with direct iteration of difference equation (8.5) has been verified). For what follows it matters that for $\mathrm{u} > 0$, all intensities are bounded from below, $r_k \geq u$; that is, forgetting "cuts off" the slow modes.

*Response*. Curves with different time and amplitude scales can be compared by means of a dimensionless shape characteristic. Let $t_\theta$ denote the moment at which the mismatch is a fraction $\theta$ of the initial one: $x(t_\theta) / x(0) = \theta$. The *effective exponent* is defined as

(18.3) $\alpha_{\mathrm{eff}} = \frac{\ln 5}{\ln \left( \frac{t_{0.1}}{t_{0.5}} \right)}.$

Quantity (18.3) is constructed so that for a power-law LC of the form $x(t) = t^{-\alpha}$ it equals the exponent $\alpha$ exactly for any observation window; for an exponential LC it exceeds unity; it is invariant to time and amplitude scales; and it is measured over the same range of learning-level change (from 50% to 90% of the "distance covered") as in a real experiment.

*Environment*. Suppose the occurrence distribution of UF values is given by the Zipf–Mandelbrot law

(18.4) $p_k = \zeta \, (k + q)^{-(1+\beta)}, \; k = 1, \ldots, K,$

where $\beta > 0$ is the exponent of the occurrence distribution (the smaller it is, the heavier the tail, i.e., the larger the share of rare situations), $q \geq 0$ is the Mandelbrot shift, and $\zeta$ is the normalizing factor. Section 18.2 takes $q = 0$ (the pure Zipf distribution); Sections 18.3 and 18.4 take $q = 1$.

*Implementation*. The computations were performed in Python using the numpy and scipy libraries (the same tools were used for processing the experimental data in Section 15.4). To speed up the computation of sums over $k$ for large $K$, distribution (18.4) was replaced by a logarithmically binned one (600 bins); the relative error of this replacement does not exceed $3 \cdot 10^{-5}$. Parameter estimation was done by least squares (curve_fit from scipy.optimize).

## 18.2. Distinguishability of the Mechanisms Generating Learning Curves

*Problem statement*. Given: three mechanisms that generate, in this book, power-law and near-power-law LCs. **Mechanism *H*** (heterogeneity of the learners) – the averaging of exponential LCs under a gamma distribution of individual learning rates (Proposition 18); **mechanism *S*** (structure of the environment) – a power-law occurrence distribution of UF values (Propositions 19 and 34); **mechanism *E*** (homogeneous environment) – an exponential LC with a nonzero asymptote (Proposition 36). It is required to determine at what volume and accuracy of observations the generating mechanism can be recovered from the observed LC.

The corresponding mismatch curves have the form

$$(18.5)\quad x_{\Gamma}(t) = A\left(1 + \frac{t}{b}\right)^{-\alpha}, \quad x_{\mathrm{S}}(t) = A \sum_{k} p_k (1 - p_k)^t,$$

$$x_{\mathrm{E}}(t) = c + A\, e^{-\gamma t},$$

where $A$ is a scale factor, $b$ is a time-scale parameter, $\alpha$ is the exponent of the power-law LC, $c$ is the asymptotic (irreducible) mismatch level, and $\gamma$ is the learning rate. Family $H$ contains three parameters to be estimated, family $S$ two ($A$ and $\beta$), and family $E$ three.

*Trial* 1: *numerical closeness*. The curve $x_S$ with exponent $\beta$ was fitted by the curve $x_H$ using least squares over the window $t \in [1; T]$. The results are given in Table 9, where $\beta$ is the exponent of occurrence distribution (18.4); $T$ is the right end of the observation window (the number of attempts); $\alpha_{\mathrm{th}} = \beta / (1 + \beta)$ is the theoretical exponent of the power-law LC (Proposition 19); $\hat{\alpha}$ is the exponent estimate obtained by fitting the three-parameter curve $x_H$; $d_{\max}$ is the maximum discrepancy between the two curves as a percentage of the range of values; and RMSE is the root-mean-square discrepancy of the same curves in absolute learning-level units.

*Table 9. Closeness of the curves generated by mechanisms H and S*

| $\beta$ | $T$ | $\alpha_{\mathrm{th}}$ | $\hat{\alpha}$ | $d_{\max}$ | **RMSE** |
|---|---|---|---|---|---|
| 0.5 | 100 | 0.333 | 0.334 | 1.8 | 0.0021 |
| 0.5 | 1000 | 0.333 | 0.335 | 1.5 | 0.0015 |

| $\beta$ | $T$ | $\alpha_{th}$ | $\hat{\alpha}$ | $d_{max}$ | RMSE |
|---|---|---|---|---|---|
| 0.5 | 10000 | 0.333 | 0.336 | 1.4 | 0.0014 |
| 1.0 | 100 | 0.500 | 0.464 | 2.0 | 0.0042 |
| 1.0 | 1000 | 0.500 | 0.476 | 2.4 | 0.0037 |
| 1.0 | 10000 | 0.500 | 0.478 | 2.4 | 0.0035 |
| 2.0 | 100 | 0.667 | 0.557 | 9.2 | 0.0155 |
| 2.0 | 1000 | 0.667 | 0.584 | 9.7 | 0.0121 |
| 2.0 | 10000 | 0.667 | 0.582 | 9.5 | 0.0109 |

Observation 1. For $\beta \leq 1$, the curves generated by mechanisms $H$ and $S$ diverge by no more than 2.4% of the range (RMSE $\leq$ 0.004) over a window spanning four orders of magnitude in the number of attempts.

In other words, two different explanations (the spread of the learners' individual characteristics and the heavy tail of the situation occurrence distribution) produce curves that differ by an amount an order of magnitude smaller than the typical error of any well-designed psychological or industrial experiment (Fig. 71). Only at $\beta = 2$ does the discrepancy reach 9.5%, i.e., become potentially detectable.

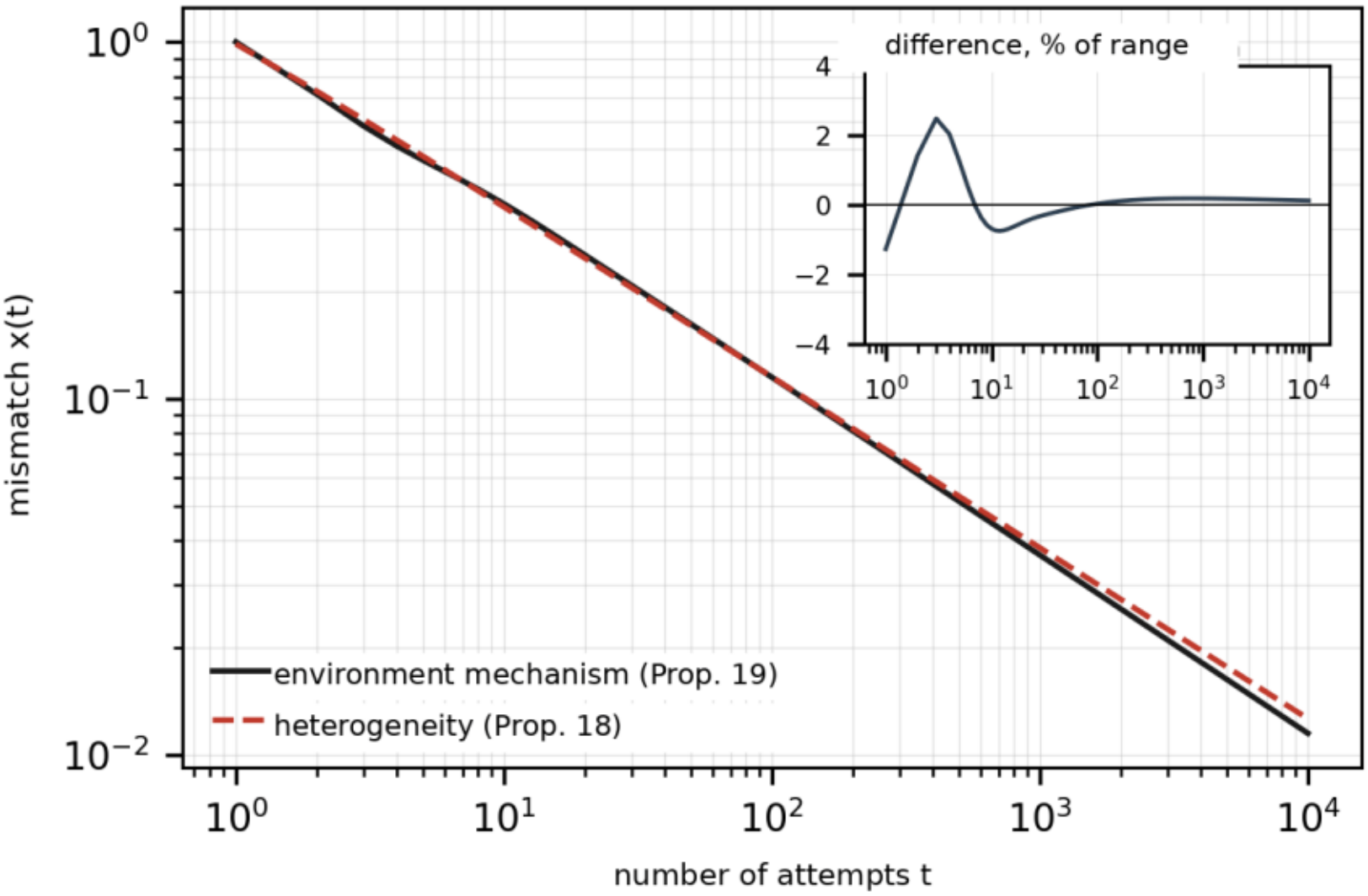

*Fig. 71. Learning curves generated by the environment mechanism and the heterogeneity mechanism ($\beta = 1$);*
*the inset shows their difference as a percentage of the range*

<u>Observation 2.</u> The local slope of the curve $x_S$ in double logarithmic coordinates reproduces the theoretical value $\alpha = \beta / (1 + \beta)$ to four decimal places already at $t \sim 10^2$.

The estimate of the same exponent obtained by fitting the three-parameter curve $x_H$ is systematically low: 0.58 instead of 0.67 at $\beta = 2$, and 0.48 instead of 0.50 at $\beta = 1$. The reason is that the free parameters $A$ and $b$ absorb the curvature of the initial segment. The practical consequence matters for Chapter 12 and for Section 15.5: the exponent of a power-law LC should be estimated from the local slope on a sufficiently distant segment rather than by fitting a three-parameter curve over the entire observation range.

*Trial* 2: *recovering the mechanism from noisy data*. The scheme of the computational experiment is as follows. A curve of one of the three mechanisms (18.5) is generated; the parameters are chosen so that all three curves decrease over the observation window from 1 to about 0.2. The observations have the form $y_i = x(t_i) + \sigma\, \varepsilon_i$, where $t_i = i = 1, \ldots, T$ are the attempt numbers, $T$ is the number of observations, $\sigma$ is the root-mean-square observation noise level expressed as a fraction of the initial mismatch, and $\varepsilon_i$ are independent standard normal random variables. Each of the three families

(18.5) was then fitted by least squares, and the mechanism is selected by the Akaike information criterion

$$(18.6)\ \mathrm{AIC} = T \ln\left(\frac{\mathrm{RSS}}{T}\right) + 2\,m,$$

where RSS is the residual sum of squares of the fit, $m$ is the number of estimated parameters of the family, and $T$ is the number of observations. The number of repetitions of each combination ($T$; $\sigma$) is 200. The result is the share of correctly recognized mechanisms; when choosing between two mechanisms, random guessing corresponds to the value 0.5.

The main result is the distinguishability map of mechanisms $H$ and $S$ (Fig. 72). Sample values corresponding to the typical conditions of real experiments are collected in Table 10.

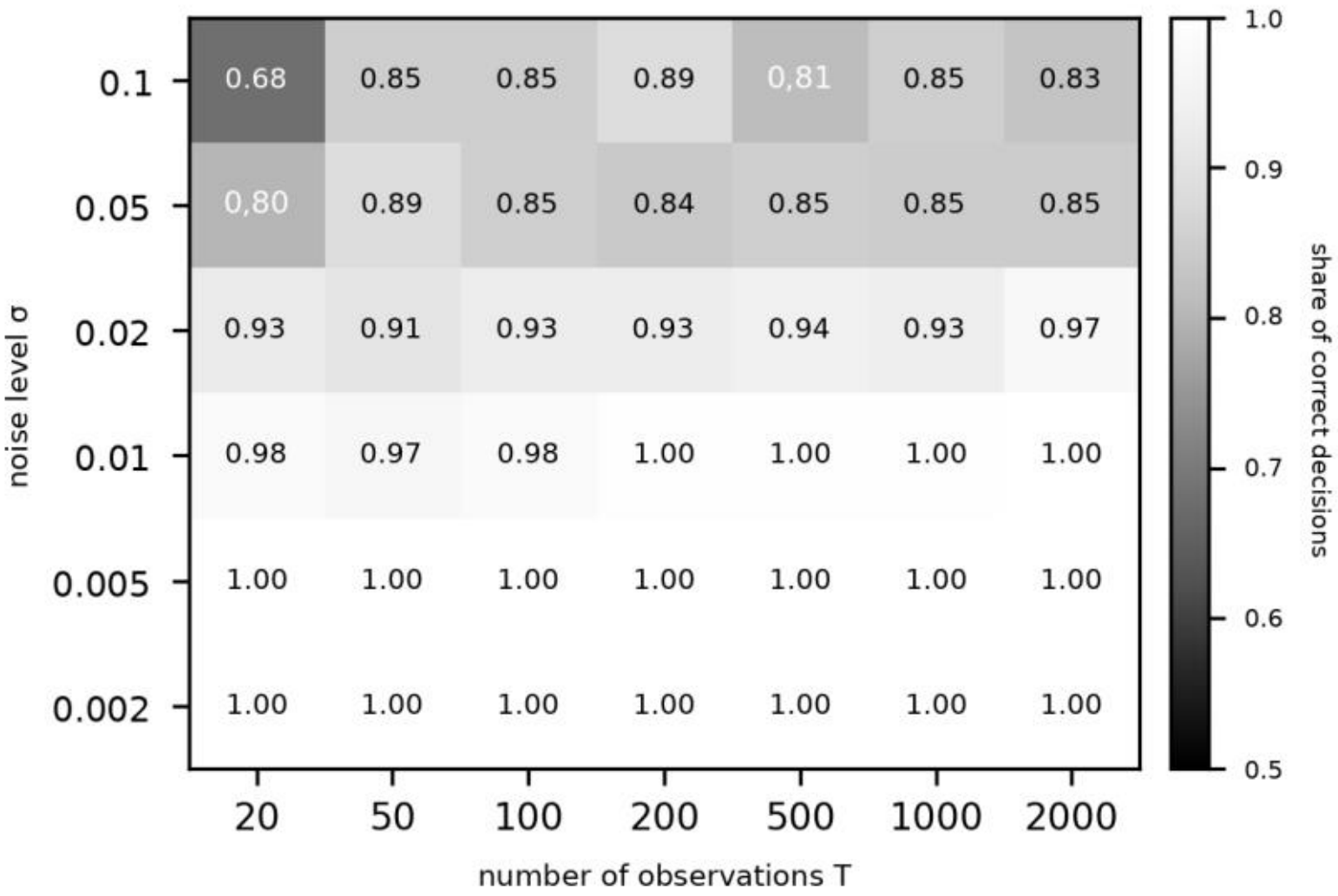

*Fig. 72. Share of correctly recognized mechanisms when choosing between heterogeneity and environment*

In Table 10, $T$ denotes the number of observations (attempts); $\sigma$ the observation noise level as a fraction of the initial mismatch; $P_{\mathrm{corr}}$ the share of correctly recognized mechanisms; $N_{\mathrm{S} \to \mathrm{H}}$ the number of cases (out of 200) in which a curve generated by the environment mechanism was attributed to the heterogeneity mechanism; and $N_{\mathrm{H} \to \mathrm{S}}$ the number of opposite errors.

*Table 10. Distinguishability of the mechanisms under typical experimental conditions*

| $T$ | $\sigma$ | $P_{\text{corr}}$ | $N_{S \to H}$ | $N_{H \to S}$ |
| --- | --- | --- | --- | --- |
| 20 | 0.02 | 0.925 | 30 | 0 |
| 20 | 0.05 | 0.802 | 44 | 0 |
| 100 | 0.02 | 0.930 | 28 | 0 |
| 100 | 0.05 | 0.853 | 59 | 0 |
| 500 | 0.02 | 0.945 | 22 | 0 |
| 500 | 0.05 | 0.853 | 59 | 0 |
| 2000 | 0.02 | 0.973 | 11 | 0 |
| 2000 | 0.05 | 0.848 | 61 | 0 |

Observation 3. The mechanism is recovered reliably (the share of correct decisions is no lower than 0.97) at a noise level $\sigma \leq 0.01$, i.e., when the learning level is measured to within one percent of the range, and already with two dozen observations. At $\sigma \leq 0.005$, recognition is error-free over the entire explored range of $T$.

Observation 4. At $\sigma = 0.05$, the share of correct decisions is 0.80–0.89 and does not grow as the number of observations increases from 20 to 2000. Lengthening the experiment does not compensate for its lack of accuracy: the additional observations fall on the segment where the two curves virtually coincide. The limitation is inherent in the problem.

Observation 5. The recognition errors are sharply asymmetric. A curve generated by the environment is declared to be generated by heterogeneity in 5–30% of cases, whereas the opposite error never occurred for $T \geq 100$. The reason is that the three-parameter family $H$ can reproduce the two-parameter family $S$ with high accuracy, but not vice versa.

The practical consequence: confirmation of the hypothesis of a spread of individual learning rates obtained by fitting a Lomax curve is not, in itself, evidence for that hypothesis, since the same fit is produced by a team of homogeneous composition acting in an environment with a heavy-tailed situation occurrence distribution.

*Consequences*. Observations 1–5 give quantitative form to the monograph's second particular conclusion (see the Conclusion) about the impossibility of unambiguously recovering the learning mechanism from the observed curve. They also set the limit of applicability of the model comparison procedure based on approximation quality used in Section 15.6: when the data accuracy is worse than 2–3%, such a comparison is uninformative, whatever the duration of the observations. Finally, they explain why **the century-long dispute over the exponential versus power-law character of learning curves (Chapter 1) could not be resolved by the means of that dispute itself: the typical data of a psychological or industrial experiment lie in the region of model parameter values where distinguishing the mechanisms is impossible in principle**.

## 18.3. Environment or Learner: Variance Decomposition

*Problem statement*. The central substantive thesis of this monograph is that the shape of the learning curve is determined chiefly by the environment – more precisely, by the occurrence distribution of the situations the learner encounters – and only secondarily by the learner. In this formulation, the thesis does not admit direct testing, since it does not specify to what extent and under what conditions it is true. Let us give it a testable form: what share of the spread in LC shape is explained by the parameters of the environment, and what share by the parameters of the learner?

We take as environment factors the occurrence distribution exponent $\beta$ and the number of possible UF values $K$; as learner factors, the mastering probability $w$, the number of experience-exchanging AEs $n$, and the forgetting probability $u$. The response is the effective exponent (18.3).

*Method*. We apply the Sobol variance decomposition [279]. Let $Y$ be the response, $D = \mathrm{Var}[Y]$ its total variance, and $X_i$ the $i$-th factor. The first-order index is the share of variance explained by the $i$-th factor on its own; the total index is the share explained by it together with all its interactions with the other factors:

(18.7) $$S_i = \frac{\mathrm{Var}\left(\mathrm{E}(Y \mid X_i)\right)}{D}, \quad S_i^{\mathrm{T}} = 1 - \frac{\mathrm{Var}\left(\mathrm{E}(Y \mid X_{-i})\right)}{D},$$

where $X_{-i}$ denotes the set of all factors except the $i$-th; $S_i \in [0; 1]$ is the first-order index; $S_i^{\mathrm{T}}$ is the total index, and always $S_i \leq S_i^{\mathrm{T}}$. Group indices are defined by the same expressions with all the factors of a group fixed simultaneously. Estimation was carried out using A. Saltelli's scheme [260] with $N = 4096$ base points, which gives 24576 response evaluations per regime.

The factor ranges: $\beta \in [0.3; 4]$ and $K \in [10^2; 10^6]$ – log-uniformly; $w \in [0.05; 1]$ and $n \in [1; 20]$ – uniformly. Three regimes were considered, differing in the range of the forgetting probability: $u = 0$ (no forgetting), $u \in [0; 10^{-3}]$, and $u \in [0; 10^{-2}]$.

The results for the baseline regime $u = 0$ are given in Table 11; in it, "factor" is the designation of the varied quantity, "group" is its membership in the environment or the learner, $S$ is the first-order index, and $S^{\mathrm{T}}$ is the total index, defined by expressions (18.7). A comparison of all three regimes is shown in Fig. 73.

*Table 11. Sensitivity indices of the effective exponent* (*regime* $u = 0$)

| Factor | Group | $S$ | $S^{\mathrm{T}}$ |
|---|---|---|---|
| $\beta$ | environment | 0.809 | 0.902 |
| $K$ | environment | 0.013 | 0.017 |
| $w$ | learner | 0.006 | 0.028 |
| $n$ | learner | 0.069 | 0.100 |
| **environment, total** | | **0.825** | **0.909** |
| **learner, total** | | **0.083** | **0.126** |

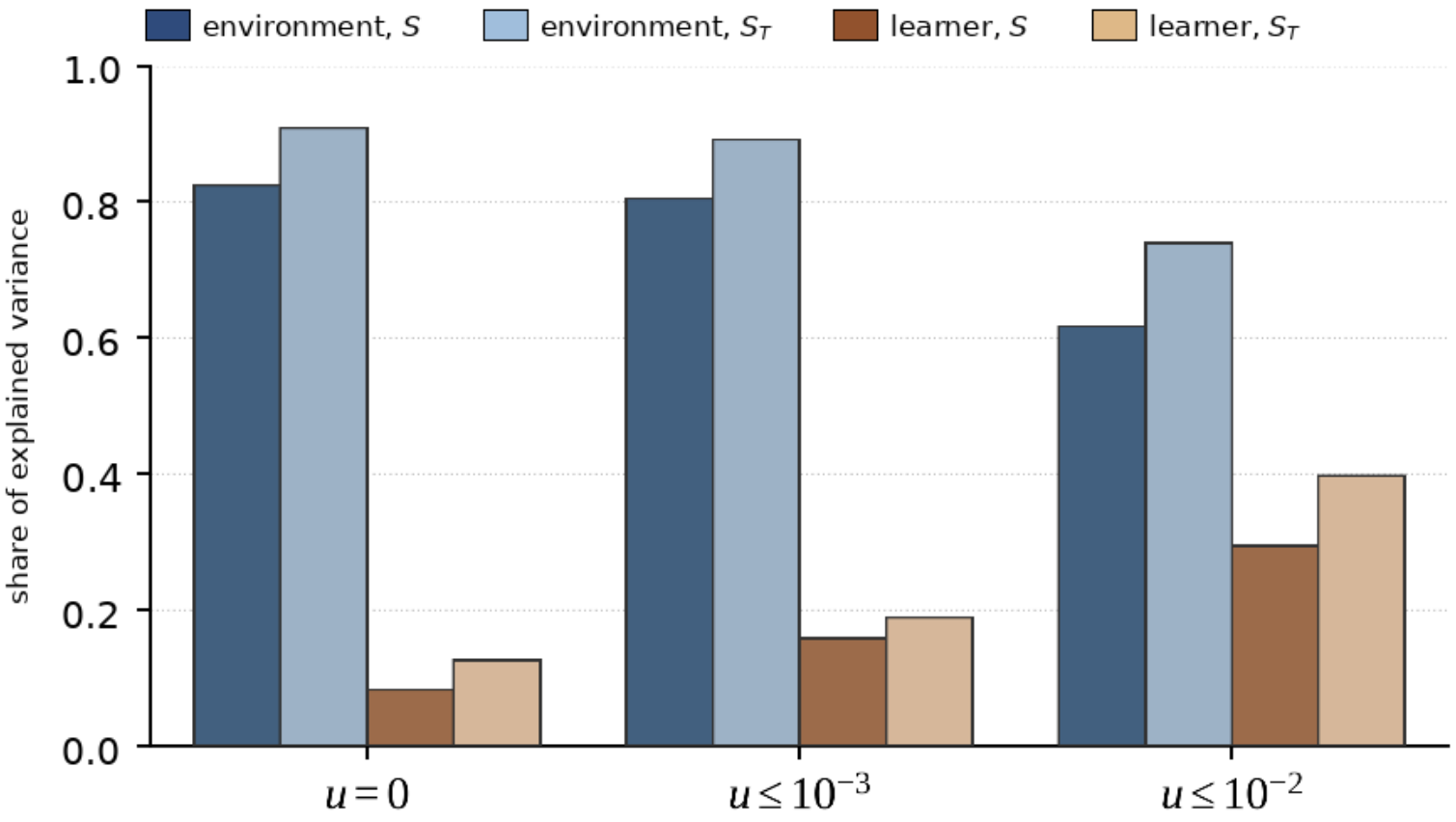

*Fig. 73. Group sensitivity indices for different ranges of the forgetting probability*

<u>Observation 6.</u> In the absence of forgetting, the structure of the environment accounts for 0.825 of the Sobol variance of the *effective exponent* (total index 0.909), with virtually all of it due to a single parameter, $\beta$ (0.809); the number of possible UF values has almost no influence (0.013). All the learner's characteristics – the mastering probability and the number of experience-exchanging elements – account for 0.083 (total index 0.126). The book's central thesis is thus confirmed quantitatively: within the model under consideration, the shape of the learning curve is determined by the environment roughly an order of magnitude more strongly than by the learner.

<u>Observation 7.</u> Forgetting changes the picture qualitatively. For $u \in [0; 10^{-2}]$, the environment's share falls to 0.618, while the learner's share rises to 0.296. The mechanism of this transition is visible from (18.1): for $u > 0$, the intensities are bounded from below, $r_k \geq u$; that is, the slow modes, which are what create the curve's heavy tail, are cut off. Beyond the characteristic time $t \sim 1 / u$, **the learning curve becomes exponential regardless of the form of the distribution** $\{p_k\}$. The dependence of the effective exponent on $\beta$ for various $u$ is shown in Fig. 74: at $u = 10^{-2}$ it virtually disappears. Thus, **the environment thesis is valid on times small compared to 1 / *u***.

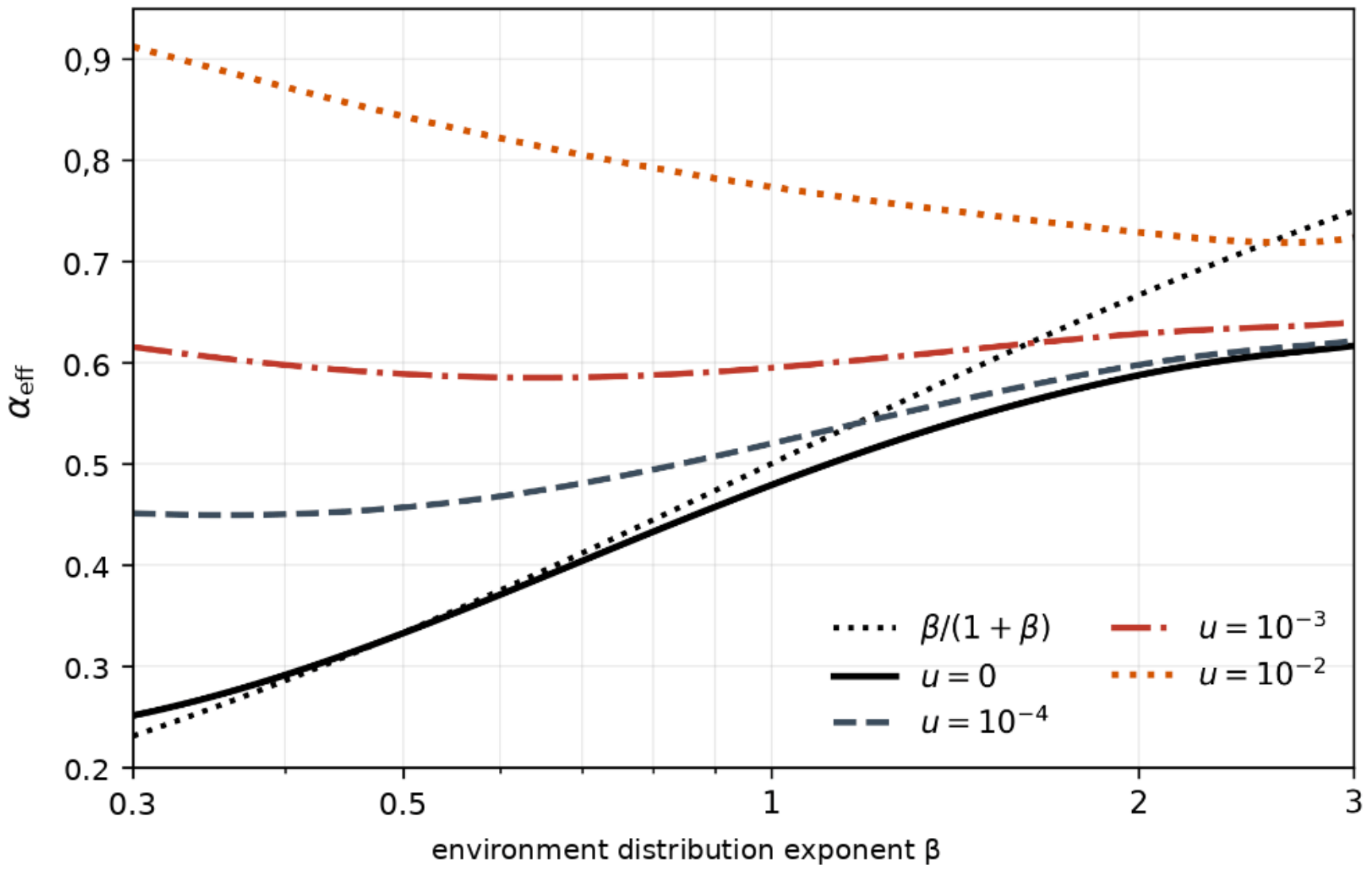

*Fig. 74. The effective exponent as a function of the environment distribution exponent for various forgetting probabilities*

Observation 7 agrees with the results of Chapter 15, where breaks in activity lead to qualitatively new LC behavior, and with the discussion of nonmonotone curves in Section 17.6: nonzero forgetting is responsible for all the effects taking the process beyond the basic model (Proposition 38). It also indicates the validity condition for the environment conclusion: that conclusion applies to activity in which what has been mastered is not lost (not forgotten) over the observation time.

## 18.4. An Experiment with a Machine Learning System

*Problem statement*. The limitation of the inverse method of model construction discussed in the Introduction is the impossibility of verifying assumptions about the internal organization of the learning system. This limitation is insurmountable for humans and animals, but for artificial neural networks it is removed: the internal organization of the learning system is fully known, and the structure of the environment, the training set size, and the possibility of transferring experience between situations are specified by the researcher. This section uses this possibility for a direct test of Proposition 34 (which is also Proposition 19): if UF values are presented independently with probabilities $p_k$ obeying a power law with exponent $\beta$, then the learning curve is a power law with exponent $\alpha = \beta / (1 + \beta)$.

*Experimental scheme*. There are $K = 20000$ UF values ("situations"). Each value $k$ is assigned a feature vector $e_k \in R^d$ of dimension $d = 24$ with independent standard normal components and a required result $z_k \in \{1, \ldots, C\}$, where $C = 8$ is the number of classes. The learning system's task is thus classification with one correct class out of $C$.

The relationship between the input and the required result is specified differently in the different regimes (see below): in regimes A and B, the result $z_k$ is assigned to each situation independently and equiprobably, i.e., it is a function only of the situation's index and not of its features; in regime C, the result is a fixed linear rule $z_k = \arg\max_c (W e_k)_c$, where $W$ is a $C \times d$ matrix with independent standard normal elements, the same for all situations. The deployment distribution $p_k$ is given by law (18.4) with $q = 1$. The training set consists of $D$ independent realizations of this distribution, i.e., pairs $(e_k, z_k)$ drawn with replacement; $D$ runs through the values 200, 400, 800, …, 25600, doubling at each step. No separate test set is formed: since the set of situations is finite and known, quality measure (18.8) is computed as the expectation over the deployment distribution, i.e., by enumerating all $K$ situations with weights $p_k$.

The learning system is a two-layer perceptron $d \to H \to C$ with the piecewise-linear ReLU activation function in the hidden layer and the normalized exponential transformation (softmax) at the output; the loss function is cross-entropy; the initial layer weights are normal with variances $2 / d$ and $1 / H$, and the biases are zero. Training is performed by stochastic gradient descent with an adaptive step (Adam with step $10^{-3}$ and momentum coefficients 0.9 and 0.999) with minibatches of size 64, randomly reshuffled in each epoch, for a fixed number of epochs equal to 200, with no early stopping and no selection of the "best" model on validation data: the network obtained after the last epoch is used, since any selection based on the deployment error would inject information about the very quantity being measured into the learning curve.

The quality measure is the error probability on the deployment distribution, normalized by the random guessing level $(C - 1) / C$:

$$(18.8)\quad x_{\text{emp}}(D) = \frac{C}{C-1} \sum_k p_k \, 1\{f_D(e_k) \neq z_k\},$$

where $f_D$ is the technology (rule) constructed by the system from a sample of size $D$, and $1\{\cdot\}$ is the indicator function. The theoretical learning curve corresponding to Proposition 34 is the share of the deployment probability mass never encountered in the training set:

$$(18.9)\quad x(D) = \sum_k p_k (1 - p_k)^D.$$

The number of epochs is chosen so that at $H = 256$ the training set error at the end of training is zero for all $D$ and all $\beta$; that is, the system has mastered everything presented to it. At $H = 16$ (regime B), zero training error is not achieved for $\beta \leq 1$ (up to 7.5% at $\beta = 0.5$), and this capacity limitation is intentional, being itself a subject of study. The computations were performed in Python; the network, the backpropagation algorithm, and the optimizer were implemented with the numpy library. Each combination ($\beta$, regime, $D$) was reproduced three times with different seeds of the pseudorandom number generator determining the features, the labeling, the composition of the training set, the initial weights, and the minibatch order; Table 12 and Figs. 75–76 give the averages over the three repetitions. The empirical learning curve was constructed from the values of $E(D)$ at eight points; its exponent $\alpha$ was estimated as the slope of a straight line fitted by least squares in double logarithmic coordinates over the segment $D \geq 800$ (the first two points were excluded to eliminate the influence of the initial segment; see Observation 2) and compared with the theoretical value $\beta / (1 + \beta)$; in addition, for regime A the mean absolute deviation $\Delta_A$ of the empirical curve from theoretical curve (18.9), taken as the exact expectation, was computed over all eight points.

The results are summarized in Table 12. In it, $\beta$ is the exponent of the situation occurrence distribution; $\alpha_A$, $\alpha_B$, $\alpha_C$ are the empirical exponents of the power-law LC obtained for regimes *A*, *B*, and *C* as the slope in double logarithmic coordinates; $\beta / (1 + \beta)$ is the theoretical value of the exponent by Proposition 34; and $\Delta_A$ is the mean absolute deviation of the regime *A* empirical curve from theoretical curve (18.9).

*Table 12. Exponents of the ANN learning curves*

| $\beta$ | $\alpha_A$ | $\alpha_B$ | $\alpha_C$ | $\beta / (1 + \beta)$ | $\Delta_A$ |
| --- | --- | --- | --- | --- | --- |
| 0.5 | 0.369 | 0.153 | 0.660 | 0.333 | 0.0026 |
| 1.0 | 0.469 | 0.415 | 0.690 | 0.500 | 0.0021 |
| 2.0 | 0.625 | 0.607 | 0.750 | 0.667 | 0.0009 |

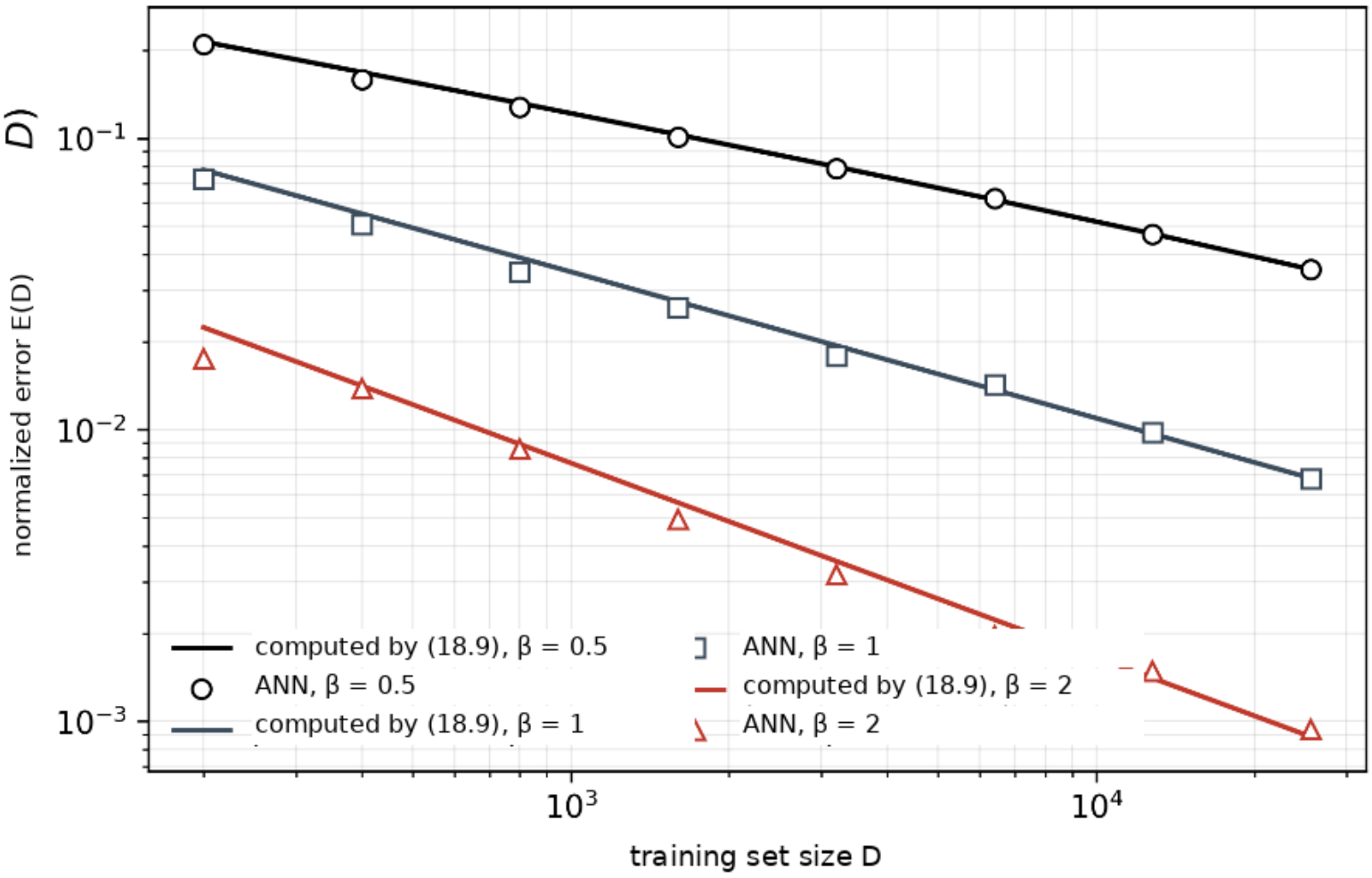

*Fig. 75. Learning curves of the neural network in regime A and the theoretical formula computation*

<u>Observation 8.</u> In regime A, the empirical learning curve of the ANN coincides with theoretical curve (18.9) with a mean absolute deviation of 0.0009 to 0.0026, while the normalized error itself varies by more than two orders of magnitude (from 0.21 to 0.0009). The empirical exponents equal 0.369, 0.469, and 0.625 for $\beta$ equal to 0.5, 1, and 2, against the theoretical 0.333, 0.500, and 0.667; the discrepancy (at most 0.04) is explained by the fact that on the finite window $D \in [800; 25600]$ and with finite $K$, the theoretical curve (18.9) itself has not yet reached its asymptotic slope. Proposition 34, obtained analytically, is thereby confirmed by a direct experiment on a learning system.

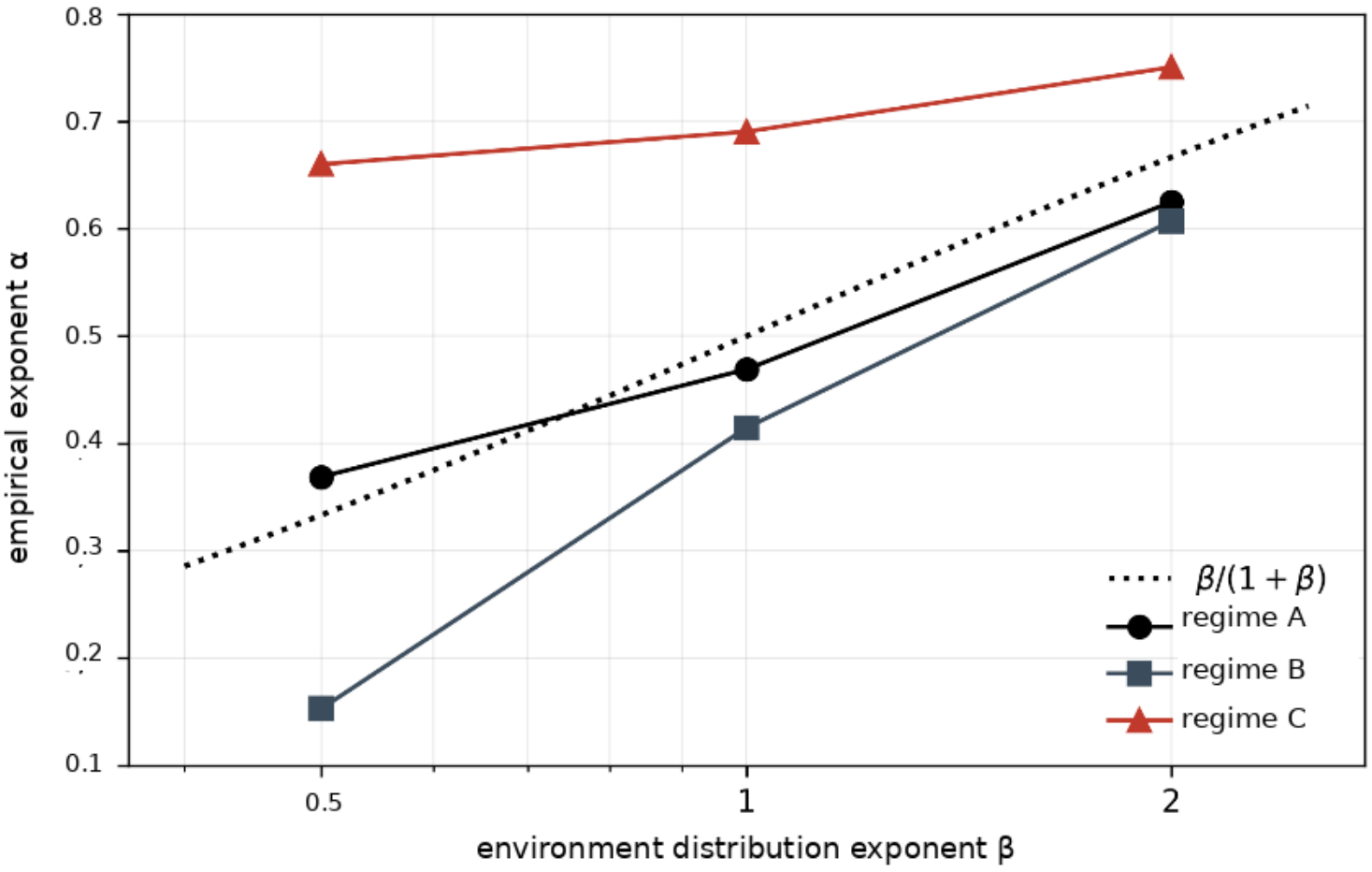

*Fig. 76. The empirical exponent of the power-law learning curve in the three training regimes*

<u>Observation 9.</u> Under limited capacity (regime B), the agreement breaks down the more strongly, the heavier the tail of the distribution: at $\beta = 0.5$, the mean deviation from the theoretical curve grows to 0.031, and the empirical exponent falls to 0.153 instead of 0.333; at $\beta = 1$, the exponent is 0.415 instead of 0.500; at $\beta = 2$, when virtually the entire probability mass is concentrated on a few situations, a capacity of 16 neurons suffices, and regime B is indistinguishable from regime A (0.607 versus 0.625). Substantively, this means that under limited capacity, rare situations are cut off: the system spends its resource on frequent situations and does not master rare ones even after they have been encountered. The training set error at $\beta = 0.5$ stays at 5–7% for any $D$. This is the same phenomenon that arose in Section 17.9 as the optimal solution of the training distribution problem (Propositions 39 and 40).

<u>Observation 10.</u> In regime C, which allows the transfer of experience between situations, the empirical exponent equals 0.660, 0.690, and 0.750 for $\beta$ equal to 0.5, 1, and 2, respectively: it lies in the narrow band 0.66–0.75, depends weakly on the occurrence distribution exponent, and for $\beta \leq 1$ substantially exceeds the theoretical value $\beta / (1 + \beta)$, while the error itself at $\beta = 0.5$ and $D = 25600$ is six times smaller than the share of unencountered "probability mass." The explanation is that if the situations are linked by a common rule, mastering one of them means partially mastering the others, and the share of unencountered "probability mass" ceases to determine the error. In this case, the shape of the learning curve is determined by the structure of the task and the organization of the learning system, and the frequency structure of the environment no longer determines it.

Observation 10 delineates the limit of applicability of the results of Section 18.3 and Chapter 12: the conclusion that the shape of the learning curve is a characteristic of the environment applies to activity that does not admit generalization across situations. These are the kinds of activity on which the power-law curves were substantiated in Sections 12.5–12.7 – debugging, assembly, and repair, where each new anomaly, each new unit, and each new fault is mastered largely independently of the others. By contrast, **for activity with a high degree of transfer (the mastering of a principle rather than a set of particular cases), the frequency structure of the environment does not determine the shape of the curve**.

## 18.5. The Optimal Training Distribution

Sections 18.2–18.4 tested the book's descriptive part. This section turns to its normative part – the problem of choosing the training distribution (Section 17.9, Propositions 39 and 40). The analytical solution of this problem was obtained in closed form, but it does not reveal what matters most for practice: how large the advantage of the optimal distribution is over the two obvious simple strategies, and how this advantage depends on the training budget. Answering this question requires computation.

*Setup*. The notation is retained from Section 17.9: $K$ is the number of UF values; $p_k$ is the deployment distribution with which the trained system encounters situations in operation; $v_k$ is the training distribution chosen by the developer; $D$ is the training budget, i.e., the number of independently presented examples. Within Model E1, the expected learning level measured under deployment conditions equals

(18.10) $L(D \mid v) = 1 - \sum_k p_k (1 - v_k)^D.$

The mismatch quantity $1 - L$ will be called the *undertraining*: it is the share of the deployment "probability mass" falling on situations never encountered during training. This quantity, rather than the learning level itself, serves as an informative measure for comparing strategies: at large budgets, the learning level of all strategies is close to unity, and the differences in it are indistinguishable by eye.

We compare three strategies: the *optimal* one $v^*$, given by Proposition 39 with the cutoff of rare situations per item 4 of Proposition 40; the *deployment* one $v \equiv p$, i.e., training with the same frequencies with which situations occur in operation; and the *uniform* one $\nu_k = 1/K$. The main measured quantity is the *equivalent budget* – the number of examples a simple strategy requires to reach the same undertraining that the optimal strategy attains with budget $D$. The ratio (see the two rightmost columns of Table 13) of the equivalent budget to $D$ shows by what factor more examples must be spent when the optimal distribution is abandoned; this measure has a direct economic meaning and does not depend on the units in which the error is measured.

The environment was specified by distribution (18.4) with exponent $\beta \in \{0.5; 1; 2\}$ and $K \in \{100; 1000; 10000\}$; the training budget varied from 2 to $10^5$. The equivalent budget was found by solving the equation via bisection.

*Verification of Proposition* 39. The control example of Section 17.9 (Table 7) was reproduced: for $K = 4$ and $p = (0.50; 0.30; 0.15; 0.05)$, the optimal distributions and the attained learning levels matched those given in the book in all five rows to three decimal places, as did the control values for the deployment and uniform strategies. Formula (17.29) is thereby confirmed.

Observation 11. Closed-form expression (17.30) for the attained criterion value is valid only for an interior solution. For a boundary solution, i.e., when rare situations are cut off, simply replacing $K$ by $m^*$ in (17.30) gives an inflated result: the cut-off situations are never mastered, and the deployment mass falling on them must be subtracted. The correct expression has the form

(18.11) $L^*(D) = 1 - \frac{(m^* - 1)^D}{J^{D-1}} - \sum_{k > m^*} p_k,$

where $J = \Sigma_{k \le m^*} p_k^{-\alpha}$, $\alpha = 1 / (D - 1)$, and $m^*$ is the support size of the optimal distribution. In the example of Section 17.9, at $D = 2$ the uncorrected formula gives 0.8125 instead of the correct value 0.6125, and the discrepancy exactly equals the cut-off mass 0.20. Note that Table 7 contains the correct values: the refinement concerns the formulation, while the computations themselves are correct.

*Size of the gain*. The main result is presented in Table 13 for the case $\beta = 1$, $K = 1000$. In the table, $D$ is the training budget; $1 - L$ is the undertraining for each of the three strategies; $m^*$ is the support size of the optimal distribution; $\kappa_d$ and $\kappa_u$ are the ratios of the equivalent budget $D_\times$ to $D$ for the deployment and uniform strategies, respectively, i.e., by what factor more examples each of them requires.

*Table 13. Comparison of three training distributions* ($\beta = 1$, $K = 1000$)

| $D$ | opt. | depl. | unif. | $m^*$ | $\kappa_d$ | $\kappa_u$ |
|---|---|---|---|---|---|---|
| 10 | $1.5 \cdot 10^{-1}$ | $2.1 \cdot 10^{-1}$ | $9.9 \cdot 10^{-1}$ | 7 | 1.9 | 187.3 |
| 30 | $6.5 \cdot 10^{-2}$ | $1.2 \cdot 10^{-1}$ | $9.7 \cdot 10^{-1}$ | 17 | 3.6 | 90.9 |
| 100 | $2.2 \cdot 10^{-2}$ | $6.8 \cdot 10^{-2}$ | $9.0 \cdot 10^{-1}$ | 53 | 9.4 | 38.2 |
| 300 | $7.3 \cdot 10^{-3}$ | $3.9 \cdot 10^{-2}$ | $7.4 \cdot 10^{-1}$ | 153 | 25.7 | 16.4 |
| 1000 | $1.8 \cdot 10^{-3}$ | $2.1 \cdot 10^{-2}$ | $3.7 \cdot 10^{-1}$ | 504 | 83.1 | 6.3 |
| 3000 | $2.2 \cdot 10^{-4}$ | $1.2 \cdot 10^{-2}$ | $5.0 \cdot 10^{-2}$ | 1000 | 293.8 | 2.8 |
| 10000 | $2.0 \cdot 10^{-7}$ | $6.3 \cdot 10^{-3}$ | $4.5 \cdot 10^{-5}$ | 1000 | 910.6 | 1.5 |

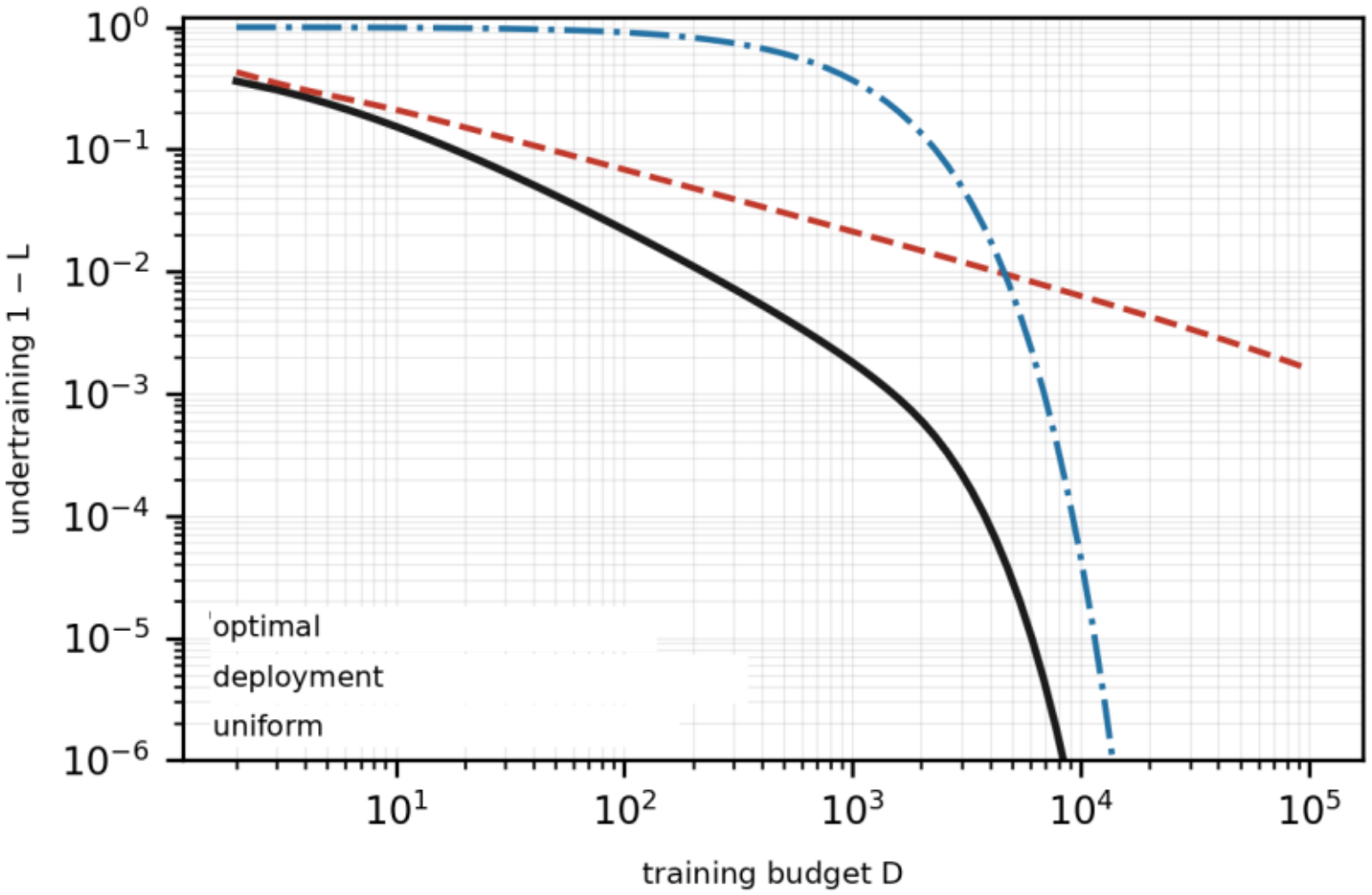

*Fig. 77. Undertraining of the three training distributions ($\beta = 1$, $K = 1000$)*

Observation 12. The advantage of the optimal distribution over the deployment one grows with the training budget, while its advantage over the uniform one shrinks. At $\beta = 1$ and $K = 1000$, the deployment strategy requires 1.9 times more examples at $D = 10$, 9.4 times more at $D = 100$, and 83 times more at $D = 1000$; the uniform strategy requires 187, 38, and 6.3 times more, respectively (Fig. 78). Both simple strategies always lose, but for opposite reasons: the deployment strategy spends examples on the repeated presentation of a few frequent situations, while the uniform one spends them on rare situations that are almost never encountered.

The size of the loss depends strongly on the heaviness of the tail of the UF distribution (the properties of the environment). At $\beta = 2$ and $K = 1000$, the deployment strategy at $D = 1000$ requires as much as $7.7 \cdot 10^3$ times more examples, whereas at $\beta = 0.5$ only 9.8 times more. The reason is that at large $\beta$ the deployment distribution concentrates on a few situations and leaves the tail virtually uncovered, whereas the optimal distribution expands its support in proportion to the budget.

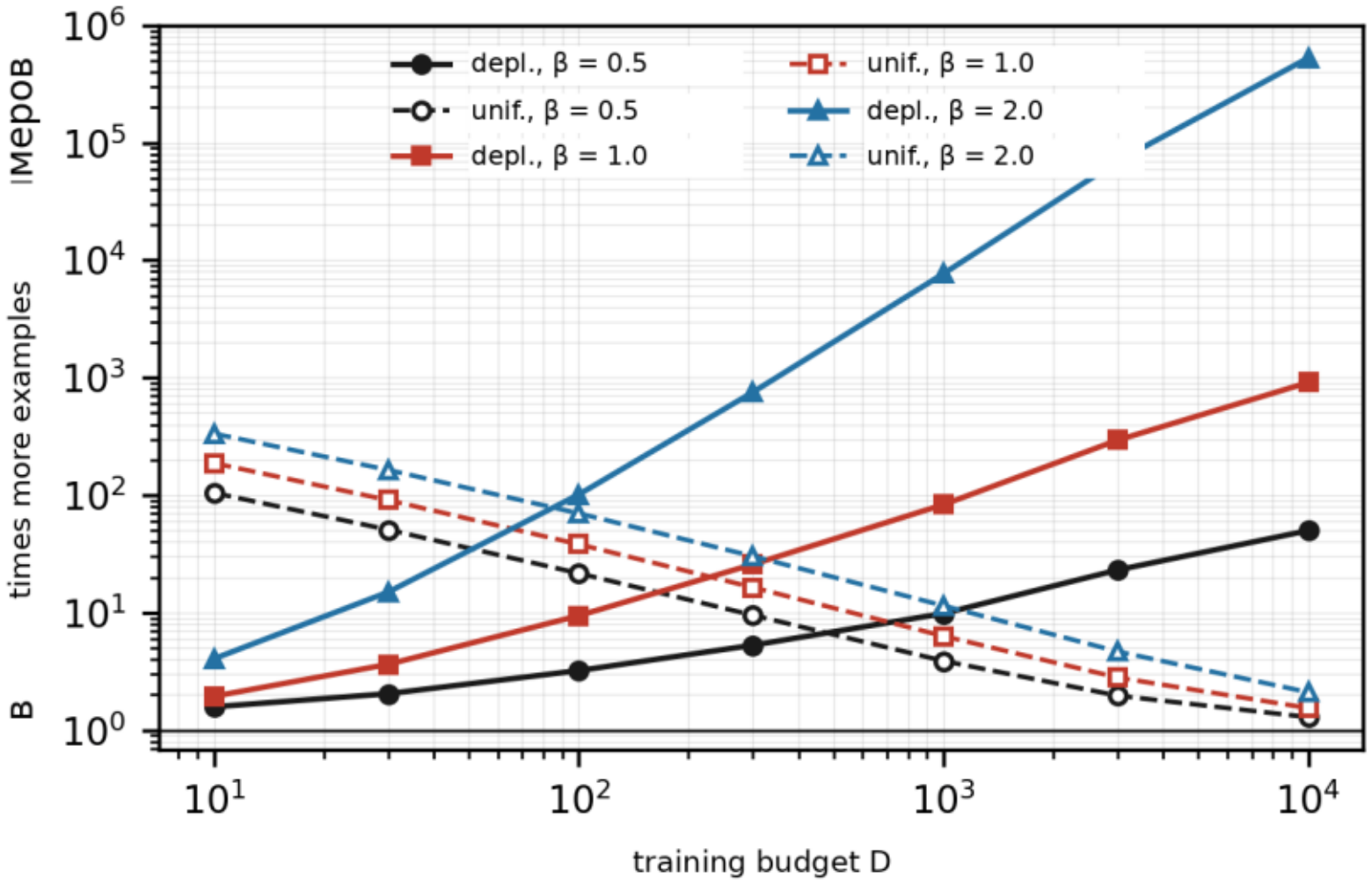

*Fig. 78. Equivalent budget of the simple strategies as a multiple of the optimal one ($K = 1000$)*

<u>Observation 13.</u> The budget at which the order of preference of the two simple strategies reverses (item 3 of Proposition 40) is proportional to the number of situations: it ranges from 2.6 to 8.4 times $K$ and grows slowly with both the environment exponent $\beta$ and $K$ itself (Table 14). In practice, therefore, when the training budget is smaller than the number of distinguishable situations, one should copy the deployment distribution, and when it exceeds that number severalfold, one should equalize.

*Table 14. The budget at which the simple strategies swap order*

| $\beta$ | $K$ | $D_\times$ | $D_\times / K$ |
| --- | --- | --- | --- |
| 0.5 | 100 | 257 | 2.6 |
| 0.5 | 1000 | 3209 | 3.2 |

| $\boldsymbol{\beta}$ | $\boldsymbol{K}$ | $\boldsymbol{D}_\times$ | $\boldsymbol{D}_\times$ / $\boldsymbol{K}$ |
|---|---|---|---|
| 0.5 | 10000 | 39009 | 3.9 |
| 1.0 | 100 | 345 | 3.4 |
| 1.0 | 1000 | 4651 | 4.7 |
| 1.0 | 10000 | 58820 | 5.9 |
| 2.0 | 100 | 498 | 5.0 |
| 2.0 | 1000 | 6730 | 6.7 |
| 2.0 | 10000 | 84168 | 8.4 |

*Structure of the optimal solution*. Item 4 of Proposition 40 establishes that rare situations are excluded from training entirely but does not answer the question of exactly how many situations remain in the support. The numerical answer turned out to be simple.

Observation 14. The support size of the optimal training distribution does not depend on the number of situations $K$ (until the support is exhausted) and is proportional to the training budget:

(18.12) $\frac{m^*(D)}{D} \rightarrow \frac{1}{1 + \beta}, \; D \rightarrow \infty.$

Agreement with the limiting value is reached already at $D$ of the order of a few hundred: at $\beta = 0.5$ the ratio is 0.667 against the theoretical 0.667, at $\beta = 1$ it is 0.500 against 0.500, and at $\beta = 2$ it is 0.334 against 0.333 (Table 15; Fig. 79).

*Table 15. The limiting share of situations in the support*

| $\boldsymbol{\beta}$ | $\boldsymbol{m}^*$ at $\boldsymbol{D} = 10^4$ | $\boldsymbol{m}^* / \boldsymbol{D}$ | $\mathbf{1 / (1 + \boldsymbol{\beta})}$ |
|---|---|---|---|
| 0.5 | 6672 | 0.667 | 0.667 |
| 1.0 | 5005 | 0.500 | 0.500 |
| 2.0 | 3338 | 0.334 | 0.333 |

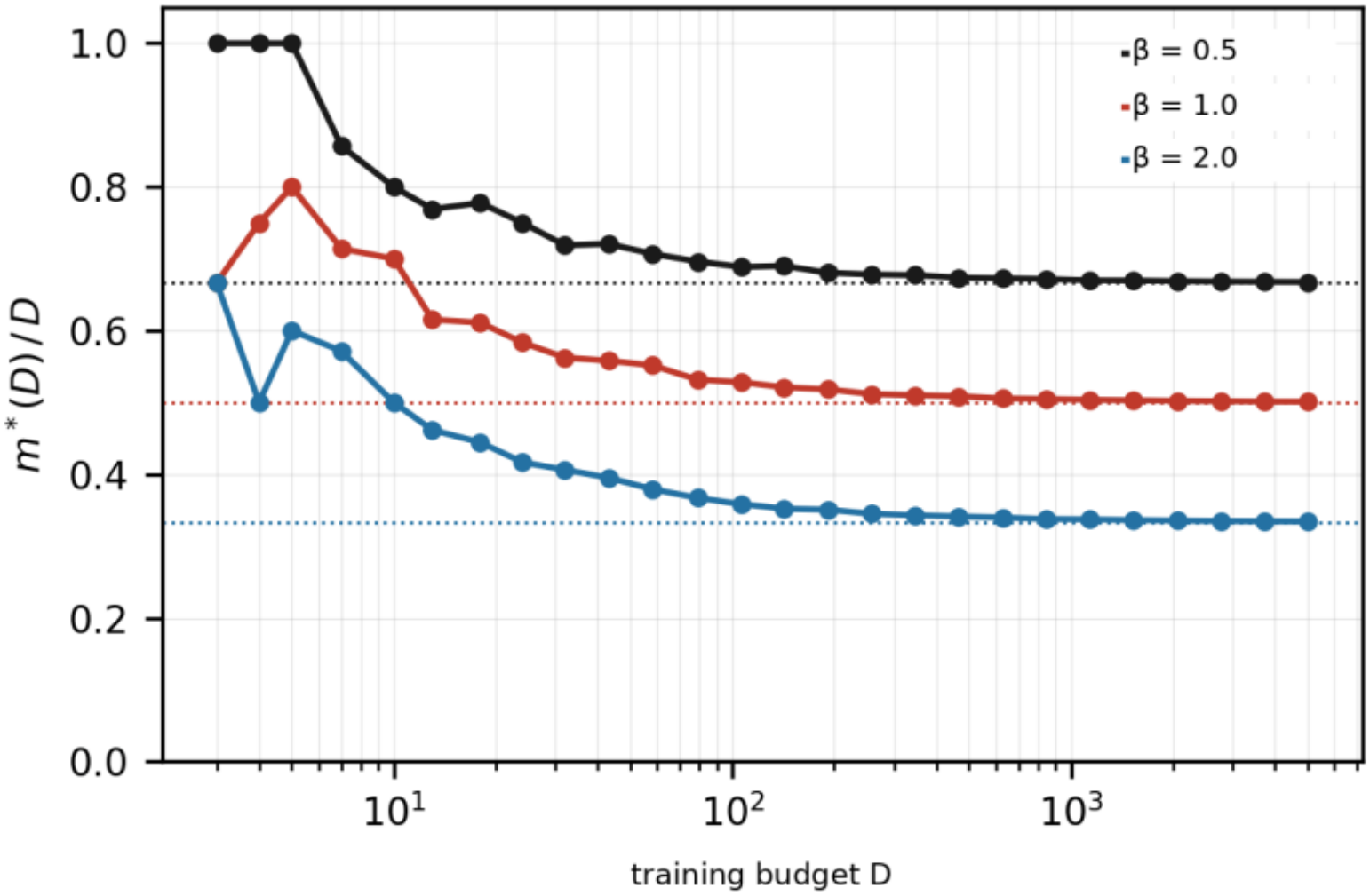

*Fig. 79. The share of the budget falling on the support of the optimal distribution*

<u>Observation 15.</u> Item 3 of Proposition 40 speaks of the existence of a budget at which the training and deployment distributions are closest. Numerically, this minimum is reached at the left edge of the range – at $D$ from 2 to 6 – after which the distance grows monotonically. The budget from which the optimal distribution is closer to the uniform one than to the deployment one lies substantially below the budget at which the simple strategies swap order, amounting to 0.2 to 0.9 times $K$. The optimal solution therefore goes over "to the side" of the uniform distribution noticeably earlier than the uniform strategy starts beating the deployment one, and over most of the practically interesting range of budgets it is closer to equalization than to copying the operating frequencies.

*Robustness to forgetting*. At the end of Section 17.9 it was stated that with nonzero forgetting, the cutoff of rare situations ceases to be optimal. This claim was tested numerically: training of duration $D$ periods was simulated with a forgetting probability $u$ per period, the learning level was measured at the end of training, and the maximization was carried out by a projected gradient method with exact Euclidean projection onto the simplex, which, unlike the exponential parameterization, produces true zeros.

<u>Observation 16.</u> In the setting with forgetting *during training*, the cutoff intensifies: at $\beta = 1$, $K = 200$, and $D = 200$, the support shrinks from 103 situations at $u = 0$ to 99 at $u = 10^{-4}$, 74 at $u = 10^{-3}$, and 30 at $u = 10^{-2}$ (Table 16). The reason is that a rare situation is presented so seldom that with nonzero forgetting it manages to be forgotten between presentations, and the example invested in it is wasted doubly. The remark of Section 17.9 refers to a different setting – forgetting during deployment with periodic retraining, where rare situations do indeed require regular repetition; for problem (17.27), however, it is incorrect.

*Table 16. Support size under nonzero forgetting*
($\beta = 1$, $K = 200$)

| $D$ | $u$ | $L$ | $m^*$ |
| --- | --- | --- | --- |
| 50 | 0 | 0.9605 | 27 |
| 50 | $10^{-4}$ | 0.9596 | 27 |
| 50 | $10^{-3}$ | 0.9521 | 26 |
| 50 | $10^{-2}$ | 0.8985 | 19 |
| 200 | 0 | 0.9914 | 103 |
| 200 | $10^{-4}$ | 0.9891 | 99 |
| 200 | $10^{-3}$ | 0.9762 | 74 |
| 200 | $10^{-2}$ | 0.9079 | 30 |

Propositions 39 and 40 have been "confirmed" numerically; two points required refinement – closed-form expression (17.30) for a boundary solution, and the caveat about forgetting. The main quantitative result is that **abandoning the optimal training distribution in favor of either of the two simple strategies costs severalfold to tens of times as much training data (far more than a few percentage points) and, with a heavy-tailed environment, thousands of times as much.** For machine learning, where the cost of a training example is directly measurable, this means that the problem of choosing the composition of the training set deserves to be solved rather than settled by default.

**Brief conclusions**. The computational experiment has made it possible to translate four of the book's claims from qualitative into quantitative form.

First. The impossibility of recovering the learning mechanism from the observed curve is a limitation of degree: the mechanism is recoverable when the data are accurate to better than one percent of the range and unrecoverable when the accuracy is worse than five percent, and in the latter case lengthening the experiment does not improve matters (Observations 3 and 4). The recognition errors are asymmetric: the environment mechanism is systematically mistaken for learner heterogeneity, but not vice versa (Observation 5).

Second. The thesis that the shape of the learning curve is determined by the environment is confirmed quantitatively: within the model used, in the absence of forgetting, the structure of the environment explains 0.83 of the variance in curve shape, and all the learner's characteristics 0.08 (Observation 6). The thesis, however, has two conditions of applicability not formulated before: observation must take place on times small compared to the inverse forgetting probability (Observation 7), and the activity being mastered must not admit substantial transfer of experience between situations (Observation 10).

Third. Proposition 34 (which is also Proposition 19) has been tested by a direct experiment on a learning system of known internal organization and was confirmed to three decimal places while the error varied over two orders of magnitude (Observation 8). Limiting the capacity of the learning system produces a cutoff of rare situations that qualitatively coincides with the optimal cutoff obtained in Section 17.9 (Observation 9).

In addition, a result of methodological character concerning the processing of experimental data has been obtained: the exponent of a power-law learning curve should be estimated from the local slope in double logarithmic coordinates, since the estimate from fitting a three-parameter curve is systematically low (Observation 2).

Fourth. The book's normative part has been "verified." Propositions 39 and 40 have been "confirmed" numerically, and the advantage of the optimal training distribution over the two simple strategies has been measured: abandoning it costs severalfold to tens of times as much training data, and with a heavy-tailed situation occurrence distribution thousands of times as much (Observation 12). It has also been established that the number of situations worth training on is the fraction $1 / (1 + \beta)$ of the training budget and does not depend on the total number of situations (Observation 14).

*On the limits of the method*. A computational experiment tests only the consequences of a model: the agreement of the computation with Observation 8 confirms Proposition 34 within the adopted "situation – required result" scheme, but does not prove that real learning systems are organized in exactly this way. All the observations hold only within the explored parameter ranges specified in the description of each trial, and only for the kinds of observation noise and the estimation procedures used. Extending these ranges, moving to other noise models (in particular, to the binomial distribution, natural when measuring the share of correct answers), and to other model selection criteria appear to be promising directions for further research.

# CONCLUSION

This monograph is an attempt at a systematic exposition of the mathematical models of iterative learning – from the first empirical approximations of learning curves to a unified theoretical construction that brings the disparate approaches together within a general model of activity.

Chapters 3–6 surveyed the variety of approaches that have taken shape in psychology, cybernetics, and control theory over the more than century-long history of research into the learning phenomenon: descriptive (axiomatic) models, models drawing analogies with physical and cybernetic processes, information-theoretic models, and models of collective behavior. Each of these approaches, taken on its own, explains particular empirically observed regularities of learning curves (monotonicity, convexity, saturation, the training effect) but does not answer the question of why learning curves have the shape they do and where the specific set of parameters comes from.

The answer to this question is provided by the general mathematical model of activity (Chapters 7 and 8): activity is viewed as the result of the coordinated functioning of components (cognitive, psychomotor, communicative, etc.), and the experience of activity as what allows the system to optimize this functioning as the number of attempts accumulates. The main result is that **the overwhelming majority of the known learning curve models (exponential, power-law, logistic, and their generalizations) turn out to be particular cases of a single model**, differing only in the specification of the probability distribution of the states of the external environment and the structure of interaction among the components of activity [214].

This has been shown explicitly (see, among other things, Table 17, whose left column lists the models from the survey of Chapters 3–6 and whose right column lists the models of Chapters 9–14 that include them as particular or coinciding cases – models which are, in turn, particular cases of the general model of Chapter 8): the exponential learning curve (see Chapters 9 and 11) arises under an exponential distribution of the mastering times of individual states; power-law curves (Chapter 12) under certain classes of heavy-tailed distributions, which explains their broad empirical applicability; and logistic and generalized curves (see Chapters 9 and 11) are obtained when the interdependence of states is taken into account. Rigorous bounds on learning curves (Chapter 14) have also been obtained, both for individual and for collective learning.

*Table 17. Correspondence between the general model and the particular learning models*

| **Model (Chapters 3–6)** | **Particular cases of the general model** |
| --- | --- |
| Model 3.1 (Chapter 3) | Model E6 (Chapter 9) |
| Model 3.2 (Chapter 3) | Model E2 (Chapter 9) |
| Model 3.3 (Chapter 3) | Models (9.4) (Chapter 9) and (10.13) (Chapter 10) |
| Model 3.4 (Chapter 3) | Models E2 and E3 (Chapter 9) |
| Model 3.5 (Chapter 3) | Models E2 and E3 (Chapter 9) |
| Model 4.1 (Chapter 4) | Models E2 and E3 (Chapter 9) |
| Model 4.2 (Chapter 4) | Models E2 and E3 (Chapter 9) |
| Model 4.3 (Chapter 4) | Model E2 (Chapter 9) |
| Model 4.4 (Chapter 4) | Not directly reducible[27] |
| Model 4.5 (Chapter 4) | Not directly reducible |
| Model 4.6 (Chapter 4) | Not directly reducible |
| Model 4.7 (Chapter 4) | Models E2 and E3 (Chapter 9) |
| Model 4.8 (Chapter 4) | Models E2 and E3 (Chapter 9) |
| Model 4.9 (Chapter 4) | Not directly reducible. In the particular (linear) case – Models E2 and E3 (Chapter 9). |
| Model 4.10 (Chapter 4) | The reduction is described in Chapter 17 |
| Model 5.1 (Chapter 5) | Models E2 and E3 (Chapter 9) |
| Model 5.2 (Chapter 5) | Models E2 and E3 (Chapter 9) |
| Model 5.3 (Chapter 5) | Models E2 and E3 (Chapter 9) |
| Model 5.4 (Chapter 5) | Models E4 (Chapter 9) and 4 (Chapter 15) |
| Model 5.5 (Chapter 5) | Model E6 (Chapter 9) |
| Model 5.6 (Chapter 5) | Model E6 (Chapter 9) |
| Model 5.7[28] (Chapter 5) | Models E2 and E3 (Chapter 9) |
| Model 5.8 (Chapter 5) | Models E2 and E6 (Chapter 9) |
| Model 5.9 (Chapter 5) | Models E6 (Chapter 9) and (14.9) (Chapter 14) |
| Model 6.1 (Chapter 6) | Not directly reducible |
| Model 6.2 (Chapter 6) | Not directly reducible |
| Model 6.3 (Chapter 6) | Models E2 and E3 (Chapter 9) |
| Model 6.4 (Chapter 6) | Not directly reducible |

[27] *The "irreducibility" of some models is, as a rule, due to their "exotic" formulation – in terms of physical processes, transients in automatic control systems, and the like.*

[28] *V.M. Glushkov's Model 5.7 is the most "direct" particular case of the general probabilistic model of experience mastering.*

Chapter 13 shows that the transition from *descriptive* models to *normative* ones – that is, to problems of *managing* the learning process – leads, generally speaking, to an unexpected result: in a broad class of settings, the optimal value of the efficiency criterion does not depend on how the training intensity is distributed over time, being determined solely by the total number of attempts. This means that the notion of an "optimal training schedule" is devoid of content within the basic model – nontrivial optimization problems (see Section 10.7) arise only when additional constraints are introduced: standard solutions, hierarchical structures, network-based resource allocation.

Chapter 15 extends the basic model in two practically important directions: accounting for the effects of fatigue and rest, which radically change the behavior of the learning curve in cyclic activity with breaks. And Chapter 10 extends it to the application of the theory to modeling technologies, where the learning curve turns out to be just one element of a broader complex of models for managing technology development and adoption.

Chapter 16 extends the learning models to the processes of self-reflection – the subject's analysis of their own activity and its results. It is shown that if self-reflection does not change the experience curve itself – that is, if the subject gains no qualitatively new information in the course of the activity – then maximizing the initial training period is optimal, and alternating training with productive activity is pointless (Propositions 32 and 33 and their corollary). This yields an operational criterion for the meaningfulness of self-reflection: it is justified to the extent that it changes the rate of subsequent learning; in the example considered, initial training loses its point if self-reflection increases the learning rate at least twofold.

Chapter 17 relates the general model to modern machine learning. It is shown that the term "learning curve" there covers three different sections of a single phenomenon – in the sample size, in the number of iterations, and in the compute budget – whose conflation is a source of terminological confusion. The chapter's main result is that both lines of explanation of power-law curves, developed in Chapter 12 on the material of debugging, assembly, and repair activities, have been independently reproduced for ANNs, with coinciding formulas: Proposition 34 is Proposition 19, and Proposition 35 is the spectral form of Proposition 18. The exponential curves of machine learning are generated by the same constant-contraction-coefficient mechanism that was discovered much earlier and described in Chapters 3 and 4; the nonmonotone curves (double descent, delayed generalization, emergent abilities) are consistent with the general model and point to the need to account for forgetting or for nonstationarity of external conditions (Proposition 38).

Chapter 18 presents a computational experiment that gives quantitative form to three of the book's claims. First, the distinguishability of the mechanisms generating power-law learning curves has been measured: the mechanism is recoverable from the observed curve when the data are accurate to better than one percent of the range and indistinguishable when the accuracy is worse than five percent, and in the latter case increasing the number of observations does not improve matters. Second, the thesis that the shape of the learning curve is determined by the environment has been confirmed, within the model used, by variance decomposition: in the absence of forgetting, the structure of the environment explains 0.83 of the variance in curve shape, while all the learner's characteristics explain 0.08; with appreciable forgetting the relationship changes, since beyond the characteristic time inverse to the forgetting probability the curve becomes exponential regardless of the environment's structure. Third, Proposition 34 has been tested by a direct experiment on an artificial neural network and was confirmed to three decimal places while the error varied over two orders of magnitude.

Thus, the main conclusion of this monograph is that the variety of empirical learning curve models proposed independently throughout the 20th and early 21st centuries are mutually consistent and describe different aspects of one and the same general model of activity. This opens the way both to systematizing the accumulated empirical material and to posing new problems – above all, those associated with empirically testing the general model's predictions for the classes of problems for which particular models have not yet been explicitly derived, and with the further development of the theory of learning management.

**Main results. First,** more than thirty models of iterative learning proposed since the end of the 19th century have been systematized, and it has been shown that all of them ultimately rest on one of the following assumptions (or on all of them at once): stationarity of the characteristics of the learning system and the external conditions, or a large number of homogeneous elements over which averaging is performed, or linearity of the dynamic dependences (Chapter 6). Second, a general experience formation model has been constructed (Chapters 7 and 8), in which the learning level is defined as the probability that the realized value of the uncertainty factor has already been mastered and not forgotten, and the learning curve is derived rather than postulated. Third, within this model the exponential, logistic, hyperbolic, and power-law learning curves, as well as curves with plateaus and with forgetting, have been obtained and studied as particular cases (Chapters 9–12). Moreover, the *self-learning models*, in which the learning level in one process is a condition for another learning process, capture the effects of *skill transfer*, *skill interference*, *overlearning*, and the presence of a *plateau* as a period of skill restructuring – that is, the phenomena that the psychology of learning regards as decisive for skill formation.

Fourth, the nature of power-law learning curves has been established: they are generated either by the averaging of exponential curves under a gamma distribution of individual learning rates (Proposition 18) or by a power-law occurrence distribution of situations, with the exponents linked by an explicit formula (Proposition 19); both hypotheses agree with the processing of experimental data on cognitive and motor skills, as well as on debugging, assembly, and repair activities (Chapter 12).

Fifth, a number of learning management problems have been solved: it has been shown that in iterative learning the value of the efficiency criterion does not depend on the distribution of training intensity over time, being determined by the total number of attempts (Proposition 23); that the uniform partition of the set of states of the external environment is asymptotically optimal (Proposition 13, Theorems 1 and 2); that a single transition from developing a technology to its productive use is optimal (Propositions 11 and 12); and that with a limited number of training presentations, the optimal training distribution differs from the deployment one, is written out in closed form, and prescribes the complete exclusion of rare situations from training, tending to the uniform one as the training budget grows (Propositions 39 and 40).

Sixth, two-sided bounds on learning curves have been obtained for individual and joint learning (Chapter 14), and the basic model has been extended to the effects of fatigue and rest, with the optimal timing and duration of breaks derived (Propositions 29–31, Chapter 15).

**Conclusions.** The main substantive conclusion was formulated above: the variety of empirical learning curve models describes different aspects of one and the same general model of activity. Four particular conclusions follow from it. First: the shape of the learning curve is primarily a characteristic of the environment – more precisely, of the occurrence distribution of the situations the learner encounters – and only secondarily of the learner; the exponential corresponds to a homogeneous environment, the power-law curve to an environment with a "heavy tail" of rare situations, i.e., to the complex character of the activity being mastered. Second: the observed learning curve does not allow the learning mechanism to be recovered unambiguously – heterogeneity of the learners, the spectral structure of the task, and the frequency structure of the environment generate curves indistin-guishable in shape. This is a direct manifestation of the limitation of the inverse method of model construction discussed in the Introduction, and it must be borne in mind in any attempt to judge the organization of a learning system from its learning curve. Third: qualitatively new effects – plateaus, nonmonotonicity, deterioration after a break – require going beyond the stationarity assumptions, namely accounting for forgetting, fatigue, or variability of the external environment. Fourth: the thesis that the shape of the learning curve is a characteristic of the environment has a normative consequence – if the training environment is being designed, then the learning curve becomes an object of control. The optimal training distribution then coincides with neither the deployment nor the uniform one, but depends on the training budget, shifting from the former to the latter as the budget grows (Propositions 39 and 40).

**Prospects.** The following directions of further research appear most topical. First – extending the results to noniterative learning: threshold and linear models of collective behavior, learning in games, and the informational and strategic reflexion of agents, which remained outside the scope of this work. Second – learning management problems in network technological structures of general form, for which analytical solutions have so far been obtained only for aggregable (series-parallel) networks. Third – the consideration of three or more interacting levels of learning processes within a single self-learning model. Fourth – generalizations of the training distribution problem: unequal costs of presenting examples of different types, the need for repeated presentation for mastering, and nonzero forgetting, under which rare situations require regular repetition (in the computational experiment of Chapter 18 the cutoff then intensified rather than disappeared; see Observation 16). Fifth – an endogenous description of fatigue: in the models of Chapter 15 it is specified as a function of "absolute" time, whereas substantively it should be determined by the accumulated load, which requires introducing a resource variable with expenditure and recovery dynamics. Sixth – models of rest that allow the learning level to grow during a break (the skill consolidation effect), which the models considered cannot generate in principle. Seventh – models with several characteristic times of different scales, capable of uniformly explaining complex learning curves, including those with plateaus.

A direction outlined in Chapter 17 deserves separate mention. The rapid development of machine learning systems has given learning curve researchers what they lacked for a hundred years: the ability to run controlled experiments with learning systems of known internal organization, in which the sample size, the structure of the environment, and the forgetting mechanism can all be varied at will. Testing the general model's predictions under these conditions is the shortest path for the regularities of iterative learning to turn from a collection of plausible hypotheses into a complete theory, coherent and testable. The first steps along this path have been taken in Chapter 18; its results show that such testing is feasible and can yield answers inaccessible to analytical study.

# MAIN NOTATION AND ABBREVIATIONS

## 1. Lowercase Latin letters

| Symbol | Meaning / notes |
| --- | --- |
| $t$ | discrete or continuous time |
| $x$ | the value of the learning level, or the magnitude of the error/mismatch, at time $t$ |
| $k$ | index of the UF (uncertainty factor) state, $k = 1, …, K$ |
| $i$, $j$ | indices of AEs (agents) / hypotheses / components of activity |
| $n$ | number of AEs (agents) in the team |
| $p_k$ | probability of the realization of the $k$-th UF state (deployment distribution) |
| $v_k$ | training distribution |
| $w$, $w_k$ | mastering probability |
| $u$, $u_k$ | forgetting probability |
| $q_k(t)$ | probability that the $k$-th experience component has been mastered by time $t$ (partial, component-wise level) |
| $y$ | action / volume of work performed |
| $z$ | result of activity (state of the subject matter of activity) |
| $h_k$ | reward (benefit) for successfully mastering the $k$-th kind of activity |
| $c$, $c(\cdot)$ | costs (a constant or a cost function) |
| $g(\cdot)$ | mastering intensity function in the difference equation of the learning curve |
| $r_i(t)$ | qualification (type) of agent $i$ in the team models; identified with the individual learning curve: $r_i(t) \equiv L_{\mathrm{i}}(t)$ |
| $d$ | dimension of the feature space (Chapters 17, 18) |
| $m^*(D)$ | support size of the optimal training distribution – the number of situations included in training (Section 18.5) |

## 2. Uppercase Latin letters

| Symbol | Meaning / notes |
| --- | --- |
| $L(t)$ | learning/experience curve – the level (share of mastered UF states / probability of correct performance) at time $t$ |
| $K$ | number of possible UF values (dimension of the subject domain / technology) |
| $N$ | set of AEs (agents), $N = \{1, …, n\}$ |
| $T$ | terminal time (horizon), number of attempts |
| $N(t)$ | run length, number of attempts |
| $W = (w_1, …, w_K)$ | vector of mastering probabilities |
| $U = (u_1, …, u_K)$ | vector of forgetting probabilities |
| $T_k(\varepsilon, \cdot)$ | time to reach learning level $1 – \varepsilon$ for the $k$-th hypothesis / component |
| $Z$ | accumulated (target) result / total volume of successfully performed work |
| $C$ | number of classes (required results) in recognition problems (Chapters 17, 18) |
| $D$ | training set size, training budget (Chapters 17, 18) |
| $H$ | number of neurons in the hidden layer of the artificial neural network (Chapter 18) |
| $M$ | model size (number of parameters of the technology), Chapter 17 |
| $S_i$, $S_i^{\mathrm{T}}$ | Sobol sensitivity indices: first-order and total (Section 18.3) |
| $J$ | normalizing sum in the solution of the training distribution problem (Sections 17.9, 18.5) |

## 3. Greek letters

| Symbol | Meaning / notes |
| --- | --- |
| $\alpha$ | exponent – parameter of the power-law LC |
| $\gamma$ | learning rate (intensity) – parameter of the exponential LC |
| $\mu$ | intensity of the process of checking environment states ("learning to learn" models, logistic LC) |

| Symbol | Meaning / notes |
| --- | --- |
| $\eta$ | parameter of the power-law LC |
| $\omega$ | UF (uncertainty factor) state, $\omega \in \Omega$ |
| $\theta$ | continuous state of nature |
| $\tau$ | moment when rest / switching begins, or auxiliary time |
| $\Delta$, $\Delta_0$ | duration of rest ($\Delta_0$ – the minimum duration sufficient for full recovery) |
| $\varepsilon$ | accuracy threshold / admissible error |
| $\rho$ | in the learning models – the state discrimination threshold / minimum probability in a partition; in the activity model – a characteristic of passive elements |
| $\alpha_{\text{eff}}$ | effective exponent of the learning curve (Chapter 18) |
| $\beta$ | exponent of the occurrence distribution of UF values (Zipf–Mandelbrot law); related to the power-law LC exponent by $\alpha = \beta / (1 + \beta)$ |
| $\zeta$ | normalizing factor of the occurrence distribution of UF values |
| $\sigma$ | root-mean-square observation noise level as a fraction of the initial mismatch (Section 18.2) |
| $\kappa_{\text{d}}$, $\kappa_{\text{u}}$ | ratio of the equivalent training budget to the optimal one for the deployment and uniform strategies (Section 18.5) |

## 4. Sets, operators, functions

| Symbol | Meaning / notes |
| --- | --- |
| $E[\cdot]$ | expectation operator |
| $\Pr(\cdot)$ | probability of an event |
| $\mathrm{I}\{\cdot\}$ | indicator function |
| $\Omega$ | set of possible UF values |
| arg max / arg min | point of maximum / minimum of a function over the indicated argument |

*Note*. Two uppercase letters are used in the book in more than one sense, following the traditions of the corresponding fields. The letter $N$ without an argument denotes the set of active elements, whereas $N(t)$ with an argument denotes the mean run length (Chapters 10 and 11); confusion is excluded by the presence or absence of the argument. The letter $T$ in all sections, including Chapter 18, denotes one and the same thing – the observation horizon, i.e., the total number of attempts; in Chapter 18 it is the number of observations in a series, which is a particular case of the same meaning.

## 5. Abbreviations

| Symbol | Meaning / notes |
| --- | --- |
| IL | iterative learning |
| LC | learning curve |
| UF | uncertainty factor(s) |
| AE | active element |
| AS | active system |
| CA | complex activity |
| MCA | methodology of complex activity |
| SEA | structural element of activity |

# INDEX